\pdfoutput=1
\documentclass[11pt]{article}

\usepackage[preprint]{acl}

\usepackage{times}
\usepackage{latexsym}
\usepackage[T1]{fontenc}
\usepackage[utf8]{inputenc}
\usepackage{microtype}
\usepackage{inconsolata}
\usepackage{graphicx}
\usepackage{amsmath,amssymb}
\usepackage{booktabs}
\usepackage{algorithm}
\usepackage{algpseudocode}
\usepackage{longtable}
\usepackage{multirow}
\usepackage{xcolor}
\usepackage{colortbl}
\usepackage{tikz}
\usepackage{eso-pic}
\usetikzlibrary{positioning,arrows.meta,fit,backgrounds,shapes.geometric}
\usepackage{pgfplots}
\pgfplotsset{compat=1.18}

\newif\ifshownotes \shownotesfalse

\makeatletter
\newif\ifpn@cell
\newcommand{\pn@is}[1]{\def\pn@tmp{#1}\ifx\@currenvir\pn@tmp\pn@celltrue\fi}
\DeclareRobustCommand{\Pending}[1]{\ifdefined\paperfinal\errmessage{a \string\Pending\space result (#1) in a final build}\fi%
  \pn@cellfalse\pn@is{tabular}\pn@is{tabular*}\pn@is{array}\pn@is{longtable}\pn@is{tabularx}%
  \ifpn@cell\else\mbox{\textcolor{black!45}{\scriptsize[pending]}}\fi}
\makeatother

\newcommand{\dci}[2]{\begin{tabular}[t]{@{}c@{}}#1\\[-1pt]{\tiny #2}\end{tabular}}

\usepackage{alphalph}
\def\paperfinal{}
\input{numbers}
\providecommand{\R}[1]{\textcolor{red}{[\detokenize{#1}?]}}
\makeatletter
\DeclareRobustCommand{\numword}[1]{\rn@word#1}
\def\rn@word\R#1{\@ifundefined{rn@#1}{\R{#1}}{\ifcase\csname rn@#1\endcsname zero\or one\or two\or three\or four\or five\or six\or seven\or eight\or nine\else\R{#1}\fi}}
\DeclareRobustCommand{\Numword}[1]{\rn@Word#1}
\def\rn@Word\R#1{\@ifundefined{rn@#1}{\R{#1}}{\ifcase\csname rn@#1\endcsname Zero\or One\or Two\or Three\or Four\or Five\or Six\or Seven\or Eight\or Nine\else\R{#1}\fi}}
\makeatother

\newcommand{\sysname}{Knack}
\newcommand{\sharedlist}{lexical-dense shortlist}
\newcommand{\ownlist}{learned shortlist}
\newcommand{\refmodel}{27B reference}
\newcommand{\fetchhead}{fetch head}

\usepgfplotslibrary{fillbetween,groupplots}
\definecolor{bm-banking}{HTML}{0072B2}
\definecolor{bm-clinc}{HTML}{56B4E9}
\definecolor{bm-ng20}{HTML}{009E73}
\definecolor{bm-reuters}{HTML}{E69F00}
\definecolor{bm-aapd}{HTML}{D55E00}
\definecolor{bm-eurlex100}{HTML}{CC79A7}
\definecolor{bm-mesh}{HTML}{000000}
\definecolor{bm-eurlex}{HTML}{8C8C8C}
\pgfplotsset{
  bm/banking/.style={color=bm-banking, mark=*},
  bm/clinc/.style={color=bm-clinc, mark=square*},
  bm/ng20/.style={color=bm-ng20, mark=triangle*},
  bm/reuters/.style={color=bm-reuters, mark=diamond*},
  bm/aapd/.style={color=bm-aapd, mark=pentagon*},
  bm/eurlex100/.style={color=bm-eurlex100, mark=o, dashed, mark options={solid}},
  bm/mesh/.style={color=bm-mesh, mark=square, dashed, mark options={solid}},
  bm/eurlex/.style={color=bm-eurlex, mark=triangle, dashed, mark options={solid}},
  seedband/.style={fill opacity=0.15, forget plot},
  knackaxis/.style={tick label style={font=\scriptsize}, label style={font=\scriptsize},
    title style={font=\scriptsize}, ymajorgrids, xmajorgrids, axis line style={gray}, every axis plot/.append style={
    semithick, mark size=1.3pt}},
}
\colorlet{kmergedc}{violet!55}
\colorlet{onereadc}{blue!55}
\pgfplotsset{tpanel/.style={width=0.5\textwidth, height=3.8cm, symbolic x coords={b1,b8,b32,b128,bsat}, xtick=data,
    xticklabels={1,8,32,128,sat.}, xlabel={requests in flight}, ymin=0, label style={font=\scriptsize},
    tick label style={font=\scriptsize}, title style={font=\small}, ymajorgrids, every axis plot/.append style={mark size=1.6pt}}}
\pgfplotsset{ojpanel/.style={knackaxis, xmode=log, width=0.29\textwidth, height=4.1cm, xmin=3, xmax=4000, clip mode=individual,
    enlarge y limits={upper, value=0.12},
    xlabel={docs/s at saturation $\rightarrow$}, every axis plot/.append style={mark size=1.4pt}}}
\pgfplotsset{ojgen/.style={xmin=200, xmax=450, xtick={250,300,400}, xticklabels={250,300,400}}}
\pgfplotsset{satpanel/.style={width=0.5\textwidth, height=4.5cm, xmin=0.8, xmax=600,
    xlabel={documents per second at saturation (one H100) $\rightarrow$}, label style={font=\scriptsize},
    tick label style={font=\scriptsize}, title style={font=\small}, ymajorgrids, xmajorgrids,
    every axis plot/.append style={mark size=1.6pt}}}
\colorlet{src-teacher}{bm-banking}
\colorlet{src-think}{bm-aapd}
\colorlet{src-true}{bm-ng20}
\colorlet{ns-skill}{bm-banking}
\colorlet{ns-know}{bm-aapd}
\colorlet{ns-calc}{bm-aapd}
\colorlet{ns-fact}{bm-aapd!35}
\pgfplotsset{gpanel/.style={knackaxis, width=\columnwidth, xmin=-0.1, xmax=1.2, xtick={0,0.25,0.5,0.75,1},
    xticklabels={0,.25,.50,.75,1}, xmajorgrids=false, ymajorgrids=false,
    extra x ticks={0,1}, extra x tick labels={}, extra x tick style={grid=major, grid style={densely dotted, gray}},
    error bars/x dir=both, error bars/x explicit, error bars/error bar style={semithick},
    every axis plot/.append style={only marks, mark size=1.8pt}}}
\colorlet{drS}{violet!40}
\colorlet{drK20}{violet}
\colorlet{drK100}{violet!55!black}
\pgfplotsset{rkpanel/.style={knackaxis, width=0.95\columnwidth, height=4.6cm, xmin=0.8, xmax=200,
    xtick={1,10,100}, xticklabels={1,10,100}, xminorticks=false, enlarge y limits=0.3, clip mode=individual,
    max space between ticks=16, yticklabel style={/pgf/number format/.cd, fixed, fixed zerofill, precision=2, skip 0.},
    title style={font=\scriptsize}, ymajorgrids, xmajorgrids, every axis plot/.append style={mark size=1.8pt}}}
\colorlet{szteach}{black!55}
\colorlet{szlegc}{black!65}
\pgfplotsset{szpanel/.style={knackaxis, xmode=log, scale only axis, width=0.376\columnwidth, height=2.5cm,
    xmin=0.1, xmax=12, xtick={0.1,1,10}, xticklabels={0.1,1,10}, minor xtick={0.2,0.3,0.4,0.5,0.6,0.7,0.8,0.9,2,3,4,5,6,7,8,9},
    xtick pos=bottom, ytick pos=left,
    ymin=-0.69, ymax=0.06, ytick={-0.6,-0.4,-0.2,0}, yticklabels={$-.6$,$-.4$,$-.2$,$0$},
    every axis plot/.append style={mark size=1.4pt}},
  szseg/.style={thin, draw opacity=0.45, mark=none, forget plot},
  szfrozen/.style={only marks, mark=*, mark options={fill=white, line width=0.5pt}},
  szfinal/.style={only marks, mark=*, mark options={line width=0.5pt}},
  szlegend/.style={legend to name=szleg, legend columns=3,
    legend style={font=\scriptsize, draw=none, fill=none, column sep=1.0mm, inner sep=0.5pt}},
  sznext/.style={width=26.6mm, xmin=0.1, xmax=12, xtick={0.1,1,10}, xticklabels={0.1,1,10},
    minor xtick={0.2,0.3,0.4,0.5,0.6,0.7,0.8,0.9,2,3,4,5,6,7,8,9}, xminorticks=true,
    ymin=-0.69, ymax=0.06, ytick={-0.6,-0.4,-0.2,0}, yticklabels={$-.6$,$-.4$,$-.2$,$0$},
    every axis plot/.append style={mark size=1.4pt}},
  sznextB/.style={sznext, yticklabels={}},
  szone/.style={knackaxis, scale only axis, width=56mm, height=30mm,
    xmin=0.095, xmax=12, xtick={0.1,1,10}, xticklabels={0.1,1,10},
    minor xtick={0.2,0.3,0.4,0.5,0.6,0.7,0.8,0.9,2,3,4,5,6,7,8,9}, xminorticks=true,
    ymin=-0.45, ymax=0.055, ytick={-0.4,-0.2,0}, yticklabels={$-.40$,$-.20$,$0$},
    xlabel={student parameters (billions)}, ylabel={score $-$ 27B teacher},
    ylabel style={yshift=-2pt}, xlabel style={yshift=1pt},
    grid=major, grid style={densely dashed, black!18}, axis line style={black!75},
    legend columns=3, legend style={font=\tiny, draw=none, fill=none, at={(0.5,1.03)}, anchor=south, column sep=1.2mm, inner sep=0.5pt}},
  szfroz/.style={only marks, mark=*, mark size=1.6pt, draw=black!65, fill=white, line width=0.55pt},
  szsh/.style={only marks, mark=*, mark size=1.7pt, draw=SwatchKnack, fill=white, line width=0.65pt},
  szown/.style={only marks, mark=*, mark size=1.85pt, draw=black, fill=SwatchKnack, line width=0.55pt},
  szstem/.style={color=SwatchKnack!55, thin, draw opacity=0.55, mark=none, forget plot},
  mtbar/.style={knackaxis, ybar=0.9pt, bar width=2.8pt, scale only axis, width=62mm, height=30mm,
    xmin=0.4, xmax=5.6, ymin=0.28, ymax=0.565,
    xtick={1,2,3,4,5}, xticklabels={MEL L3,{\hspace*{-2pt}CodiEsp},EURLex57K,{\hspace*{2pt}MAG-CS},MeSH},
    ytick={0.3,0.4,0.5}, yticklabels={.30,.40,.50},
    ylabel={test nDCG@5}, ylabel style={yshift=-2pt},
    xmajorgrids=false, yminorgrids=false, tick label style={font=\scriptsize},
    every axis plot/.append style={mark=none}},
  mtbT0/.style={draw=bm-banking, fill=bm-banking!22, line width=0.5pt},
  mtbT1/.style={draw=bm-aapd!85!black, fill=bm-aapd!80, line width=0.5pt},
  mtbS0/.style={draw=violet, fill=violet!18, line width=0.5pt},
  mtbS1/.style={draw=violet!85!black, fill=violet!85, line width=0.5pt},
  mtlegend/.style={legend to name=mtleg, legend columns=2,
    legend style={font=\scriptsize, draw=none, fill=none, column sep=2mm, inner sep=1pt,
      /tikz/every even column/.append style={column sep=3mm}}},
  tzgroup/.style={knackaxis, xmode=log, scale only axis, width=21.8mm, height=23.5mm,
    enlarge y limits={0.12}, clip=false, xmin=7, xmax=1.5e4,
    xtick={1e1,1e2,1e3,1e4}, xticklabels={0,100,1k,10k}, xminorticks=false, xtick pos=bottom, ytick pos=left,
    title style={align=center, font=\scriptsize, yshift=-1mm},
    every axis plot/.append style={semithick}},
  s1axis/.style={knackaxis, scale only axis, width=52mm, height=31mm,
    xmin=0.38, xmax=0.86, ymin=0.0, ymax=0.59,
    xtick={0.4,0.5,0.6,0.7,0.8}, xticklabels={.40,.50,.60,.70,.80},
    ytick={0.1,0.2,0.3,0.4,0.5}, yticklabels={.10,.20,.30,.40,.50},
    xlabel={MASSIVE accuracy $\uparrow$}, ylabel={EURLex57K nDCG@5 $\uparrow$},
    ylabel style={yshift=-2pt}, xlabel style={yshift=1pt},
    grid=major, grid style={densely dashed, black!22}, axis line style={black!75}},
  s1mKnack/.style={only marks, mark=*, mark size=2.4pt, draw=black, fill=SwatchKnack, line width=0.6pt},
  s1mKev/.style={only marks, mark=square*, mark size=1.9pt, draw=black, fill=SwatchKev, line width=0.5pt},
  s1mKevOpen/.style={only marks, mark=square*, mark size=1.9pt, draw=black, fill=SwatchKev!35, line width=0.5pt},
  s1mLaya/.style={only marks, mark=*, mark size=1.9pt, draw=black, fill=SwatchLaya, line width=0.5pt},
  s1mLayaOpen/.style={only marks, mark=*, mark size=1.9pt, draw=black, fill=SwatchLaya!35, line width=0.5pt},
  s1mJeva/.style={only marks, mark=diamond*, mark size=2.1pt, draw=black, fill=SwatchJeva, line width=0.5pt},
  s1mJevaOpen/.style={only marks, mark=diamond*, mark size=2.1pt, draw=black, fill=SwatchJeva!35, line width=0.5pt},
  s1mOther/.style={only marks, mark=*, mark size=1.9pt, draw=black, fill=SwatchQwen, line width=0.5pt}}
\definecolor{KnackWinCell}{HTML}{FFE5A0}
\definecolor{KnackRowColor}{HTML}{FBECEC}
\colorlet{SwatchKnack}{violet}
\definecolor{SwatchQwen}{HTML}{0072B2}
\definecolor{SwatchKev}{HTML}{F6D56A}
\definecolor{SwatchLaya}{HTML}{B2483F}
\definecolor{SwatchJeva}{HTML}{8C6D31}
\definecolor{SwatchBig}{HTML}{009E73}
\newcommand{\ModelKey}[1]{\textcolor{#1}{\rule{0.75ex}{0.75ex}}\,}
\makeatletter
\def\rn@B#1\R#2{\@ifundefined{rn@bold.#1.#2}{\rn@missing{bold.#1.#2}\R{#2}}{\expandafter\ifx
  \csname rn@bold.#1.#2\endcsname\rn@yes\cellcolor{KnackWinCell}\textbf{\R{#2}}\else\R{#2}\fi}}
\makeatother
\tikzset{szband/.style={fill=black, fill opacity=0.07, draw=none},
  szline/.style={densely dashed, thin, szteach},
  szlabel/.style={anchor=north west, font=\tiny, inner sep=1pt, text=szteach, xshift=1pt, yshift=-1pt},
  szbandlabel/.style={yshift=3pt, rotate=90, anchor=west, font=\tiny, inner sep=0.5pt, text=szteach},
  s1pin/.style={pin edge={black!50, thin, shorten <=1pt}, font=\scriptsize, inner sep=1pt},
  s1pLaya/.style={pin={[s1pin, text=SwatchLaya, pin distance=3.6mm]22:{Laya (0.4B)}}},
  s1pKev08/.style={pin={[s1pin, text=black!85, pin distance=4mm]15:{Kev-0.8B}}},
  s1pKev4/.style={pin={[s1pin, text=black!85, pin distance=4.5mm]196:{Kev-4B}}},
  s1pJeva/.style={pin={[s1pin, text=SwatchJeva!90!black, pin distance=4.2mm]232:{Jeva-4B}}},
  s1pSemif/.style={pin={[s1pin, text=SwatchQwen!85!black, pin distance=4.5mm]164:{SemIf-4B}}},
  s1pCygnet/.style={pin={[s1pin, text=SwatchQwen!85!black, pin distance=5.5mm]184:{Cygnet-12B}}},
  s1pLayaFT/.style={pin={[s1pin, text=SwatchLaya, pin distance=7mm]180:{Laya (0.4B) + labels}}},
  s1pKev08FT/.style={pin={[s1pin, text=black!85, pin distance=5.5mm]154:{Kev-0.8B + labels}}},
  s1pJevaFT/.style={pin={[s1pin, text=SwatchJeva!90!black, anchor=north, pin distance=2.6mm]275:{Jeva-4B + labels}}},
  s1pKnack/.style={label={[font=\scriptsize\bfseries, text=SwatchKnack, inner sep=1pt, yshift=-2pt, xshift=-9pt]below:{\sysname{} (0.8B)}}}}
\colorlet{OwnCell}{violet!9}
\colorlet{RefLine}{black!55}
\colorlet{PendingInk}{black!42}
\tikzset{pendnote/.style={font=\scriptsize\itshape, text=PendingInk, align=center, inner sep=1pt},
  ownstar/.style={star, star points=5, star point ratio=2.3, inner sep=1.1pt, draw=violet, fill=white, line width=0.7pt},
  sharedstar/.style={ownstar, fill=violet}}
\pgfplotsset{
  tzHeroBase/.style={knackaxis, scale only axis, height=32mm, axis lines*=left,
    axis line style={black!65, line width=0.5pt}, tick style={black!55, thin},
    tick label style={font=\scriptsize}, label style={font=\scriptsize},
    ymajorgrids=true, xmajorgrids=false, grid style={black!10, thin},
    title style={font=\scriptsize, anchor=south west, at={(0,1.04)}, inner sep=0pt}, clip=false},
  tzHeroA/.style={tzHeroBase, width=63.8mm, xmin=1.65, xmax=350, ymin=0.425, ymax=0.726,
    xtick={2,10,30,100,300}, xticklabels={2,10,30,100,300}, xminorticks=false,
    ytick={0.45,0.50,0.55,0.60,0.65,0.70}, yticklabels={.45,.50,.55,.60,.65,.70},
    xlabel style={yshift=1pt}, ylabel style={yshift=-2pt}},
  tzHeroB/.style={tzHeroBase, width=63.8mm, xmin=-75, xmax=2100, ymin=0.425, ymax=0.726,
    xtick={0,200,1000,2000}, xticklabels={0,200,1k,2k},
    ytick={0.45,0.50,0.55,0.60,0.65,0.70}, yticklabels={.45,.50,.55,.60,.65,.70},
    xlabel style={yshift=1pt}, ylabel style={yshift=-2pt}},
  tzQwenLine/.style={SwatchQwen, semithick, mark=*, mark size=1.5pt},
  tzMoePts/.style={only marks, mark=square*, mark size=1.6pt, SwatchBig!85!black},
  tzOtherPts/.style={only marks, mark=triangle*, mark size=1.65pt, black!55},
  tzKnackCurve/.style={SwatchKnack, solid, very thick, mark=*, mark size=1.55pt},
  tzSeqkdCurve/.style={SwatchQwen!85!black, densely dashdotted, semithick, mark=diamond*, mark size=1.5pt, mark options={solid}},
  tzOcatsCurve/.style={bm-reuters!85!black, semithick, mark=triangle*, mark size=1.5pt},
  tzCdCurve/.style={black!50, densely dashed, semithick, mark=square*, mark size=1.3pt},
  stairHaxis/.style={knackaxis, scale only axis, width=41.5mm, height=24mm, xmin=0.27, xmax=0.90,
    ymin=0.45, ymax=4.55, y dir=reverse, clip=false, xtick={0.3,0.4,0.5,0.6,0.7,0.8,0.9},
    xticklabels={.30,.40,.50,.60,.70,.80,.90}, xlabel={mean test score}, xlabel style={yshift=2.5pt},
    ytick={1,2,3,4}, yticklabel style={font=\tiny, align=right}, ymajorgrids=false, xmajorgrids=true,
    axis x line*=bottom, axis y line*=left, y axis line style={draw=none}, ytick style={draw=none}},
  tzStem/.style={ycomb, SwatchKnack!65, semithick, mark=none, forget plot},
  tzDot/.style={only marks, mark=*, mark size=1.35pt, draw=SwatchKnack!85!black, fill=SwatchKnack},
  tzOther/.style={only marks, mark=triangle*, mark size=1.3pt, black!55},
  ojAxis/.style={knackaxis, width=0.30\textwidth, height=3.1cm, xmin=-80, xmax=2100, xtick={0,1000,2000},
    xticklabels={0,1k,2k}, enlarge y limits={0.12}, clip=false}}
\colorlet{SwatchKnackDark}{SwatchKnack!85!black}
\colorlet{SwatchBigDark}{SwatchBig!85!black}
\colorlet{FaintLine}{black!45}
\colorlet{SubtleInk}{black!70}

\colorlet{TzAmber}{bm-reuters!85!black}
\newcommand{\tzStandaloneZone}{\fill[black!4, rounded corners=2pt] (axis cs:1.75,0.43) rectangle (axis cs:44,0.671);}
\tikzset{tzLead/.style={draw=black!35, line width=0.35pt}}
\newcommand{\tzHalos}[8]{%
  \coordinate (tzPds) at (axis cs:#1,#2);
  \coordinate (tzPglm) at (axis cs:#3,#4);
  \coordinate (tzPq27) at (axis cs:#5,#6);
  \coordinate (tzPq9) at (axis cs:#7,#8);
  \node[circle, fill=SwatchBig!18, draw=SwatchBig!45, thin, minimum size=6.6mm, inner sep=0pt] at (tzPds) {};
  \node[circle, fill=SwatchBig!18, draw=SwatchBig!45, thin, minimum size=5.7mm, inner sep=0pt] at (tzPglm) {};
  \node[circle, fill=SwatchQwen!15, draw=SwatchQwen!40, thin, minimum size=3.7mm, inner sep=0pt] at (tzPq27) {};
  \node[circle, fill=SwatchQwen!15, draw=SwatchQwen!40, thin, minimum size=2.8mm, inner sep=0pt] at (tzPq9) {};}
\newcommand{\tzHaloFn}[2]{%
  \coordinate (tzPfn) at (axis cs:#1,#2);
  \node[circle, fill=SwatchBig!18, draw=SwatchBig!45, thin, minimum size=4.8mm, inner sep=0pt] at (tzPfn) {};}
\newcommand{\tzOtherCoords}[4]{%
  \coordinate (tzPqrr4) at (axis cs:#1,#2);
  \coordinate (tzPdistil) at (axis cs:#3,#4);}
\newcommand{\tzSpeedSpan}[3]{%
  \draw[RefLine, densely dashed, thin] (axis cs:#1,#2) -- (axis cs:15.5,#2);
  \draw[SwatchKnack!80!black, densely dashed, semithick, -{Stealth[length=1.8mm,width=1.3mm]}]
    (axis cs:15.5,#2) -- (axis cs:168,#2);
  \node[fill=white, inner sep=0.8pt, font=\scriptsize\bfseries, text=SwatchKnackDark, anchor=south, yshift=0.35mm]
    at (axis cs:51.5,#2) {#3};}
\newcommand{\tzJobArc}[4]{%
  \draw[SwatchKnack, thick, densely dotted, -{Stealth[length=1.8mm,width=1.3mm]}]
    (axis cs:#1,#2) .. controls (axis cs:98,0.472) and (axis cs:162,0.545) ..
    ([xshift=-1.4mm, yshift=-2.3mm]axis cs:#3,#4);
  \node[font=\scriptsize, text=SwatchKnackDark, align=right, anchor=south east, inner sep=1pt]
    at (axis cs:122,0.542) {learns on the job\\[-1.5pt]{\tiny (same 0.8B, 1 pass)}};}
\newcommand{\tzStarA}[3]{%
  \node[circle, fill=SwatchKnack!16, minimum size=4.6mm, inner sep=0pt] at (axis cs:#1,#2) {};
  \node[sharedstar, scale=1.35] (tzKstarA) at (axis cs:#1,#2) {};
  \node[font=\scriptsize\bfseries, text=SwatchKnackDark, anchor=south east, inner sep=1pt]
    at ([xshift=3.2mm, yshift=1.4mm]tzKstarA.north) {#3};}
\newcommand{\tzLabelsA}[3]{%
  \node[font=\tiny, text=SwatchBigDark, anchor=south west, inner sep=1pt] (tzLfn) at (axis cs:2.15,0.703) {Flash-Next (#3)};
  \draw[tzLead, shorten >=0.95mm] ([xshift=4.75mm, yshift=-0.1mm]tzLfn.south west) -- (tzPfn);
  \node[font=\tiny, text=SwatchBigDark, anchor=north west, inner sep=1pt] (tzLglm) at (axis cs:3.65,0.632) {GLM-5.3 (#1)};
  \draw[tzLead, shorten >=0.95mm] ([xshift=0.8mm, yshift=0.1mm]tzLglm.north west) -- (tzPglm);
  \node[font=\tiny, text=SwatchBigDark, align=left, anchor=north west, inner sep=1pt] (tzLds) at (axis cs:2.02,0.599) {DeepSeek-V4.1\\[-1.5pt](#2)};
  \draw[tzLead, shorten >=0.95mm] (axis cs:2.3,0.600) -- (tzPds);
  \node[font=\tiny, text=SwatchQwen!85!black, anchor=south, inner sep=1pt] at (axis cs:12.4,0.684) {27B teacher};
  \node[font=\tiny, text=black!68, anchor=west, inner sep=1pt] (tzLdistil) at (axis cs:21.5,0.646) {Distilled SFT 0.8B};
  \draw[tzLead, shorten <=0.3mm, shorten >=0.85mm] (tzLdistil.west) -- (tzPdistil);
  \node[font=\tiny, text=SwatchQwen!85!black, anchor=west, inner sep=1pt] at (axis cs:25.5,0.618) {Qwen3.5-9B};
  \node[font=\tiny, text=black!68, anchor=north, inner sep=1pt] (tzLqrr) at ([yshift=-1.9mm]tzPqrr4) {Qwen3-Rr-4B};
  \draw[tzLead, shorten <=0.15mm, shorten >=0.75mm] (tzLqrr.north) -- (tzPqrr4);
  \node[font=\tiny, text=SwatchQwen!85!black, anchor=east, inner sep=1pt] at (axis cs:28.2,0.453) {Zero-shot 0.8B};}
\newcommand{\tzTeachLineB}[2]{%
  \draw[RefLine, densely dashed, semithick] (axis cs:0,#1) -- (axis cs:2040,#1);
  \node[font=\tiny, text=RefLine, anchor=south west, inner sep=1pt] at (axis cs:8,0.668) {#2};}
\newcommand{\tzStarB}[3]{%
  \node[sharedstar, scale=1.18] at (axis cs:#1,#2) {};
  \node[font=\scriptsize\bfseries, text=SwatchKnackDark, anchor=south east, inner sep=1pt]
    at (axis cs:2060,0.684) {#3};}
\newcommand{\tzCalloutsB}[5]{%
  \draw[<->, SwatchKnackDark, thin] ([yshift=1.0mm]axis cs:#1,#2) -- ([yshift=-1.0mm]axis cs:#1,#3);
  \node[font=\tiny\bfseries, text=SwatchKnackDark, anchor=west, align=left, inner sep=1pt]
    at (axis cs:268,0.542) {#4};
  \node[font=\tiny, text=TzAmber, anchor=south east, inner sep=1pt] at (axis cs:2030,0.568) {#5};}
\newcommand{\tzSeqkdLabelB}[1]{%
  \node[font=\tiny, text=SwatchQwen!85!black, anchor=north east, inner sep=1pt] at (axis cs:2040,0.633) {#1};}

\tikzset{stairTri/.style={isosceles triangle, isosceles triangle apex angle=60, shape border rotate=-90,
    fill=RefLine, draw=none, inner sep=0pt, minimum height=1.35mm}}
\newcommand{\stairRange}[7]{%
  \fill[black!22] (axis cs:#2,#1-0.22) rectangle (axis cs:#3,#1+0.22);
  \fill[SwatchKnack!82] (axis cs:#3,#1-0.22) rectangle (axis cs:#4,#1+0.22);
  \draw[black!55, line width=0.3pt] (axis cs:#2,#1-0.22) rectangle (axis cs:#4,#1+0.22);
  \node[stairTri] at ([yshift=1.45mm]axis cs:#5,#1-0.22) {};
  \node[font=\tiny\bfseries, text=SwatchKnackDark, anchor=west, inner sep=0.5pt] at ([xshift=0.4mm]axis cs:#4,#1) {#6};
  \node[font=\tiny, text=SubtleInk, anchor=west, inner sep=0.5pt] at ([xshift=1.2mm]axis cs:0.90,#1) {#7};}
\newcommand{\stairRecHead}[1]{\node[font=\tiny\bfseries, text=SubtleInk, anchor=south west, inner sep=0.5pt]
  at ([xshift=1.2mm, yshift=0.4mm]axis cs:0.90,0.45) {#1};}
\newcommand{\stairHLegend}[3]{\node[font=\tiny, anchor=south, inner sep=0pt] at ([yshift=3.6mm]axis cs:0.575,0.45)
  {\textcolor{black!22}{\rule{2.4mm}{1.5mm}}~#1\quad\textcolor{SwatchKnack!82}{\rule{2.4mm}{1.5mm}}~#2\quad
   \textcolor{RefLine}{$\blacktriangledown$}~#3};}
\colorlet{PassFrame}{violet!50}
\definecolor{StuLo}{HTML}{ECE8F7}
\definecolor{StuHi}{HTML}{CDC3EA}
\definecolor{StuEdge}{HTML}{5A4A9C}
\definecolor{HeadFill}{HTML}{FCE3C6}
\definecolor{HeadEdge}{HTML}{C8641E}
\definecolor{CtxFill}{HTML}{DCF0EC}
\definecolor{CtxEdge}{HTML}{1B7F6B}
\definecolor{TeachFill}{HTML}{E2EDF8}
\definecolor{InkGray}{HTML}{3B3B3B}
\definecolor{ChipFill}{HTML}{F4F4F2}
\definecolor{ChipEdge}{HTML}{8E8E8A}
\colorlet{FetchAccent}{HeadEdge}
\DeclareRobustCommand{\stepbadge}[1]{\tikz[baseline=(sb.base)]\node[circle, fill=InkGray, text=white,
  font=\scriptsize\bfseries, inner sep=0pt, minimum size=3.3mm] (sb) {#1};}
\newcommand{\szTeachLab}[1]{\node[font=\tiny, text=szteach, anchor=south west, inner sep=1pt] at (axis cs:0.102,0.004) {#1};}

\newcommand{\dcK}{50}%
\newcommand{\dcCand}{200}%
\newcommand{\dcPoolZ}{800}%
\newcommand{\dcPicks}{5}%
\newcommand{\dcFetchLayer}{7}%
\newcommand{\dcReadFrom}{8}%
\newcommand{\dcLastLayer}{23}%
\newcommand{\dcLayers}{24}%
\newcommand{\dcDepth}{29}%
\newcommand{\dcHeadParams}{2.63M}%
\newcommand{\dcPCA}{256}%
\newcommand{\dcHidden}{1{,}024}%
\newcommand{\dcWarm}{200}%
\newcommand{\dcBlock}{500}%
\newcommand{\dcDevCalls}{1{,}200}%
\newcommand{\dcDevDocs}{5{,}200}%
\newcommand{\dcDocTok}{2{,}048}%
\newcommand{\dcTeachTok}{5{,}000}%
\newcommand{\dcTestTok}{6{,}000}%
\newcommand{\dcMaxOut}{512}%
\newcommand{\dcRandNeg}{50}%
\newcommand{\dcTailW}{\tfrac{1}{2}}%
\newcommand{\dcLoraR}{16}%
\newcommand{\dcLoraA}{32}%
\newcommand{\dcLoraDrop}{.05}%
\newcommand{\dcLr}{$10^{-4}$}%
\newcommand{\dcBatch}{16}%
\newcommand{\dcMinSteps}{100}%
\newcommand{\dcHoldout}{15\%}%
\newcommand{\dcMaxEpochs}{36}%
\newcommand{\dcMinEpochs}{8}%
\newcommand{\dcPatience}{5}%
\newcommand{\dcPriorCap}{1.5}%
\newcommand{\dcSeenMass}{.05}%
\newcommand{\dcAllFit}{50}%
\newcommand{\dcMidMax}{150}%
\newcommand{\dcRrPassTok}{128}%
\newcommand{\dcRrKeyTok}{96}%
\newcommand{\dcRrNa}{100}%
\newcommand{\dcRrNb}{200}%
\newcommand{\dcRrNc}{500}%
\newcommand{\dcRrSample}{20k}%
\newcommand{\dcRrVal}{500}%
\newcommand{\dcRrMetricK}{10}%
\newcommand{\dcRrRows}{14}%
\newcommand{\dcRrDepth}{100}%
\newcommand{\dcRrWin}{20}%
\newcommand{\dcRrStep}{10}%
\newcommand{\dcCdSmall}{200}%
\newcommand{\dcCdStepA}{700}%
\newcommand{\dcCdMid}{1{,}200}%
\newcommand{\dcCdLarge}{2{,}000}%
\newcommand{\dcCdPlotMid}{1200}%
\newcommand{\dcCdPlotLarge}{2000}%
\newcommand{\dcMidMin}{51}%
\newcommand{\dcLoraWarm}{3\%}%
\newcommand{\dcClip}{1.0}%
\newcommand{\dcHeadLr}{$3\cdot10^{-4}$}%
\newcommand{\dcHeadBatch}{128}%
\newcommand{\dcViews}{3}%
\newcommand{\dcViewsMaxV}{1{,}500}%
\newcommand{\dcWarmNegV}{4{,}500}%
\newcommand{\dcWarmNeg}{1{,}024}%
\newcommand{\dcKeyTok}{96}%
\newcommand{\dcTbRate}{0.20}%
\newcommand{\dcTbWallet}{3}%
\newcommand{\dcTbWarmBlocks}{3}%
\newcommand{\dcTbMinSend}{2}%
\newcommand{\dcTbPool}{20}%
\newcommand{\dcTbGrid}{20}%
\newcommand{\dcTbExpMin}{0.1}%
\newcommand{\dcTbExpMax}{2.0}%
\newcommand{\dcTbSlopeFloor}{$10^{-12}$}%
\newcommand{\dcCtxSteps}{600}%
\newcommand{\dcCtxMinSteps}{250}%
\newcommand{\dcCtxEpochs}{5}%
\newcommand{\dcCtxPatience}{600}%
\newcommand{\dcCtxPool}{2{,}000}%
\newcommand{\dcTbRatePct}{20\%}%
\newcommand{\dcSizeStream}{10{,}000}%
\newcommand{\dcBankMax}{100k}%
\newcommand{\dcKeyCacheMax}{4M}%
\newcommand{\dcLogprobChunk}{128}%
\newcommand{\dcLoraMicro}{16{,}384}%
\newcommand{\dcCtxMicro}{32{,}768}%
\newcommand{\dcCtxLr}{$3\cdot10^{-4}$}%
\newcommand{\dcCtxDeltaLr}{$10^{-4}$}%
\newcommand{\dcCtxKlCap}{50}%
\newcommand{\dcCtxHoldout}{10\%}%
\newcommand{\dcCtxHoldCap}{200}%
\newcommand{\dcLoraEpochs}{2}%
\newcommand{\dcLoraMaxPasses}{8}%
\newcommand{\dcWarmShrink}{0.5}%
\newcommand{\dcHeadScalarLr}{$2\cdot10^{-2}$}%
\newcommand{\dcHeadWd}{0.01}%
\newcommand{\dcHeadPriorWd}{$10^{-3}$}%
\newcommand{\dcRandFracPct}{75\%}%
\newcommand{\dcHardFracPct}{25\%}%
\newcommand{\dcCtxBatch}{16}%
\newcommand{\dcRrQueryTok}{512}%
\newcommand{\dcAdamBOne}{0.9}%
\newcommand{\dcAdamBTwo}{0.999}%
\newcommand{\dcAdamEps}{$10^{-8}$}%
\newcommand{\dcGridSplitLayers}{$\{3, 7\}$}%
\newcommand{\dcGridBlocks}{$\{250, 500, 1{,}000, 4{,}000\}$}%
\newcommand{\dcGridWarmup}{$\{50, 200, 800\}$}%
\newcommand{\dcGridBudgetPct}{$\{5, 10, 20, 40\}\%$}%
\newcommand{\dcGridTeacherK}{$\{50, 200\}$}%
\newcommand{\dcSeedCount}{3}%
\newcommand{\dcCandTail}{150}%
\newcommand{\dcGoldGateMin}{100}%
\newcommand{\dcGoldGateMax}{200}%
\newcommand{\dcCtxParams}{18.35M}%
\newcommand{\dcDeltaParams}{7.22M}%
\newcommand{\dcLoraParams}{10.82M}%
\newcommand{\dcCtxInter}{3{,}584}%
\newcommand{\dcAttnHeads}{8}%
\newcommand{\dcKvHeads}{2}%
\newcommand{\dcHeadDim}{256}%
\newcommand{\dcViewHi}{0.8}%
\newcommand{\dcViewLo}{0.2}%
\newcommand{\dcExploreBonus}{0.75}%
\newcommand{\dcFtEpochs}{2}%
\newcommand{\dcFtGroup}{16}%
\newcommand{\dcFtPool}{200}%
\newcommand{\dcFtQpb}{8}%
\newcommand{\dcFtWarm}{10\%}%
\newcommand{\dcFtWd}{.01}%
\newcommand{\dcFtLoraR}{16}%
\newcommand{\dcFtLrQ}{$2\times10^{-4}$}%
\newcommand{\dcFtLrB}{$5\times10^{-6}$}%
\newcommand{\dcRevStart}{46}%
\newcommand{\dcUsbQ}{2{,}000}%
\newcommand{\dcUsbChunk}{200}%
\newcommand{\dcUsbBOneWarm}{10}%
\newcommand{\dcUsbTok}{16{,}384}%

\title{Knack: Sample-Efficient On-the-Job Learning for Fixed-Option and Ranking Tasks}

\author{Khalid Shaikh \\ Apple \\ \texttt{k\_shaikh@apple.com}}

\renewcommand{\dblfloatpagefraction}{0.6}
\begin{document}
\newcommand{\KnackRepairTable}{%
\begin{table*}[t]
\centering\small
\begin{tabular*}{\textwidth}{@{\extracolsep{\fill}}lrrrrrr@{}}
\toprule
& Projections & Alignment & \multicolumn{4}{c}{Controlled KL on the same \dcCtxPool{} unlabeled inputs (student / alignment)} \\
\cmidrule(l){4-7}
Dataset & $\Delta$Recall@50 & $\Delta$Score & \begin{tabular}[b]{@{}r@{}}Post-warmup /\\Post-warmup\end{tabular} & \begin{tabular}[b]{@{}r@{}}Post-warmup /\\Final\end{tabular} & \begin{tabular}[b]{@{}r@{}}Final /\\Post-warmup\end{tabular} & \begin{tabular}[b]{@{}r@{}}Final /\\Final\end{tabular} \\
\midrule
EURLex57K & +.2265 & +.0243 & .1840 & .3935 & .2415 & .0818 \\
PubMed-MeSH & +.1410 & +.0059 & .2760 & .4914 & .3992 & .1860 \\
MS MARCO & +.2332 & +.0441 & .1692 & .2324 & .2201 & .1043 \\
HotpotQA & +.0487 & +.0465 & .0981 & .1523 & .1839 & .0769 \\
\bottomrule
\end{tabular*}
\caption{\textbf{Reusing the frozen bank.} The first two result columns compare final and post-warmup parameters via one-component substitutions at the final student checkpoint. The last four (\textit{Controlled KL}) cross each student with each alignment fitted on the same \dcCtxPool{} unlabeled post-warmup inputs. KL measures divergence vs.\ exact re-encoding on the same ordered options (lower is better). Entries average three seeds on validation splits.}
\label{tab:bankcheck}
\end{table*}}

\def\tzemp{}
\newsavebox{\knackteaser}
\sbox{\knackteaser}{\begin{minipage}[b]{\textwidth}\centering\begin{minipage}[b]{\dimexpr0.5\textwidth-0.5\columnsep\relax}\raggedright
\begin{tikzpicture}
  \begin{axis}[xmode=log, tzHeroA,
      xlabel={End-to-end throughput (docs/s per GPU, log) $\rightarrow$},
      ylabel={Mean score (\R{kf.lang19.n} sets) $\uparrow$},
      title={\textbf{(a) Accuracy vs.\ throughput} (all \R{kf.lang19.n} benchmarks)}]
    \tzStandaloneZone
    \tzSpeedSpan{\Rx{usb.t1.glm.dpsx}}{\Rx{ktf.all19.teacher.x}}{\R{usb.t1.q27b.speedmean}$\times$ faster than 27B}
    \tzHalos{\Rx{usb.t1.ds.dpsx}}{\Rx{ktf.all19.ds.x}}{\Rx{usb.t1.glm.dpsx}}{\Rx{ktf.all19.glm.x}}{\Rx{usb.t1.q27b.dpsx}}{\Rx{ktf.all19.teacher.x}}{\Rx{usb.t1.q9b.dpsx}}{\Rx{ktf.all19.gen9b.x}}
    \tzHaloFn{\Rx{usb.t1.fn.dpsx}}{\Rx{ktf.all19.fn.x}}
    \addplot[tzQwenLine] coordinates {
      (\Rx{usb.t1.zs08.dpsx},\Rx{ktf.all19.frozen.x})
      (\Rx{usb.t1.q9b.dpsx},\Rx{ktf.all19.gen9b.x})
      (\Rx{usb.t1.q27b.dpsx},\Rx{ktf.all19.teacher.x})};
    \addplot[tzMoePts] coordinates {
      (\Rx{usb.t1.ds.dpsx},\Rx{ktf.all19.ds.x})
      (\Rx{usb.t1.glm.dpsx},\Rx{ktf.all19.glm.x})
      (\Rx{usb.t1.fn.dpsx},\Rx{ktf.all19.fn.x})};
    \addplot[tzOtherPts] coordinates {
      (\Rx{usb.t1.qrr4.dpsx},\Rx{ktf.all19.b1.x})
      (\Rx{usb.t1.distil.dpsx},\Rx{ktf.all19.distil.x})};
    \tzOtherCoords{\Rx{usb.t1.qrr4.dpsx}}{\Rx{ktf.all19.b1.x}}{\Rx{usb.t1.distil.dpsx}}{\Rx{ktf.all19.distil.x}}
    \tzJobArc{\Rx{usb.t1.zs08.dpsx}}{\Rx{ktf.all19.frozen.x}}{\Rx{usb.t1.knack.dpsx}}{\Rx{stair.all19.own.x}}
    \tzStarA{\Rx{usb.t1.knack.dpsx}}{\Rx{stair.all19.own.x}}{\sysname{} 0.8B (\R{stair.all19.own})}
    \tzLabelsA{\R{fp.glm.total}B}{\R{fp.ds.total}B}{\R{fp.fn.total}B}
  \end{axis}
\end{tikzpicture}%
\end{minipage}\hfill%
\begin{minipage}[b]{\dimexpr0.5\textwidth-0.5\columnsep\relax}\raggedleft
\begin{tikzpicture}
  \begin{axis}[tzHeroB,
      xlabel={Teacher queries along stream $\rightarrow$},
      ylabel={Mean score (\R{t2pa.cd.nsets} sets) $\uparrow$},
      title={\textbf{(b) Online learning vs.\ query budget} (all \R{t2pa.cd.nsets} benchmarks)}]
    \tzTeachLineB{\Rx{ktf.all19.teacher.x}}{27B teacher (\R{stair.all19.teacher})}
    \addplot[tzOcatsCurve] coordinates {
      (\dcCdSmall,\Rx{t2pa.cd.mean19.oc.n200.x})
      (\dcCdPlotMid,\Rx{t2cu.mean19.oc.b1200.x})
      (\dcCdPlotLarge,\Rx{t2pa.cd.mean19.oc.n2000.x})};
    \addplot[tzSeqkdCurve] coordinates {
      (\dcCdSmall,\Rx{samebb.mean19.seqkd_sh.b200.x})
      (\dcCdPlotMid,\Rx{samebb.mean19.seqkd_sh.b1200.x})
      (\dcCdPlotLarge,\Rx{samebb.mean19.seqkd_sh.b2000.x})};
    \addplot[tzKnackCurve] coordinates {
      (0,\Rx{ktf.all19.frozen.x})
      (\dcCdSmall,\Rx{t2pa.cd.mean19.knack.n200.x})
      (\Rx{t2cu.labels.c700.mean.x},\Rx{t2cu.mean19.knack.c700.x})
      (\Rx{t2cu.labels.c1200.mean.x},\Rx{t2cu.mean19.knack.c1200.x})
      (\Rx{t2cu.labels.c1700.mean.x},\Rx{t2cu.mean19.knack.c1700.x})
      (\Rx{t2pa.cd.c2000.mean.x},\Rx{t2pa.cd.mean19.knack.n2000.x})};
    \tzStarB{\Rx{t2pa.cd.c2000.mean.x}}{\Rx{t2pa.cd.mean19.knack.n2000.x}}{\sysname{} 0.8B, $\le$2k cap (\R{t2pa.cd.mean19.knack.n2000})}
    \tzSeqkdLabelB{Distilled SFT 0.8B (\R{samebb.mean19.seqkd_sh.b2000})}
    \tzCalloutsB{\dcCdSmall}{\Rx{t2pa.cd.mean19.oc.n200.x}}{\Rx{t2pa.cd.mean19.knack.n200.x}}{\R{t2pa.cd.b200.vs_oc}\\[-1.5pt]vs.\ OCaTS}{OCaTS (\R{t2pa.cd.mean19.oc.n2000})}
  \end{axis}
\end{tikzpicture}%
\end{minipage}
  \captionof{figure}{\textbf{A Qwen3.5-0.8B student in \sysname{} closes the gap to its Qwen3.8-27B teacher and frontier MoEs in one pass at \R{usb.t1.q27b.speedmean}$\times$ speed.}
  \textbf{(a)} Mean score (\R{kf.lang19.n} sets) vs.\ E2E docs/s/GPU (Tab.~\ref{tab:main1}): shaded standalone zone (\sharedlist{}), dotted \emph{learns on the job} arc.
  \textbf{(b)} Mean score vs.\ teacher queries against 0.8B SFT and OCaTS (Tab.~\ref{tab:frontier}); dashed line: 27B.}
  \label{fig:teaser}\end{minipage}}
\newlength{\knackteaserht}\setlength{\knackteaserht}{\dimexpr\ht\knackteaser+\dp\knackteaser+3mm\relax}
\newcommand{\knackteaserslot}{\begin{figure}[b!]\rule{0pt}{\knackteaserht}\end{figure}}
\renewcommand{\bottomfraction}{0.6}
\maketitle
\AddToShipoutPictureFG*{\AtTextLowerLeft{\usebox{\knackteaser}}}

\begin{abstract}
\knackteaserslot
Caching option representations cuts serving cost in large-catalog tagging and passage ranking, yet online updates change the model that reads the cache and force costly bank rebuilds.
We present \sysname{}, an online distillation framework that trains a unified decision model (Qwen3.5-0.8B) for retrieval and ranking in a single pass as a background teacher labels a decreasing fraction of inputs.
Our key insight is that the initial option bank can stay frozen: \sysname{} retrieves \dcK{} candidates at an intermediate layer and refits a cross-attention contextualizer and upper-layer residual on unlabeled inputs.
This cache alignment absorbs weight drift and missing cross-attention, matching full re-encoding up to \R{ablu.lin.tag.speedup}$\times$ faster.
Across \R{kf.lang19.n} tagging benchmarks, the 0.8B student closes the gap to its Qwen3.8-27B teacher at \R{usb.t1.q27b.speedmean}$\times$ throughput and matches frontier MoEs up to \R{fp.ds.total}B, including GLM-5.3-Flash at \R{usb.t1.glm.speedmean}$\times$ per GPU.
Across \dcRrRows{} reranking splits, the same 0.8B backbone learns from Qwen3-Reranker-4B to outscore \R{rrt3.pareto.dom_n} of \R{rrt3.pareto.comp_n} competing rerankers on BM25 in one pass, trailing only Qwen3-Reranker-4B and 8B at \R{rrt3.spd.knack.x4b}$\times$ its 4B teacher's GPU throughput.
\end{abstract}

\section{Introduction}
\label{sec:intro}
\knackteaserslot

\begin{figure*}[t]
  \centering
  \input{figures/pipeline}
  \caption{\textbf{\sysname{} retrieves and scores options in one pass} (Sec.~\ref{sec:skills}).
  \textbf{(a) Serving:} \stepbadge{1} input + \dcK{}-slot letter template pass layers 0--\dcFetchLayer{},
  \stepbadge{2} \fetchhead{} picks \dcK{} options,
  \stepbadge{3} layer-\dcFetchLayer{} contextualizer aligns cached states, and
  \stepbadge{4} layers \dcReadFrom{}--\dcLastLayer{} (with $\delta$) score all \dcK{} in one token read.
  \textbf{(b) Learning:} \stepbadge{1} query-credit limiter queries the teacher on $\le$\dcCand{} candidates;
  \stepbadge{2} block updates fit LoRA, \fetchhead{}, contextualizer, and $\delta$ before promotion.}
  \label{fig:pipeline}
\end{figure*}

Consider a document tagger with thousands of labels, or a reranker scoring hundreds of passages per query. Encoding each option once saves work per request,
but as the model learns from new inputs, its hidden states shift.
Rebuilding the bank after every update ties learning cost to catalog size.
Keeping it fixed raises two problems: can the updated model still retrieve the right options,
and can it score cached states built without the input or updated weights?

Prior work solves these halves separately. Split-layer models cache early option states to speed up inference \citep{cao2020deformer,macavaney2020prettr} or unify retrieval and scoring \citep{lee2021yono,jiang2022reatt,zhang2025impragtitle}, but assume fixed weights. Online distillation updates a student from a teacher as inputs arrive \citep{werling2015onthejob,stogiannidis2023ocats,ramirez2024cache}, but relies on external retrieval or full re-encoding.

We introduce \sysname{}, uniting frozen-cache single-pass serving with continuous student updates (Fig.~\ref{fig:pipeline}). Our core hypothesis is that an adapting student need not re-encode its option bank: retrieval drift and missing cross-attention can be absorbed by lightweight alignment layers on unlabeled inputs. Specifically, \sysname{} retrieves \dcK{} candidates at layer \dcFetchLayer{} via a shared-backbone \fetchhead{}, aligns their frozen states with a cross-attention contextualizer and residual $\delta$ refitted after each update, and scores all \dcK{} in one token read.

Evaluated across \R{kf.lang19.n} document-tagging benchmarks from zero labels, a 0.8B \sysname{} student rises from \R{ktf.grp.all19.frozen} to \R{stair.all19.own} in fewer than 2,000 teacher queries on average, matching frontier MoEs up to \R{fp.ds.total}B and its 27B teacher overall (ahead on multi-label, narrowly behind on single-label) at \R{usb.t1.q27b.speedmean}$\times$ PyTorch and \R{e10.b.tag.q27b.xe2e}$\times$ vLLM throughput (Fig.~\ref{fig:teaser}a, Tabs.~\ref{tab:main1}, \ref{tab:splitgen}).
Without test-time teacher deferral, it beats OCaTS and overtakes matched 0.8B SFT within \dcCdMid{} queries (Fig.~\ref{fig:teaser}b, Tab.~\ref{tab:frontier}).
On \dcRrRows{} passage-reranking benchmarks with a 4B teacher, one-pass scoring over \dcRrNc{} candidates beats \R{rrt3.pareto.dom_n} of \R{rrt3.pareto.comp_n} competing rerankers on BM25 at \R{rrt3.spd.knack.vs8b_e2e}$\times$ 8B throughput (Tab.~\ref{tab:rrsota}).
Finally, refitting cache alignment beats keeping it frozen on all 17 validation benchmarks (Tab.~\ref{tab:knack-rone}), and gains transfer across \R{st.nstudents} student backbones.

\paragraph{Contributions.}
\begin{itemize}\setlength{\itemsep}{0.5pt}
\item \textbf{Unified retrieve-and-score distillation.} We replace external retrieval with a layer-\dcFetchLayer{} \fetchhead{} and single-token readout trained by soft listwise KL over a \dcCand{}-option pool, overtaking 0.8B SFT within \dcCdMid{} queries (Tab.~\ref{tab:frontier}).
\item \textbf{Online adaptation without cache re-encoding.} We keep the option bank frozen and refit lightweight alignment on unlabeled inputs, matching exact re-encoding up to \R{ablu.lin.tag.speedup}$\times$ faster without rebuilds while sharing one bank across \R{e13.e2.m8} students (Tabs.~\ref{tab:v15abl}, \ref{tab:knack-rone}, \ref{tab:e1bank}, \ref{tab:e2multitenant}).
\item \textbf{Broad evaluation and task-boundary analysis.} Across \R{kf.lang19.n} tagging sets, \dcRrRows{} reranking splits, and \R{st.nstudents} backbones (\R{st.params.min}--\R{st.params.max}), \sysname{} matches frontier LLMs on in-context tasks, while probes isolate where distillation stalls on knowledge and logic (Tabs.~\ref{tab:main1}--\ref{tab:rrsota}, Fig.~\ref{fig:size}, App.~\ref{app:boundary}).
\end{itemize}

\section{Setting and baselines}
\label{sec:problem}
\label{sec:setting}

\paragraph{Stream and splits.} For input $d$ from a stationary stream, the target is a subset $G(d)$ of a fixed inventory $\mathcal{V}$. We start without task labels and run three seeds.
For tagging we average accuracy on \numword{\R{t2pa.cd.nsingle}} single-label datasets and nDCG@5 on \R{t2pa.cd.nmulti} multi-label datasets, giving each dataset equal weight \citep{bhatia2016xc,chalkidis2020lmtc}.
We used five datasets for design, added eight for validation, and left six unseen during development. Final design choices used validation splits on \R{abl.tag.nsets} tagging and \R{abl.rr.nsets} reranking datasets (App.~\ref{app:protocol}).
Thus the \R{ktf.split.held14.nc} held-out tagging datasets include eight used for validation. Tagging is in English, including translated CodiEsp.
Reranking adds Arabic and Finnish and uses nDCG@\dcRrMetricK{} on \dcRrRows{} splits.

\paragraph{Time and supervision.} Replay is block-synchronous. A checkpoint serves a full block before its labels arrive. An accepted update serves the next input. Replay omits the time spent waiting for labels, fitting and validating the update.
A teacher query counts one selected input, whose compute cost varies by task (Sec.~\ref{sec:loss}).

\paragraph{Two shortlists.} For tagging, models score $\le$\dcK{} options. \sysname{} fetches its \emph{\ownlist{}}, standalone
baselines use a label-free \emph{\sharedlist{}} (soft-lexical and dense RRF, App.~\ref{app:shortlist}), and
joint retrieve-and-tag baselines use native retrievers (identical at $|\mathcal{V}|\le\dcAllFit{}$, Tab.~\ref{tab:ownlistgrid}).

\paragraph{Baselines and statistics.} Baselines span zero-shot and distilled 0.8B SFT \citep{hsieh2023distilling}, 0.6B
to 8B cross-encoders \citep{qwen3embedding2025}, System One models \citep{typesafe2026systemone}, online cascades and
taggers \citep{stogiannidis2023ocats,zhang2024lmtx}, and 9B to \R{fp.ds.total}B LLMs
(App.~\ref{app:baselines}). Wins require seed-conditioned 95\% bootstrap intervals (10,000 resamples) excluding zero,
exceeding \R{cn.repeat.max} repeated-evaluation variance, with matching sign across seeds. We time PyTorch bf16 and vLLM per GPU
(App.~\ref{app:speed}).

\section{\sysname{}: retrieval, scoring and online learning}
\label{sec:skills}
\label{sec:knack}
\sysname{} serves a 0.8B student in one pass over a frozen option bank while a background teacher labels a small fraction of inputs each block (Fig.~\ref{fig:pipeline}, Alg.~\ref{alg:loop}).
Below we cover serving (Sec.~\ref{sec:readout}), one-call updates (Sec.~\ref{sec:loss}), and the adaptive budget (Sec.~\ref{sec:loop}; sizes and hyperparameters in Tab.~\ref{tab:hparams}).

\begin{algorithm}[t]
  \small
  \caption{\textbf{\sysname{} online loop} (Sec.~\ref{sec:skills}, Eq.~\ref{eq:send}).}
  \label{alg:loop}
  \algrenewcommand\algorithmicrequire{\textbf{Input:}}
  \algrenewcommand\algorithmiccomment[1]{\hfill{\color{gray}\(\triangleright\) #1}}
  \algtext*{EndFor}
  \begin{algorithmic}[1]
    \Require student, teacher $T$, options $\mathcal{V}$, stream $x_1, x_2, \dots$
    \State bank, head $\gets \textsc{InitBank}(\mathcal{V})$ \Comment{initial (Day~0), $0$ calls}
    \For{warm-up $\mathcal{B}_0$, then blocks $\mathcal{B}_t$ of $B = \dcBlock{}$ inputs}
      \State serve each $x \in \mathcal{B}_t$ in one pass, $\mathcal{P} \gets \mathcal{P} \cup \mathcal{B}_t$
      \State $Q_t \gets \mathcal{B}_0$ if $t = 0$, else $\tfrac{3}{4}$ random $\cup$ $\tfrac{1}{4}$ lowest-margin
      \For{each $x \in Q_t$, off the serving path}
        \State $(G_x, q_x, a_x) \gets T(x, U_x)$, $|U_x| \le \dcCand{}$
        \State $(C_x, t_x) \gets \textsc{Shortlist}(U_x, G_x, q_x, a_x)$ \Comment{\dcK{} slots}
      \EndFor
      \State track random-slice agreement $q_t$
      \State fit LoRA (Eq.~\ref{eq:kl}), refresh input states, refit head
      \State self-distill contextualizer and $\delta$ on $\mathcal{P}$, $0$ teacher calls
      \State promote before next block if holdouts improve
    \EndFor
  \end{algorithmic}
\end{algorithm}

\subsection{Single-pass serving via an option bank}
\label{sec:readout}
Re-encoding options per input is slow, yet raw cached states break attention.
\sysname{} encodes each option once through layers 0 to $\ell$ ($\ell=\dcFetchLayer{}$, \dcLayers{}-layer Qwen3.5-0.8B, dim \dcHidden{}), storing frozen states $H_c$, \dcPCA{}-d PCA keys $k_c$, and IDF weights in an option bank.

\begin{table*}[!tp]
  \centering
  \fontsize{8}{9}\selectfont
  \setlength{\tabcolsep}{2.0pt}
  \begin{tabular}{@{}l r l c c c c c c @{\hspace{6pt}} >{\columncolor{OwnCell}}c @{\hspace{6pt}} c@{}}
    \toprule
    & & & \multicolumn{6}{c}{\textbf{Standalone pipelines} (\sharedlist{}, $\uparrow$)} & \multicolumn{1}{c}{\textbf{Single model}} & \textbf{Teacher} \\
    \cmidrule(lr){4-9}\cmidrule(lr){10-10}\cmidrule(l){11-11}
    Test set & $n$ & Metric $\uparrow$ & \begin{tabular}[b]{@{}c@{}}Distilled\\SFT (0.8B)\end{tabular} & \begin{tabular}[b]{@{}c@{}}Qwen3-Rr\\(4B)\end{tabular} & \begin{tabular}[b]{@{}c@{}}Qwen3.5\\(9B)\end{tabular} & \begin{tabular}[b]{@{}c@{}}Qwen3.8\\Flash-Next\end{tabular} & \begin{tabular}[b]{@{}c@{}}GLM-5.3\\Flash\end{tabular} & \begin{tabular}[b]{@{}c@{}}DeepSeek\\V4.1-Flash\end{tabular} & \begin{tabular}[b]{@{}c@{}}\ModelKey{SwatchKnack}\textbf{\sysname{}}\\(0.8B, 1 pass)\end{tabular} & \begin{tabular}[b]{@{}c@{}}Qwen3.8-27B\\(lexical-dense)\end{tabular} \\
    \midrule
    \multicolumn{11}{@{}l}{\textit{$\le$\dcAllFit{} tags (all fit in \dcK{}): both shortlists contain every tag}} \\
    Enron-Spam\smash{$^{u}$} & \R{ns.enron.n} & {\scriptsize acc.} & \R{kf.enron.distil} & \R{kf.enron.b1} & \R{kf.enron.gen9b} & \R{ktf.enron.fn} & \R{ktf.enron.glm} & \R{ktf.enron.ds} & \R{kf.enron.own} & \R{kf.enron.teacher} \\
    SMS Spam\smash{$^{u}$} & \R{ns.sms.n} & {\scriptsize acc.} & \R{kf.sms.distil} & \R{kf.sms.b1} & \R{kf.sms.gen9b} & \R{ktf.sms.fn} & \R{ktf.sms.glm} & \R{ktf.sms.ds} & \R{kf.sms.own} & \R{kf.sms.teacher} \\
    AG News\smash{$^{u}$} & \R{ns.agnews.n} & {\scriptsize acc.} & \R{kf.agnews.distil} & \R{kf.agnews.b1} & \R{kf.agnews.gen9b} & \R{ktf.agnews.fn} & \R{ktf.agnews.glm} & \R{ktf.agnews.ds} & \R{kf.agnews.own} & \R{kf.agnews.teacher} \\
    20NG\smash{$^{u}$} & \R{kt.ng20.n} & {\scriptsize acc.} & \R{kf.ng20.distil} & \R{kf.ng20.b1} & \R{kf.ng20.gen9b} & \R{ktf.ng20.fn} & \R{ktf.ng20.glm} & \R{ktf.ng20.ds} & \R{kf.ng20.own} & \R{kf.ng20.teacher} \\
    MultiEURLEX L1\smash{$^{u}$} & \R{n2.mel1.n} & {\scriptsize nDCG@5} & \R{kf.mel1.distil} & \R{kf.mel1.b1} & \R{kf.mel1.gen9b} & \R{ktf.mel1.fn} & \R{ktf.mel1.glm} & \R{ktf.mel1.ds} & \R{kf.mel1.own} & \R{kf.mel1.teacher} \\
    \cmidrule(l{2pt}r{2pt}){1-11}
    \textit{mean, \numword{\R{stair.fit5.n}} sets} & & & \R{ktf.grp.fit5.distil} & \R{ktf.grp.fit5.b1} & \R{ktf.grp.fit5.gen9b} & \R{ktf.grp.fit5.fn} & \textbf{\R{ktf.grp.fit5.glm}} & \R{ktf.grp.fit5.ds} & \R{stair.fit5.own} & \R{stair.fit5.teacher} \\
    \midrule
    \multicolumn{11}{@{}l}{\textit{\dcMidMin{} to \dcMidMax{} tags}} \\
    AAPD & \R{kt.aapd.n} & {\scriptsize nDCG@5} & \R{kf.aapd.distil} & \R{kf.aapd.b1} & \R{kf.aapd.gen9b} & \R{ktf.aapd.fn} & \R{ktf.aapd.glm} & \R{ktf.aapd.ds} & \R{kf.aapd.own} & \R{kf.aapd.teacher} \\
    MASSIVE en-US & \R{ns.massive.n} & {\scriptsize acc.} & \R{kf.massive_en.distil} & \R{kf.massive_en.b1} & \R{kf.massive_en.gen9b} & \R{ktf.massive_en.fn} & \R{ktf.massive_en.glm} & \R{ktf.massive_en.ds} & \R{kf.massive_en.own} & \R{kf.massive_en.teacher} \\
    MPST & \R{n2.mpst.n} & {\scriptsize nDCG@5} & \R{kf.mpst.distil} & \R{kf.mpst.b1} & \R{kf.mpst.gen9b} & \R{ktf.mpst.fn} & \R{ktf.mpst.glm} & \R{ktf.mpst.ds} & \R{kf.mpst.own} & \R{kf.mpst.teacher} \\
    BANKING77 & \R{kt.banking.n} & {\scriptsize acc.} & \R{kf.banking77.distil} & \R{kf.banking77.b1} & \R{kf.banking77.gen9b} & \R{ktf.banking77.fn} & \R{ktf.banking77.glm} & \R{ktf.banking77.ds} & \R{kf.banking77.own} & \R{kf.banking77.teacher} \\
    EURLEX-100 & \R{kt.eurlex100.n} & {\scriptsize nDCG@5} & \R{kf.eurlex100.distil} & \R{kf.eurlex100.b1} & \R{kf.eurlex100.gen9b} & \R{ktf.eurlex100.fn} & \R{ktf.eurlex100.glm} & \R{ktf.eurlex100.ds} & \R{kf.eurlex100.own} & \R{kf.eurlex100.teacher} \\
    Reuters-21578 & \R{kt.reuters.n} & {\scriptsize nDCG@5} & \R{kf.reuters.distil} & \R{kf.reuters.b1} & \R{kf.reuters.gen9b} & \R{ktf.reuters.fn} & \R{ktf.reuters.glm} & \R{ktf.reuters.ds} & \R{kf.reuters.own} & \R{kf.reuters.teacher} \\
    BGC\smash{$^{d}$} & \R{n2.bgc.n} & {\scriptsize nDCG@5} & \R{kf.bgc.distil} & \R{kf.bgc.b1} & \R{kf.bgc.gen9b} & \R{ktf.bgc.fn} & \R{ktf.bgc.glm} & \R{ktf.bgc.ds} & \R{kf.bgc.own} & \R{kf.bgc.teacher} \\
    CLINC150\smash{$^{d}$} & \R{kt.clinc.n} & {\scriptsize acc.} & \R{kf.clinc150.distil} & \R{kf.clinc150.b1} & \R{kf.clinc150.gen9b} & \R{ktf.clinc150.fn} & \R{ktf.clinc150.glm} & \R{ktf.clinc150.ds} & \R{kf.clinc150.own} & \R{kf.clinc150.teacher} \\
    \cmidrule(l{2pt}r{2pt}){1-11}
    \textit{mean, \numword{\R{stair.mid8.n}} sets} & & & \R{ktf.grp.mid8.distil} & \R{ktf.grp.mid8.b1} & \R{ktf.grp.mid8.gen9b} & \R{ktf.grp.mid8.fn} & \R{ktf.grp.mid8.glm} & \R{ktf.grp.mid8.ds} & \textbf{\R{stair.mid8.own}} & \R{stair.mid8.teacher} \\
    \midrule
    \multicolumn{11}{@{}l}{\textit{more than \dcMidMax{} tags}} \\
    MultiEURLEX L3 & \R{n2.mel3.n} & {\scriptsize nDCG@5} & \R{kf.mel3.distil} & \R{kf.mel3.b1} & \R{kf.mel3.gen9b} & \R{ktf.mel3.fn} & \R{ktf.mel3.glm} & \R{ktf.mel3.ds} & \R{kf.mel3.own} & \R{kf.mel3.teacher} \\
    EURLex57K\smash{$^{d}$} & \R{kt.eurlex.n} & {\scriptsize nDCG@5} & \R{kf.eurlex57k.distil} & \R{kf.eurlex57k.b1} & \R{kf.eurlex57k.gen9b} & \R{ktf.eurlex57k.fn} & \R{ktf.eurlex57k.glm} & \R{ktf.eurlex57k.ds} & \R{kf.eurlex57k.own} & \R{kf.eurlex57k.teacher} \\
    MAG-CS\smash{$^{d}$} & \R{kt.magcs.n} & {\scriptsize nDCG@5} & \R{kf.magcs.distil} & \R{kf.magcs.b1} & \R{kf.magcs.gen9b} & \R{ktf.magcs.fn} & \R{ktf.magcs.glm} & \R{ktf.magcs.ds} & \R{kf.magcs.own} & \R{kf.magcs.teacher} \\
    PubMed-MeSH\smash{$^{d}$} & \R{kt.mesh.n} & {\scriptsize nDCG@5} & \R{kf.mesh.distil} & \R{kf.mesh.b1} & \R{kf.mesh.gen9b} & \R{ktf.mesh.fn} & \R{ktf.mesh.glm} & \R{ktf.mesh.ds} & \R{kf.mesh.own} & \R{kf.mesh.teacher} \\
    BioDEX & \R{kt.biodex.n} & {\scriptsize nDCG@5} & \R{kf.biodex.distil} & \R{kf.biodex.b1} & \R{kf.biodex.gen9b} & \R{ktf.biodex.fn} & \R{ktf.biodex.glm} & \R{ktf.biodex.ds} & \R{kf.biodex.own} & \R{kf.biodex.teacher} \\
    CodiEsp\smash{$^{*,u}$} & \R{kt.codiesp.n} & {\scriptsize nDCG@5} & \R{kf.codiesp.distil} & \R{kf.codiesp.b1} & \R{kf.codiesp.gen9b} & \R{ktf.codiesp.fn} & \R{ktf.codiesp.glm} & \R{ktf.codiesp.ds} & \R{kf.codiesp.own} & \R{kf.codiesp.teacher} \\
    \cmidrule(l{2pt}r{2pt}){1-11}
    \textit{mean, \numword{\R{stair.big6.n}} sets} & & & \R{ktf.grp.big6.distil} & \R{ktf.grp.big6.b1} & \R{ktf.grp.big6.gen9b} & \R{ktf.grp.big6.fn} & \R{ktf.grp.big6.glm} & \R{ktf.grp.big6.ds} & \textbf{\R{stair.big6.own}} & \R{stair.big6.teacher} \\
    \midrule
    \multicolumn{3}{@{}l}{\textbf{Mean, \R{kf.lang19.n} sets} (deployed)} & \R{ktf.grp.all19.distil} & \R{ktf.grp.all19.b1} & \R{ktf.grp.all19.gen9b} & \R{ktf.grp.all19.fn} & \R{ktf.grp.all19.glm} & \R{ktf.grp.all19.ds} & \textbf{\R{stair.all19.own}} & \R{stair.all19.teacher} \\
    \multicolumn{3}{@{}l}{\textbf{End-to-end docs/s per GPU}\smash{$^{\S}$}} & \R{usb.t1.distil.dps} & \R{usb.t1.qrr4.dps} & \R{usb.t1.q9b.dps} & \R{usb.t1.fn.dps} & \R{usb.t1.glm.dps} & \R{usb.t1.ds.dps} & \R{sf.knack.dps} & \R{usb.t1.q27b.dps} \\
    \bottomrule
  \end{tabular}
  \caption{\textbf{End-to-end deployed tagging across \R{kf.lang19.n} sets} (Sec.~\ref{sec:setting}). Baselines use the \sharedlist{} while \sysname{} (shaded, 3-seed SD $\le$\R{ktf.lang19.sd.max}) fetches its \ownlist{} (\R{stair.all19.shared} shared). $^{*}$\R{kt.codiesp.nstream}-doc stream (Tab.~\ref{tab:ownlistgrid}, supplement S2). $^{d}$Dev, $^{u}$unseen (split breakdown in Tab.~\ref{tab:splitgen}). $^{\S}$MoEs: \R{mdl.glm.gpus}-GPU vLLM, else 1-GPU PyTorch. Bold: best.}
  \label{tab:main1}
\end{table*}

Online, layers 0 to $\ell$ encode input $d$ and a \dcK{}-slot lettered template (\texttt{A.}, \texttt{B.}, \dots) under gapped RoPE reserving fixed slot width (max tag length on tagging, \dcRrPassTok{} tokens on reranking, App.~\ref{app:knackdetail}), yielding $\{h_{d,t}\}$ and mean $\bar{h}_d$.
The \fetchhead{} scores every option via
{\small\begin{equation}
  Z(d,c) =
    \underbrace{\tau\langle e_d, f_c\rangle}_{\text{\fetchhead{}}}
  + \underbrace{\beta M_{\dcFetchLayer{}}(d,c)}_{\text{token match}}
  + \underbrace{\gamma M_0(d,c)}_{\text{lexical}}
  + \underbrace{\mkern5mu u_c\mkern5mu}_{\text{prior}},
  \label{eq:fetch}
\end{equation}}%
picking top-\dcK{} shortlist $C_d$ from unit-norm $e_d=\phi_{\text{in}}(\bar{h}_d)$ and $f_c=\phi_{\text{key}}(k_c)$, MaxSim $M_{\dcFetchLayer{}}$ \citep{khattab2020colbert}, lexical $M_0$ ($+w z_d(c)$, z-scored first-stage score, on reranking), and frequency-gated prior $u_c$.
\sysname{} inserts each cached $H_c$ after its letter prefix; the layer-$\ell$ contextualizer (a layer-$\ell$ copy with zero-init $\tanh$ gates on post-prefix tokens) aligns them to $d$.
Layers \dcReadFrom{} to \dcLastLayer{} (with $\delta$ merged into LoRA) then run with contiguous positions $0, 1, \dots$ and read $p_\theta(\cdot\mid d,C_d)$ from final-token logits over \dcK{} letters in one pass (\citealp{robinson2023mcqa,lee2021yono,jiang2022reatt,zhang2025impragtitle}).
As LoRA shifts input states against fixed $(k_c, H_c)$, projection refits update retrieval ($\mathcal{O}(|\mathcal{V}|)$) while cache alignment adapts cached-option states, cutting KL vs.\ exact re-encoding from \R{e7.ctx.tag6.kl_raw} to \R{e7.ctx.tag6.kl_ctx} on six tagging sets (Tab.~\ref{tab:ctxfid}).

\subsection{Learning from one teacher query}
\label{sec:loss}
\label{sec:parts}
\label{sec:headloss}
Scoring only the served \dcK{} slots leaves retrieval blind to missed positives.
For each $x_i\in Q_t$, \sysname{} builds pool $U_i$ ($\le$\dcCand{} options: $C_i$, top-\dcPoolZ{} Eq.~\ref{eq:fetch} picks, and $\le$\dcCandTail{} semantic, lexical, and unseen options, Tab.~\ref{tab:hparams}) for one teacher call (27B tagging, 4B reranking; \citealp{yang2025qwen3,qwen3embedding2025}, App.~\ref{app:teacherchoice}), yielding picks $G_i$, weights $q_i$, scores $a_i$, and targets $t_i$.
On single-label sets, 27B averages two letter reads over $U_i$ (reversing top \dcK{} and remaining options separately) for $a_i$ ($G_i=\{\arg\max a_i\}$, $q_1=1$) and renormalizes $a_i$ on $C_i$ into $t_i$.
On multi-label sets, 27B generates $\le$\dcPicks{} tags $G_i$ with normalized token-probability weights $q_i$ ($t_i$ on $C_i$), then letter-scores $U_i\setminus G_i$ given $G_i$ (if $\ge 1$ pick and $\ge 2$ remain) for tail $a_i$.
On reranking, 4B scores $\le$\dcCand{} pairs pointwise ($a_i$), taking top \dcPicks{} as $G_i$ and calibrated score-plus-rank $T(a_i)$ on $C_i$ as $t_i$ (normalized on $G_i$ as $q_i$, App.~\ref{app:knackdetail}).
Any pick $g_{ij}\notin C_i$ replaces a random non-pick slot in $C_i$ \citep{ross2011dagger,agarwal2024gkd}.

Because LoRA shifts input states against the frozen bank, each block runs four stages in order: (1) fit rank-\dcLoraR{} LoRA on $D$ via forward KL \citep{hinton2015distilling},
{\small\begin{equation}
  \mathcal{L}_{\text{LoRA}} = \frac{1}{|D|}\sum_{i \in D}\operatorname{KL}(t_i \,\|\, p_{\theta,i}),
  \label{eq:kl}
\end{equation}}%
(2) refresh query states and refit the \fetchhead{} against frozen initial keys $\{k_c\}$ over $N_i=(U_i\cup R_i)\setminus G_i$ (\dcRandNeg{} random $R_i$, $B_i=\sum_{c\in N_i}e^{Z_{ic}}$),
{\small\begin{equation}
  \mathcal{L}_{\text{fetch}} = \tfrac{1}{|D|}\sum_{i,j} q_{ij}\!\bigl(\log(e^{Z_{i,g_{ij}}}+B_i)-Z_{i,g_{ij}}\bigr) + \lambda_i\mathcal{L}_{\text{tail}},
  \label{eq:headloss}
\end{equation}}%
with $\mathcal{L}_{\text{tail}}=\operatorname{KL}\bigl(a_i\,\|\,\operatorname{softmax}(Z_{i,U_i\setminus G_i})\bigr)$ and $\lambda_i=\dcTailW{}$ on multi-label ($0$ else); (3) self-distill contextualizer and $\delta$ on $\le$\dcCtxPool{} unlabeled $d\in\mathcal{P}$ from exact full re-encoding $(H^{(\ell)}_d, p^{\text{full}}_{\theta,d})$,
{\small\begin{equation}
  \mathcal{L}_{\text{ctx}} = \tfrac{1}{|\mathcal{P}|}\sum_{d\in\mathcal{P}}\!\bigl(\operatorname{nMSE}(\tilde{H}^{(\ell)}_d, H^{(\ell)}_d) + w_{\text{KL}}\operatorname{KL}(p^{\text{full}}_{\theta,d}\,\|\,p_{\theta,d})\bigr),
  \label{eq:ctx}
\end{equation}}%
and (4) gate on \dcHoldout{} labeled and \dcCtxHoldout{} unlabeled holdouts before merging LoRA $+\,\delta$ and promoting.
One call thus trains retrieval and scoring, while cache alignment uses zero calls.

\subsection{Adaptive teacher query budget}
\label{sec:loop}
Fixed rates waste calls after saturation, while uncapped schedules cannot bound unknown stream lengths; \sysname{} therefore front-loads queries and tapers as agreement flattens.
Post-warm-up ($|\mathcal{B}_0|=\dcWarm{}$), block $\mathcal{B}_t$ ($B=\dcBlock{}$) scales its $n_t$ queries ($\tfrac{3}{4}$ random, $\tfrac{1}{4}$ lowest-margin) by learning slope $\times$ disagreement $s_t=1-\bar{q}_t$ under credit balance $W_t\le\dcTbWallet{}B$ (refill $\dcTbRate{}B$, cap $\dcTbWallet{}B+\dcTbRate{}N$).
On $\mathcal{B}_t$'s random slice, $q_t$ is mean agreement from cached served answers with no extra pass (nDCG@\dcPicks{} vs.\ $G_i$ on tagging, nDCG@\dcRrMetricK{} under $T(a_i)$ on reranking).
Past block \dcTbWarmBlocks{}, $\hat{q}(C)=c-a(C/B)^{-b}$ fits $(C_{k-1}, q_k)$ with $C_{\mathrm{ref}}=|\mathcal{B}_0|+n_1$ anchoring $\hat{q}'(C_{\mathrm{ref}})$:
{\small\begin{equation}
  \begin{aligned}
    a_t &= \operatorname{round}\!\Bigl(B \cdot \frac{\hat{q}'(C_{t-1})}{\hat{q}'(C_{\mathrm{ref}})} \cdot s_t\Bigr),\\
    n_t &= \operatorname{clip}\bigl(a_t, \dcTbMinSend{}, \min(B, \lfloor W_{t-1}\rfloor)\bigr),
  \end{aligned}
  \label{eq:send}
\end{equation}}%
and $W_t=\min\bigl(\dcTbWallet{}B,\max(0,W_{t-1}-n_t)+\dcTbRate{}B\bigr)$ (App.~\ref{app:knackdetail}), lifting live accuracy while strictly capping calls.

\section{Tagging across \R{kf.lang19.n} language sets}
\label{sec:learns}
\label{sec:results}
We test quality/speed (Sec.~\ref{sec:main}), scoring vs.\ retrieval (Sec.~\ref{sec:stair}), and prior systems (Sec.~\ref{sec:frontier}).

\subsection{Held-out quality and serving speed}
\label{sec:main}
\begin{figure}[t]
  \centering
  \begin{tikzpicture}
  \begin{axis}[stairHaxis,
      yticklabels={{$\le$\dcAllFit{} tags},{\dcMidMin{} to \dcMidMax{} tags},{$>$\dcMidMax{} tags},{\textbf{All \R{kf.lang19.n} sets}}}]
    \stairRange{1}{\Rx{stair.fit5.frozen.x}}{\Rx{stair.fit5.shared.x}}{\Rx{stair.fit5.own.x}}{\Rx{stair.fit5.teacher.x}}{\R{stair.fit5.own}}{\R{ktf.rec50.fit5.shared}$\to$\R{ktf.rec50.fit5.own}}
    \stairRange{2}{\Rx{stair.mid8.frozen.x}}{\Rx{stair.mid8.shared.x}}{\Rx{stair.mid8.own.x}}{\Rx{stair.mid8.teacher.x}}{\R{stair.mid8.own}}{\R{ktf.rec50.mid8.shared}$\to$\R{ktf.rec50.mid8.own}}
    \stairRange{3}{\Rx{stair.big6.frozen.x}}{\Rx{stair.big6.shared.x}}{\Rx{stair.big6.own.x}}{\Rx{stair.big6.teacher.x}}{\R{stair.big6.own}}{\R{ktf.rec50.big6.shared}$\to$\R{ktf.rec50.big6.own}}
    \stairRange{4}{\Rx{stair.all19.frozen.x}}{\Rx{stair.all19.shared.x}}{\Rx{stair.all19.own.x}}{\Rx{stair.all19.teacher.x}}{\R{stair.all19.own}}{\R{ktf.rec50.all19.shared}$\to$\R{ktf.rec50.all19.own}}
    \stairRecHead{recall@\dcK{}}
    \stairHLegend{ranking step (\sharedlist{})}{fetch step (\ownlist{})}{27B}
  \end{axis}
\end{tikzpicture}
  \caption{\textbf{Ranking vs.\ shortlist gains} from zero-shot 0.8B (Tab.~\ref{tab:main1} means). Grey: learned ranking (\sharedlist{}); purple: \ownlist{} lift; ticks: 27B; right: R@\dcK{}.}
  \label{fig:stair}
\end{figure}

\sysname{} matches 27B and MoEs up to \R{fp.ds.total}B across \R{kf.lang19.n} sets, rising from \R{ktf.grp.all19.frozen} to \R{stair.all19.own} ($\pm$\R{ktf.grp.all19.sd4}) in \R{ktf.grp.all19.labels} queries vs.\ \R{u200.all19.inloop} in-loop 27B, \R{stair.all19.teacher} standalone 27B, and \R{ktf.grp.all19.ds}--\R{ktf.grp.all19.fn} for MoEs (Tabs.~\ref{tab:main1}, \ref{tab:splitgen}).

On \R{ktf.split.held14.nc} held-out sets, it nears 27B (\R{u200.held14.knack} vs.\ \R{u200.held14.inloop} in-loop, 95\% CI \R{u200.held14.ci}; \R{u200.held14.sh50} standalone; \R{u200.held14.own50} \ownlist{}, Tab.~\ref{tab:u200ceil}) and ties in-loop 27B on six unseen sets (\R{u200.unt6.knack}/\R{u200.unt6.inloop}, \R{u200.unt6.ci}).
Gains track shortlist headroom: dev sets start $\le$\R{u200.clinc150.r50_sh} shared R@\dcK{} ($\Delta$R@\dcK{} \R{ktf.split.dev5.dr50}), five unseen sets have $\le$\dcAllFit{} tags (\R{ktf.rec50.fit5.shared} R@\dcK{}), and CodiEsp has \R{kt.codiesp.nstream} docs.
Below \R{u200.clinc150.r50_sh} shared R@\dcK{}, \sysname{} beats 27B on 3/4 held-out streams: EURLEX-100 (\R{u200.eurlex100.knack}/\R{u200.eurlex100.sh50}), MultiEURLEX L3 (\R{u200.mel3.knack}/\R{u200.mel3.sh50}), and BioDEX (\R{u200.biodex.knack}/\R{u200.biodex.sh50}); only MPST trails, where $U_{\dcCand{}}$ lowers 27B (\R{u200.mpst.knack}/\R{u200.mpst.sh50}).

At 1-H100 saturation, PyTorch \sysname{} serves \R{sf.knack.dps} docs/s vs.\ \R{usb.t1.q27b.dps} for 27B (\R{usb.t1.q27b.speedmean}$\times$, \R{usb.t1.glm.speedmean}$\times$/GPU vs.\ GLM-5.3-Flash, \R{e10.b.tag.q27b.xe2e}$\times$ vs.\ vLLM 27B, Tab.~\ref{tab:likeforlike_speed}):
\par\vspace{1pt}\noindent
{\centering\scriptsize
\setlength{\tabcolsep}{2.8pt}\renewcommand{\arraystretch}{0.88}%
\begin{tabular}{@{}l r r@{}}
  \toprule
  Generative 27B to \sysname{} (4-set E2E, Tab.~\ref{tab:speedladder}) & PyTorch $\uparrow$ & vLLM $\uparrow$ \\
  \midrule
  Input cap (\dcTestTok{} to \dcDocTok{} tokens, 27B) & \R{e9.f_length}$\times$ & \R{e9.vgen.f_length}$\times$ \\
  Model size (27B to 0.8B gen., \sharedlist{}) & \R{e9.f_modelsize}$\times$ & \R{e9.vgen.f_modelsize}$\times$ \\
  Letter readout vs.\ gen.\ (\sharedlist{})$^*$ & \R{e9.split.f_letter}$\times$ & \R{e9.split.vgen.f_letter}$\times$ \\
  In-model \fetchhead{} vs.\ \sharedlist{} & \R{e9.split.f_inmodel}$\times$ & \R{e9.split.vgen.f_inmodel}$\times$ \\
  Cached-state insertion vs.\ exact re-encoding & \R{e9.f_splicing}$\times$ & \R{e9.vgen.f_splicing}$\times$ \\
  \midrule
  \textbf{Total} ($^*$model-only: \R{e9.split.f_letter_mod}$\times$ / \R{e9.split.vgen.f_letter_mod}$\times$) & \textbf{\R{e9.total}$\times$} & \textbf{\R{e9.vgen.total}$\times$} \\
  \bottomrule
\end{tabular}\par}\vspace{1pt}\noindent
In-model retrieval outruns external-retriever 0.8B pipelines (\R{e11.ana.zs08.x.bge}$\times$--\R{e10.b.tag.seqkd.xe2e}$\times$ E2E): $\ge$\R{e11.ana.zs08.x.bge}$\times$ vs.\ vLLM readout + bge-small (\R{e11.ana.zs08.bge} docs/s) and \R{e11.ana.sft08.x.bge}$\times$/\R{e11.ana.sft08.x.q3}$\times$ vs.\ SFT with bge-small/Qwen3-Emb-0.6B, while its \ownlist{} adds \R{e11.acc.all19.own_vs_q3.d} on the same SFT scorer (\R{e11.acc.all19.ownlist}/\R{e11.acc.all19.q3}; R@\dcK{} \R{e11.rec50.vgt150.own}/\R{e11.rec50.vgt150.q3} above \dcMidMax{} tags, Tabs.~\ref{tab:fastdense_e2e}, \ref{tab:fastdense_acc}).

\begin{table}[!tb]
  \centering\scriptsize
  \setlength{\tabcolsep}{1.4pt}
  \begin{tabular}{@{}l c >{\columncolor{OwnCell}}c @{\hspace{4pt}} c c c@{}}
    \toprule
    & & \cellcolor{white} & \multicolumn{3}{c}{\textbf{27B teacher setups} ($\uparrow$)} \\
    \cmidrule(l){4-6}
    Benchmark split & $\Delta$R@\dcK{}$\uparrow$ & \textbf{\sysname{}}$\uparrow$ & Lexical-dense \dcK{} & Learned \dcK{} & In-loop \\
    \midrule
    Unseen (\R{ktf.split.untouched6.nc})\smash{$^{*}$} & \R{ktf.split.untouched6.dr50} & \R{u200.unt6.knack} & \R{u200.unt6.sh50} & \R{u200.unt6.own50} & \R{u200.unt6.inloop} \\
    Validation (\R{ktf.split.held8.nc}) & \R{ktf.split.held8.dr50} & \R{u200.held8.knack} & \R{u200.held8.sh50} & \R{u200.held8.own50} & \R{u200.held8.inloop} \\
    \textit{Held-out (\R{ktf.split.held14.nc})} & \R{ktf.split.held14.dr50} & \R{u200.held14.knack} & \R{u200.held14.sh50} & \R{u200.held14.own50} & \R{u200.held14.inloop} \\
    Development (\R{ktf.split.dev5.nc}) & \R{ktf.split.dev5.dr50} & \R{u200.dev5.knack} & \R{u200.dev5.sh50} & \R{u200.dev5.own50} & \R{u200.dev5.inloop} \\
    \midrule
    \textbf{All (\R{kf.lang19.n})} & \R{lst.all19.dr50} & \textbf{\R{u200.all19.knack}} & \R{u200.all19.sh50} & \R{u200.all19.own50} & \R{u200.all19.inloop} \\
    \bottomrule
  \end{tabular}
  \caption{\textbf{Split generalization} (three-seed means, Tab.~\ref{tab:u200ceil}). $\Delta$R@\dcK{}: learned minus lexical-dense R@\dcK{}. \textit{In-loop}: 27B on $U_{\dcCand{}}$. $^{*}$Five of six unseen sets have $\le$\dcAllFit{} tags (\R{ktf.rec50.fit5.shared} R@\dcK{}) and CodiEsp has \R{kt.codiesp.nstream} stream docs.}
  \label{tab:splitgen}
\end{table}

\begin{table}[!tb]
  \centering\scriptsize
  \setlength{\tabcolsep}{1.4pt}
  \begin{tabular}{@{}l c c c c@{}}
    \toprule
    System & Params & \begin{tabular}[b]{@{}c@{}}Teacher\\calls$\downarrow$\end{tabular} & \begin{tabular}[b]{@{}c@{}}Test\\score$\uparrow$\end{tabular} & \begin{tabular}[b]{@{}c@{}}docs/s$\uparrow$\\per GPU\end{tabular} \\
    \midrule
    \multicolumn{5}{@{}l}{\textit{Same 27B teacher and call cap, all \R{t2pa.cd.nsets} test sets}} \\
    OCaTS \citep{stogiannidis2023ocats} & 0.1B & \dcCdSmall{} & \R{t2pa.cd.mean19.oc.n200} & \R{usb.t2.ocats.dps} \\
    OCaTS (Qwen3.5-0.8B emb.) & 0.8B & \dcCdSmall{} & \R{samebb.mean19.oc_q08.b200} & \textit{not timed} \\
    Distilled SFT (Qwen3.5-0.8B) & 0.8B & \dcCdSmall{} & \textbf{\R{samebb.mean19.seqkd_sh.b200}} & \R{usb.t2.distil.dps} \\
    \ModelKey{SwatchKnack}\textbf{\sysname{} (Qwen3.5-0.8B)} & 0.8B & \dcCdSmall{} & \R{t2pa.cd.mean19.knack.n200} & \R{sf.knack.dps.s1} \\
    \cmidrule(lr){1-5}
    OCaTS \citep{stogiannidis2023ocats} & 0.1B & \dcCdLarge{} & \R{t2pa.cd.mean19.oc.n2000} & \R{usb.t2.ocats.dps} \\
    OCaTS (Qwen3.5-0.8B emb.) & 0.8B & \dcCdLarge{} & \R{samebb.mean19.oc_q08.b2000} & \textit{not timed} \\
    Distilled SFT (Qwen3.5-0.8B) & 0.8B & \dcCdLarge{} & \R{samebb.mean19.seqkd_sh.b2000} & \R{usb.t2.distil.dps} \\
    \ModelKey{SwatchKnack}\textbf{\sysname{} (Qwen3.5-0.8B)} & 0.8B & \R{t2pa.cd.c2000.mean} & \textbf{\R{t2pa.cd.mean19.knack.n2000}} & \R{sf.knack.dps.s1} \\
    \midrule
    \multicolumn{5}{@{}l}{\textit{LLM-taught extreme tagger, all \R{t2pa.lmtx.nsets} test sets}} \\
    LMTX, matched cap \citep{zhang2024lmtx} & 66M & \dcCdLarge{} & \R{t2pa.lmtx.mean19.mat3fair.own} & \R{usb.t2.lmtx.dps} \\
    LMTX, six cycles \citep{zhang2024lmtx} & 66M & \R{lmtx.calls.med} & \R{t2pa.lmtx.mean19.nat6.own} & \R{usb.t2.lmtx.dps} \\
    \ModelKey{SwatchKnack}\textbf{\sysname{} (Qwen3.5-0.8B)} & 0.8B & \R{ktf.grp.all19.labels} & \textbf{\R{stair.all19.own}} & \R{sf.knack.dps.s1} \\
    \midrule
    \multicolumn{5}{@{}l}{\textit{Open single-pass System One models, \R{t2pa.s1b.n16} uncontaminated sets}} \\
    \ModelKey{SwatchLaya}Laya \citep{laya2026} & 0.4B & \textit{offline} & \R{t2pa.s1b.mean16.laya} & \R{usb.t2.laya.dps} \\
    \ModelKey{SwatchKev}Kev-0.8B \citep{palmer2026kev08b} & 0.8B & \textit{offline} & \R{t2pa.s1b.mean16.kev08} & \R{usb.t2.kev08.dps} \\
    \ModelKey{SwatchJeva}Jeva-4B \citep{li2026jeva} & 4B & \textit{offline} & \R{t2pa.s1b.mean16.jeva} & \R{usb.t2.jeva.dps} \\
    \ModelKey{SwatchQwen}SemIf-4B \citep{semif} & 4B & none & \R{t2pa.s1b.mean16.semif} & \R{usb.t2.semif.dps} \\
    \ModelKey{SwatchKev}Kev-4B \citep{palmer2026kev4b} & 4B & \textit{offline} & \R{t2pa.s1b.mean16.kev4b} & \R{usb.t2.kev4b.dps} \\
    \ModelKey{SwatchQwen}Cygnet-12B \citep{cygnet2026} & 12B & none & \R{t2pa.s1b.mean16.cygnet} & \R{usb.t2.cygnet.dps} \\
    \ModelKey{SwatchKnack}\textbf{\sysname{} (Qwen3.5-0.8B)} & 0.8B & \R{ktf.s1b.labels16} & \textbf{\R{ktf.s1b.mean16.own}} & \R{sf.knack.dps.s1} \\
    \bottomrule
  \end{tabular}
  \caption{\textbf{Prior taggers and System One models} (no deferral, Tab.~\ref{tab:samebb19}, supplement S4 to S7, bold: best).
  \sysname{}: \ownlist{} (\R{ktf.s1b.mean16.shared} on the \sharedlist{} in the bottom panel, \numword{\R{usb.t2.nsets}}-set speed).}
  \label{tab:frontier}
\end{table}

\subsection{Ranking versus shortlist gains}
\label{sec:stair}
Scoring and retrieval both lift quality, with retrieval dominating large pools (Fig.~\ref{fig:stair}).
On the \sharedlist{}, learned scoring adds \R{stair.all19.readerd} to match 0.8B SFT; the \ownlist{} adds \R{stair.all19.ownd} (R@\dcK{} \R{ktf.rec50.all19.shared} to \R{ktf.rec50.all19.own}).
Larger models edge ahead up to \dcAllFit{} tags, while \sysname{} leads above (\R{stair.big6.own}/\R{stair.big6.teacher} above \dcMidMax{}).

Controls rule out teacher copying, slot position, and label frequency: on the \numword{\R{e7.tele.extv.n}} largest pools, \sysname{} recovers \R{e7.denoise.ex4.min}\%--\R{e7.denoise.ex4.max}\% of 27B top-1 misses on four sets (\R{e7.denoise.biodex.pct}\% BioDEX) and beats a \R{e7.knn.k}-NN teacher vote on all \numword{\R{e7.knn.nsets}} (Tabs.~\ref{tab:e7split}, \ref{tab:e7ctrl}).
Slot reversal shifts score by \R{e7.ord.all19.own_rev}, with top picks following text into slots \dcRevStart{}--\dcK{} on \R{e7.rev.all19.own} of docs (chance \R{e7.rev.chance}).
Dropping $u_c$ shifts pooled score by \R{e7.uc0on.pool.d4} (adding $u_c$ to 27B keeps it near \sysname{}, Tab.~\ref{tab:e7ctrl}); calibrated micro-F1 across \R{mf1.meta.nsets} multi-label sets differs from 27B by \R{e10.c.val10.vs.t27.d4} (Supp.\ S3).

\begin{figure}[!tb]
  \centering
  \begin{tikzpicture}
  \begin{axis}[s1axis]
    \addplot[s1mLayaOpen] coordinates {(\Rx{s1b.massive.laya},\Rx{s1b.eurlex.laya})};
    \addplot[s1mKevOpen] coordinates {(\Rx{s1b.massive.kev08},\Rx{s1b.eurlex.kev08})};
    \addplot[s1mKev] coordinates {(\Rx{s1b.massive.kev4b},\Rx{s1b.eurlex.kev4b})};
    \addplot[s1mJevaOpen] coordinates {(\Rx{jv.s1b.massive_en.jeva},\Rx{jv.s1b.eurlex57k.jeva})};
    \addplot[s1mOther] coordinates {(\Rx{s1b.massive.semif},\Rx{s1b.eurlex.semif}) (\Rx{s1b.massive.cygnet},\Rx{s1b.eurlex.cygnet})};
    \node[s1pLaya] at (axis cs:\Rx{s1b.massive.laya},\Rx{s1b.eurlex.laya}) {};
    \node[s1pKev08] at (axis cs:\Rx{s1b.massive.kev08},\Rx{s1b.eurlex.kev08}) {};
    \node[s1pKev4] at (axis cs:\Rx{s1b.massive.kev4b},\Rx{s1b.eurlex.kev4b}) {};
    \node[s1pJeva] at (axis cs:\Rx{jv.s1b.massive_en.jeva},\Rx{jv.s1b.eurlex57k.jeva}) {};
    \node[s1pSemif] at (axis cs:\Rx{s1b.massive.semif},\Rx{s1b.eurlex.semif}) {};
    \node[s1pCygnet] at (axis cs:\Rx{s1b.massive.cygnet},\Rx{s1b.eurlex.cygnet}) {};
    \addplot[only marks, mark=o, mark size=2.1pt, draw=SwatchKnack, line width=0.65pt] coordinates {(\Rx{ktf.massive_en.shared.x},\Rx{ktf.eurlex57k.shared.x})};
    \addplot[s1mKnack] coordinates {(\Rx{ktf.massive_en.own.x},\Rx{ktf.eurlex57k.own.x})};
    \node[s1pKnack] at (axis cs:\Rx{ktf.massive_en.own.x},\Rx{ktf.eurlex57k.own.x}) {};
  \end{axis}
\end{tikzpicture}
  \caption{\textbf{Single-pass System One models: MASSIVE (acc.) vs.\ EURLex57K (nDCG@5)} (supp.\ S4; top-right better). Filled/hollow: \ownlist{}/\sharedlist{}.}
  \label{fig:s1scatter}
\end{figure}

\subsection{Prior systems and query-budget scaling}
\label{sec:frontier}
\label{sec:onjob}

\begin{table*}[!tp]
  \centering
  \fontsize{8}{9}\selectfont
  \setlength{\tabcolsep}{3.6pt}
  \begin{tabular}{@{}l c c c @{\hspace{7pt}} c c c @{\hspace{7pt}} c c c@{}}
    \toprule
    & \multicolumn{3}{c}{\textbf{Lexical BM25} ($\uparrow$, zero dense)} & \multicolumn{3}{c}{\textbf{Hybrid BM25 + dense} ($\uparrow$, RRF)} & \multicolumn{3}{c}{\textbf{Single-GPU speed} ($\uparrow$)} \\
    \cmidrule(lr){2-4}\cmidrule(lr){5-7}\cmidrule(l){8-10}
    System & All \dcRrRows{} & \R{rrt3.n_ood} OOD & \R{rrt3.n_full} official & All \dcRrRows{} & \R{rrt3.n_ood} OOD & \R{rrt3.n_full} official & GPU q/s & E2E q/s & vs.\ 4B \\
    \midrule
    \multicolumn{10}{@{}l}{\textit{First-stage retrieval \& zero-shot student}} \\
    First-stage only (no reranker) & \R{rrt3.bm25.none.all14} & \R{rrt3.bm25.none.ood7} & \R{rrt3.bm25.none.full11} & \R{rrt3.rrf.none.all14} & \R{rrt3.rrf.none.ood7} & \R{rrt3.rrf.none.full11} & \textit{n/a} & \textit{n/a} & \textit{n/a} \\
    Zero-shot Qwen3.5-0.8B (1-call, top \dcK{}) & \R{rrt3.bm25.zs08b.all14} & \R{rrt3.bm25.zs08b.ood7} & \R{rrt3.bm25.zs08b.full11} & \R{rrt3.rrf.zs08b.all14} & \R{rrt3.rrf.zs08b.ood7} & \R{rrt3.rrf.zs08b.full11} & \textbf{\R{rrt3.spd.zs08b.mod_qps}} & \R{rrt3.spd.zs08b.e2e_qps} & \textbf{\R{rrt3.spd.zs08b.x4b}$\times$} \\
    \midrule
    \multicolumn{10}{@{}l}{\textit{Frontier LLMs (1-call listwise over top \dcK{})$^*$}} \\
    DeepSeek-V4.1-Flash (\R{fp.ds.total}B/\R{fp.ds.active} to \R{fp.ds.active.gen}B) & \R{rrt3.bm25.ds_1s.all14} & \R{rrt3.bm25.ds_1s.ood7} & \R{rrt3.bm25.ds_1s.full11} & \R{rrt3.rrf.ds_1s.all14} & \R{rrt3.rrf.ds_1s.ood7} & \R{rrt3.rrf.ds_1s.full11} & \R{rrt3.spd.ds_1s.mod_qps} & \R{rrt3.spd.ds_1s.e2e_qps} & \R{rrt3.spd.ds_1s.x4b}$\times$ \\
    Qwen3.8-27B (\R{fp.t27.total}B) & \R{rrt3.bm25.t27_1s.all14} & \R{rrt3.bm25.t27_1s.ood7} & \R{rrt3.bm25.t27_1s.full11} & \R{rrt3.rrf.t27_1s.all14} & \R{rrt3.rrf.t27_1s.ood7} & \R{rrt3.rrf.t27_1s.full11} & \R{rrt3.spd.t27_1s.mod_qps} & \R{rrt3.spd.t27_1s.e2e_qps} & \R{rrt3.spd.t27_1s.x4b}$\times$ \\
    Qwen3.8-Flash-Next (\R{fp.fn.total}B/\R{fp.fn.active}B) & \R{rrt3.bm25.fn_1s.all14} & \R{rrt3.bm25.fn_1s.ood7} & \R{rrt3.bm25.fn_1s.full11} & \R{rrt3.rrf.fn_1s.all14} & \R{rrt3.rrf.fn_1s.ood7} & \textbf{\R{rrt3.rrf.fn_1s.full11}} & \R{rrt3.spd.fn_1s.mod_qps} & \R{rrt3.spd.fn_1s.e2e_qps} & \R{rrt3.spd.fn_1s.x4b}$\times$ \\
    GLM-5.3-Flash (\R{fp.glm.total}B/\R{fp.glm.active}B) & \R{rrt3.bm25.glm_1s.all14} & \R{rrt3.bm25.glm_1s.ood7} & \R{rrt3.bm25.glm_1s.full11} & \R{rrt3.rrf.glm_1s.all14} & \R{rrt3.rrf.glm_1s.ood7} & \textbf{\R{rrt3.rrf.glm_1s.full11}} & \R{rrt3.spd.glm_1s.mod_qps} & \R{rrt3.spd.glm_1s.e2e_qps} & \R{rrt3.spd.glm_1s.x4b}$\times$ \\
    \midrule
    \multicolumn{10}{@{}l}{\textit{Offline-trained rerankers (top \dcRrDepth{})}} \\
    monoT5-3B & \R{rrt3.bm25.monot5.all14} & \R{rrt3.bm25.monot5.ood7} & \R{rrt3.bm25.monot5.full11} & \R{rrt3.rrf.monot5.all14} & \R{rrt3.rrf.monot5.ood7} & \R{rrt3.rrf.monot5.full11} & \R{rrt3.spd.monot5.mod_qps} & \R{rrt3.spd.monot5.e2e_qps} & \R{rrt3.spd.monot5.x4b}$\times$ \\
    RankZephyr-7B (listwise) & \R{rrt3.bm25.rankzephyr.all14} & \R{rrt3.bm25.rankzephyr.ood7} & \R{rrt3.bm25.rankzephyr.full11} & \R{rrt3.rrf.rankzephyr.all14} & \R{rrt3.rrf.rankzephyr.ood7} & \R{rrt3.rrf.rankzephyr.full11} & \R{rrt3.spd.rankzephyr.mod_qps} & \R{rrt3.spd.rankzephyr.e2e_qps} & \R{rrt3.spd.rankzephyr.x4b}$\times$ \\
    FIRST-7B (listwise) & \R{rrt3.bm25.first.all14} & \R{rrt3.bm25.first.ood7} & \R{rrt3.bm25.first.full11} & \R{rrt3.rrf.first.all14} & \R{rrt3.rrf.first.ood7} & \R{rrt3.rrf.first.full11} & \R{rrt3.spd.first.mod_qps} & \R{rrt3.spd.first.e2e_qps} & \R{rrt3.spd.first.x4b}$\times$ \\
    bge-reranker-v2-m3 (0.6B) & \R{rrt3.bm25.bgerr.all14} & \R{rrt3.bm25.bgerr.ood7} & \R{rrt3.bm25.bgerr.full11} & \R{rrt3.rrf.bgerr.all14} & \R{rrt3.rrf.bgerr.ood7} & \R{rrt3.rrf.bgerr.full11} & \R{rrt3.spd.bgerr.mod_qps} & \R{rrt3.spd.bgerr.e2e_qps} & \R{rrt3.spd.bgerr.x4b}$\times$ \\
    Qwen3-Reranker-0.6B & \R{rrt3.bm25.qwen3rr06b.all14} & \R{rrt3.bm25.qwen3rr06b.ood7} & \R{rrt3.bm25.qwen3rr06b.full11} & \R{rrt3.rrf.qwen3rr06b.all14} & \R{rrt3.rrf.qwen3rr06b.ood7} & \R{rrt3.rrf.qwen3rr06b.full11} & \R{rrt3.spd.qwen3rr06b.mod_qps} & \R{rrt3.spd.qwen3rr06b.e2e_qps} & \R{rrt3.spd.qwen3rr06b.x4b}$\times$ \\
    mxbai-rerank-large-v2 (1.5B) & \R{rrt3.bm25.mxbailv2.all14} & \R{rrt3.bm25.mxbailv2.ood7} & \R{rrt3.bm25.mxbailv2.full11} & \R{rrt3.rrf.mxbailv2.all14} & \R{rrt3.rrf.mxbailv2.ood7} & \R{rrt3.rrf.mxbailv2.full11} & \R{rrt3.spd.mxbailv2.mod_qps} & \R{rrt3.spd.mxbailv2.e2e_qps} & \R{rrt3.spd.mxbailv2.x4b}$\times$ \\
    \cmidrule(lr){1-10}
    bge-reranker-v2-m3 (distilled, 4B)$^\dagger$ & \R{rrt3.bm25.bgerr_ft.all14} & \R{rrt3.bm25.bgerr_ft.ood7} & \R{rrt3.bm25.bgerr_ft.full11} & \R{rrt3.rrf.bgerr_ft.all14} & \R{rrt3.rrf.bgerr_ft.ood7} & \R{rrt3.rrf.bgerr_ft.full11} & \R{rrt3.spd.bgerr_ft.mod_qps} & \R{rrt3.spd.bgerr_ft.e2e_qps} & \R{rrt3.spd.bgerr_ft.x4b}$\times$ \\
    Qwen3-Reranker-0.6B (distilled, 4B)$^\dagger$ & \R{rrt3.bm25.qwen3rr06b_ft.all14} & \textbf{\R{rrt3.bm25.qwen3rr06b_ft.ood7}} & \R{rrt3.bm25.qwen3rr06b_ft.full11} & \R{rrt3.rrf.qwen3rr06b_ft.all14} & \textbf{\R{rrt3.rrf.qwen3rr06b_ft.ood7}} & \R{rrt3.rrf.qwen3rr06b_ft.full11} & \R{rrt3.spd.qwen3rr06b_ft.mod_qps} & \R{rrt3.spd.qwen3rr06b_ft.e2e_qps} & \R{rrt3.spd.qwen3rr06b_ft.x4b}$\times$ \\
    \midrule
    \ModelKey{SwatchKnack}\sysname{} (Qwen3.5-0.8B, 4B, top \dcRrDepth{}) & \R{rrn100.bm25.own100.all14} & \R{rrn100.bm25.own100.ood7} & \R{rrn100.bm25.own100.full11} & \textbf{\R{rrn100.rrf.own100.all14}} & \R{rrn100.rrf.own100.ood7} & \R{rrn100.rrf.own100.full11} & \multicolumn{3}{c@{}}{\textit{see Tab.~\ref{tab:e3depth}}$^\ddagger$} \\
    \rowcolor{OwnCell}\ModelKey{SwatchKnack}\textbf{\sysname{} (Qwen3.5-0.8B, 4B, top \dcRrNc{})} & \textbf{\R{rrt3.bm25.knack.all14}} & \R{rrt3.bm25.knack.ood7} & \textbf{\R{rrt3.bm25.knack.full11}} & \textbf{\R{rrt3.rrf.knack.all14}} & \R{rrt3.rrf.knack.ood7} & \R{rrt3.rrf.knack.full11} & \textbf{\R{rrt3.spd.knack.mod_qps}} & \textbf{\R{rrt3.spd.knack.e2e_qps}} & \textbf{\R{rrt3.spd.knack.x4b}$\times$} \\
    \specialrule{0.7pt}{1.5pt}{1.5pt}
    \multicolumn{10}{@{}l}{\textit{Reference: offline-supervised cross-encoders (top \dcRrDepth{}, \dcRrDepth{} passes per query)}} \\
    Qwen3-Reranker-4B (online teacher) & \R{rrt3.bm25.qwen3rr4b.all14} & \R{rrt3.bm25.qwen3rr4b.ood7} & \R{rrt3.bm25.qwen3rr4b.full11} & \R{rrt3.rrf.qwen3rr4b.all14} & \R{rrt3.rrf.qwen3rr4b.ood7} & \R{rrt3.rrf.qwen3rr4b.full11} & \R{rrt3.spd.qwen3rr4b.mod_qps} & \R{rrt3.spd.qwen3rr4b.e2e_qps} & \R{rrt3.spd.qwen3rr4b.x4b}$\times$ \\
    Qwen3-Reranker-8B (8B reference) & \R{rrt3.bm25.qwen3rr8b.all14} & \R{rrt3.bm25.qwen3rr8b.ood7} & \R{rrt3.bm25.qwen3rr8b.full11} & \R{rrt3.rrf.qwen3rr8b.all14} & \R{rrt3.rrf.qwen3rr8b.ood7} & \R{rrt3.rrf.qwen3rr8b.full11} & \R{rrt3.spd.qwen3rr8b.mod_qps} & \R{rrt3.spd.qwen3rr8b.e2e_qps} & \R{rrt3.spd.qwen3rr8b.x4b}$\times$ \\
    \bottomrule
  \end{tabular}
  \caption{\textbf{Passage reranking (mean nDCG@\dcRrMetricK{}) and single-GPU speed} across \dcRrRows{} splits on BM25 and RRF (bold: best non-reference).
  \R{rrt3.n_ood} out-of-distribution (\textit{OOD}) splits drop Qwen3-Rr training sets, \textit{\R{rrt3.n_full} official} covers official test splits (excluding \R{rrt3.n_half} split-test sets), and \textit{GPU} (\textit{E2E}) \textit{q/s} times model (live BM25) queries/s.
  $^*$Sampled. $^\dagger$Same 4B labels (App.~\ref{app:e6}). $^\ddagger$Trained student checkpoint (\R{e13.e3.t4.k100.mod_qps}/\R{e13.e3.t4.k100.e2e_qps} vs.\ \R{e13.e3.t4.k500.mod_qps}/\R{e13.e3.t4.k500.e2e_qps} q/s at top \dcRrNc{}, Tab.~\ref{tab:e3depth}).}
  \label{tab:rrsota}
\end{table*}

\begin{figure}[!t]
  \centering
{\tiny
  \tikz[baseline=-0.5ex]\node[sharedstar, inner sep=0.85pt] {};\,\textbf{\sysname{} (Qwen3.5-0.8B)}\hspace{4.5pt}%
  \tikz[baseline=-0.5ex]\fill[SwatchBigDark] (-0.8mm,-0.8mm) rectangle (0.8mm,0.8mm);\,Frontier LLMs (1-call)\hspace{4.5pt}%
  \tikz[baseline=-0.5ex]\fill[SwatchQwen] (0,0) circle (0.8mm);\,Offline rerankers\\[1.5pt]
  \tikz[baseline=-0.5ex]\draw[SwatchQwen, fill=white, semithick] (0,0) circle (0.8mm);\,Zero-shot 0.8B\hspace{4.5pt}%
  \tikz[baseline=-0.5ex]\draw[SwatchQwen, fill=white, semithick] (-0.8mm,-0.65mm) -- (0.8mm,-0.65mm) -- (0,0.85mm) -- cycle;\,Distilled 0.6B\hspace{4.5pt}%
  \tikz[baseline=-0.5ex]\node[diamond, fill=SubtleInk, inner sep=0.8pt] {};\,4B teacher, 8B\hspace{4.5pt}%
  \tikz[baseline=-0.4ex]\draw[SwatchKnackDark, densely dashed, semithick] (0,0) -- (3.2mm,0);\,Pareto frontier\par
}\vspace{2pt}
\begin{tikzpicture}
  \begin{axis}[xmode=log, knackaxis, scale only axis, width=60mm, height=28mm,
      xmin=0.08, xmax=48, ymin=0.350, ymax=0.618,
      xtick={0.1,0.5,2,10,30}, xticklabels={0.1,0.5,2,10,30}, xminorticks=false,
      ytick={0.40,0.45,0.50,0.55,0.60}, yticklabels={.40,.45,.50,.55,.60},
      axis lines*=left, axis line style={black!65, line width=0.5pt}, tick style={black!55, thin},
      ymajorgrids=true, xmajorgrids=false, grid style={black!10, thin},
      title style={font=\scriptsize, anchor=south west, at={(0,1.03)}, inner sep=0pt},
      xlabel style={yshift=1pt}, ylabel style={yshift=-2pt}, clip=false,
      xlabel={Model-only throughput (queries/s per GPU, log) $\rightarrow$},
      ylabel={Mean nDCG@\dcRrMetricK{} $\uparrow$},
      title={\textbf{Lexical BM25} (zero dense retriever)}]
    \fill[black!4] (rel axis cs:0,0) rectangle (axis cs:\Rx{rrt3.spd.knack.mod_qps.x},\Rx{rrt3.bm25.knack.all14.x});
    \node[font=\tiny\itshape, text=RefLine, anchor=south west, inner sep=1pt, xshift=1.5mm, yshift=9.5mm]
      at (rel axis cs:0,0) {\R{rrt3.pareto.dom_n}/\R{rrt3.pareto.comp_n} rerankers dominated};
    \draw[RefLine, densely dashed, thin]
      ({rel axis cs:0,0}|-{axis cs:1,\Rx{rrt3.bm25.none.all14.x}}) --
      ([xshift=-1.5mm]axis cs:\Rx{rrt3.spd.zs08b.mod_qps.x},\Rx{rrt3.bm25.none.all14.x});
    \node[font=\tiny, text=RefLine, anchor=south west, inner sep=1pt, xshift=1.2mm, yshift=0.3mm]
      at ({rel axis cs:0,0}|-{axis cs:1,\Rx{rrt3.bm25.none.all14.x}})
      {BM25 only (\R{rrt3.bm25.none.all14})};
    \addplot[SwatchKnackDark, densely dashed, semithick] coordinates {
      (\Rx{rrt3.spd.qwen3rr8b.mod_qps.x},\Rx{rrt3.bm25.qwen3rr8b.all14.x})
      (\Rx{rrt3.spd.qwen3rr4b.mod_qps.x},\Rx{rrt3.bm25.qwen3rr4b.all14.x})
      (\Rx{rrt3.spd.knack.mod_qps.x},\Rx{rrt3.bm25.knack.all14.x})};
    \draw[-{Stealth[length=1.6mm,width=1.2mm]}, SwatchKnack, semithick, densely dotted, shorten >=3.0pt, shorten <=2.2pt]
      (axis cs:\Rx{rrt3.spd.zs08b.mod_qps.x},\Rx{rrt3.bm25.zs08b.all14.x}) --
      (axis cs:\Rx{rrt3.spd.knack.mod_qps.x},\Rx{rrt3.bm25.knack.all14.x});
    \node[font=\tiny, text=SwatchKnackDark, align=right, anchor=east, inner sep=1pt, xshift=-1.2mm, yshift=-12.5mm]
      at (axis cs:\Rx{rrt3.spd.knack.mod_qps.x},\Rx{rrt3.bm25.knack.all14.x})
      {\textbf{\R{rrq4b.bm25.d.zeroshot08b_1s}}\\[-1.5pt]vs.\ zero-shot};
    \addplot[only marks, mark=square*, mark size=1.6pt, color=SwatchBigDark] coordinates {
      (\Rx{rrt3.spd.t27_1s.mod_qps.x},\Rx{rrt3.bm25.t27_1s.all14.x})
      (\Rx{rrt3.spd.ds_1s.mod_qps.x},\Rx{rrt3.bm25.ds_1s.all14.x})
      (\Rx{rrt3.spd.glm_1s.mod_qps.x},\Rx{rrt3.bm25.glm_1s.all14.x})
      (\Rx{rrt3.spd.fn_1s.mod_qps.x},\Rx{rrt3.bm25.fn_1s.all14.x})};
    \addplot[only marks, mark=*, mark size=1.55pt, color=SwatchQwen] coordinates {
      (\Rx{rrt3.spd.rankzephyr.mod_qps.x},\Rx{rrt3.bm25.rankzephyr.all14.x})
      (\Rx{rrt3.spd.first.mod_qps.x},\Rx{rrt3.bm25.first.all14.x})
      (\Rx{rrt3.spd.monot5.mod_qps.x},\Rx{rrt3.bm25.monot5.all14.x})
      (\Rx{rrt3.spd.mxbailv2.mod_qps.x},\Rx{rrt3.bm25.mxbailv2.all14.x})
      (\Rx{rrt3.spd.qwen3rr06b.mod_qps.x},\Rx{rrt3.bm25.qwen3rr06b.all14.x})
      (\Rx{rrt3.spd.bgerr.mod_qps.x},\Rx{rrt3.bm25.bgerr.all14.x})};
    \addplot[only marks, mark=triangle*, mark size=1.9pt, draw=SwatchQwen, fill=white, line width=0.6pt] coordinates {
      (\Rx{rrt3.spd.bgerr_ft.mod_qps.x},\Rx{rrt3.bm25.bgerr_ft.all14.x})
      (\Rx{rrt3.spd.qwen3rr06b_ft.mod_qps.x},\Rx{rrt3.bm25.qwen3rr06b_ft.all14.x})};
    \addplot[only marks, mark=o, mark size=1.65pt, draw=SwatchQwen, fill=white, line width=0.6pt] coordinates {
      (\Rx{rrt3.spd.zs08b.mod_qps.x},\Rx{rrt3.bm25.zs08b.all14.x})};
    \addplot[only marks, mark=diamond*, mark size=1.9pt, color=SubtleInk] coordinates {
      (\Rx{rrt3.spd.qwen3rr8b.mod_qps.x},\Rx{rrt3.bm25.qwen3rr8b.all14.x})
      (\Rx{rrt3.spd.qwen3rr4b.mod_qps.x},\Rx{rrt3.bm25.qwen3rr4b.all14.x})};
    \node[circle, fill=OwnCell, minimum size=4.2mm, inner sep=0pt]
      at (axis cs:\Rx{rrt3.spd.knack.mod_qps.x},\Rx{rrt3.bm25.knack.all14.x}) {};
    \node[sharedstar, inner sep=1.4pt]
      at (axis cs:\Rx{rrt3.spd.knack.mod_qps.x},\Rx{rrt3.bm25.knack.all14.x}) {};
    \node[font=\scriptsize\bfseries, text=SwatchKnackDark, anchor=south, inner sep=1pt, xshift=0.00mm, yshift=2.45mm]
      at (axis cs:\Rx{rrt3.spd.knack.mod_qps.x},\Rx{rrt3.bm25.knack.all14.x}) {\sysname{}};
    \node[font=\tiny, text=SubtleInk, anchor=east, inner sep=1pt, xshift=-1.00mm, yshift=0.00mm]
      at (axis cs:\Rx{rrt3.spd.qwen3rr8b.mod_qps.x},\Rx{rrt3.bm25.qwen3rr8b.all14.x}) {Q3-Rr-8B};
    \node[font=\tiny, text=SubtleInk, anchor=south, inner sep=1pt, xshift=-1.40mm, yshift=0.95mm]
      at (axis cs:\Rx{rrt3.spd.qwen3rr4b.mod_qps.x},\Rx{rrt3.bm25.qwen3rr4b.all14.x}) {4B teacher};
    \node[font=\tiny, text=SwatchBigDark, anchor=west, inner sep=1pt, xshift=1.00mm, yshift=0.00mm]
      at (axis cs:\Rx{rrt3.spd.t27_1s.mod_qps.x},\Rx{rrt3.bm25.t27_1s.all14.x}) {27B};
    \node[font=\tiny, text=SwatchBigDark, anchor=east, inner sep=1pt, xshift=-1.00mm, yshift=0.00mm]
      at (axis cs:\Rx{rrt3.spd.glm_1s.mod_qps.x},\Rx{rrt3.bm25.glm_1s.all14.x}) {GLM};
    \node[font=\tiny, text=SwatchBigDark, anchor=west, inner sep=1pt, xshift=1.00mm, yshift=0.00mm]
      at (axis cs:\Rx{rrt3.spd.fn_1s.mod_qps.x},\Rx{rrt3.bm25.fn_1s.all14.x}) {Flash-Next};
    \node[font=\tiny, text=SwatchBigDark, anchor=west, inner sep=1pt, xshift=1.00mm, yshift=0.00mm]
      at (axis cs:\Rx{rrt3.spd.ds_1s.mod_qps.x},\Rx{rrt3.bm25.ds_1s.all14.x}) {DeepSeek};
    \node[font=\tiny, text=SwatchQwen, align=left, anchor=north west, inner sep=0.8pt, xshift=-4.80mm, yshift=-1.00mm]
      at (axis cs:\Rx{rrt3.spd.rankzephyr.mod_qps.x},\Rx{rrt3.bm25.rankzephyr.all14.x}) {RankZephyr-\\[-1.6pt]7B};
    \node[font=\tiny, text=SwatchQwen, anchor=west, inner sep=1pt, xshift=1.00mm, yshift=0.00mm]
      at (axis cs:\Rx{rrt3.spd.first.mod_qps.x},\Rx{rrt3.bm25.first.all14.x}) {FIRST-7B};
    \node[font=\tiny, text=SwatchQwen, anchor=east, inner sep=1pt, xshift=-1.00mm, yshift=0.00mm]
      at (axis cs:\Rx{rrt3.spd.monot5.mod_qps.x},\Rx{rrt3.bm25.monot5.all14.x}) {monoT5-3B};
    \node[font=\tiny, text=SwatchQwen, anchor=east, inner sep=1pt, xshift=-1.00mm, yshift=0.00mm]
      at (axis cs:\Rx{rrt3.spd.mxbailv2.mod_qps.x},\Rx{rrt3.bm25.mxbailv2.all14.x}) {mxbai-1.5B};
    \node[font=\tiny, text=SwatchQwen, anchor=north, inner sep=1pt, xshift=-0.40mm, yshift=-1.00mm]
      at (axis cs:\Rx{rrt3.spd.qwen3rr06b.mod_qps.x},\Rx{rrt3.bm25.qwen3rr06b.all14.x}) {Q3-0.6B};
    \node[font=\tiny, text=SwatchQwen, anchor=north, inner sep=1pt, xshift=0.30mm, yshift=-1.00mm]
      at (axis cs:\Rx{rrt3.spd.bgerr.mod_qps.x},\Rx{rrt3.bm25.bgerr.all14.x}) {BGE-0.6B};
    \draw[SwatchQwen, thin]
      ([yshift=0.85mm]axis cs:\Rx{rrt3.spd.qwen3rr06b_ft.mod_qps.x},\Rx{rrt3.bm25.qwen3rr06b_ft.all14.x}) --
      ([xshift=-0.20mm, yshift=2.65mm]axis cs:\Rx{rrt3.spd.qwen3rr06b_ft.mod_qps.x},\Rx{rrt3.bm25.qwen3rr06b_ft.all14.x});
    \node[font=\tiny, text=SwatchQwen, align=center, anchor=south, inner sep=0.8pt, xshift=-0.20mm, yshift=2.65mm]
      at (axis cs:\Rx{rrt3.spd.qwen3rr06b_ft.mod_qps.x},\Rx{rrt3.bm25.qwen3rr06b_ft.all14.x}) {Q3-0.6B\\[-1.6pt](dist.)};
    \draw[SwatchQwen, thin]
      ([yshift=0.85mm]axis cs:\Rx{rrt3.spd.bgerr_ft.mod_qps.x},\Rx{rrt3.bm25.bgerr_ft.all14.x}) --
      ([xshift=-0.45mm, yshift=2.85mm]axis cs:\Rx{rrt3.spd.bgerr_ft.mod_qps.x},\Rx{rrt3.bm25.bgerr_ft.all14.x});
    \node[font=\tiny, text=SwatchQwen, align=center, anchor=south, inner sep=0.8pt, xshift=-0.45mm, yshift=2.85mm]
      at (axis cs:\Rx{rrt3.spd.bgerr_ft.mod_qps.x},\Rx{rrt3.bm25.bgerr_ft.all14.x}) {BGE-0.6B\\[-1.6pt](dist.)};
    \node[font=\tiny, text=SwatchQwen, anchor=south east, inner sep=1pt, xshift=-0.75mm, yshift=0.75mm]
      at (axis cs:\Rx{rrt3.spd.zs08b.mod_qps.x},\Rx{rrt3.bm25.zs08b.all14.x}) {Zero-shot 0.8B};
  \end{axis}
\end{tikzpicture}
  \caption{\textbf{BM25 quality vs.\ model-only q/s} (\dcRrRows{} splits, PyTorch; RRF Fig.~\ref{fig:rrpareto_rrf}; E2E Tab.~\ref{tab:rrsota}). Shaded: dominated by \sysname{} ($N=\dcRrNc{}$, \R{rrt3.pareto.dom_n}/\R{rrt3.pareto.comp_n}); $N=\dcRrDepth{}$ is \R{e13.e3.t4.k100_vs_q06.mod_x}$\times$ faster (\R{e13.e3.t4.k100_vs_q06.e2e_x}$\times$ E2E) than distilled 0.6B (Tab.~\ref{tab:e3depth}).}
  \label{fig:rrpareto}
\end{figure}

\sysname{} beats prior taggers, SFT, and System One models up to 12B without deferral (Tab.~\ref{tab:frontier}, Fig.~\ref{fig:s1scatter}).
At \dcCdSmall{} queries it (\R{samebb.mean19.knack.b200}) beats OCaTS and trails SFT (\R{samebb.mean19.seqkd_sh.b200}), then passes SFT by \dcCdMid{} (\R{samebb.mean19.knack.b1200} vs.\ \R{samebb.mean19.seqkd_sh.b1200} shared, \R{samebb.mean19.seqkd_own.b1200} final shortlist, Tab.~\ref{tab:samebb19}); replay averages \R{e1.all19.w200} pre- and \R{e1.all19.post} post-warm-up (Tab.~\ref{tab:livestream}).
At \dcCdLarge{} queries it leads OCaTS, LMTX (\R{t2pa.lmtx.mean19.nat6.own}), and six System One models on \R{t2pa.s1b.n16} sets (\R{ktf.s1b.mean16.own} vs.\ $\le$\R{t2pa.s1b.mean16.cygnet}).

\paragraph{Scaling and cross-architecture transfer.}
\label{sec:otherstudents}
\label{sec:size}
Across \R{st.nstudents} SmolLM2, Gemma, Llama-3.2, and Qwen3.5 backbones (\R{st.params.min}--\R{st.params.max}, \dcDepth{}\% split, \citealp{allal2025smollm2,team2025gemma3,gemmateam2026gemma4,grattafiori2024llama3,yang2025qwen3}), the \ownlist{} lifts all \R{st.own_lift.ncells} cells (Fig.~\ref{fig:size}; pretraining also varies).
On six validation tasks, Llama-3.2-1B closes \R{gg.t3.gap}\% of the teacher gap on tagging and \R{gg.r3.gap}\% on reranking (Tab.~\ref{tab:gengrid}).

\section{Passage reranking}
\label{sec:rerank}
\begin{table*}[t]
  \centering\scriptsize
  \newcommand{\ablsame}{$''$}
  \setlength{\tabcolsep}{2.8pt}
  \begin{tabular}{@{}l ccc cc c c c@{}}
    \toprule
    & \multicolumn{3}{c}{\R{abl.tag.nsets} tagging ($\uparrow$)} & \multicolumn{2}{c}{\R{abl.rr.nsets} reranking ($\uparrow$)} & & & \\
    \cmidrule(lr){2-4}\cmidrule(lr){5-6}
    Method / ablation & Val. & Live & \R{abl.taghr.nsets} harder sets & Val. & Live & R@\dcK{}$\uparrow$ (Tag $\cdot$ Rerank) & Calls$\downarrow$ (Tag $\cdot$ Rerank) & Speed$\uparrow$ \\
    \midrule
    Zero-shot student & \R{ablu.zs.tag.lvl}$^{\dagger}$ & \R{ablu.zs.tag.live.lvl}$^{\dagger}$ & \R{ablu.zs.taghr.lvl}$^{\dagger}$ & \R{ablu.zs.rr.lvl}$^{\dagger}$ & \R{ablu.zs.rr.live.lvl}$^{\dagger}$ & \R{ablu.zs.tag.r50.lvl}$^{\dagger}$ $\cdot$ \R{ablu.zs.rr.r50.lvl}$^{\dagger}$ & 0 $\cdot$ 0 & \R{ablu.zs.tag.dps} $\cdot$ \R{ablu.zs.rr.dps} \\
    \rowcolor{OwnCell}\ModelKey{SwatchKnack}\textbf{Full \sysname{}} & \textbf{\R{ablu.ctrl.tag.lvl}} & \textbf{\R{ablu.ctrl.tag.live.lvl}} & \textbf{\R{ablu.ctrl.taghr.lvl}} & \textbf{\R{ablu.ctrl.rr.lvl}} & \textbf{\R{ablu.ctrl.rr.live.lvl}} & \textbf{\R{ablu.ctrl.tag.r50.lvl}} $\cdot$ \textbf{\R{ablu.ctrl.rr.r50.lvl}} & \textbf{\R{ablu.ctrl.tag.calls}} $\cdot$ \textbf{\R{ablu.ctrl.rr.calls}} & \textbf{\R{ablu.ctrl.tag.dps}} $\cdot$ \textbf{\R{ablu.ctrl.rr.dps}} \\
    \midrule
    \multicolumn{9}{@{}l}{\textit{Shared-backbone fetch (Section~\ref{sec:readout}, Eq.~\ref{eq:fetch})}} \\
    w/o \fetchhead{} (\sharedlist{}) & \R{ablu.nfh.tag.lvl}$^{\dagger}$ & \R{ablu.nfh.tag.live.lvl}$^{\dagger}$ & \R{ablu.nfh.taghr.lvl}$^{\dagger}$ & \R{ablu.nfh.rr.lvl}$^{\dagger}$ & \R{ablu.nfh.rr.live.lvl}$^{\dagger}$ & \R{ablu.nfh.tag.r50.lvl}$^{\dagger}$ $\cdot$ \R{ablu.nfh.rr.r50.lvl}$^{\dagger}$ & \R{ablu.nfh.tag.calls} $\cdot$ \R{ablu.nfh.rr.calls} & \R{ablu.nfh.tag.dps} $\cdot$ \R{ablu.nfh.rr.dps} \\
    \midrule
    \multicolumn{9}{@{}l}{\textit{Soft listwise distillation and multi-view \dcCand{}-way teacher pool (Section~\ref{sec:loss}, Eqs.~\ref{eq:kl} and~\ref{eq:headloss})}} \\
    Hard-winner SFT (no soft KL) & \R{ablu.hard.tag.lvl}$^{\dagger}$ & \R{ablu.hard.tag.live.lvl}$^{\dagger}$ & \R{ablu.hard.taghr.lvl}$^{\dagger}$ & \R{ablu.hard.rr.lvl}$^{\dagger}$ & \R{ablu.hard.rr.live.lvl}$^{\dagger}$ & \R{ablu.hard.tag.r50.lvl}$^{\dagger}$ $\cdot$ \R{ablu.hard.rr.r50.lvl}$^{\dagger}$ & \R{ablu.hard.tag.calls} $\cdot$ \R{ablu.hard.rr.calls} & \ablsame{} \\
    Served-\dcK{} teacher pool ($|U_i|=\dcK{}$) & \R{ablu.s50.tag.lvl}$^{\dagger}$ & \R{ablu.s50.tag.live.lvl}$^{\dagger}$ & \R{ablu.s50.taghr.lvl}$^{\dagger}$ & \R{ablu.s50.rr.lvl} & \R{ablu.s50.rr.live.lvl}$^{\dagger}$ & \R{ablu.s50.tag.r50.lvl}$^{\dagger}$ $\cdot$ \R{ablu.s50.rr.r50.lvl} & \R{ablu.s50.tag.calls} $\cdot$ \R{ablu.s50.rr.calls} & \ablsame{} \\
    \midrule
    \multicolumn{9}{@{}l}{\textit{Single-pass linear-cost serving (Sections~\ref{sec:readout} and~\ref{sec:headloss})}} \\
    Exact full re-encoding & \R{ablu.exact2p.tag.lvl}$^{\dagger}$ & \R{ablu.exact2p.tag.live.lvl}$^{\dagger}$ & \R{ablu.exact2p.taghr.lvl}$^{\dagger}$ & \R{ablu.exact2p.rr.lvl} & \R{ablu.exact2p.rr.live.lvl}$^{\dagger}$ & \R{ablu.exact2p.tag.r50.lvl} $\cdot$ \R{ablu.exact2p.rr.r50.lvl} & \R{ablu.exact2p.tag.calls} $\cdot$ \R{ablu.exact2p.rr.calls} & \R{ablu.exact2p.tag.dps} $\cdot$ \R{ablu.exact2p.rr.dps} \\
    No cache alignment (both removed) & \R{ablu.noctx.tag.lvl}$^{\dagger}$ & \R{ablu.noctx.tag.live.lvl}$^{\dagger}$ & \R{ablu.noctx.taghr.lvl}$^{\dagger}$ & \R{ablu.noctx.rr.lvl}$^{\dagger}$ & \R{ablu.noctx.rr.live.lvl}$^{\dagger}$ & \R{ablu.noctx.tag.r50.lvl} $\cdot$ \R{ablu.noctx.rr.r50.lvl} & \R{ablu.noctx.tag.calls} $\cdot$ \R{ablu.noctx.rr.calls} & \R{ablu.noctx.tag.dps} $\cdot$ \R{ablu.noctx.rr.dps} \\
    \midrule
    \multicolumn{9}{@{}l}{\textit{Adaptive query budget controller (Section~\ref{sec:loop}, Eq.~\ref{eq:send})}} \\
    Uniform random querying (call-matched) & \R{ablu.unif.tag.lvl} & \R{ablu.unif.tag.live.lvl}$^{\dagger}$ & \R{ablu.unif.taghr.lvl} & \R{ablu.unif.rr.lvl} & \R{ablu.unif.rr.live.lvl}$^{\dagger}$ & \R{ablu.unif.tag.r50.lvl} $\cdot$ \R{ablu.unif.rr.r50.lvl} & \R{ablu.unif.tag.calls} $\cdot$ \R{ablu.unif.rr.calls} & \ablsame{} \\
    \bottomrule
  \end{tabular}
  \caption{\textbf{Single-variable validation ablations} (\R{abl.tag.nsets} tagging, \R{abl.rr.nsets} reranking sets, \R{tcalls.ndraws} seeds, \R{tcalls.ndocs} inputs).
  \textit{Live}: score on each input before updating on it (post-warm-up). \textit{\R{abl.taghr.nsets} harder}: tagging sets with remaining headroom (App.~\ref{app:loo}). Frozen alignment: Tab.~\ref{tab:knack-rone}. \textit{Speed}: PyTorch tagging docs/s $\cdot$ reranking model q/s (\ablsame{} same as Full \sysname{}; without the \fetchhead{}, no retrieval to time). $^{\dagger}$95\% interval excludes zero (Tab.~\ref{tab:v15ablfull}).}
  \label{tab:v15abl}
\end{table*}

\paragraph{Transfer protocol.}
To test whether the same zero-label loop transfers to open-domain ranking, we reuse it unchanged with Qwen3-Reranker-4B as teacher \citep{qwen3embedding2025}.
BM25 or RRF \citep{cormack2009rrf} supplies $N$ \dcRrPassTok{}-token passages; \sysname{} picks \dcK{} via cached keys and first-stage scores for one-pass readout ($N=\dcRrNc{}$ picked on BM25 from $\{\dcRrNa{},\dcRrNb{},\dcRrNc{}\}$, Tab.~\ref{tab:rrdiff}).

\paragraph{Candidate depth and reach.}
\sysname{} beats \R{rrt3.pareto.dom_n}/\R{rrt3.pareto.comp_n} competing rerankers on BM25 and matches or beats them on hybrid across \dcRrRows{} splits, rising from \R{rrt3.bm25.zs08b.all14}/\R{rrt3.rrf.zs08b.all14} zero-shot to \R{rrq4b.bm25.knack.mean} BM25 and \R{rrq4b.rrf.knack.mean} hybrid nDCG@\dcRrMetricK{} (Tab.~\ref{tab:rrsota}, Figs.~\ref{fig:rrpareto}, \ref{fig:rrpareto_rrf}).
At matched $N=\dcRrDepth{}$, those checkpoints score \R{rrn100.bm25.own100.all14} BM25 and \R{rrn100.rrf.own100.all14} hybrid (Tab.~\ref{tab:rrn100}), matching a same-label distilled 0.6B cross-encoder on BM25 (\R{rrt3.bm25.qwen3rr06b_ft.all14}) and leading on hybrid (\R{rrt3.rrf.qwen3rr06b_ft.all14}, Tab.~\ref{tab:e6ft}).
Reaching $N=\dcRrNc{}$ is \sysname{}'s edge: cross-encoders pay $\mathcal{O}(N)$ full passes, whereas cached keys and one-pass readout scan \dcRrNc{} BM25 passages to hit \R{rrq4b.bm25.knack.mean} (\R{e6.bm25.k100.all14.knack_vs_q06ft} over top-\dcRrDepth{} distilled 0.6B, \R{rrq4b.bm25.d.fetch} over top \dcK{}) while outrunning $N=\dcRrDepth{}$ 0.6B E2E.

\paragraph{Training overlap.}
On the \R{rrt3.n_ood} splits outside 4B's training mix, \sysname{} ($N=\dcRrNc{}$) beats off-the-shelf 0.6B to 7B rerankers and 1-call LLMs (\R{rrt3.bm25.knack.ood7} BM25, \R{rrt3.rrf.knack.ood7} hybrid, Tab.~\ref{tab:rrsota}).
Distilled 0.6B leads at $N=\dcRrDepth{}$ in $\mathcal{O}(N)$ passes (\R{rrt3.bm25.qwen3rr06b_ft.ood7} vs.\ \R{rrn100.bm25.own100.ood7} BM25, \R{rrt3.rrf.qwen3rr06b_ft.ood7} vs.\ \R{rrn100.rrf.own100.ood7} hybrid), and supervised 4B and 8B references retain higher means (\R{rrt3.bm25.qwen3rr4b.all14}, \R{rrt3.bm25.qwen3rr8b.all14} BM25).

\paragraph{Serving.}
\sysname{} outruns 0.6B--8B cross-encoders at both $N=\dcRrNc{}$ and matched $N=\dcRrDepth{}$ on one H100 (Fig.~\ref{fig:rrpareto}).
With live BM25, PyTorch \sysname{} ($N=\dcRrNc{}$) serves \R{rrt3.spd.knack.e2e_qps} E2E q/s (\R{rrt3.spd.knack.mod_qps} model) vs.\ \R{rrt3.spd.qwen3rr06b_ft.e2e_qps} (\R{rrt3.spd.qwen3rr06b_ft.mod_qps}) for top-\dcRrDepth{} distilled 0.6B and \R{rrt3.spd.knack.vs8b_e2e}$\times$ PyTorch 8B; top-\dcK{} \sysname{} runs \R{e10.b.rr100.qrr06.xe2e}$\times$/\R{e10.b.rr100.qrr8.xe2e}$\times$ faster E2E than top-\dcRrDepth{} vLLM 0.6B/8B (Tab.~\ref{tab:likeforlike_speed}).
At matched $N=\dcRrDepth{}$ on six timed splits (Tab.~\ref{tab:rrsota}), PyTorch \sysname{} reaches \R{e13.e3.t4.k100.mod2} model (\R{e13.e3.t4.k100.e2e2} E2E) q/s, \R{e13.e3.t4.k100_vs_k500.mod_x}$\times$--\R{e13.e3.t4.k100_vs_k500.e2e_x}$\times$ faster than paired $N=\dcRrNc{}$ (\R{e13.e3.t4.k500.mod2}/\R{e13.e3.t4.k500.e2e2}), beating PyTorch 0.6B (\R{e13.e3.t4.q06.mod2}/\R{e13.e3.t4.q06.e2e2}) by \R{e13.e3.t4.k100_vs_q06.mod_x}$\times$ model (\R{e13.e3.t4.k100_vs_q06.e2e_x}$\times$ E2E) and vLLM 0.6B (\R{e13.e3.t4.vq06.mod2}/\R{e13.e3.t4.vq06.e2e2}) by \R{e13.e3.t4.k100_vs_vq06.mod_x}$\times$ (\R{e13.e3.t4.k100_vs_vq06.e2e_x}$\times$ E2E; \R{e13.e3.c128.k100_vs_vq06.mod_x}$\times$/\R{e13.e3.c128.k100_vs_vq06.e2e_x}$\times$ at \dcRrPassTok{}-tok cap, Tabs.~\ref{tab:likeforlike_speed}, \ref{tab:e3depth}).

\section{Ablations and cost}
\label{sec:ablations}

\subsection{Component ablations and task boundary}
\label{sec:mechabl}
\begin{table}[t]
  \centering\scriptsize
  \setlength{\tabcolsep}{3.5pt}
  \begin{tabular}{@{}llcccc@{}}
    \toprule
    Task & Align. & Val.$\uparrow$ & Live$\uparrow$ & KL$\downarrow$ & Paired $\Delta\uparrow$ [95\% CI] \\
    \midrule
    Tagging & \textbf{Refit} & \textbf{.6242} & \textbf{.6120} & \textbf{.0609} & +.0220 [.0202, .0237] \\
    (13 sets) & Frozen & .6023 & .5919 & .3266 & \\
    \addlinespace[2pt]
    BM25 & \textbf{Refit} & \textbf{.6883} & \textbf{.6829} & \textbf{.0515} & +.0411 [.0358, .0464] \\
    (4 sets) & Frozen & .6472 & .6474 & .2784 & \\
    \bottomrule
  \end{tabular}
  \caption{\textbf{Refitting versus freezing cache alignment after warm-up.} Three paired seeds per dataset; refitting improves validation scores on all 17 datasets and cuts KL divergence to exact re-encoding at matched teacher query counts (App.~\ref{app:subcomp}).}
  \label{tab:knack-rone}
  \vspace{-6pt}
\end{table}

Cache alignment enables one-pass serving; refreshing the bank adds cost with no gain.
Raw states drop scores from \R{ablu.ctrl.tag.lvl} to \R{ablu.noctx.tag.lvl} (tag) and \R{ablu.ctrl.rr.lvl} to \R{ablu.noctx.rr.lvl} (rerank, Tab.~\ref{tab:v15abl}).
With alignment, one-pass serving stays within \R{ablu.exact2p.tag.d}/\R{ablu.exact2p.rr.d} of exact re-encoding at \R{ablu.lin.tag.speedup}$\times$/\R{ablu.lin.rr.speedup}$\times$ speed (\R{ablu.exact2p.tag.live.d}/\R{ablu.exact2p.rr.live.d} live).
$\delta$ nears final scores, the contextualizer lifts live scores (App.~\ref{app:subcomp}), and refitting both beats freezing by .0220/.0411 (tag/rerank, Tab.~\ref{tab:knack-rone}).

\paragraph{Does the option bank need refreshing?}
Re-encoding $k_c$ costs \R{subablu.reenc.tag.refresh_s}~s (tag) and \R{subablu.reenc.rr.refresh_s}~s (rerank) per update across 17 sets for no gain (\R{subablu.reenc.tag.d} \R{subablu.reenc.tag.ci}, \R{subablu.reenc.rr.d} \R{subablu.reenc.rr.ci}), while projection updates lift recall on all four sets (Tab.~\ref{tab:bankcheck}).
On EURLex57K, PubMed-MeSH, HotpotQA, and MS MARCO (\dcSeedCount{} seeds, Tab.~\ref{tab:e1bank}), refreshing $k_c,H_c$ gives no gain (\R{e13.e1.all4.full_rep.val_d}, CI \R{e13.e1.all4.full_rep.val_rci}; tag \R{e13.e1.tag2.full_rep.val_d}, rerank \R{e13.e1.rr2.full_rep.val_d}) while adding \R{e13.e1.rr.upd_pct_min}\%--\R{e13.e1.rr.upd_pct_max}\% rerank update time (\R{e13.e1.rr.gpuh_pct_min}\%--\R{e13.e1.rr.gpuh_pct_max}\% GPU-h; \R{e13.e1.msmarco.corpus_h}~h on 8.84M passages).
Dropping alignment on fresh states collapses all four (\R{e13.e1.all4.full_norep.val_d}, KL \R{e13.e1.kl.jump_min}$\times$--\R{e13.e1.kl.jump_max}$\times$ to \R{e13.e1.kl.norep_min}--\R{e13.e1.kl.norep_max}), showing alignment fixes missing cross-attention and drift.

\paragraph{Retrieval, supervision, and querying.}
In Tab.~\ref{tab:v15abl}, \fetchhead{} adds \R{ablu.nfh.tag.d}/\R{ablu.nfh.rr.d} (tag/rerank), soft KL adds \R{ablu.hard.tag.d}/\R{ablu.hard.rr.d} over hard SFT, and the \dcCand{}-option pool adds \R{ablu.s50.tag.d}/\R{ablu.s50.rr.d} over served-\dcK{}; adaptive querying matches uniform final scores and lifts live tagging \R{ablu.unif.tag.live.d} (Fig.~\ref{fig:tcalls}, Tab.~\ref{tab:v15ablfull}).

\paragraph{When does 0.8B suffice?}
Offline \R{k2.lim.nmax}-label probes on 16 sets (App.~\ref{app:boundary}, Tab.~\ref{tab:capbound}) bound 0.8B: on \numword{\R{lim.kind.language.n}} language sets it rises from \R{lim.kind.language.frozen} to \R{lim.kind.language.P} (\R{lim.kind.language.teacher_P} teacher, \R{lim.kind.language.G} gold), while gold stalls at \R{lim.kind.knowledge.G}/\R{lim.kind.knowledge.teacher_P} on \numword{\R{lim.kind.knowledge.n}} knowledge exams and \R{lim.kind.logic.G}/\R{lim.kind.logic.teacher_T} on chain-of-thought logic.
Online runs agree (Tab.~\ref{tab:earlygate}): \R{e2.fam.know.npos}/\R{e2.fam.know.n} knowledge and \R{e2.fam.logi_thk.npos}/\R{e2.fam.logi_thk.n} CoT vs.\ \R{e2.fam.logi_dir.npos}/\R{e2.fam.logi_dir.n} direct logic streams close \R{e2.thr.closed_pct}\% of the gap.

\subsection{Serving and learning costs}
\label{sec:syscost}
A frozen bank keeps latency low and enables shared storage: batch-1 p50 is \R{usb.t1.knack.p50.min}--\R{usb.t1.knack.p50.max}~ms (tag) and \R{usb.rr.knack.p50}~ms (rerank), using \R{sys.bank.tag57k.gb}~GB GPU (EURLex57K) and \R{sys.bank.rr.gb}~GB host (MS MARCO).
$M=\R{e13.e2.m8}$ students share one bank ($\max|\Delta p|=\R{e13.e2.max_dp}$) at \R{e13.e2.m8.qps_min}$\times$--\R{e13.e2.m8.qps_max}$\times$ speed, cutting GPU RAM \R{e13.e2.codiesp.m8.gpu_red}\%--\R{e13.e2.fiqa.m8.gpu_red}\% (CodiEsp--FiQA \dcRrSample{}) and raising H100 density \R{e13.e2.cap.codiesp.x}$\times$--\R{e13.e2.cap.fiqa20k.x}$\times$ (\R{e13.e2.cap.fiqa100k.x}$\times$ at \dcBankMax{}, Tab.~\ref{tab:e2multitenant}; costs Tab.~\ref{tab:cost}).
Update latency bounds short streams: at 10~q/s, a \dcDevDocs{}-query stream ends before update 1 finishes (Supp.\ Tab.~S19).
\section{Related work}
\label{sec:related}\label{app:related}
\paragraph{Split-layer retrieval and caching.}
Prior work splits encoding from scoring \citep{cao2020deformer,macavaney2020prettr}, retrieves in-model \citep{lee2021yono,jiang2022reatt,zhang2025impragtitle}, caches prefixes \citep{gim2024promptcache,lu2025turborag,yao2025cacheblend}, or aligns caches under fixed weights \citep{zhao2026comb,xie2026sempic,chen2026attuner,pan2026cacheweave}, whereas weight updates add drift \citep{shi2026kvsharearena}; \sysname{} freezes the bank and self-distills alignment per block.

\paragraph{Learning from a teacher.}
Cascades defer hard inputs on-path \citep{werling2015onthejob,stogiannidis2023ocats,ramirez2024cache,chen2024frugalgpt}; our student serves all traffic while off-path listwise distillation \citep{hinton2015distilling,reddi2021rankdistil,agarwal2024gkd} beyond the shortlist trains scorer and \fetchhead{}.

\paragraph{Tagging and ranking.}
Extreme taggers use gold sets \citep{zhang2021xrtransformer,dahiya2023ngame}, offline prompts \citep{zhang2024lmtx}, or static retrieval \citep{zhu2024icxml,doosterlinck2024irera}, while rerankers pay $\mathcal{O}(N)$ passes \citep{nogueira2020monot5,qwen3embedding2025} or fixed listwise prompts \citep{sun2023rankgpt,pradeep2023rankzephyr,gangireddy2024first}; \sysname{} unifies both in one online, single-pass model (Apps.~\ref{app:langdetail}, \ref{app:rerank}).

\section{Conclusion}
\label{sec:conclusion}
\label{sec:moving}
\label{sec:discussion}

We presented \sysname{}, an online distillation loop that adapts a 0.8B student from zero labels via single-pass retrieval, scoring, and self-distilled cache alignment over a frozen option bank (Tab.~\ref{tab:knack-rone}).
Across \R{kf.lang19.n} tagging sets and \R{st.nstudents} backbones, it matches MoEs up to \R{fp.ds.total}B and its 27B teacher (\R{stair.all19.own} vs.\ \R{u200.all19.inloop}, \R{usb.t1.q27b.speedmean}$\times$ speed).
On \dcRrRows{} reranking splits, \dcRrNc{}-passage scoring hits \R{rrq4b.bm25.knack.mean} BM25 and \R{rrq4b.rrf.knack.mean} hybrid nDCG@\dcRrMetricK{}, beating \R{rrt3.pareto.dom_n}/\R{rrt3.pareto.comp_n} rerankers on BM25.
\sysname{} targets stationary, fixed-inventory streams with in-context evidence; extending to evolving inventories, shifting traffic, and reasoning tasks is a key next step (Sec.~\ref{sec:mechabl}, App.~\ref{app:boundary}).

\clearpage
\section*{Limitations}

\paragraph{Scope and cold start.}
Our experiments assume a fixed inventory and stationary inputs.
The student serves the first \dcWarm{} inputs without task supervision. Short streams can end before it recovers from this initial period.
Block-synchronous replay omits queueing and training delays between blocks. Teacher-first deployment would change both user-facing quality and cost.
With up to \R{k2.lim.nmax} labeled examples, offline fits leave gaps on knowledge and multi-step logic tasks (App.~\ref{app:boundary}). These experiments cannot isolate model capacity, decoding depth or optimization as the cause.

\paragraph{Shortlist ceiling.} Standalone baselines in Table~\ref{tab:main1} score the \sharedlist{}
(\R{ktf.rec50.big6.shared} recall@\dcK{} above \dcMidMax{} tags) while \sysname{} scores its \ownlist{}
(\R{lst.big6.r50.own}, ranker-only swap in Appendix Table~\ref{tab:ownlistgrid}). Single-token letter readout fixes the
slate at \dcK{} options, so any ground-truth option ranked below \dcK{} by the \fetchhead{} cannot be recovered on that
input.

\paragraph{Teacher ceiling, pretraining overlap, and passage truncation.} Learning online from teacher preferences with
zero task training labels can propagate systematic teacher errors. In passage reranking, the offline training mix of
Qwen3-Reranker-4B overlaps \R{rrt3.n_mix} of the \dcRrRows{} splits, leaving \R{rrt3.n_ood} out of distribution where
\sysname{} trails 4B while still outscoring off-the-shelf 0.6B to 7B rerankers. All reranking systems evaluate
\dcRrPassTok{}-token truncated passages, which may disadvantage cross-encoders trained with longer contexts, and
remaining student gaps concentrate on short streams such as ArguAna and SCIDOCS
(Appendix~\ref{app:rerank}). Older public benchmarks such as Reuters-21578, 20NG, and MS MARCO may also overlap
pretraining corpora, which we partially assess using zero-shot Qwen3.5-0.8B on identical weights and specialized corpora
(BioDEX, PubMed-MeSH, EURLex57K, BGC). Screening unfamiliar tasks or systematic teacher errors before promotion
could use a \dcGoldGateMin{}-to-\dcGoldGateMax{}-example labeled validation gate
(Appendices~\ref{app:earlygate} and~\ref{app:deploy}).

\paragraph{Small vocabularies.} When all candidates fit in \dcK{} slots (at most \dcAllFit{} tags), the \fetchhead{}
orders the complete option set rather than filtering a larger pool, leaving larger pretrained backbones a small edge on
broad topic classification (Table~\ref{tab:main1}).

\paragraph{Stationary streams and unannounced shifts.} Our online protocol assumes a stationary stream
(Section~\ref{sec:setting}). Once student-teacher agreement flattens and Eq.~\ref{eq:send} tapers toward \dcTbMinSend{}
queries per block, late unannounced domain shifts or cold mid-stream label additions receive minimal teacher supervision
until queries accumulate, trailing an untapered uniform budget over the post-change window. When a domain change or
catalog expansion is known operationally, an explicit controller reset clears the fitted agreement history while keeping
the query-credit balance intact so teacher spend stays bounded (Appendix~\ref{app:knackdetail}). Reliable automatic drift
detection from low post-taper sampling rates without false resets remains open for future work.

\paragraph{Server non-determinism.} Shared live teacher inference servers are not bit-deterministic across GPU nodes,
introducing minor run-to-run variance (\R{cn.repeat.max} repeated-evaluation variance) that we control via three-seed runs and
seed-conditioned bootstrap intervals (Appendix~\ref{app:protocol}).

\paragraph{Bank footprint and hardware scope.} Static option banks scale linearly with pool size, from
\R{sys.bank.tag57k.gb}~GB on GPU for EURLex57K to \R{sys.bank.rr.gb}~GB on host storage for MS MARCO
(\R{sys.bank.rr.keys.gb}~GB keys, with the remainder in streamed layer-\dcFetchLayer{} token states,
Section~\ref{sec:syscost}). Throughput is timed in PyTorch bf16 and vLLM on one GPU generation (8-GPU vLLM normalized
per GPU for frontier MoEs, Appendix~\ref{app:speed}), and may vary under quantization or alternative hardware. For the same reason, we
benchmark open-weight MoEs rather than proprietary APIs so prompts, model weights, and single-hardware latency remain
reproducible.

\paragraph{Model families and language coverage.} Student backbones below 0.8B come from different model families,
confounding scale with pretraining below 0.8B (Appendix~\ref{app:students}). Tagging benchmarks are English-only (with
Arabic and Finnish evaluated on Mr.\ TyDi reranking), and we did not benchmark open-ended generation while task adapters
remain mounted.

\section*{Ethical Considerations}

\paragraph{Data and privacy.} Our experiments use only public benchmarks (Appendix~\ref{app:licenses},
Table~\ref{tab:licenses}).

\paragraph{Compute.} Because the query-credit rate limiter tapers teacher calls and the 0.8B student serves \R{sf.knack.dps} docs/s
per GPU, total compute including teacher calls and retrains breaks even with frontier serving within \R{cost.be.min} to
\R{cost.be.max} documents and, assuming serving alone after the measured learning run, is projected to cut GPU time by \R{cost.fn.1m} to \R{cost.ds.1m}$\times$ at one million documents
(Table~\ref{tab:cost}).

\paragraph{Intended use and bias.} \sysname{} targets closed-set ranking over practitioner-supplied options. Since
teacher biases transfer to a student trained on teacher labels, high-stakes deployments should audit a gold sample before promotion.

\paragraph{AI assistance.} AI assistants helped draft and edit code and prose. All designs, claims, and reported results
are our responsibility.

\paragraph{Code release.} We will release the open-source implementation and benchmark scripts upon publication.

\bibliography{refs}

\clearpage
\appendix
\twocolumn[{%
  \section*{Appendix Contents and Reproducibility Index}
  {\scriptsize
  \setlength{\tabcolsep}{3.5pt}
  \noindent
  \begin{tabular}[t]{@{}l l r@{}}
    \toprule
    \textbf{Appendix topic} & \textbf{Sec.} & \textbf{Page} \\
    \midrule
    Benchmarks, models, and experimental setup & App.~\ref{app:benchmarks} & p.~\pageref{app:benchmarks} \\
    \sysname{} online loop and teacher formulation & App.~\ref{app:knackdetail} & p.~\pageref{app:knackdetail} \\
    Tagging results and shortlist controls & App.~\ref{app:langdetail} & p.~\pageref{app:langdetail} \\
    Scaling across student backbones & App.~\ref{app:students} & p.~\pageref{app:students} \\
    Passage reranking and depth controls & App.~\ref{app:rerank} & p.~\pageref{app:rerank} \\
    Component and hyperparameter ablations & App.~\ref{app:loo} & p.~\pageref{app:loo} \\
    Offline and online boundary probes & App.~\ref{app:boundary} & p.~\pageref{app:boundary} \\
    Serving costs and update delays & App.~\ref{app:deploy} & p.~\pageref{app:deploy} \\
    \bottomrule
  \end{tabular}\hfill
  \begin{tabular}[t]{@{}l l l@{}}
    \toprule
    \textbf{ARR item} & \textbf{Reproducibility artifact} & \textbf{Where} \\
    \midrule
    B1 to B3 & Citations, licenses, and intended use & App.~\ref{app:licenses}, Tab.~\ref{tab:licenses} \\
    B4 to B6 & Data stewardship, languages, and splits & Tab.~\ref{tab:datasets}, Ethics \\
    C1 & Hardware, parameters, and GPU hours & Tab.~\ref{tab:compute}, \ref{tab:cost} \\
    C2 & Hyperparameter grid and validation splits & App.~\ref{app:protocol}, Tab.~\ref{tab:hparams} \\
    C3 & Seed counts and bootstrap intervals & Sec.~\ref{sec:setting}, App.~\ref{app:protocol} \\
    C4 & Software versions and evaluation metrics & App.~\ref{app:benchmarks} \\
    E1 & AI assistant disclosure & Ethics \\
    Prompts & Verbatim prompt templates and decoding & App.~\ref{app:prompts} \\
    \bottomrule
  \end{tabular}\par}
  \vspace{4pt}
  {\small Supplementary tables S1 to S19 give the full budget curves, additional retrieval pipelines, task probes, runtime checks and delayed replay.}\par
  \vspace{6pt}%
}]
\raggedbottom
\renewcommand{\dblfloatpagefraction}{0.75}
\section{Benchmarks, models and experimental setup}
\label{sec:setup}
\label{app:benchmarks}
\label{app:gold}
\label{sec:gold}
\paragraph{Benchmarks, domains, languages and splits.} All benchmarks are public. Table~\ref{tab:datasets} summarizes
the domain, ISO language code, candidate vocabulary or pool size, training stream length, official test size, and
primary metric for every evaluated benchmark, and Table~\ref{tab:main1} groups the \R{kf.lang19.n} primary language
sets by label-space size.
\begin{itemize}
  \item \emph{Language, one correct label.} BANKING77 \citep{casanueva2020banking}, CLINC150 \citep{larson2019clinc},
        MASSIVE en-US \citep{fitzgerald2023massive}, 20NG \citep{lang1995newsweeder}, AG News
        \citep{zhang2015agnews}, SMS Spam \citep{almeida2011sms} and Enron-Spam \citep{metsis2006enron}.
  \item \emph{Language, several correct labels.} Reuters-21578 \citep{lewis1987reuters,apte1994modapte} (multi-label
        with \R{kt.reuters.gold} gold labels per document), AAPD \citep{yang2018sgm}, MultiEURLEX levels~1 and~3
        \citep{chalkidis2021multieurlex}, MPST \citep{kar2018mpst}, BGC \citep{aly2019bgc}, EURLex57K
        \citep{chalkidis2019eurlex}, EURLEX-100 \citep{chalkidis2022lexglue}, BioDEX \citep{doosterlinck2023biodex},
        PubMed-MeSH \citep{zhang2022micol}, CodiEsp \citep{mirandaescalada2020codiesp} and MAG-CS
        \citep{zhang2021match}.
  \item \emph{Knowledge and logic boundary probes.} MMLU-Pro \citep{wang2024mmlupro}, MedMCQA \citep{pal2022medmcqa},
        ARC \citep{clark2018arc}, SciQ \citep{welbl2017sciq}, OpenBookQA \citep{mihaylov2018obqa}, StepGame
        \citep{shi2022stepgame}, ProofWriter \citep{tafjord2021proofwriter} and CLUTRR \citep{sinha2019clutrr}
        (Appendix~\ref{app:knowledge}).
  \item \emph{Reranking.} MS MARCO (DL19, DL20 and dev) \citep{bajaj2016msmarco}, and FiQA, NFCorpus, SciFact,
        HotpotQA, NQ, SCIDOCS and ArguAna from BEIR \citep{thakur2021beir}, plus FEVER \citep{thorne2018fever},
        Mr.\ TyDi \citep{zhang2021mrtydi} and LoTTE \citep{santhanam2022colbertv2}.
\end{itemize}
Across the suite, every primary tagging benchmark except CodiEsp, all three ESCO skill-extraction sets, all
knowledge and logic sets, and \R{rrsota.n_en} of the \dcRrRows{} passage-reranking splits are English (\texttt{en}).
CodiEsp originates in Spanish (\texttt{es}) and is evaluated in the organisers' official English translation, while
Mr.\ TyDi tests non-English Arabic (\texttt{ar}) and Finnish (\texttt{fi}) passage retrieval, defining the multilingual
scope of our experiments. EURLex57K uses the \R{data.eurlex57k.labels} concepts of its annotations as candidates, and
CodiEsp's \R{codiesp.goldunnamed} gold codes without a released name count as misses for every system. Each benchmark
carries a one-line domain instruction written before evaluation. LexGLUE's EURLEX-100 test documents are the
MultiEURLEX test documents, so level~1, EURLEX-100 and level~3 are three label lists on the same documents. ESCO's
three skill-extraction sets \citep{zhang2022skillspan,decorte2022esco,decorte2023techwolf} have no training split and
too few validation sentences for a stream, so they appear only in supplement S2. For validation-driven
design and ablations (Table~\ref{tab:v15abl}, Appendix~\ref{app:loo}), each of the \R{ds.val.tag.nsets} $>$\dcAllFit{}-tag dev/val
tagging sets uses a disjoint \R{ds.val.tag.n}-document validation split carved from training data, and each of the
\R{ds.val.rr.nsets} development reranking sets (MS MARCO, HotpotQA, FEVER and Mr.\ TyDi-ar) uses a disjoint
\R{ds.val.rr.n}-query validation split. Where a benchmark ships no separate training split (MMLU-Pro, SCIDOCS, ArguAna
and LoTTE-science), its test split is partitioned into equal disjoint stream and scored test halves. Reuters' stream
has \R{kt.reuters.nstream} documents and CodiEsp's has \R{kt.codiesp.nstream}.

\begin{table*}[t]
  \centering\scriptsize
  \setlength{\tabcolsep}{3.0pt}
  \resizebox{\textwidth}{!}{\begin{tabular}{@{}l l c r r r l @{\hspace{8pt}} l l c r r r l@{}}
    \toprule
    Benchmark & Domain & Lang. & $|\mathcal{V}|$ & Stream & Test & Metric & Benchmark & Domain & Lang. & Pool / $|\mathcal{V}|$ & Stream & Test & Metric \\
    \midrule
    \multicolumn{7}{@{}l}{\textit{Primary tagging: single-label (\R{t2pa.cd.nsingle}) and multi-label (\R{t2pa.cd.nmulti})}} & \multicolumn{7}{@{}l}{\textit{Passage reranking (\dcRrRows{} splits, twelve datasets, top $N=\dcRrNc{}$)}} \\
    Enron-Spam & Email & \texttt{en} & \R{data.enron.tags} & \R{ns.enron.nstream} & \R{ns.enron.n} & acc. & MS MARCO DL19 & Web QA & \texttt{en} & \dcRrNc{} & \R{ds.rr.msmarco.nstream} & \R{rr2.dl19.n} & nDCG@\dcRrMetricK{} \\
    SMS Spam & SMS & \texttt{en} & \R{data.sms.tags} & \R{ns.sms.nstream} & \R{ns.sms.n} & acc. & MS MARCO DL20 & Web QA & \texttt{en} & \dcRrNc{} & \R{ds.rr.msmarco.nstream} & \R{rr2.dl20.n} & nDCG@\dcRrMetricK{} \\
    AG News & News & \texttt{en} & \R{data.agnews.tags} & \R{ns.agnews.nstream} & \R{ns.agnews.n} & acc. & MS MARCO dev & Web QA & \texttt{en} & \dcRrNc{} & \R{ds.rr.msmarco.nstream} & \R{rr2.dev.n} & nDCG@\dcRrMetricK{} \\
    20NG & Forums & \texttt{en} & \R{data.ng20.tags} & \R{kt.ng20.nstream} & \R{kt.ng20.n} & acc. & FiQA & Finance QA & \texttt{en} & \dcRrNc{} & \R{ds.rr.fiqa.nstream} & \R{rr2.fiqa.n} & nDCG@\dcRrMetricK{} \\
    MASSIVE en-US & Intents & \texttt{en} & \R{data.massive_en.tags} & \R{ns.massive.nstream} & \R{ns.massive.n} & acc. & NFCorpus & Biomedical & \texttt{en} & \dcRrNc{} & \R{ds.rr.nfcorpus.nstream} & \R{rr2.nfcorpus.n} & nDCG@\dcRrMetricK{} \\
    BANKING77 & Banking & \texttt{en} & \R{data.banking77.tags} & \R{kt.banking.nstream} & \R{kt.banking.n} & acc. & SciFact & Science claims & \texttt{en} & \dcRrNc{} & \R{ds.rr.scifact.nstream} & \R{rr2.scifact.n} & nDCG@\dcRrMetricK{} \\
    CLINC150 & Intents & \texttt{en} & \R{data.clinc150.tags} & \R{kt.clinc.nstream} & \R{kt.clinc.n} & acc. & HotpotQA & Multi-hop QA & \texttt{en} & \dcRrNc{} & \R{ds.rr.hotpotqa.nstream} & \R{rr2.hotpotqa.n} & nDCG@\dcRrMetricK{} \\
    MultiEURLEX L1 & EU law & \texttt{en} & \R{data.mel1.tags} & \R{n2.mel1.nstream} & \R{n2.mel1.n} & nDCG@5 & NQ & Wikipedia QA & \texttt{en} & \dcRrNc{} & \R{ds.rr.nq.nstream} & \R{rr2.nq.n} & nDCG@\dcRrMetricK{} \\
    AAPD & CS arXiv & \texttt{en} & \R{data.aapd.tags} & \R{kt.aapd.nstream} & \R{kt.aapd.n} & nDCG@5 & SCIDOCS$^\S$ & Citation & \texttt{en} & \dcRrNc{} & \R{ds.rr.scidocs.nstream} & \R{rr2.scidocs.n} & nDCG@\dcRrMetricK{} \\
    MPST & Film plots & \texttt{en} & \R{data.mpst.tags} & \R{n2.mpst.nstream} & \R{n2.mpst.n} & nDCG@5 & ArguAna$^\S$ & Arguments & \texttt{en} & \dcRrNc{} & \R{ds.rr.arguana.nstream} & \R{rr2.arguana.n} & nDCG@\dcRrMetricK{} \\
    EURLEX-100 & EU law & \texttt{en} & \R{data.eurlex100.tags} & \R{kt.eurlex100.nstream} & \R{kt.eurlex100.n} & nDCG@5 & FEVER & Fact check & \texttt{en} & \dcRrNc{} & \R{ds.rr.fever.nstream} & \R{rr2.fever.n} & nDCG@\dcRrMetricK{} \\
    Reuters-21578 & Newswire & \texttt{en} & \R{data.reuters.tags} & \R{kt.reuters.nstream} & \R{kt.reuters.n} & nDCG@5 & Mr.\ TyDi-ar & Open QA & \texttt{ar} & \dcRrNc{} & \R{ds.rr.mrtydi_ar.nstream} & \R{rr2.tydiar.n} & nDCG@\dcRrMetricK{} \\
    BGC & Book blurbs & \texttt{en} & \R{data.bgc.tags} & \R{n2.bgc.nstream} & \R{n2.bgc.n} & nDCG@5 & Mr.\ TyDi-fi & Open QA & \texttt{fi} & \dcRrNc{} & \R{ds.rr.mrtydi_fi.nstream} & \R{rr2.tydifi.n} & nDCG@\dcRrMetricK{} \\
    MultiEURLEX L3 & EU law & \texttt{en} & \R{data.mel3.tags} & \R{n2.mel3.nstream} & \R{n2.mel3.n} & nDCG@5 & LoTTE-science$^\S$ & Science QA & \texttt{en} & \dcRrNc{} & \R{ds.rr.lotte_science.nstream} & \R{rr2.lotte.n} & nDCG@\dcRrMetricK{} \\
    \cmidrule(lr){8-14}
    EURLex57K & EU law & \texttt{en} & \R{data.eurlex57k.tags} & \R{kt.eurlex.nstream} & \R{kt.eurlex.n} & nDCG@5 & \multicolumn{7}{@{}l}{\textit{Offline capacity probes: knowledge (5) and logic (3)}} \\
    MAG-CS & CS papers & \texttt{en} & \R{data.magcs.tags} & \R{kt.magcs.nstream} & \R{kt.magcs.n} & nDCG@5 & MMLU-Pro$^\S$ & Multi-domain & \texttt{en} & \R{ds.probe.mmlupro.opts} & \R{ns.mmlupro.nstream} & \R{k2.t1.mmlupro.n} & acc. \\
    PubMed-MeSH & Biomedical & \texttt{en} & \R{data.mesh.tags} & \R{kt.mesh.nstream} & \R{kt.mesh.n} & nDCG@5 & MedMCQA & Medical exam & \texttt{en} & \R{ds.probe.medmcqa.opts} & \R{ds.probe.pool} & \R{k2.t1.medmcqa.n} & acc. \\
    BioDEX & Pharmacovig. & \texttt{en} & \R{data.biodex.tags} & \R{kt.biodex.nstream} & \R{kt.biodex.n} & nDCG@5 & ARC & Science exam & \texttt{en} & \R{ds.probe.arc.opts} & \R{ds.probe.pool} & \R{k2.t1.arc.n} & acc. \\
    CodiEsp & Biomedical & \texttt{es$\to$en} & \R{data.codiesp.tags} & \R{kt.codiesp.nstream} & \R{kt.codiesp.n} & nDCG@5 & SciQ & Science exam & \texttt{en} & \R{ds.probe.sciq.opts} & \R{ds.probe.pool} & \R{k2.t1.sciq.n} & acc. \\
    \cmidrule(lr){1-7}
    \multicolumn{7}{@{}l}{\textit{Test-only skill extraction (3 ESCO sets, no training stream)}} & OpenBookQA & Science exam & \texttt{en} & \R{ds.probe.obqa.opts} & \R{ds.probe.pool} & \R{k2.t1.obqa.n} & acc. \\
    ESCO HOUSE & Job postings & \texttt{en} & \R{data.esco_house.labels} & n/a & \R{data.esco_house.test_docs} & nDCG@5 & StepGame & Spatial logic & \texttt{en} & \R{ds.probe.stepgame.opts} & \R{ds.probe.pool} & \R{k2.t1.stepgame.n} & acc. \\
    ESCO TECH & Job postings & \texttt{en} & \R{data.esco_house.labels} & n/a & \R{data.esco_tech.test_docs} & nDCG@5 & ProofWriter & Deductive & \texttt{en} & \R{ds.probe.proofwriter.opts} & \R{ds.probe.pool} & \R{k2.t1.proofwriter.n} & acc. \\
    ESCO TECHWOLF & Job postings & \texttt{en} & \R{data.esco_house.labels} & n/a & \R{data.esco_techwolf.test_docs} & nDCG@5 & CLUTRR & Kinship & \texttt{en} & \R{ds.probe.clutrr.opts} & \R{ds.probe.pool} & \R{k2.t1.clutrr.n} & acc. \\
    \bottomrule
  \end{tabular}}
  \caption{\textbf{Benchmark domains, ISO language codes, candidate counts, split sizes and metrics.} Left: all
    \R{kf.lang19.n} primary tagging benchmarks and three test-only ESCO sets. Right: all \dcRrRows{} passage-reranking
    splits (showing \sysname{}'s per-query first-stage pool depth $N=\dcRrNc{}$ and online stream queries, with MS MARCO
    sharing one training stream across DL19, DL20 and dev) and eight offline capacity-probe benchmarks (Appendix~\ref{app:knowledge},
    pool of \R{ds.probe.pool} training items). Validation ablations use disjoint \R{ds.val.tag.n}-document tagging splits
    (\R{ds.val.tag.nsets} sets) and \R{ds.val.rr.n}-query reranking splits (\R{ds.val.rr.nsets} sets). $^\S$Half-split
    test set (disjoint stream and test halves). Higher is better on every metric.}
  \label{tab:datasets}
\end{table*}

\subsection{Protocol and baselines}\label{app:protocol}
\paragraph{Protocol.} The design and every constant of Appendix~\ref{app:knackdetail} were chosen on
validation splits only, never on a test split. Design choices were locked on five development sets (CLINC150,
BGC, EURLex57K, MAG-CS and PubMed-MeSH, each a stream of \dcDevDocs{} training documents with \dcDevCalls{} teacher calls
and a disjoint validation sample from the training split) and verified on eight cross-benchmark validation splits without
retuning, while final single-pass serving and adaptive querying choices were selected across all \R{abl.tag.nsets}
$>$\dcAllFit{}-tag dev/val tagging splits and \R{abl.rr.nsets} reranking development validation splits before any official
test evaluation (Appendix~\ref{app:loo}). The paper's headline runs use each benchmark's full training stream, evaluate
the official test split in a single locked test evaluation, and score both the final student and the
\dcDevCalls{}-call checkpoint. Because EU legislation spans EURLex57K and MultiEURLEX, validation splits were kept
strictly separate from official test scoring.

\paragraph{Comparison protocols.}\label{app:baselines}
We evaluate the same test documents. Shared-server inference can vary across nodes, so intervals condition on trained seeds. Repeated evaluation changes a dataset score by at most \R{cn.repeat.max}.
\begin{center}\scriptsize
\begin{tabular}{@{}p{.31\columnwidth}p{.61\columnwidth}@{}}
\toprule
Comparison & Candidates and supervision\\
\midrule
Standalone & Lexical-dense top \dcK{}, zero-shot or teacher-distilled. Single-label 27B averages two orders.\\
Ranker control & Each model reads the student's top \dcK{} for each seed.\\
In-loop teacher & Up to \dcCand{} options per input, using training-time readout.\\
Online baselines & Native retrieval, common query caps and no test-time deferral.\\
Rerankers & First-stage top \dcRrDepth{} for cross-encoders, top \dcK{} for one-call models.\\
\bottomrule
\end{tabular}
\end{center}
Distilled SFT uses standard supervised fine-tuning: a LoRA adapter (rank \R{kn.lorar}, $\alpha$ \R{kn.loraalpha}, every
linear layer, learning rate \R{kn.lr} with a \R{kn.warmuppct}\% warm-up and cosine decay, batch \R{kn.batchrows})
trained for \R{kn.epochs} epochs with token-level cross-entropy on the 27B teacher's written reply and the prompt
masked, on a uniform random sample of stream inputs. The adapter is merged and decoded greedily on the \sharedlist{}.

\subsection{Models and metrics}
\paragraph{Models, software and hardware.}\label{app:models} The default student is Qwen3.5-0.8B and the tagging
teacher is Qwen3.8-27B with thinking disabled, while passage reranking uses Qwen3-Reranker-4B (and Qwen3-Reranker-8B in
Table~\ref{tab:rrsota5fs}) as its pointwise teacher. Zero-shot scaling references use Qwen3.5 at 0.8B, 2B, 4B and 9B.
Training and in-process serving run on Python~\R{set.python}, CUDA~\R{set.cuda}, PyTorch~\R{set.torch},
Transformers~\R{set.transformers}, Triton~\R{set.triton}, \texttt{flash-linear-attention}~\R{set.fla} and
\texttt{causal-conv1d}~\R{set.causal_conv1d}, with lexical BM25 retrieval via \texttt{bm25s}~\R{set.bm25s} (Lucene
scoring) and teacher or multi-GPU frontier inference via vLLM~\R{set.vllm}. Configuration files pin the engine,
container image, runtime flags and model-hub revision of every checkpoint. Every single-GPU model runs on one NVIDIA
H100 80GB HBM3 GPU, whereas multi-GPU Mixture-of-Experts models run on an 8-GPU H100 node. Generation baselines stop
decoding as soon as finished output lines contain ten option names or five distinct exact names, which cannot alter the
scored top five (verified on all stored outputs).

\paragraph{Evaluation metrics.} Single-label tasks report top-1 accuracy. Multi-label tagging reports binary nDCG@5
with $\log_2(i+1)$ rank discount over all test documents carrying at least one gold label (with micro-F1 at fixed set
size and shortlist recall@\dcK{} in Appendix~\ref{app:lists}). Passage reranking reports \texttt{trec\_eval}-compatible
nDCG@\dcRrMetricK{} with linear graded relevance gains and $\log_2(i+1)$ discount against official qrels, computed over
the identical \dcRrPassTok{}-token passage strings for every model. Every paired comparison reports a seed-conditioned
95\% bootstrap interval over 10,000 resamples across identical test items (higher is better on all accuracy and ranking
metrics).

\subsection{Shared shortlist and reply matching}
\paragraph{The \sharedlist{}.}\label{app:shortlist}\label{sec:shortlist} The \sharedlist{} fuses a lexical and a dense
ranking of the tag names with reciprocal-rank fusion ($k=60$, equal weights, \citealp{cormack2009rrf}). The lexical
ranker scores a name by the largest share of its IDF-weighted, stemmed content words found inside one 12-token window
of the input, where an input word may also stand in for a name word it is a close embedding neighbour of. The dense
ranker lets every 20-word passage of the input and every distinct one- to three-word mention nominate its nearest
names in a small sentence-embedding space \citep{xiao2023cpack}. Its top \R{sys.shortlist} names are the \sharedlist{}.
It uses no labels, and all its constants were set on development data. Every standalone LLM baseline in
Tables~\ref{tab:main1} and~\ref{tab:frontier} reads the document cut to its first \R{kn.doctokens} tokens, whereas
deployed \sysname{} reads the first \dcDocTok{} tokens during both online training and test-time serving (which favors
the \R{kn.doctokens}-token baselines on long-document accuracy while shortening \sysname{}'s timed input), the teacher in
\sysname{}'s loop reads up to \dcTeachTok{} tokens, and OCaTS and
LMTX read up to their encoders' native input limits.

\paragraph{How a generator's reply becomes labels.}\label{app:matcher} Generation rows write text, which is matched to
the document's own \R{sys.shortlist} options by number or by name, with typographic quotes, dashes and bracketed codes
folded.

\subsection{Compute accounting}
\label{app:compute}
All GPU runs execute on 1-GPU or 8-GPU NVIDIA H100 80GB HBM3 nodes, with GPU-hours computed as wall-clock duration
times allocated GPUs (CPU-only scoring tasks contribute zero GPU-hours). Table~\ref{tab:compute} reports the completed
GPU-hours needed to reproduce every reported result in the main paper, appendices, and supplement:
\R{compute.repro.main.total.h}~H100-hours for the four core main-paper \sysname{} suites (three seeds each, about
1.5~H100-hours per tagging stream and 4.0~H100-hours per reranking stream), \R{compute.repro.apx.total.h}~H100-hours
for appendix and supplement \sysname{} evaluations, and \R{compute.repro.base.total.h}~H100-hours for all reported
baselines, capacity probes, and serving speed benchmarks, totaling \R{compute.repro.all.h}~H100-hours. Failed or
retried jobs, retired studies, and earlier exploratory development sweeps are excluded.

\begin{table}[t]
  \centering\scriptsize
  \setlength{\tabcolsep}{3pt}
  \resizebox{\columnwidth}{!}{%
  \begin{tabular}{@{}l r@{}}
    \toprule
    Reported suite (completed runs only) & H100-h \\
    \midrule
    \multicolumn{2}{@{}l}{\textit{Main-paper \sysname{} suites (3 seeds each)}} \\
    Main \R{kf.lang19.n}-set tagging (Tab.~\ref{tab:main1}) & \R{compute.repro.main.tag.h} \\
    Equal-label budgets \& curves (Tab.~\ref{tab:frontier}, Fig.~\ref{fig:teaser}b) & \R{compute.repro.main.tab2.h} \\
    Passage reranking, 4B teacher (Tab.~\ref{tab:rrsota}) & \R{compute.repro.main.rr4b.h} \\
    Mechanism ablations, 7 arms $\times$ 17 sets (Tab.~\ref{tab:v15abl}) & \R{compute.repro.main.abl.h} \\
    \cmidrule(lr){1-2}
    \textit{Subtotal, main-paper \sysname{}} & \textbf{\R{compute.repro.main.total.h}} \\
    \midrule
    \multicolumn{2}{@{}l}{\textit{Appendix and supplement \sysname{} suites (3 seeds)}} \\
    Ranker-only swap grid (App.~\ref{app:langdetail}) & \R{compute.repro.apx.grid.h} \\
    Reranking: 8B teacher \& 3 extra retrievers (App.~\ref{app:rerank}) & \R{compute.repro.apx.rrext.h} \\
    Cross-family backbones, \R{st.nstudents} models (App.~\ref{app:students}) & \R{compute.repro.apx.students.h} \\
    Sub-component ablations (App.~\ref{app:loo}) & \R{compute.repro.apx.subabl.h} \\
    Alignment refit, bank probes \& delayed replay (App.~\ref{app:loo}, S19) & \R{compute.repro.apx.repair.h} \\
    Option-bank refresh, 4 arms $\times$ 4 sets (Tab.~\ref{tab:e1bank})$^{a}$ & \R{compute.repro.apx.e1bank.h} \\
    Cross-family, depth-control, early-gate \& fidelity checks (Apps.~\ref{app:langdetail}, \ref{app:loo}, \ref{app:boundary}) & \R{compute.repro.apx.probes.h} \\
    \cmidrule(lr){1-2}
    \textit{Subtotal, appendix and supplement \sysname{}} & \textbf{\R{compute.repro.apx.total.h}} \\
    \midrule
    \multicolumn{2}{@{}l}{\textit{Baselines, prior art, capacity probes and speed}} \\
    Reranking grids, 1-call LLMs \& fine-tuned cross-encoders (App.~\ref{app:rerank}) & \R{compute.repro.base.rr.h} \\
    Prior-art \& same-backbone taggers (Tab.~\ref{tab:frontier}, App.~\ref{app:langdetail}) & \R{compute.repro.base.tag.h} \\
    Offline knowledge \& logic probes (App.~\ref{app:knowledge}) & \R{compute.repro.base.limall.h} \\
    Serving speed, multi-tenant \& dense controls (Tab.~\ref{tab:cost}, App.~\ref{app:deploy}) & \R{compute.repro.base.speed.h} \\
    \cmidrule(lr){1-2}
    \textit{Subtotal, baselines, probes and speed} & \textbf{\R{compute.repro.base.total.h}} \\
    \midrule
    \textbf{Total reproduction compute (paper \& supp.)} & \textbf{\R{compute.repro.all.h}} \\
    \bottomrule
  \end{tabular}}
  \caption{\textbf{Verified NVIDIA H100 80GB reproduction compute (lower is better).} Totals sum completed wall-clock
    GPU-hours (duration times allocated GPUs, rounded to the nearest H100-hour, CPU-only scoring counts as zero) across
    all experiments reported in the main paper, appendices, and supplement. Failed or retried jobs, retired studies,
    and prior exploratory development sweeps are excluded. $^{a}$Active execution across nine H100 tasks
    (\R{e13.e1.compute.exec_h}~H100-h), excluding \R{e13.e1.compute.ssh_hold_h}~H100-h of idle post-job allocation
    time (\R{e13.e1.compute.alloc_h}~H100-h node-allocated).}
  \label{tab:compute}
\end{table}

\subsection{Prompts and decoding}
\label{app:prompts}
Every fixed-option prompt shares the same structure: a one-line domain instruction, the document, and the candidate
options. The benchmark instructions and prompt builders are fixed across all runs in our implementation.

\paragraph{Templates.} Each prompt is rendered in the model's chat template with thinking disabled (braces mark fields,
and line breaks inside instructions are for layout). Standard option lists use shortlist order lettered A to Z and a to
x (up to \dcK{} slots), while single-label teacher reads and multi-label Stage~2 (tail letter scoring) extend to \dcCand{} single-token
letters (adding Greek, Cyrillic and Latin characters after slot \dcK{}). An example domain instruction (AAPD) is
``Computer science paper abstracts from arXiv. Tags are the arXiv subject categories of the paper.'' The eight verbatim
templates below cover every system evaluated in the paper:
\begin{enumerate}
  \item \emph{Single-label letter readout} (student, zero-shot models, single-label \refmodel{}, and single-label 27B
        teacher over $|U_i| \le \dcCand{}$ options).
  \item \emph{Multi-label baseline generation} (\refmodel{} written labels and standalone generation baselines over the
        numbered \sharedlist{}).
  \item \emph{Zero-shot reranking letter readout} (zero-shot 0.8B using the standard ranking prompt with each
        benchmark's task instruction).
  \item \emph{Multi-label 27B teacher Stage~1 (tag generation)} (shuffled candidates $1$ to $M$, $|U_i| \le \dcCand{}$, omitting the
        clause ``or write NONE if none of the candidate tags apply'' whenever $|\mathcal{V}| \le \dcCand{}$).
  \item \emph{Multi-label 27B teacher Stage~2 (tail letter scoring)} (forward and reversed letter readout over shuffled $U_i \setminus
        G_i$, run whenever Stage~1 returns at least one pick and at least two candidates remain).
  \item \emph{Deployed \sysname{} single-pass reranking} (repeated-query ranking prompt, repeating the query block after
        the \dcK{} candidate passages so linear-attention layers attend to the query immediately before the answer
        token).
  \item \emph{Pointwise cross-encoder reranker} (Qwen3-Reranker-0.6B, 4B and 8B, including \sysname{}'s 4B and 8B
        reranking teachers, scored by $\log P(\text{yes}) - \log P(\text{no})$ at the next token).
  \item \emph{Frontier LLM listwise reranking} (RankLLM template used for 1-call top-\dcK{} and 9-call
        \dcRrWin{}-passage sliding-window frontier LLMs as well as RankZephyr-7B. FIRST-7B uses the identical template
        with alphabetical identifiers A to T and example \texttt{[B] > [A]}, reading first-token identifier
        log-probabilities immediately after \texttt{[}).
\end{enumerate}
\begin{scriptsize}
\noindent\textbf{Template 1: Single-label letter readout (student and 27B teacher).}
\begin{verbatim}
{domain instruction}

Document:
"""
{document}
"""

Candidate tags:
A. {first option}
B. {second option}
...
x. {last option}

Which of the candidate tags should a professional
indexer assign to this document? Choose only from the
candidate tags. Answer with only the letter of the one
candidate tag that best applies, exactly as written in
the list. Write nothing else.
\end{verbatim}
\noindent\textbf{Template 2: Multi-label baseline generation.}
\begin{verbatim}
{domain instruction, Document block as above}

Candidate tags:
1. {first option}
2. {second option}
...

Which of the candidate tags should a professional
indexer assign to this document? Choose only from the
candidate tags. Answer with one tag per line, most
relevant first, at most 10 tags, each copied exactly
as written in the list. Write nothing else.
\end{verbatim}
\noindent\textbf{Template 3: Zero-shot reranking letter readout.}
\begin{verbatim}
{task instruction}

Query:
"""
{query}
"""

Candidate passages:
A. {first passage}
...

Which of the candidate passages best answers the query?
Choose only from the candidate passages. Answer with
only the letter of the one candidate passage that is
most relevant to the query, exactly as written in the
list. Write nothing else.
\end{verbatim}
\noindent\textbf{Template 4: Multi-label 27B teacher Stage 1 (tag generation, shuffled $U_i$).}
\begin{verbatim}
{domain instruction, Document block as above}

Candidate tags:
1. {first shuffled option}
2. {second shuffled option}
...
{M}. {last shuffled option}

Which of the candidate tags should a professional
indexer assign to this document? Choose only from the
candidate tags. Answer with one tag per line, most
relevant first, at most 5 genuinely applicable tags,
each copied exactly as written in the list, or write
NONE if none of the candidate tags apply. Write nothing
else.
\end{verbatim}
\noindent\textbf{Template 5: Multi-label 27B teacher Stage 2 (tail letter scoring, shuffled $U_i \setminus G_i$).}
\begin{verbatim}
{domain instruction, Document block as above}

Candidate tags:
A. {first remaining shuffled option}
B. {second remaining shuffled option}
...

Already assigned: {picks}. Which ONE more of the
candidate tags should also be assigned to this document?
Answer with only its letter, exactly as written in the
list. Write nothing else.
\end{verbatim}
\noindent\textbf{Template 6: Deployed \sysname{} single-pass reranking (query repeated).}
\begin{verbatim}
{task instruction}

Query:
"""
{query}
"""

Candidate passages:
A. {first passage}
...
x. {last passage}

Query:
"""
{query}
"""

Which of the candidate passages best answers the query?
Choose only from the candidate passages. Answer with
only the letter of the one candidate passage that is
most relevant to the query, exactly as written in the
list. Write nothing else.
\end{verbatim}
\noindent\textbf{Template 7: Pointwise yes/no cross-encoder (Qwen3-Reranker).}
\begin{verbatim}
<|im_start|>system
Judge whether the Document meets the requirements based
on the Query and the Instruct provided. Note that the
answer can only be "yes" or "no".<|im_end|>
<|im_start|>user
<Instruct>: {task instruction}
<Query>: {query}
<Document>: {passage}<|im_end|>
<|im_start|>assistant
<think>

</think>
\end{verbatim}
\noindent\textbf{Template 8: Frontier LLM listwise reranking (RankLLM).}
\begin{verbatim}
System: You are RankLLM, an intelligent assistant that
can rank passages based on their relevancy to the query

User: I will provide you with {num} passages, each
indicated by a numerical identifier []. Rank the
passages based on their relevance to the search query:
{query}.
[1] {first passage}
[2] {second passage}
...
[{num}] {last passage}
Search Query: {query}.
Rank the {num} passages above based on their relevance
to the search query. All the passages should be
included and listed using identifiers, in descending
order of relevance. The output format should be
[] > [], e.g., [2] > [1], Answer concisely and directly
and only respond with the ranking results, do not say
any word or explain.
\end{verbatim}
\end{scriptsize}

\paragraph{Decoding and listwise parsing.} Every letter read (student or teacher) and every Qwen3-Reranker pointwise
read requests one token at temperature \R{set.temp} with allowed tokens restricted to the valid option letters (or
\texttt{yes} and \texttt{no}), returning per-option probabilities (or $\log P(\text{yes}) - \log P(\text{no})$). Two-pass
teacher reads average forward and reversed option orders per option. Written multi-label replies decode greedily at
temperature \R{set.temp} with at most \R{set.gen.maxtokens} output tokens, and \sysname{}'s teacher additionally returns
per-token log-probabilities to form pick weights $q_j$. Thinking is disabled throughout. For RankLLM listwise replies
(Template~8), any closing reasoning tag is stripped, numeric (or alphabetical for FIRST-7B) identifiers are extracted in
emitted order, duplicate or out-of-range identifiers are discarded, and any omitted passages (or the entire window on an
empty or unparseable reply) are appended in their incoming first-stage order.

\subsection{Datasets, models and licenses}
\label{app:licenses}
Our experiments use only public benchmarks and publicly released model checkpoints, used strictly for aggregate
research evaluation under each source's stated terms. Public text-classification and retrieval collections, including
Enron-Spam, SMS Spam, 20 Newsgroups, and the biomedical and translated Spanish document benchmarks, are established
academic releases used unmodified as distributed. No dataset was collected or annotated by us, and we redistribute
neither benchmark data nor model weights adapted on benchmark streams. Table~\ref{tab:licenses} lists the license or
terms of every dataset and model, as stated by its source.
\begin{table*}[t]
  \centering\scriptsize
  \setlength{\tabcolsep}{3pt}
  \begin{tabular}{@{}p{0.28\textwidth}p{0.19\textwidth}@{\hspace{8pt}}p{0.29\textwidth}p{0.19\textwidth}@{}}
    \toprule
    Dataset & License or terms & Dataset or model & License or terms \\
    \midrule
    EURLex57K & CC BY-ND 4.0 & MS MARCO (passages), TREC DL 2019 and 2020 queries & research, non-commercial \\
    EURLEX-100 (LexGLUE), MultiEURLEX & CC BY 4.0, CC BY-SA 4.0 & FiQA-2018 & not stated \\
    BioDEX & per article (PMC open access) & NFCorpus & CC BY-SA 4.0 \\
    ESCO TECH, HOUSE, TECHWOLF & terms of the source & SciFact & CC BY-NC 2.0 \\
    PubMed-MeSH, MAG-CS (MICoL split) & Apache-2.0 (repository) & HotpotQA & CC BY-SA 4.0 \\
    CodiEsp & CC BY 4.0 & Natural Questions (test), NQ-open (train questions) & CC BY-SA 3.0 \\
    AAPD & not stated & SCIDOCS & GPL-3.0 \\
    Reuters-21578 & research use & ArguAna & CC BY 4.0 \\
    BANKING77 & CC BY 4.0 & FEVER & CC BY-SA 3.0 \\
    CLINC150 & CC BY 3.0 & Mr.TyDi & Apache-2.0 \\
    20 Newsgroups & not stated & LoTTE & CC BY-SA (Stack Exchange) \\
    MPST & CC BY 4.0 & \multicolumn{2}{@{}l}{\textit{Models}} \\
    Blurb Genre Collection & CC BY-NC 4.0 & Qwen3.5, Qwen3.8-27B \citep{yang2025qwen3}, Qwen3-Reranker \citep{qwen3embedding2025} & Apache-2.0 \\
    SMS Spam & CC BY 4.0 & Qwen3.8-Flash-Next \citep{yang2025qwen3}, Gemma-3 \citep{team2025gemma3} & terms of the source \\
    Enron-Spam & research use & Gemma-4 \citep{gemmateam2026gemma4} (students, Cygnet's base) & Apache-2.0 \\
    AG News & research, non-commercial & Llama-3.2 \citep{grattafiori2024llama3} & Llama 3.2 Community License \\
    MASSIVE & CC BY 4.0 & SmolLM2 \citep{allal2025smollm2}, DistilBERT, all-mpnet-base-v2 & Apache-2.0 \\
    MMLU-Pro & MIT & GLM-5.3-Flash \citep{glm5team2026glm5}, DeepSeek-V4.1-Flash \citep{deepseekai2024deepseekv3}, bge-small-en-v1.5 \citep{xiao2023cpack} & MIT \\
    MedMCQA & Apache-2.0 & Laya \citep{laya2026}, Kev \citep{palmer2026kev08b}, Jeva-4B \citep{li2026jeva} & Apache-2.0 \\
    ARC & CC BY-SA 4.0 & Cygnet \citep{cygnet2026}, SemIf-OpenJev \citep{semif} & MIT \\
    SciQ & CC BY-NC 3.0 & FIRST \citep{gangireddy2024first} & MIT \\
    OpenBookQA & Apache-2.0 & Qwen3-Embedding-0.6B \citep{qwen3embedding2025}, mxbai-rerank-large-v2 \citep{li2025prorank} & Apache-2.0 \\
    StepGame, ProofWriter, CLUTRR & MIT, CC BY 4.0, CC BY-NC 4.0 & BGE \citep{xiao2023cpack,chen2024bgem3}, RankZephyr \citep{pradeep2023rankzephyr} & Apache-2.0 / MIT \\
    & & monoT5 \citep{nogueira2020monot5} & not stated (code Apache-2.0) \\
    & & SPLADE++ \citep{formal2022spladepp} & CC BY-NC-SA 4.0 \\
    \bottomrule
  \end{tabular}
  \caption{\textbf{Licenses and terms of all evaluated datasets and models.} Every entry records the license or usage
    terms stated by its original release card, repository or BEIR listing (``not stated'' marks releases without an
    explicit license string, ``terms of the source'' follows published release terms, and no performance metric is
    reported here). Baseline reproduction checks in Appendix~\ref{app:langdetail} additionally use public EURLex-4K,
    ISEAR, Rotten Tomatoes and IMDB releases under research-use or unstated terms. BioDEX uses licensed MedDRA terms,
    which we do not redistribute.}
  \label{tab:licenses}
\end{table*}

\section{The \sysname{} Loop and Teacher Protocols in Full}
\label{app:knackdetail}
\label{app:trainset}
This appendix gives the complete mathematical, algorithmic and systems specification of the single-pass serving and
online adaptation loop summarized in Section~\ref{sec:skills}, followed by its teacher-readout design and scaling
trade-offs in Subsection~\ref{app:teacherchoice}. Every hyperparameter and validation search grid is consolidated in
Table~\ref{tab:hparams}.

\begin{table*}[t]
  \centering\scriptsize
  \setlength{\tabcolsep}{3.5pt}
  \resizebox{\textwidth}{!}{%
  \begin{tabular}{@{}l l l l@{}}
    \toprule
    Component & Hyperparameter & Value (deployed) & Validation grid or scope \\
    \midrule
    \multicolumn{4}{@{}l}{\textit{Single-pass serving and offline option bank}} \\
    Architecture & Split layer $L_f$ / total layers $L$ & \dcFetchLayer{} / \dcLayers{} & $L_f \in$ \dcGridSplitLayers{} (validated on both tasks) \\
    Candidate pools & Served slate $K$ / teacher pool $|U_i|$ / pre-filter & \dcK{} / \dcCand{} / \dcPoolZ{} & $|U_i| \in$ \dcGridTeacherK{} \\
    Input lengths & Student / teacher tagging doc cap (tokens) & \dcDocTok{} / \dcTeachTok{} & Rerank query \dcRrQueryTok{}, passage \dcRrPassTok{} \\
    Option bank & Static key length / PCA dim / host key \& state caps & \dcKeyTok{} tok / \dcPCA{} / \dcKeyCacheMax{}, \dcBankMax{} & Frozen Day-0 keys (zero online re-encoding) \\
    \midrule
    \multicolumn{4}{@{}l}{\textit{Student LoRA (forward-KL distillation)}} \\
    Adapter shape & LoRA rank $r$ / scaling $\alpha$ / dropout / layers & \dcLoraR{} / \dcLoraA{} / \dcLoraDrop{} / all \dcLayers{} (\dcLoraParams{}) & All linear projections, frozen embeddings \& head \\
    Optimizer & AdamW ($\beta_1, \beta_2, \epsilon$, weight decay) & \dcAdamBOne{}, \dcAdamBTwo{}, \dcAdamEps{}, 0 & Cosine decay after \dcLoraWarm{} warm-up, clip \dcClip{} \\
    Training budget & Peak LR / batch / epochs (step floor, pass cap) & \dcLr{} / \dcBatch{} / \dcLoraEpochs{} (\dcMinSteps{}, $\le$\dcLoraMaxPasses{} passes) & Token micro-batch \dcLoraMicro{}, LoRA warm-start scaling \dcWarmShrink{} \\
    \midrule
    \multicolumn{4}{@{}l}{\textit{Residual \fetchhead{} ($L_{\text{rank}}$ and multi-label tail KL)}} \\
    Network & Query and key MLPs / trainable params & \dcHidden{}$\to$\dcHidden{}$\to$\dcPCA{} / \dcHeadParams{} & Residual gates initialized at $\alpha_q = \alpha_f = 0$ \\
    Optimization & MLP LR / scalar LR / WD (MLP, prior) & \dcHeadLr{} / \dcHeadScalarLr{} / \dcHeadWd{}, \dcHeadPriorWd{} & AdamW, grad clip \dcClip{}, batch up to \dcHeadBatch{} \\
    Early stopping & Epochs / patience / ID-hashed holdout & \dcMinEpochs{} to \dcMaxEpochs{} / \dcPatience{} / \dcHoldout{} & Keeps serving head unless held-out loss drops \\
    Negatives \& prior & Random outsiders / tail-KL weight / prior cap (mass) & \dcRandNeg{} / $\dcTailW{}$ / \dcPriorCap{} ($w_c >$ \dcSeenMass{}) & Tagging Day-0 views: \dcViews{} ($|\mathcal{V}|<$ \dcViewsMaxV{}) \\
    Teacher pool $U_i$ & Semantic / lexical view weights / unseen bonus & \dcViewHi{}, \dcViewLo{} (swapped) / \dcExploreBonus{} ($w_c \le$ \dcSeenMass{}) & Reranking: first-stage top \dcK{} replaces the unseen view \\
    Reranking target & Score map $T(s)$ & $\tfrac{1}{2}\operatorname{softmax}(s/\sigma)+\tfrac{1}{2}\pi_{\text{rank}}$ & $\pi_{\text{rank}}$: reciprocal-rank prior (teacher's query, below) \\
    \midrule
    \multicolumn{4}{@{}l}{\textit{Contextualizer and upper-layer residual $\delta$ (label-free self-distillation)}} \\
    Modules & Layer-\dcFetchLayer{} copy (\dcCtxParams{}) + rank-\dcLoraR{} $\delta$ (\dcDeltaParams{}) & Zero-init $\tanh(\alpha),\tanh(\beta)$ \& $\delta=0$ & Post-prefix updates, $\delta$ on layers \dcReadFrom{} to \dcLastLayer{} \\
    Optimization & Contextualizer LR / $\delta$ LR / batch / micro-batch & \dcCtxLr{} / \dcCtxDeltaLr{} / \dcCtxBatch{} / \dcCtxMicro{} tok & AdamW, grad clip \dcClip{}, KL weight cap \dcCtxKlCap{} \\
    Step budget & First-block steps / warm epochs (min to max) / patience & \dcCtxSteps{} / \dcCtxEpochs{} (\dcCtxMinSteps{} to \dcCtxSteps{}) / \dcCtxPatience{} & Pool \dcCtxPool{} unlabeled inputs, \dcCtxHoldout{} holdout ($\le$\dcCtxHoldCap{}) \\
    \midrule
    \multicolumn{4}{@{}l}{\textit{Adaptive online teacher querying and item selection}} \\
    Stream cadence & Warm-up $W$ / block size $B$ / refill rate $\rho$ & \dcWarm{} / \dcBlock{} / \dcTbRatePct{} & $W \in$ \dcGridWarmup{}, $B \in$ \dcGridBlocks{}, $\rho \in$ \dcGridBudgetPct{} \\
    Query-credit limiter & Initial balance \& cap $W_0$ / 100\%-query blocks / floor & \dcTbWallet{}$B$ / \dcTbWarmBlocks{} / \dcTbMinSend{} & Curve grid \dcTbGrid{} exponents in $[\dcTbExpMin{}, \dcTbExpMax{}]$ \\
    Probes \& selection & Minimum random probe pool / random vs.\ margin & $\ge$\dcTbPool{} / \dcRandFracPct{} vs.\ \dcHardFracPct{} & Identical across all \dcSeedCount{} random seeds \\
    \bottomrule
  \end{tabular}}
  \caption{\textbf{Consolidated \sysname{} hyperparameters and validation search grids.} One unified configuration is
    shared across all tagging and passage-reranking benchmarks (only Day-0 \fetchhead{} warm-start and initial scales
    differ for reranking, where first-stage score weight $w$ initializes at one). Every constant and search grid was
    selected strictly on disjoint validation splits before any official test evaluation (Appendix~\ref{app:protocol}),
    and no performance metric is reported in this table.}
  \label{tab:hparams}
\end{table*}

\paragraph{Offline initialization and the frozen option bank.} Before serving begins, with zero teacher calls, each
candidate name (at most \dcKeyTok{} tokens) runs once through layers 0 to \dcFetchLayer{} of the frozen base model. Its
mean-pooled layer-\dcFetchLayer{} state is stored as the static key $k_c$, and its standalone token states after the
chat header are stored in the offline option bank for single-pass serving. A fixed projection $W_{P0}$ retains the top
\dcPCA{} principal directions of the centered, normalized keys, and neither $k_c$ nor $W_{P0}$ is rebuilt online. The
lexical matcher $M_0$ is constructed from the candidate names, and on tagging the \fetchhead{} is warm-started by softmax
cross-entropy from synthetic views of each name (\dcViews{} views per tag when the vocabulary has fewer than
\dcViewsMaxV{} tags, else one) against all tags (or \dcWarmNeg{} sampled negatives above \dcWarmNegV{} tags), with the
seen-prior $u$ initialized to zero. Passage reranking skips synthetic warm-starting and initializes $\tau = \beta = \gamma
= 0$ with first-stage score weight $w = 1$ so initial retrieval preserves the first-stage ranking until labeled queries
arrive.

\paragraph{Single-pass cached-option insertion and position IDs.} Because the shortlist is not known until layer \dcFetchLayer{}, the lower pass leaves fixed RoPE position gaps in the prompt template so cached option states can be inserted later without re-running layers 0 to \dcFetchLayer{}.
Online, layers 0 to \dcFetchLayer{} encode the input prefix (length $P$: chat header, document or query, and footer) together with the \dcK{}-slot lettered template (\texttt{A.}, \texttt{B.}, \dots, separators, and closing suffix) using positions $0$ to $P-1$ on the prefix and $P + \mathrm{rel}$ on the template, reserving a fixed width per slot (max tag length on tagging, \dcRrPassTok{} tokens on reranking).
Once the \fetchhead{} selects shortlist $C_d$, \sysname{} inserts each chosen option's frozen initial layer-\dcFetchLayer{} states $H_c$ (post-chat-header) directly after its letter prefix and before its separator or closing suffix, leaving prefix states untouched.
The contextualizer (updating only suffix positions $\ge P$) and upper layers \dcReadFrom{} to \dcLastLayer{} then run over the packed sequence with contiguous position IDs $0, 1, \dots$ (matching the exact full-prompt layout in Eq.~\ref{eq:ctx}), reading fp32 logits over the \dcK{} option letters from the final token.

\paragraph{The fetch score.} With $\bar h_d$ denoting the mean layer-\dcFetchLayer{} state of input $d$ under the
current adapter and $\mu$ the offline mean key,
{\allowdisplaybreaks\begin{gather*}
  e_d = \mathrm{norm}\big(W_{P0}x + \alpha_q\,\mathrm{MLP}_q(x)\big),\\
  f_c = \mathrm{norm}\big(W_{P0}y + \alpha_f\,\mathrm{MLP}_f(y)\big),\\
  x = \bar h_d - \mu,\quad y = k_c - \mu,\\
  M_7(d,c) = \max_{t\in d}\cos\big(W_{P0}(h^{(7)}_t-\mu),\,W_{P0}\,y\big),\\
  u_c = 1.5\,\sigma(v_c)\,\mathbb{1}[w_c > 0.05],\\
  \mathrm{MLP}: \mathrm{LN},\,1024 \to 1024,\, \mathrm{GELU},\,1024 \to 256,\\
  \tau\in[4,45],\ \beta\in[1,20],\ \gamma\in[2,45],\\
  \text{initially } \tau = 16,\ \beta = 10,\ \gamma = 32,
\end{gather*}}%
where each residual MLP starts switched off ($\alpha_q = \alpha_f = 0$), $w_c$ is the cumulative teacher weight
candidate $c$ has received over the head's training inputs, and $\tau$, $\beta$, $\gamma$ are learned log-scales clipped
to the ranges shown on tagging. On passage reranking, $\tau$, $\beta$, and $\gamma$ start at zero alongside first-stage
score weight $w = 1$, use a straight-through zero floor ($\ge 0$) so uninformative signals can turn off cleanly, and are
unlocked at the first retrain (or whenever all three remain closed). $M_0$ matches each name word softly against the document's
stemmed words on layer-0 embeddings, weights by IDF over the candidate names, and normalizes by name length so long
names are not favored. Any candidate with cumulative teacher weight $w_c \le \dcSeenMass{}$ has $u_c = 0$ exactly. When
new tags or previously unseen passages enter live, their frozen base-model layer-\dcFetchLayer{} states $H_c$ and mean
keys $k_c$ are encoded once, projected onto fixed $(\mu, W_{P0})$, and initialized at $u_c = 0$ without restarting the
live student LoRA, \fetchhead{} MLPs, or contextualizer.

\paragraph{The teacher's candidates.} Every task builds $U_i$ the same way, from a pool of the \dcPoolZ{} highest-$Z$
candidates. Writing $Z = Z_{\text{sem}} + \gamma M_0$ with $Z_{\text{sem}} = \tau\langle e_d, f_c\rangle + \beta M_7 +
u_c$ and $Z_{\text{lex}} = \gamma M_0 + u_c$, and $z(\cdot)$ for a z-score over the pool, $U_i$ takes the head's top
\dcK{} shortlist $C_i$ by $Z$ ($F_1$, exactly the served options), then round-robins the top \dcK{} of three diversity rankings with
duplicates skipped, then fills with next-best remaining candidates until \dcCand{} (or all of $\mathcal{V}$ when
$|\mathcal{V}| \le \dcCand{}$):
\begin{gather*}
  F_2: 0.8\,z(Z_{\text{sem}}) + 0.2\,z(Z_{\text{lex}}),\\
  F_3: 0.2\,z(Z_{\text{sem}}) + 0.8\,z(Z_{\text{lex}}),\\
  F_4: z(Z) + 0.75\,(1-\text{seen}),\\
  \text{filler}: z(Z) + 0.5\,(1-\text{seen}).
\end{gather*}
On passage reranking $Z$ also carries the first-stage term $w z_d(c)$, and $F_4$ is the first-stage top \dcK{} over the
whole retrieved pool.

\paragraph{Teacher operations per selected input.} One teacher query per selected input reads all of $U_i$ and returns picks $G_i$, weights
$q_j$ and the rest of its answer $a_i$. On tagging the 27B teacher sees the document cut to \dcTeachTok{} tokens. On
single-label sets it reads $U_i$ as one lettered list (single-token letters, the served \dcK{} positions keeping the
standard letters) in two passes, once in order and once with positions 1 to \dcK{} and the rest each reversed in place.
Whenever a letter read exceeds \dcLogprobChunk{} options, the server splits the log-probability request into chunks of at
most \dcLogprobChunk{} token identifiers carrying the first option's letter in every chunk as a shared anchor so all
chunks normalize onto one exact scale.
The averaged letter distribution is $a_i$ over $U_i$, $G_i = \{\arg\max a_i\}$ and $q_1 = 1$. On multi-label sets it
sees $U_i$ shuffled (seeded per input), at temperature zero with at most \dcMaxOut{} output tokens, and may answer
``none'' only when $|\mathcal{V}| > \dcCand{}$. Reply lines are matched to candidate names and de-duplicated, keeping the
first \dcPicks{} in reply order. Each pick's probability $p_j$ is the product of the token probabilities of its reply
line, normalized to $q_j = p_j / \sum_k p_k$ (falling back to normalized $1/\log_2(j+1)$ only if token decoding
mismatches). When there is at least one pick and at least two options remain, a second read of $U_i \setminus G_i$ in a
new shuffle, conditioned on $G_i$ and asking for one more label, gives the two-pass letter distribution $a_i$ over $U_i
\setminus G_i$. It leaves $G_i$ and $q$ unchanged and feeds only the \fetchhead{} (Eq.~\ref{eq:headloss}). On passage
reranking the Qwen3-Reranker-4B cross-encoder scores every passage of $U_i$ on one scale, $a_i$ holds these scores $s$,
and $G_i$ is the \dcPicks{} highest. A calibrated target turns any score vector into a distribution that puts mass on
every passage,
\begin{gather*}
  T(s) = \tfrac{1}{2}\operatorname{softmax}(s/\sigma) + \tfrac{1}{2}\,\pi_{\text{rank}},\\
  \sigma = \max\bigl(1, \operatorname{std}(s_{(1..10)})/1.5\bigr),\\
  \pi_{\text{rank}}(c) \propto 1/r_c \text{ if } r_c \le 10, \text{ else } 0.1/r_c,
\end{gather*}
where $r_c$ is the rank of passage $c$. The pick weights are $T(s)$ at $G_i$, renormalized, and the student target is $T$
of the scores of its \dcK{} slate options. An input with no pick still counts toward the query budget.

\paragraph{Single-pass readout versus order-averaged (2-order) baselines.} Deployed \sysname{} reads all \dcK{} option letters in a single
forward pass because online LoRA training absorbs slot-position bias over the served shortlist order. By contrast,
zero-shot models up to 27B and frontier MoE baselines are evaluated in their stronger order-averaged (2-order) mode on
single-label sets (and tag-name generation on multi-label sets), while still timed at single-pass cost in
Table~\ref{tab:main1} so reported speedups remain lower bounds (Appendix~\ref{app:speed}).

\paragraph{Adaptive querying and selection.} \sysname{} fits a power-law learning curve to online student-teacher agreement so queries taper smoothly as learning flattens, while a query-credit rate limiter bounds total spend.
For block $\mathcal{B}_t$ of size $B$, let $W_{t-1}$ be the query-credit balance (initialized at $\dcTbWallet{}B$); in blocks $t \le \dcTbWarmBlocks{}$, $a_t = B$.
For $t > \dcTbWarmBlocks{}$, \sysname{} fits $\hat{q}_b(C) = c_b - a_b (C/B)^{-b}$ ($0 \le c_b \le 1$, $a_b \ge 0$) by inverse-variance weighted least squares ($w_k = n_k / \sigma_{\text{pool}}^2$) across \dcTbGrid{} exponents $b \in [\dcTbExpMin{}, \dcTbExpMax{}]$ to past cumulative call counts and random-slice agreements $(C_1, q_1), \dots, (C_{t-1}, q_{t-1})$.
It averages these fits with weights $w_b \propto \exp(-\chi_b^2 / 2)$ into $\hat{q}(C) = \sum_b w_b \hat{q}_b(C)$, evaluates $\hat{q}'(C_{\text{ref}})$ at $C_{\text{ref}} = C_{\text{warm}} + n_1$ and $\hat{q}'(C_{t-1})$ (defaulting to $a_t = \dcTbMinSend{}$ if $\hat{q}'(C_{\text{ref}}) \le$ \dcTbSlopeFloor{}), sets $s_t = 1 - \bar{q}_t$ over the shortest trailing block suffix containing at least \dcTbPool{} random picks, and computes $n_t$ via Eq.~\ref{eq:send}.
Given $n_t$, $\operatorname{round}(\tfrac{3}{4}n_t)$ inputs are sampled uniformly without replacement from $\mathcal{B}_t$, and the remaining $n_t - \operatorname{round}(\tfrac{3}{4}n_t)$ are those with the smallest top-two student probability margin $p^{(1)}_i - p^{(2)}_i$.
Agreement $q_t$ is computed strictly on the uniform random slice from the student's cached served answers, requiring no extra pass and recording any fetch miss.
Per input, $q_t$ is binary nDCG@5 of the served top five against the teacher's picks on tagging (for a multi-label ``none'' answer, one if the student also names no label and zero otherwise) and nDCG@\dcRrMetricK{} under the gains $T(s)$ on reranking.
On a known domain shift or catalog expansion, an operator can reset the curve history and $C_{\text{ref}}$ while keeping $W_t$ intact so total calls stay within the $\dcTbWallet{}B + \dcTbRate{}N$ cap (Figure~\ref{fig:tcalls}).

\begin{figure}[t]
  \centering
  \input{figures/teacher_calls_by_mode}
  \caption{\textbf{Adaptive querying} (\R{tcalls.nstreams} streams, mean/IQR): \textbf{(a)} calls/\dcBlock{} inputs (log) taper post-warm-up; \textbf{(b)} cumulative calls vs.\ 1:1 and \R{tcalls.ceil.total} cap.}
  \label{fig:tcalls}
\end{figure}

\paragraph{Student LoRA in full.}\label{app:loraloss} The warm-up retrain starts a fresh LoRA adapter (rank \dcLoraR{},
$\alpha$ \dcLoraA{}, dropout \dcLoraDrop{}, every linear layer of all \dcLayers{} decoder layers, with embeddings and
output head frozen). Every later retrain starts from the warm-up adapter with its up-projection matrices halved. Each
fit uses AdamW at \dcLr{} after a \dcLoraWarm{} linear warm-up and cosine decay to zero, gradient clip \dcClip{}, batch
\dcBatch{} rows, on every queried input with at least one pick, for two epochs or \dcMinSteps{} steps,
whichever is more, with the step floor capped at eight passes over the rows. Each training row holds the pre-update served \dcK{}-option
shortlist in served order, with any pick outside the top \dcK{} replacing a uniformly random non-pick slot. The loss is
the mean of $\operatorname{KL}(t_i \,\|\, p_{\theta,i})$ over the rows of each batch (Eq.~\ref{eq:kl}), computed from
the same single forward pass that serves the input.

\paragraph{Fetch-head ranking loss and contextualizer self-distillation.} With $N_i = (U_i \cup R_i)\setminus G_i$
holding non-pick candidates plus \dcRandNeg{} random outsiders redrawn each step (fixed per held-out input), the
\fetchhead{} minimizes Eq.~\ref{eq:headloss} from the serving head's weights using AdamW (MLP learning rate \dcHeadLr{},
batch up to \dcHeadBatch{}, global gradient clip \dcClip{}). A fixed \dcHoldout{} of inputs, chosen by a hash of their
identifiers and set aside before any prior is built, drives early stopping after \dcMinEpochs{} to \dcMaxEpochs{} epochs
with patience \dcPatience{} on the ranking term alone, restores the best epoch, and decides acceptance in streams with
zero task training labels (when a \dcGoldGateMin{}-to-\dcGoldGateMax{}-example gold gate is unavailable,
Appendix~\ref{app:deploy}): the refit replaces the serving head only if its held-out ranking loss is lower, else the
serving head is kept unchanged. After the \fetchhead{} refit, \sysname{} jointly fits the \dcCtxParams{} contextualizer and the zero-initialized \dcDeltaParams{} rank-\dcLoraR{} upper-layer residual $\delta$ (layers \dcReadFrom{} to \dcLastLayer{}).
The contextualizer is a deep copy of Qwen3.5-0.8B's full-attention layer \dcFetchLayer{} (\dcAttnHeads{} query and \dcKvHeads{} key-value heads of dimension \dcHeadDim{}, a \dcHidden{}$\to$\dcCtxInter{}$\to$\dcHidden{} SwiGLU MLP, two RMSNorms, and two zero-initialized scalar gates $\tanh(\alpha)$ and $\tanh(\beta)$ updating option-suffix positions alone).
Both modules train on up to \dcCtxPool{} already-served unlabeled inputs with AdamW (learning rate \dcCtxLr{} on the contextualizer, \dcCtxDeltaLr{} on $\delta$, global gradient clip \dcClip{}).
They minimize Eq.~\ref{eq:ctx}: normalized MSE between contextualizer and full-pass layer-\dcFetchLayer{} suffix states plus forward KL from the full-pass student's option distribution to the single-pass output. The KL weight is balanced at the zero-gate starting point ($\alpha = \beta = 0$, $\delta = 0$) as
$w_{\text{KL}} = \min\bigl(\dcCtxKlCap{},\,\mathcal{L}_{\text{nMSE},0} / \max(\mathcal{L}_{\text{KL},0}, 10^{-8})\bigr)$
so near-zero initial KL cannot dominate. A held-out split of \dcCtxHoldout{} (at most \dcCtxHoldCap{} inputs) governs
acceptance and early stopping. A cold fit copies base layer \dcFetchLayer{} with zero $\tanh$ gates and runs up to
\dcCtxSteps{} steps. A warm fit loads the previous contextualizer and $\delta$, keeps them only if they strictly beat
the zero-gate no-op on the held-out split, and runs \dcCtxEpochs{} epochs within \dcCtxMinSteps{} to \dcCtxSteps{}
steps. Both stop early on held-out patience (capped at \dcCtxPatience{} steps) and restore the best held-out checkpoint,
which is the starting point when no step beats it. At swap-in, both the student LoRA and $\delta$ are merged into the
base weights for zero-overhead serving.

\paragraph{Contextualizer fidelity.} Table~\ref{tab:ctxfid} benchmarks single-pass contextualized states and option
readouts against exact full re-encoding on the identical inputs. Self-distilling the contextualizer and $\delta$
raises spliced option-state cosine similarity from \R{e7.ctx.tag6.cos_raw.l3} to \R{e7.ctx.tag6.cos_ctx.l3} on tagging
and from \R{e7.ctx.rr4.cos_raw.l3} to \R{e7.ctx.rr4.cos_ctx.l3} on passage reranking while cutting readout KL
from \R{e7.ctx.tag6.kl_raw.l3} to \R{e7.ctx.tag6.kl_ctx.l3} and from \R{e7.ctx.rr4.kl_raw.l3} to
\R{e7.ctx.rr4.kl_ctx.l3}. Downstream scores match exact full re-encoding within \R{e7.ctx.task.maxabs} across all
\numword{\R{e7.ctx.task.n}} tagging benchmarks and tie on passage reranking (\R{e7.ctx.rr.exact_ctx.d4}
\R{e7.ctx.rr.exact_ctx.ci4} nDCG@\dcRrMetricK{}, whereas omitting the contextualizer loses \R{e7.ctx.rr.noctx}). Applied
unchanged to dense Llama-3.2-1B-Instruct, self-distillation lifts option-state cosine from \R{e7.ctx.llama3.cos_raw.l3}
to \R{e7.ctx.llama3.cos_ctx.l3} and cuts readout KL from \R{e7.ctx.llama3.kl_raw.l3} to \R{e7.ctx.llama3.kl_ctx.l3}
across \numword{\R{e7.ctx.llama3.n}} tagging sets, and on MS MARCO passages it cuts readout KL from
\R{e7.ctx.llama_msmarco.kl_raw} to \R{e7.ctx.llama_msmarco.kl_ctx} while lifting top-1 agreement with the exact readout
from \R{e7.ctx.llama_msmarco.agree_raw} to \R{e7.ctx.llama_msmarco.agree_ctx}.

\begin{table}[t]
  \centering\scriptsize
  \setlength{\tabcolsep}{2.4pt}
  \begin{tabular}{@{}l cc cc ccc@{}}
    \toprule
    & \multicolumn{2}{c}{Cosine} & \multicolumn{2}{c}{KL} & \multicolumn{3}{c}{Task score} \\
    \cmidrule(lr){2-3}\cmidrule(lr){4-5}\cmidrule(l){6-8}
    Benchmark & raw & ctx & raw & ctx & raw & ctx & exact \\
    \midrule
    \multicolumn{8}{@{}l}{\textit{Qwen3.5-0.8B (document tagging)}} \\
    BANKING77 & \R{e7.ctx.banking77.cos_raw} & \R{e7.ctx.banking77.cos_ctx} & \R{e7.ctx.banking77.kl_raw} & \R{e7.ctx.banking77.kl_ctx} & \R{e7.ctx.task.banking77.raw_c} & \R{e7.ctx.task.banking77.ctx_c} & \R{e7.ctx.task.banking77.exact_c} \\
    CLINC150 & \R{e7.ctx.clinc150.cos_raw} & \R{e7.ctx.clinc150.cos_ctx} & \R{e7.ctx.clinc150.kl_raw} & \R{e7.ctx.clinc150.kl_ctx} & \R{e7.ctx.task.clinc150.raw_c} & \R{e7.ctx.task.clinc150.ctx_c} & \R{e7.ctx.task.clinc150.exact_c} \\
    BGC & \R{e7.ctx.bgc.cos_raw} & \R{e7.ctx.bgc.cos_ctx} & \R{e7.ctx.bgc.kl_raw} & \R{e7.ctx.bgc.kl_ctx} & \R{e7.ctx.task.bgc.raw_c} & \R{e7.ctx.task.bgc.ctx_c} & \R{e7.ctx.task.bgc.exact_c} \\
    EURLex57K & \R{e7.ctx.eurlex57k.cos_raw} & \R{e7.ctx.eurlex57k.cos_ctx} & \R{e7.ctx.eurlex57k.kl_raw} & \R{e7.ctx.eurlex57k.kl_ctx} & \R{e7.ctx.task.eurlex57k.raw_c} & \R{e7.ctx.task.eurlex57k.ctx_c} & \R{e7.ctx.task.eurlex57k.exact_c} \\
    MAG-CS & \R{e7.ctx.magcs.cos_raw} & \R{e7.ctx.magcs.cos_ctx} & \R{e7.ctx.magcs.kl_raw} & \R{e7.ctx.magcs.kl_ctx} & \R{e7.ctx.task.magcs.raw_c} & \R{e7.ctx.task.magcs.ctx_c} & \R{e7.ctx.task.magcs.exact_c} \\
    PubMed-MeSH & \R{e7.ctx.mesh.cos_raw} & \R{e7.ctx.mesh.cos_ctx} & \R{e7.ctx.mesh.kl_raw} & \R{e7.ctx.mesh.kl_ctx} & \R{e7.ctx.task.mesh.raw_c} & \R{e7.ctx.task.mesh.ctx_c} & \R{e7.ctx.task.mesh.exact_c} \\
    \textit{mean, \numword{\R{e7.ctx.tag6.n}} tag sets} & \R{e7.ctx.tag6.cos_raw.l3} & \R{e7.ctx.tag6.cos_ctx.l3} & \R{e7.ctx.tag6.kl_raw.l3} & \R{e7.ctx.tag6.kl_ctx.l3} & & & \\
    \midrule
    \multicolumn{8}{@{}l}{\textit{Qwen3.5-0.8B (passage reranking)}} \\
    MS MARCO DL19 & \R{e7.ctx.msmarco.cos_raw} & \R{e7.ctx.msmarco.cos_ctx} & \R{e7.ctx.msmarco.kl_raw} & \R{e7.ctx.msmarco.kl_ctx} & \textit{n/a} & \textit{n/a} & \textit{n/a} \\
    HotpotQA & \R{e7.ctx.hotpotqa.cos_raw} & \R{e7.ctx.hotpotqa.cos_ctx} & \R{e7.ctx.hotpotqa.kl_raw} & \R{e7.ctx.hotpotqa.kl_ctx} & \textit{n/a} & \textit{n/a} & \textit{n/a} \\
    FEVER & \R{e7.ctx.fever.cos_raw} & \R{e7.ctx.fever.cos_ctx} & \R{e7.ctx.fever.kl_raw} & \R{e7.ctx.fever.kl_ctx} & \textit{n/a} & \textit{n/a} & \textit{n/a} \\
    SciFact & \R{e7.ctx.scifact.cos_raw} & \R{e7.ctx.scifact.cos_ctx} & \R{e7.ctx.scifact.kl_raw} & \R{e7.ctx.scifact.kl_ctx} & \textit{n/a} & \textit{n/a} & \textit{n/a} \\
    \textit{mean, \numword{\R{e7.ctx.rr4.n}} passage sets} & \R{e7.ctx.rr4.cos_raw.l3} & \R{e7.ctx.rr4.cos_ctx.l3} & \R{e7.ctx.rr4.kl_raw.l3} & \R{e7.ctx.rr4.kl_ctx.l3} & & & \\
    \midrule
    \multicolumn{8}{@{}l}{\textit{Llama-3.2-1B-Instruct (cross-family transfer)}} \\
    BANKING77 & \R{e7.ctx.llama_banking77.cos_raw} & \R{e7.ctx.llama_banking77.cos_ctx} & \R{e7.ctx.llama_banking77.kl_raw} & \R{e7.ctx.llama_banking77.kl_ctx} & \textit{n/a} & \textit{n/a} & \textit{n/a} \\
    CLINC150 & \R{e7.ctx.llama_clinc150.cos_raw} & \R{e7.ctx.llama_clinc150.cos_ctx} & \R{e7.ctx.llama_clinc150.kl_raw} & \R{e7.ctx.llama_clinc150.kl_ctx} & \textit{n/a} & \textit{n/a} & \textit{n/a} \\
    EURLex57K & \R{e7.ctx.llama_eurlex57k.cos_raw} & \R{e7.ctx.llama_eurlex57k.cos_ctx} & \R{e7.ctx.llama_eurlex57k.kl_raw} & \R{e7.ctx.llama_eurlex57k.kl_ctx} & \textit{n/a} & \textit{n/a} & \textit{n/a} \\
    MS MARCO passages & \R{e7.ctx.llama_msmarco.cos_raw} & \R{e7.ctx.llama_msmarco.cos_ctx} & \R{e7.ctx.llama_msmarco.kl_raw} & \R{e7.ctx.llama_msmarco.kl_ctx} & \textit{n/a} & \textit{n/a} & \textit{n/a} \\
    \bottomrule
  \end{tabular}
  \caption{\textbf{Single-pass contextualizer fidelity against exact full re-encoding} (three-seed means). Columns
  compare uncontextualized cached-state insertion (\textit{raw}) and self-distilled \sysname{} (\textit{ctx}) against exact
  full re-encoding (\textit{exact}) in option-state cosine similarity, readout KL divergence, and probe task score (scored
  on Qwen3.5-0.8B tagging test samples, while \textit{n/a} marks state-fidelity-only rows whose full-stream task scores
  appear in Tables~\ref{tab:v15ablfull} and~\ref{tab:gengrid}).}
  \label{tab:ctxfid}
\end{table}

\paragraph{Serving and training systems details.} Student LoRA training runs forward and backward passes in
\texttt{bfloat16} with \texttt{float32} master weights, letter logits, and gradient accumulation (with gradient
checkpointing disabled), packing optimizer steps into token micro-batches of at most \dcLoraMicro{} tokens for the
student LoRA and \dcCtxMicro{} tokens for the contextualizer. On large passage corpora, the static option bank keeps a
chunked host key cache of up to \dcKeyCacheMax{} passages alongside an LRU state cache of at least \dcBankMax{}
passages, storing cached training states and host option states in page-locked memory slabs with asynchronous device prefetching.
Single-pass serving and contextualizer hot paths use deterministic zero-atomic Triton CUDA kernels (with exact PyTorch
fallbacks) fusing depthwise causal 1-D convolution with SiLU, zero-centered and gated RMSNorm, contextualizer residual
gating, and single-pass bank-state stitching.

\paragraph{Block-synchronous simulation.}\label{app:loopsim}
We record each prediction before querying the teacher for its block. At block close the selected labels become available, training and holdout evaluation finish, and the next input uses the accepted checkpoint or the previous one if the candidate fails. The 27B tagging or 4B reranking server is shared across runs. We count the inputs sent to that server and read gold labels only for evaluation.
Replay preserves causal order but advances no arrival clock during these operations. A real request arriving before promotion would still use the previous checkpoint (App.~\ref{app:deploy}).

\subsection{Teacher Readout and Scaling}
\label{app:teacherchoice}
\label{app:strongteacher}

We shuffle multi-label candidates with a per-input seed to reduce position bias \citep{tang2024permsc,debiasfirst2026}. For single-label tasks, the second read reverses order separately within the top \dcK{} and remaining options. Pointwise passage scoring has no list position.
Generating several tags lets each pick depend on earlier ones. Table~\ref{tab:tc-gc} measures the gain beyond the first pick. Pruning near-duplicates narrows it on several sets (supplement S1).
\begin{table}[t]
  \centering\scriptsize
  \setlength{\tabcolsep}{2pt}
  \begin{tabular}{@{}lrr@{}}
  \toprule
  Dataset & Letter readout & Generation\\
  \midrule
    EURLex57K       &  \R{cr.eurlex57k.r27.c25}  &  \R{cr.eurlex57k.gen27.c25} \\
    PubMed-MeSH     &  \R{cr.mesh.r27.c25}  &  \R{cr.mesh.gen27.c25} \\
    MAG-CS          &  \R{cr.magcs.r27.c25}  &  \R{cr.magcs.gen27.c25} \\
    CodiEsp         &  \R{cr.codiesp.r27.c25}  &  \R{cr.codiesp.gen27.c25} \\
    MultiEURLEX L3  &  \R{cr.mel3.r27.c25}  &  \R{cr.mel3.gen27.c25} \\
    BioDEX          &  \R{cr.biodex.r27.c25}  &  \R{cr.biodex.gen27.c25} \\
  \bottomrule
  \end{tabular}
  \caption{Mean correct tags at ranks 2 to 5 for the 27B teacher on identical lexical-dense shortlists, decoded greedily.}
  \label{tab:tc-gc}
\end{table}
\paragraph{Chain-of-thought reasoning adds cost without improving teacher labels.} Enabling chain-of-thought thinking
before the 27B teacher's readout significantly alters top-label accuracy on only \R{tc.decision.choice.nsig} of
\R{tc.decision.n} tagging benchmarks (BANKING77, CLINC150, 20NG, Reuters-21578, AAPD, EURLex57K, and PubMed-MeSH) while reducing teacher throughput by \R{tc.ratio} times. Deployed \sysname{}
therefore queries the 27B teacher with thinking disabled.

\subsubsection{Choosing the teacher's size}
\label{app:teachersize}
\label{app:bigteacher}

The larger mixture-of-experts teachers require \R{mdl.glm.gpus} GPUs each and show mixed gains on tagging (Table~\ref{tab:main1}). Qwen3-Reranker-8B trails 27B on \R{rr8.nbelow} of \R{rr8.nsets} tagging benchmarks. For passages we use a specialist 4B teacher to avoid packing \dcCand{} passages into a single prompt.

\section{Tagging and shortlist controls}
\label{app:langdetail}
\label{app:main1full}

Table~\ref{tab:ownlistgrid} holds the learned shortlist fixed across rankers. Table~\ref{tab:u200ceil} evaluates the training-time teacher on the expanded pool using the final student checkpoints. The three teacher columns in Table~\ref{tab:splitgen} therefore differ in candidate coverage and readout protocol.
\label{app:u200ceil}
\begin{table*}[t]
  \centering\scriptsize
  \setlength{\tabcolsep}{2.4pt}
  \resizebox{\textwidth}{!}{\begin{tabular}{@{}l r l c c c c c c c @{\hspace{4pt}}!{\color{black!45}\vrule width 0.5pt}@{\hspace{4pt}} >{\columncolor{OwnCell}}c @{\hspace{4pt}}!{\color{black!45}\vrule width 0.5pt}@{\hspace{4pt}} c@{}}
    \toprule
    & & & \multicolumn{7}{c}{\textbf{Controlled ranker-only evaluation}: external scorers score \sysname{}'s \ownlist{} (\dcK{} options)} & \multicolumn{1}{c}{\textbf{Single model}} & \textbf{Teacher} \\
    \cmidrule(lr){4-10}\cmidrule(lr){11-11}\cmidrule(l){12-12}
    Test set & $n$ & Metric & \begin{tabular}[b]{@{}c@{}}Zero-shot\\(0.8B)\end{tabular} & \begin{tabular}[b]{@{}c@{}}Distilled\\SFT (0.8B)\end{tabular} & \begin{tabular}[b]{@{}c@{}}Qwen3-Rr\\(4B)\end{tabular} & \begin{tabular}[b]{@{}c@{}}Qwen3.5\\(9B)\end{tabular} & \begin{tabular}[b]{@{}c@{}}Qwen3.8\\Flash-Next$^{\dagger}$\end{tabular} & \begin{tabular}[b]{@{}c@{}}GLM-5.3\\Flash$^{\dagger}$\end{tabular} & \begin{tabular}[b]{@{}c@{}}DeepSeek\\V4.1-Flash$^{\dagger}$\end{tabular} & \begin{tabular}[b]{@{}c@{}}\ModelKey{SwatchKnack}\textbf{\sysname{}}\\(0.8B, 1 pass)\end{tabular} & \begin{tabular}[b]{@{}c@{}}Qwen3.8-27B\\(\ownlist{})\end{tabular} \\
    \midrule
    \multicolumn{12}{@{}l}{\textit{$\le$\dcAllFit{} tags (all fit)}} \\
    Enron-Spam & \R{ns.enron.n} & {\scriptsize acc.} & \R{kf.enron.frozen.own} & \R{kf.enron.distil.own} & \R{kf.enron.b1.own} & \R{kf.enron.gen9b.own} & \R{ktf.enron.fn.own} & \R{ktf.enron.glm.own} & \R{ktf.enron.ds.own} & \R{kf.enron.own} & \R{kf.enron.teacher.own} \\
    SMS Spam & \R{ns.sms.n} & {\scriptsize acc.} & \R{kf.sms.frozen.own} & \R{kf.sms.distil.own} & \R{kf.sms.b1.own} & \R{kf.sms.gen9b.own} & \R{ktf.sms.fn.own} & \R{ktf.sms.glm.own} & \R{ktf.sms.ds.own} & \R{kf.sms.own} & \R{kf.sms.teacher.own} \\
    AG News & \R{ns.agnews.n} & {\scriptsize acc.} & \R{kf.agnews.frozen.own} & \R{kf.agnews.distil.own} & \R{kf.agnews.b1.own} & \R{kf.agnews.gen9b.own} & \R{ktf.agnews.fn.own} & \R{ktf.agnews.glm.own} & \R{ktf.agnews.ds.own} & \R{kf.agnews.own} & \R{kf.agnews.teacher.own} \\
    20NG & \R{kt.ng20.n} & {\scriptsize acc.} & \R{kf.ng20.frozen.own} & \R{kf.ng20.distil.own} & \R{kf.ng20.b1.own} & \R{kf.ng20.gen9b.own} & \R{ktf.ng20.fn.own} & \R{ktf.ng20.glm.own} & \R{ktf.ng20.ds.own} & \R{kf.ng20.own} & \R{kf.ng20.teacher.own} \\
    MultiEURLEX L1 & \R{n2.mel1.n} & {\scriptsize nDCG@5} & \R{kf.mel1.frozen.own} & \R{kf.mel1.distil.own} & \R{kf.mel1.b1.own} & \R{kf.mel1.gen9b.own} & \R{ktf.mel1.fn.own} & \R{ktf.mel1.glm.own} & \R{ktf.mel1.ds.own} & \R{kf.mel1.own} & \R{kf.mel1.teacher.own} \\
    \cmidrule(l{2pt}r{2pt}){1-12}
    \textit{mean, five sets} & & & \R{stair.fit5.frozen.own} & \R{stair.fit5.distil.own} & \R{stair.fit5.b1.own} & \R{stair.fit5.gen9b.own} & \textbf{\R{ktf.grp.fit5.fn.own}} & \R{ktf.grp.fit5.glm.own} & \R{ktf.grp.fit5.ds.own} & \R{stair.fit5.own} & \R{stair.fit5.teacher.own} \\
    \midrule
    \multicolumn{12}{@{}l}{\textit{\dcMidMin{} to \dcMidMax{} tags}} \\
    AAPD & \R{kt.aapd.n} & {\scriptsize nDCG@5} & \R{kf.aapd.frozen.own} & \R{kf.aapd.distil.own} & \R{kf.aapd.b1.own} & \R{kf.aapd.gen9b.own} & \R{ktf.aapd.fn.own} & \R{ktf.aapd.glm.own} & \R{ktf.aapd.ds.own} & \R{kf.aapd.own} & \R{kf.aapd.teacher.own} \\
    MASSIVE en-US & \R{ns.massive.n} & {\scriptsize acc.} & \R{kf.massive_en.frozen.own} & \R{kf.massive_en.distil.own} & \R{kf.massive_en.b1.own} & \R{kf.massive_en.gen9b.own} & \R{ktf.massive_en.fn.own} & \R{ktf.massive_en.glm.own} & \R{ktf.massive_en.ds.own} & \R{kf.massive_en.own} & \R{kf.massive_en.teacher.own} \\
    MPST & \R{n2.mpst.n} & {\scriptsize nDCG@5} & \R{kf.mpst.frozen.own} & \R{kf.mpst.distil.own} & \R{kf.mpst.b1.own} & \R{kf.mpst.gen9b.own} & \R{ktf.mpst.fn.own} & \R{ktf.mpst.glm.own} & \R{ktf.mpst.ds.own} & \R{kf.mpst.own} & \R{kf.mpst.teacher.own} \\
    BANKING77 & \R{kt.banking.n} & {\scriptsize acc.} & \R{kf.banking77.frozen.own} & \R{kf.banking77.distil.own} & \R{kf.banking77.b1.own} & \R{kf.banking77.gen9b.own} & \R{ktf.banking77.fn.own} & \R{ktf.banking77.glm.own} & \R{ktf.banking77.ds.own} & \R{kf.banking77.own} & \R{kf.banking77.teacher.own} \\
    EURLEX-100 & \R{kt.eurlex100.n} & {\scriptsize nDCG@5} & \R{kf.eurlex100.frozen.own} & \R{kf.eurlex100.distil.own} & \R{kf.eurlex100.b1.own} & \R{kf.eurlex100.gen9b.own} & \R{ktf.eurlex100.fn.own} & \R{ktf.eurlex100.glm.own} & \R{ktf.eurlex100.ds.own} & \R{kf.eurlex100.own} & \R{kf.eurlex100.teacher.own} \\
    Reuters-21578 & \R{kt.reuters.n} & {\scriptsize nDCG@5} & \R{kf.reuters.frozen.own} & \R{kf.reuters.distil.own} & \R{kf.reuters.b1.own} & \R{kf.reuters.gen9b.own} & \R{ktf.reuters.fn.own} & \R{ktf.reuters.glm.own} & \R{ktf.reuters.ds.own} & \R{kf.reuters.own} & \R{kf.reuters.teacher.own} \\
    BGC & \R{n2.bgc.n} & {\scriptsize nDCG@5} & \R{kf.bgc.frozen.own} & \R{kf.bgc.distil.own} & \R{kf.bgc.b1.own} & \R{kf.bgc.gen9b.own} & \R{ktf.bgc.fn.own} & \R{ktf.bgc.glm.own} & \R{ktf.bgc.ds.own} & \R{kf.bgc.own} & \R{kf.bgc.teacher.own} \\
    CLINC150 & \R{kt.clinc.n} & {\scriptsize acc.} & \R{kf.clinc150.frozen.own} & \R{kf.clinc150.distil.own} & \R{kf.clinc150.b1.own} & \R{kf.clinc150.gen9b.own} & \R{ktf.clinc150.fn.own} & \R{ktf.clinc150.glm.own} & \R{ktf.clinc150.ds.own} & \R{kf.clinc150.own} & \R{kf.clinc150.teacher.own} \\
    \cmidrule(l{2pt}r{2pt}){1-12}
    \textit{mean, eight sets} & & & \R{stair.mid8.frozen.own} & \R{stair.mid8.distil.own} & \R{stair.mid8.b1.own} & \R{stair.mid8.gen9b.own} & \textbf{\R{ktf.grp.mid8.fn.own}} & \R{ktf.grp.mid8.glm.own} & \R{ktf.grp.mid8.ds.own} & \R{stair.mid8.own} & \R{stair.mid8.teacher.own} \\
    \midrule
    \multicolumn{12}{@{}l}{\textit{more than \dcMidMax{} tags}} \\
    MultiEURLEX L3 & \R{n2.mel3.n} & {\scriptsize nDCG@5} & \R{kf.mel3.frozen.own} & \R{kf.mel3.distil.own} & \R{kf.mel3.b1.own} & \R{kf.mel3.gen9b.own} & \R{ktf.mel3.fn.own} & \R{ktf.mel3.glm.own} & \R{ktf.mel3.ds.own} & \R{kf.mel3.own} & \R{kf.mel3.teacher.own} \\
    EURLex57K & \R{kt.eurlex.n} & {\scriptsize nDCG@5} & \R{kf.eurlex57k.frozen.own} & \R{kf.eurlex57k.distil.own} & \R{kf.eurlex57k.b1.own} & \R{kf.eurlex57k.gen9b.own} & \R{ktf.eurlex57k.fn.own} & \R{ktf.eurlex57k.glm.own} & \R{ktf.eurlex57k.ds.own} & \R{kf.eurlex57k.own} & \R{kf.eurlex57k.teacher.own} \\
    MAG-CS & \R{kt.magcs.n} & {\scriptsize nDCG@5} & \R{kf.magcs.frozen.own} & \R{kf.magcs.distil.own} & \R{kf.magcs.b1.own} & \R{kf.magcs.gen9b.own} & \R{ktf.magcs.fn.own} & \R{ktf.magcs.glm.own} & \R{ktf.magcs.ds.own} & \R{kf.magcs.own} & \R{kf.magcs.teacher.own} \\
    PubMed-MeSH & \R{kt.mesh.n} & {\scriptsize nDCG@5} & \R{kf.mesh.frozen.own} & \R{kf.mesh.distil.own} & \R{kf.mesh.b1.own} & \R{kf.mesh.gen9b.own} & \R{ktf.mesh.fn.own} & \R{ktf.mesh.glm.own} & \R{ktf.mesh.ds.own} & \R{kf.mesh.own} & \R{kf.mesh.teacher.own} \\
    BioDEX & \R{kt.biodex.n} & {\scriptsize nDCG@5} & \R{kf.biodex.frozen.own} & \R{kf.biodex.distil.own} & \R{kf.biodex.b1.own} & \R{kf.biodex.gen9b.own} & \R{ktf.biodex.fn.own} & \R{ktf.biodex.glm.own} & \R{ktf.biodex.ds.own} & \R{kf.biodex.own} & \R{kf.biodex.teacher.own} \\
    CodiEsp$^{*}$ & \R{kt.codiesp.n} & {\scriptsize nDCG@5} & \R{kf.codiesp.frozen.own} & \R{kf.codiesp.distil.own} & \R{kf.codiesp.b1.own} & \R{kf.codiesp.gen9b.own} & \R{ktf.codiesp.fn.own} & \R{ktf.codiesp.glm.own} & \R{ktf.codiesp.ds.own} & \R{kf.codiesp.own} & \R{kf.codiesp.teacher.own} \\
    \cmidrule(l{2pt}r{2pt}){1-12}
    \textit{mean, six sets} & & & \R{stair.big6.frozen.own} & \R{stair.big6.distil.own} & \R{stair.big6.b1.own} & \R{stair.big6.gen9b.own} & \R{ktf.grp.big6.fn.own} & \R{ktf.grp.big6.glm.own} & \R{ktf.grp.big6.ds.own} & \textbf{\R{stair.big6.own}} & \R{stair.big6.teacher.own} \\
    \midrule
    \multicolumn{3}{@{}l}{\textbf{Mean, all \R{kf.lang19.n} sets}} & \R{stair.all19.frozen.own} & \R{stair.all19.distil.own} & \R{stair.all19.b1.own} & \R{stair.all19.gen9b.own} & \R{ktf.grp.all19.fn.own} & \R{ktf.grp.all19.glm.own} & \R{ktf.grp.all19.ds.own} & \textbf{\R{stair.all19.own}} & \R{stair.all19.teacher.own} \\
    \multicolumn{3}{@{}l}{\textbf{Change vs.\ standalone \sharedlist{}}} & \R{ktf.grid.all19.d.frozen} & \R{ktf.grid.all19.d.distil} & \R{ktf.grid.all19.d.b1} & \R{ktf.grid.all19.d.gen9b} & \R{ktf.grid.all19.d.fn} & \R{ktf.grid.all19.d.glm} & \R{ktf.grid.all19.d.ds} & & \R{ktf.grid.all19.d.teacher} \\
    \multicolumn{3}{@{}l}{\textbf{\sysname{} W\,/\,T\,/\,L vs.\ column}} & \R{ktf.grid.wtl.frozen.w}/\R{ktf.grid.wtl.frozen.t}/\R{ktf.grid.wtl.frozen.l} & \R{ktf.grid.wtl.distil.w}/\R{ktf.grid.wtl.distil.t}/\R{ktf.grid.wtl.distil.l} & \R{ktf.grid.wtl.b1.w}/\R{ktf.grid.wtl.b1.t}/\R{ktf.grid.wtl.b1.l} & \R{ktf.grid.wtl.gen9b.w}/\R{ktf.grid.wtl.gen9b.t}/\R{ktf.grid.wtl.gen9b.l} & \R{kf.fr.fn.own.w}/\R{kf.fr.fn.own.t}/\R{kf.fr.fn.own.l} & \R{kf.fr.glm.own.w}/\R{kf.fr.glm.own.t}/\R{kf.fr.glm.own.l} & \R{kf.fr.ds.own.w}/\R{kf.fr.ds.own.t}/\R{kf.fr.ds.own.l} & & \R{ktf.grid.wtl.teacher.w}/\R{ktf.grid.wtl.teacher.t}/\R{ktf.grid.wtl.teacher.l} \\
    \bottomrule
  \end{tabular}}
  \caption{\textbf{Controlled ranker-only evaluation on \sysname{}'s \ownlist{}} across all \R{kf.lang19.n} tagging
  benchmarks (accuracy or nDCG@5 as listed per row, higher is better, three-seed mean on full test splits). Every
  external baseline scores \sysname{}'s \dcK{} fetched options instead of the \sharedlist{}, isolating scorer ranking on
  identical candidates. Shaded column marks single-pass \sysname{}, and bold marks the highest group or overall mean.
  $^{\dagger}$Frontier MoEs score seed 0 paired against \sysname{} seed 0, with W/T/L sign verified on all three seeds.
  $^{*}$Short stream (\R{kt.codiesp.nstream} docs).}
  \label{tab:ownlistgrid}
\end{table*}
\begin{table*}[t]
  \centering\scriptsize
  \setlength{\tabcolsep}{2.8pt}
  \resizebox{\textwidth}{!}{%
  \begin{tabular}{@{}l r >{\columncolor{OwnCell}}c c c c c c c c c@{}}
    \toprule
    & & \multicolumn{1}{c}{\cellcolor{OwnCell}\textbf{Student}} & \multicolumn{5}{c}{\textbf{Qwen3.8-27B teacher across candidate pools}} & \multicolumn{3}{c}{\textbf{Candidate recall}} \\
    \cmidrule(lr){3-3}\cmidrule(lr){4-8}\cmidrule(l){9-11}
    Test set / split & $|\mathcal{V}|$ & \multicolumn{1}{c}{\cellcolor{OwnCell}\begin{tabular}[b]{@{}c@{}}\textbf{\sysname{} (0.8B)}\\(\ownlist{})\end{tabular}} & \begin{tabular}[b]{@{}c@{}}In-loop\\($U_{\dcCand{}}$)\end{tabular} & \begin{tabular}[b]{@{}c@{}}In-loop $-$ \sysname{}\\(95\% interval)\end{tabular} & \begin{tabular}[b]{@{}c@{}}27B\\W/T/L\end{tabular} & \begin{tabular}[b]{@{}c@{}}27B\\(\ownlist{})\end{tabular} & \begin{tabular}[b]{@{}c@{}}27B\\(\sharedlist{})\end{tabular} & \begin{tabular}[b]{@{}c@{}}R@\dcK{}\\(\sharedlist{})\end{tabular} & \begin{tabular}[b]{@{}c@{}}R@\dcK{}\\(\ownlist{})\end{tabular} & \begin{tabular}[b]{@{}c@{}}R@\dcCand{}\\($U_{\dcCand{}}$)\end{tabular} \\
    \midrule
    \multicolumn{11}{@{}l}{\textit{$\le$\dcAllFit{} tags (all fit in \dcK{})}} \\
    Enron-Spam & \R{u200.enron.v} & \R{u200.enron.knack} & \R{u200.enron.inloop} & \R{u200.enron.d}~\R{u200.enron.ci} & \R{u200.enron.wtl} & \R{u200.enron.own50} & \R{u200.enron.sh50} & \R{u200.enron.r50_sh} & \R{u200.enron.r50_own} & \R{u200.enron.r200} \\
    SMS Spam & \R{u200.sms.v} & \R{u200.sms.knack} & \R{u200.sms.inloop} & \R{u200.sms.d}~\R{u200.sms.ci} & \R{u200.sms.wtl} & \R{u200.sms.own50} & \R{u200.sms.sh50} & \R{u200.sms.r50_sh} & \R{u200.sms.r50_own} & \R{u200.sms.r200} \\
    AG News & \R{u200.agnews.v} & \R{u200.agnews.knack} & \R{u200.agnews.inloop} & \R{u200.agnews.d}~\R{u200.agnews.ci} & \R{u200.agnews.wtl} & \R{u200.agnews.own50} & \R{u200.agnews.sh50} & \R{u200.agnews.r50_sh} & \R{u200.agnews.r50_own} & \R{u200.agnews.r200} \\
    20NG & \R{u200.ng20.v} & \R{u200.ng20.knack} & \R{u200.ng20.inloop} & \R{u200.ng20.d}~\R{u200.ng20.ci} & \R{u200.ng20.wtl} & \R{u200.ng20.own50} & \R{u200.ng20.sh50} & \R{u200.ng20.r50_sh} & \R{u200.ng20.r50_own} & \R{u200.ng20.r200} \\
    MultiEURLEX L1 & \R{u200.mel1.v} & \R{u200.mel1.knack} & \R{u200.mel1.inloop} & \R{u200.mel1.d}~\R{u200.mel1.ci} & \R{u200.mel1.wtl} & \R{u200.mel1.own50} & \R{u200.mel1.sh50} & \R{u200.mel1.r50_sh} & \R{u200.mel1.r50_own} & \R{u200.mel1.r200} \\
    \cmidrule(lr){1-11}
    \textit{mean, \numword{\R{stair.fit5.n}} sets} & & \R{u200.fit5.knack} & \R{u200.fit5.inloop} & \R{u200.fit5.d} & \R{u200.fit5.wtl} & \textbf{\R{u200.fit5.own50}} & \R{u200.fit5.sh50} & \R{u200.fit5.r50_sh} & \R{u200.fit5.r50_own} & \R{u200.fit5.r200} \\
    \midrule
    \multicolumn{11}{@{}l}{\textit{\dcMidMin{} to \dcMidMax{} tags}} \\
    AAPD & \R{u200.aapd.v} & \R{u200.aapd.knack} & \R{u200.aapd.inloop} & \R{u200.aapd.d}~\R{u200.aapd.ci} & \R{u200.aapd.wtl} & \R{u200.aapd.own50} & \R{u200.aapd.sh50} & \R{u200.aapd.r50_sh} & \R{u200.aapd.r50_own} & \R{u200.aapd.r200} \\
    MASSIVE en-US & \R{u200.massive_en.v} & \R{u200.massive_en.knack} & \R{u200.massive_en.inloop} & \R{u200.massive_en.d}~\R{u200.massive_en.ci} & \R{u200.massive_en.wtl} & \R{u200.massive_en.own50} & \R{u200.massive_en.sh50} & \R{u200.massive_en.r50_sh} & \R{u200.massive_en.r50_own} & \R{u200.massive_en.r200} \\
    MPST & \R{u200.mpst.v} & \R{u200.mpst.knack} & \R{u200.mpst.inloop} & \R{u200.mpst.d}~\R{u200.mpst.ci} & \R{u200.mpst.wtl} & \R{u200.mpst.own50} & \R{u200.mpst.sh50} & \R{u200.mpst.r50_sh} & \R{u200.mpst.r50_own} & \R{u200.mpst.r200} \\
    BANKING77 & \R{u200.banking77.v} & \R{u200.banking77.knack} & \R{u200.banking77.inloop} & \R{u200.banking77.d}~\R{u200.banking77.ci} & \R{u200.banking77.wtl} & \R{u200.banking77.own50} & \R{u200.banking77.sh50} & \R{u200.banking77.r50_sh} & \R{u200.banking77.r50_own} & \R{u200.banking77.r200} \\
    EURLEX-100 & \R{u200.eurlex100.v} & \R{u200.eurlex100.knack} & \R{u200.eurlex100.inloop} & \R{u200.eurlex100.d}~\R{u200.eurlex100.ci} & \R{u200.eurlex100.wtl} & \R{u200.eurlex100.own50} & \R{u200.eurlex100.sh50} & \R{u200.eurlex100.r50_sh} & \R{u200.eurlex100.r50_own} & \R{u200.eurlex100.r200} \\
    Reuters-21578 & \R{u200.reuters.v} & \R{u200.reuters.knack} & \R{u200.reuters.inloop} & \R{u200.reuters.d}~\R{u200.reuters.ci} & \R{u200.reuters.wtl} & \R{u200.reuters.own50} & \R{u200.reuters.sh50} & \R{u200.reuters.r50_sh} & \R{u200.reuters.r50_own} & \R{u200.reuters.r200} \\
    BGC & \R{u200.bgc.v} & \R{u200.bgc.knack} & \R{u200.bgc.inloop} & \R{u200.bgc.d}~\R{u200.bgc.ci} & \R{u200.bgc.wtl} & \R{u200.bgc.own50} & \R{u200.bgc.sh50} & \R{u200.bgc.r50_sh} & \R{u200.bgc.r50_own} & \R{u200.bgc.r200} \\
    CLINC150 & \R{u200.clinc150.v} & \R{u200.clinc150.knack} & \R{u200.clinc150.inloop} & \R{u200.clinc150.d}~\R{u200.clinc150.ci} & \R{u200.clinc150.wtl} & \R{u200.clinc150.own50} & \R{u200.clinc150.sh50} & \R{u200.clinc150.r50_sh} & \R{u200.clinc150.r50_own} & \R{u200.clinc150.r200} \\
    \cmidrule(lr){1-11}
    \textit{mean, \numword{\R{stair.mid8.n}} sets} & & \R{u200.mid8.knack} & \R{u200.mid8.inloop} & \R{u200.mid8.d} & \R{u200.mid8.wtl} & \textbf{\R{u200.mid8.own50}} & \R{u200.mid8.sh50} & \R{u200.mid8.r50_sh} & \R{u200.mid8.r50_own} & \R{u200.mid8.r200} \\
    \midrule
    \multicolumn{11}{@{}l}{\textit{more than \dcMidMax{} tags ($|U_{\dcCand{}}|=\dcCand{}$)}} \\
    MultiEURLEX L3 & \R{u200.mel3.v} & \R{u200.mel3.knack} & \R{u200.mel3.inloop} & \R{u200.mel3.d}~\R{u200.mel3.ci} & \R{u200.mel3.wtl} & \R{u200.mel3.own50} & \R{u200.mel3.sh50} & \R{u200.mel3.r50_sh} & \R{u200.mel3.r50_own} & \R{u200.mel3.r200} \\
    EURLex57K & \R{u200.eurlex57k.v} & \R{u200.eurlex57k.knack} & \R{u200.eurlex57k.inloop} & \R{u200.eurlex57k.d}~\R{u200.eurlex57k.ci} & \R{u200.eurlex57k.wtl} & \R{u200.eurlex57k.own50} & \R{u200.eurlex57k.sh50} & \R{u200.eurlex57k.r50_sh} & \R{u200.eurlex57k.r50_own} & \R{u200.eurlex57k.r200} \\
    MAG-CS & \R{u200.magcs.v} & \R{u200.magcs.knack} & \R{u200.magcs.inloop} & \R{u200.magcs.d}~\R{u200.magcs.ci} & \R{u200.magcs.wtl} & \R{u200.magcs.own50} & \R{u200.magcs.sh50} & \R{u200.magcs.r50_sh} & \R{u200.magcs.r50_own} & \R{u200.magcs.r200} \\
    PubMed-MeSH & \R{u200.mesh.v} & \R{u200.mesh.knack} & \R{u200.mesh.inloop} & \R{u200.mesh.d}~\R{u200.mesh.ci} & \R{u200.mesh.wtl} & \R{u200.mesh.own50} & \R{u200.mesh.sh50} & \R{u200.mesh.r50_sh} & \R{u200.mesh.r50_own} & \R{u200.mesh.r200} \\
    BioDEX & \R{u200.biodex.v} & \R{u200.biodex.knack} & \R{u200.biodex.inloop} & \R{u200.biodex.d}~\R{u200.biodex.ci} & \R{u200.biodex.wtl} & \R{u200.biodex.own50} & \R{u200.biodex.sh50} & \R{u200.biodex.r50_sh} & \R{u200.biodex.r50_own} & \R{u200.biodex.r200} \\
    CodiEsp$^{*}$ & \R{u200.codiesp.v} & \R{u200.codiesp.knack} & \R{u200.codiesp.inloop} & \R{u200.codiesp.d}~\R{u200.codiesp.ci} & \R{u200.codiesp.wtl} & \R{u200.codiesp.own50} & \R{u200.codiesp.sh50} & \R{u200.codiesp.r50_sh} & \R{u200.codiesp.r50_own} & \R{u200.codiesp.r200} \\
    \cmidrule(lr){1-11}
    \textit{mean, \numword{\R{stair.big6.n}} sets} & & \textbf{\R{u200.big6.knack}} & \R{u200.big6.inloop} & \R{u200.big6.d} & \R{u200.big6.wtl} & \R{u200.big6.own50} & \R{u200.big6.sh50} & \R{u200.big6.r50_sh} & \R{u200.big6.r50_own} & \R{u200.big6.r200} \\
    \midrule
    \multicolumn{11}{@{}l}{\textbf{Protocol benchmark-split means}} \\
    \textit{Development sets (\R{ktf.split.dev5.n})} & & \textbf{\R{u200.dev5.knack}} & \R{u200.dev5.inloop} & \R{u200.dev5.d}~\R{u200.dev5.ci} & \R{u200.dev5.wtl} & \R{u200.dev5.own50} & \R{u200.dev5.sh50} & \R{u200.dev5.r50_sh} & \R{u200.dev5.r50_own} & \R{u200.dev5.r200} \\
    \textit{Validation sets (\R{ktf.split.held8.n})} & & \R{u200.held8.knack} & \R{u200.held8.inloop} & \R{u200.held8.d}~\R{u200.held8.ci} & \R{u200.held8.wtl} & \textbf{\R{u200.held8.own50}} & \R{u200.held8.sh50} & \R{u200.held8.r50_sh} & \R{u200.held8.r50_own} & \R{u200.held8.r200} \\
    \textit{Unseen sets (\R{ktf.split.untouched6.n})} & & \R{u200.unt6.knack} & \R{u200.unt6.inloop} & \R{u200.unt6.d}~\R{u200.unt6.ci} & \R{u200.unt6.wtl} & \R{u200.unt6.own50} & \textbf{\R{u200.unt6.sh50}} & \R{u200.unt6.r50_sh} & \R{u200.unt6.r50_own} & \R{u200.unt6.r200} \\
    \textit{Held-out sets (\R{ktf.split.held14.n})} & & \R{u200.held14.knack} & \R{u200.held14.inloop} & \R{u200.held14.d}~\R{u200.held14.ci} & \R{u200.held14.wtl} & \textbf{\R{u200.held14.own50}} & \R{u200.held14.sh50} & \R{u200.held14.r50_sh} & \R{u200.held14.r50_own} & \R{u200.held14.r200} \\
    \textbf{Mean, all \R{kf.lang19.n} sets} & & \textbf{\R{u200.all19.knack}} & \R{u200.all19.inloop} & \R{u200.all19.d}~\R{u200.all19.ci} & \R{u200.all19.wtl} & \R{u200.all19.own50} & \R{u200.all19.sh50} & \R{u200.all19.r50_sh} & \R{u200.all19.r50_own} & \R{u200.all19.r200} \\
    \bottomrule
  \end{tabular}}
  \caption{\textbf{Full-test in-loop 27B scores on $U_{\dcCand{}}$ across all \R{kf.lang19.n} tagging benchmarks}
  (single-label accuracy or multi-label nDCG@5 as in Table~\ref{tab:main1}, higher is better, three-seed mean on full
  test splits). Columns compare deployed single-pass \sysname{} on its \dcK{}-option \ownlist{} (shaded) against
  Qwen3.8-27B evaluated in its full training-time in-loop protocol over $U_{\dcCand{}}$ ($\le$\dcCand{} options),
  27B on \sysname{}'s \ownlist{} (reproducing Table~\ref{tab:ownlistgrid}), and 27B on the \sharedlist{} (reproducing
  Table~\ref{tab:main1}), alongside candidate recall@\dcK{} and recall@\dcCand{}.
  Paired differences and 27B W/T/L outcomes report in-loop 27B minus \sysname{} (positive favors 27B, bold marks highest
  score mean per summary row). $^{*}$Short stream (\R{kt.codiesp.nstream} docs).}
  \label{tab:u200ceil}
\end{table*}

\subsection{Supervision at common budgets}
\label{app:samebb}\label{app:skills}\label{sec:skillsres}\label{app:s1base}\label{app:s1rerun}\label{app:lmtx}\label{app:multif1}\label{app:onjob}
Table~\ref{tab:samebb19} compares the same test splits without deferral. OCaTS uses weighted neighbor votes for multiple labels. Its 0.8B variant uses centered, normalized last-layer embeddings. We select objectives and thresholds on validation data and transfer BioDEX thresholds to CodiEsp.
In the common-budget comparison SFT trains on nested prefixes for five epochs at \dcCdSmall{} and two epochs at \dcCdMid{} and \dcCdLarge{}. The 27B teacher reads the baselines' lexical-dense candidates and the student's own candidates for \sysname{}. For SFT on the learned shortlist, access to the final retrieval head makes this a diagnostic of ranking quality.
We reimplemented LMTX from its published settings \citep{zhang2024lmtx} and compare a matched cap with its six-cycle schedule. The supplement gives extended baselines (S2), validation-calibrated F1 (S3), open models and LMTX (S4 to S5), and per-dataset budget curves (S6 to S7 and Fig.~S1). F1 thresholds use official validation labels and exclude MultiEURLEX L1 and CodiEsp.

\begin{table*}[t]
\centering\small
\begin{tabular}{@{}lrrrrr@{}}
\toprule
Query cap & OCaTS & OCaTS 0.8B & SFT shared & SFT learned & \sysname{}\\
\midrule
\dcCdSmall{} & \R{t2pa.cd.mean19.oc.n200} & \R{samebb.mean19.oc_q08.b200} & \R{samebb.mean19.seqkd_sh.b200} & \R{samebb.mean19.seqkd_own.b200} & \R{samebb.mean19.knack.b200}\\
\dcCdMid{} & \R{t2cu.mean19.oc.b1200} & \R{samebb.mean19.oc_q08.b1200} & \R{samebb.mean19.seqkd_sh.b1200} & \R{samebb.mean19.seqkd_own.b1200} & \R{samebb.mean19.knack.b1200}\\
\dcCdLarge{} & \R{t2pa.cd.mean19.oc.n2000} & \R{samebb.mean19.oc_q08.b2000} & \R{samebb.mean19.seqkd_sh.b2000} & \R{samebb.mean19.seqkd_own.b2000} & \R{samebb.mean19.knack.b2000}\\
\bottomrule
\end{tabular}
\caption{Three-seed mean test score across \R{samebb.nsets} tagging datasets. SFT uses either lexical-dense or learned candidates. At the \dcCdLarge{} cap, \sysname{} averages \R{t2pa.cd.c2000.mean} queries because some streams end early. The caps count inputs, with different numbers of teacher operations per input.}
\label{tab:samebb19}\label{tab:cd}
\end{table*}
\subsection{Predicting before each update}\label{app:livestream}
We score each logged prediction against training-split gold labels before any update for that block. This includes the initial \dcWarm{} inputs in the full-stream score. Recording left controller states and adapters unchanged. We report reranking only where training relevance judgments permit scoring.
\begin{figure*}[t]
  \centering
  \input{figures/livecurve}
  \caption{\textbf{Live-stream scores before each update (\dcBlock{}-input bins)} across \textbf{(a)} all
  \R{e1.meta.ntag} document-tagging benchmarks and \textbf{(b)} all \numword{\R{e1.meta.nrr8}} lexical
  BM25 passage-reranking benchmarks with training-split relevance judgments (three-seed means against training gold; bands show 95\% bootstrap intervals).
  Grey shading marks the \dcWarm{}-input warm-up before the first update, dashed curves show zero-shot Qwen3.5-0.8B on the same inputs, and dotted horizontal lines mark the end-of-stream test mean.
  Shorter streams end at \R{e1.tag.codiesp.n} (CodiEsp), \R{e1.rr.bm25.scifact.n} (SciFact), \R{e1.rr.bm25.nfcorpus.n} (NFCorpus), and \R{e1.tag.sms.n} (SMS Spam).}
  \label{fig:livecurve}
\end{figure*}

\begin{table*}[t]
  \centering
  \fontsize{6.8}{7.8}\selectfont
  \setlength{\tabcolsep}{3.0pt}
  \begin{tabular}{@{}l r >{\columncolor{OwnCell}}c c >{\columncolor{OwnCell}}c c c c c c c@{}}
    \toprule
    Benchmark / group & Served & \multicolumn{1}{c}{\cellcolor{OwnCell}0 to end} & 0 to \dcWarm{} & \multicolumn{1}{c}{\cellcolor{OwnCell}\dcWarm{} to end} & Zero-shot & Live $-$ ZS (95\% interval) & W/T/L & \R{e1.win.p501} to end & \R{e1.win.p2001} to end & End test \\
    \midrule
    \multicolumn{11}{@{}l}{\textbf{Panel A: Document tagging (\R{e1.meta.ntag} benchmarks, 27B teacher, single-label accuracy or multi-label nDCG@5)}} \\
    Enron-Spam & \R{e1.tag.enron.n} & \R{e1.tag.enron.full} & \R{e1.tag.enron.w200} & \R{e1.tag.enron.post} & \R{e1.tag.enron.zs} & \R{e1.tag.enron.d}~\R{e1.tag.enron.ci} & \R{e1.tag.enron.wtl} & \R{e1.tag.enron.p500} & \R{e1.tag.enron.p2000} & \R{e1.tag.enron.test} \\
    SMS Spam & \R{e1.tag.sms.n} & \R{e1.tag.sms.full} & \R{e1.tag.sms.w200} & \R{e1.tag.sms.post} & \R{e1.tag.sms.zs} & \R{e1.tag.sms.d}~\R{e1.tag.sms.ci} & \R{e1.tag.sms.wtl} & \R{e1.tag.sms.p500} & \R{e1.tag.sms.p2000} & \R{e1.tag.sms.test} \\
    AG News & \R{e1.tag.agnews.n} & \R{e1.tag.agnews.full} & \R{e1.tag.agnews.w200} & \R{e1.tag.agnews.post} & \R{e1.tag.agnews.zs} & \R{e1.tag.agnews.d}~\R{e1.tag.agnews.ci} & \R{e1.tag.agnews.wtl} & \R{e1.tag.agnews.p500} & \R{e1.tag.agnews.p2000} & \R{e1.tag.agnews.test} \\
    20NG & \R{e1.tag.ng20.n} & \R{e1.tag.ng20.full} & \R{e1.tag.ng20.w200} & \R{e1.tag.ng20.post} & \R{e1.tag.ng20.zs} & \R{e1.tag.ng20.d}~\R{e1.tag.ng20.ci} & \R{e1.tag.ng20.wtl} & \R{e1.tag.ng20.p500} & \R{e1.tag.ng20.p2000} & \R{e1.tag.ng20.test} \\
    MASSIVE en-US & \R{e1.tag.massive_en.n} & \R{e1.tag.massive_en.full} & \R{e1.tag.massive_en.w200} & \R{e1.tag.massive_en.post} & \R{e1.tag.massive_en.zs} & \R{e1.tag.massive_en.d}~\R{e1.tag.massive_en.ci} & \R{e1.tag.massive_en.wtl} & \R{e1.tag.massive_en.p500} & \R{e1.tag.massive_en.p2000} & \R{e1.tag.massive_en.test} \\
    BANKING77 & \R{e1.tag.banking77.n} & \R{e1.tag.banking77.full} & \R{e1.tag.banking77.w200} & \R{e1.tag.banking77.post} & \R{e1.tag.banking77.zs} & \R{e1.tag.banking77.d}~\R{e1.tag.banking77.ci} & \R{e1.tag.banking77.wtl} & \R{e1.tag.banking77.p500} & \R{e1.tag.banking77.p2000} & \R{e1.tag.banking77.test} \\
    CLINC150 & \R{e1.tag.clinc150.n} & \R{e1.tag.clinc150.full} & \R{e1.tag.clinc150.w200} & \R{e1.tag.clinc150.post} & \R{e1.tag.clinc150.zs} & \R{e1.tag.clinc150.d}~\R{e1.tag.clinc150.ci} & \R{e1.tag.clinc150.wtl} & \R{e1.tag.clinc150.p500} & \R{e1.tag.clinc150.p2000} & \R{e1.tag.clinc150.test} \\
    MultiEURLEX L1 & \R{e1.tag.mel1.n} & \R{e1.tag.mel1.full} & \R{e1.tag.mel1.w200} & \R{e1.tag.mel1.post} & \R{e1.tag.mel1.zs} & \R{e1.tag.mel1.d}~\R{e1.tag.mel1.ci} & \R{e1.tag.mel1.wtl} & \R{e1.tag.mel1.p500} & \R{e1.tag.mel1.p2000} & \R{e1.tag.mel1.test} \\
    AAPD & \R{e1.tag.aapd.n} & \R{e1.tag.aapd.full} & \R{e1.tag.aapd.w200} & \R{e1.tag.aapd.post} & \R{e1.tag.aapd.zs} & \R{e1.tag.aapd.d}~\R{e1.tag.aapd.ci} & \R{e1.tag.aapd.wtl} & \R{e1.tag.aapd.p500} & \R{e1.tag.aapd.p2000} & \R{e1.tag.aapd.test} \\
    MPST & \R{e1.tag.mpst.n} & \R{e1.tag.mpst.full} & \R{e1.tag.mpst.w200} & \R{e1.tag.mpst.post} & \R{e1.tag.mpst.zs} & \R{e1.tag.mpst.d}~\R{e1.tag.mpst.ci} & \R{e1.tag.mpst.wtl} & \R{e1.tag.mpst.p500} & \R{e1.tag.mpst.p2000} & \R{e1.tag.mpst.test} \\
    EURLEX-100 & \R{e1.tag.eurlex100.n} & \R{e1.tag.eurlex100.full} & \R{e1.tag.eurlex100.w200} & \R{e1.tag.eurlex100.post} & \R{e1.tag.eurlex100.zs} & \R{e1.tag.eurlex100.d}~\R{e1.tag.eurlex100.ci} & \R{e1.tag.eurlex100.wtl} & \R{e1.tag.eurlex100.p500} & \R{e1.tag.eurlex100.p2000} & \R{e1.tag.eurlex100.test} \\
    Reuters-21578 & \R{e1.tag.reuters.n} & \R{e1.tag.reuters.full} & \R{e1.tag.reuters.w200} & \R{e1.tag.reuters.post} & \R{e1.tag.reuters.zs} & \R{e1.tag.reuters.d}~\R{e1.tag.reuters.ci} & \R{e1.tag.reuters.wtl} & \R{e1.tag.reuters.p500} & \R{e1.tag.reuters.p2000} & \R{e1.tag.reuters.test} \\
    BGC & \R{e1.tag.bgc.n} & \R{e1.tag.bgc.full} & \R{e1.tag.bgc.w200} & \R{e1.tag.bgc.post} & \R{e1.tag.bgc.zs} & \R{e1.tag.bgc.d}~\R{e1.tag.bgc.ci} & \R{e1.tag.bgc.wtl} & \R{e1.tag.bgc.p500} & \R{e1.tag.bgc.p2000} & \R{e1.tag.bgc.test} \\
    MultiEURLEX L3 & \R{e1.tag.mel3.n} & \R{e1.tag.mel3.full} & \R{e1.tag.mel3.w200} & \R{e1.tag.mel3.post} & \R{e1.tag.mel3.zs} & \R{e1.tag.mel3.d}~\R{e1.tag.mel3.ci} & \R{e1.tag.mel3.wtl} & \R{e1.tag.mel3.p500} & \R{e1.tag.mel3.p2000} & \R{e1.tag.mel3.test} \\
    EURLex57K & \R{e1.tag.eurlex57k.n} & \R{e1.tag.eurlex57k.full} & \R{e1.tag.eurlex57k.w200} & \R{e1.tag.eurlex57k.post} & \R{e1.tag.eurlex57k.zs} & \R{e1.tag.eurlex57k.d}~\R{e1.tag.eurlex57k.ci} & \R{e1.tag.eurlex57k.wtl} & \R{e1.tag.eurlex57k.p500} & \R{e1.tag.eurlex57k.p2000} & \R{e1.tag.eurlex57k.test} \\
    MAG-CS & \R{e1.tag.magcs.n} & \R{e1.tag.magcs.full} & \R{e1.tag.magcs.w200} & \R{e1.tag.magcs.post} & \R{e1.tag.magcs.zs} & \R{e1.tag.magcs.d}~\R{e1.tag.magcs.ci} & \R{e1.tag.magcs.wtl} & \R{e1.tag.magcs.p500} & \R{e1.tag.magcs.p2000} & \R{e1.tag.magcs.test} \\
    PubMed-MeSH & \R{e1.tag.mesh.n} & \R{e1.tag.mesh.full} & \R{e1.tag.mesh.w200} & \R{e1.tag.mesh.post} & \R{e1.tag.mesh.zs} & \R{e1.tag.mesh.d}~\R{e1.tag.mesh.ci} & \R{e1.tag.mesh.wtl} & \R{e1.tag.mesh.p500} & \R{e1.tag.mesh.p2000} & \R{e1.tag.mesh.test} \\
    BioDEX & \R{e1.tag.biodex.n} & \R{e1.tag.biodex.full} & \R{e1.tag.biodex.w200} & \R{e1.tag.biodex.post} & \R{e1.tag.biodex.zs} & \R{e1.tag.biodex.d}~\R{e1.tag.biodex.ci} & \R{e1.tag.biodex.wtl} & \R{e1.tag.biodex.p500} & \R{e1.tag.biodex.p2000} & \R{e1.tag.biodex.test} \\
    CodiEsp$^{\ast}$ & \R{e1.tag.codiesp.n} & \R{e1.tag.codiesp.full} & \R{e1.tag.codiesp.w200} & \R{e1.tag.codiesp.post} & \R{e1.tag.codiesp.zs} & \R{e1.tag.codiesp.d}~\R{e1.tag.codiesp.ci} & \R{e1.tag.codiesp.wtl} & \R{e1.tag.codiesp.p500} & \textit{n/a} & \R{e1.tag.codiesp.test} \\
    \cmidrule(lr){1-11}
    \textit{Development sets (\R{e1.meta.ndev})} & & \R{e1.dev5.full} & \R{e1.dev5.w200} & \R{e1.dev5.post} & \R{e1.dev5.zs} & \R{e1.dev5.d}~\R{e1.dev5.ci} & \R{e1.dev5.wtl} & \R{e1.dev5.p500} & \R{e1.dev5.p2000} & \R{e1.dev5.test} \\
    \textit{Validation sets (\R{e1.meta.nheld8})} & & \R{e1.held8.full} & \R{e1.held8.w200} & \R{e1.held8.post} & \R{e1.held8.zs} & \R{e1.held8.d}~\R{e1.held8.ci} & \R{e1.held8.wtl} & \R{e1.held8.p500} & \R{e1.held8.p2000} & \R{e1.held8.test} \\
    \textit{Unseen sets (\R{e1.meta.nunt6})} & & \R{e1.unt6.full} & \R{e1.unt6.w200} & \R{e1.unt6.post} & \R{e1.unt6.zs} & \R{e1.unt6.d}~\R{e1.unt6.ci} & \R{e1.unt6.wtl} & \R{e1.unt6.p500} & \R{e1.unt6.p2000}$^{\ast}$ & \R{e1.unt6.test} \\
    \textit{Held-out (\R{e1.meta.nheld14})} & & \R{e1.held14.full} & \R{e1.held14.w200} & \R{e1.held14.post} & \R{e1.held14.zs} & \R{e1.held14.d}~\R{e1.held14.ci} & \R{e1.held14.wtl} & \R{e1.held14.p500} & \R{e1.held14.p2000}$^{\ast}$ & \R{e1.held14.test} \\
    \textit{Tagging (\R{e1.meta.ntag13}, Table~\ref{tab:v15abl})} & & \R{e1.tag13.full} & \R{e1.tag13.w200} & \R{e1.tag13.post} & \R{e1.tag13.zs} & \R{e1.tag13.d}~\R{e1.tag13.ci} & \R{e1.tag13.wtl} & \R{e1.tag13.p500} & \R{e1.tag13.p2000} & \R{e1.tag13.test} \\
    \textbf{Mean, all \R{e1.meta.ntag} tagging sets} & & \textbf{\R{e1.all19.full}} & \R{e1.all19.w200} & \textbf{\R{e1.all19.post}} & \R{e1.all19.zs} & \textbf{\R{e1.all19.d}}~\R{e1.all19.ci} & \textbf{\R{e1.all19.wtl}} & \R{e1.all19.p500} & \R{e1.all19.p2000}$^{\ast}$ & \R{e1.all19.test} \\
    \midrule
    \multicolumn{11}{@{}l}{\textbf{Panel B: Passage reranking, lexical BM25 (\numword{\R{e1.meta.nrr8}} benchmarks with training-split relevance judgments (qrels), 4B teacher, nDCG@\dcRrMetricK{})}} \\
    MS MARCO & \R{e1.rr.bm25.msmarco.n} & \R{e1.rr.bm25.msmarco.full} & \R{e1.rr.bm25.msmarco.w200} & \R{e1.rr.bm25.msmarco.post} & \R{e1.rr.bm25.msmarco.zs} & \R{e1.rr.bm25.msmarco.d}~\R{e1.rr.bm25.msmarco.ci} & \R{e1.rr.bm25.msmarco.wtl} & \R{e1.rr.bm25.msmarco.p500} & \R{e1.rr.bm25.msmarco.p2000} & \R{e1.rr.bm25.msmarco.test} \\
    HotpotQA & \R{e1.rr.bm25.hotpotqa.n} & \R{e1.rr.bm25.hotpotqa.full} & \R{e1.rr.bm25.hotpotqa.w200} & \R{e1.rr.bm25.hotpotqa.post} & \R{e1.rr.bm25.hotpotqa.zs} & \R{e1.rr.bm25.hotpotqa.d}~\R{e1.rr.bm25.hotpotqa.ci} & \R{e1.rr.bm25.hotpotqa.wtl} & \R{e1.rr.bm25.hotpotqa.p500} & \R{e1.rr.bm25.hotpotqa.p2000} & \R{e1.rr.bm25.hotpotqa.test} \\
    FEVER & \R{e1.rr.bm25.fever.n} & \R{e1.rr.bm25.fever.full} & \R{e1.rr.bm25.fever.w200} & \R{e1.rr.bm25.fever.post} & \R{e1.rr.bm25.fever.zs} & \R{e1.rr.bm25.fever.d}~\R{e1.rr.bm25.fever.ci} & \R{e1.rr.bm25.fever.wtl} & \R{e1.rr.bm25.fever.p500} & \R{e1.rr.bm25.fever.p2000} & \R{e1.rr.bm25.fever.test} \\
    Mr.\ TyDi-ar & \R{e1.rr.bm25.mrtydi_ar.n} & \R{e1.rr.bm25.mrtydi_ar.full} & \R{e1.rr.bm25.mrtydi_ar.w200} & \R{e1.rr.bm25.mrtydi_ar.post} & \R{e1.rr.bm25.mrtydi_ar.zs} & \R{e1.rr.bm25.mrtydi_ar.d}~\R{e1.rr.bm25.mrtydi_ar.ci} & \R{e1.rr.bm25.mrtydi_ar.wtl} & \R{e1.rr.bm25.mrtydi_ar.p500} & \R{e1.rr.bm25.mrtydi_ar.p2000} & \R{e1.rr.bm25.mrtydi_ar.test} \\
    FiQA & \R{e1.rr.bm25.fiqa.n} & \R{e1.rr.bm25.fiqa.full} & \R{e1.rr.bm25.fiqa.w200} & \R{e1.rr.bm25.fiqa.post} & \R{e1.rr.bm25.fiqa.zs} & \R{e1.rr.bm25.fiqa.d}~\R{e1.rr.bm25.fiqa.ci} & \R{e1.rr.bm25.fiqa.wtl} & \R{e1.rr.bm25.fiqa.p500} & \R{e1.rr.bm25.fiqa.p2000} & \R{e1.rr.bm25.fiqa.test} \\
    NFCorpus & \R{e1.rr.bm25.nfcorpus.n} & \R{e1.rr.bm25.nfcorpus.full} & \R{e1.rr.bm25.nfcorpus.w200} & \R{e1.rr.bm25.nfcorpus.post} & \R{e1.rr.bm25.nfcorpus.zs} & \R{e1.rr.bm25.nfcorpus.d}~\R{e1.rr.bm25.nfcorpus.ci} & \R{e1.rr.bm25.nfcorpus.wtl} & \R{e1.rr.bm25.nfcorpus.p500} & \R{e1.rr.bm25.nfcorpus.p2000} & \R{e1.rr.bm25.nfcorpus.test} \\
    SciFact$^{\ast}$ & \R{e1.rr.bm25.scifact.n} & \R{e1.rr.bm25.scifact.full} & \R{e1.rr.bm25.scifact.w200} & \R{e1.rr.bm25.scifact.post} & \R{e1.rr.bm25.scifact.zs} & \R{e1.rr.bm25.scifact.d}~\R{e1.rr.bm25.scifact.ci} & \R{e1.rr.bm25.scifact.wtl} & \R{e1.rr.bm25.scifact.p500} & \textit{n/a} & \R{e1.rr.bm25.scifact.test} \\
    Mr.\ TyDi-fi & \R{e1.rr.bm25.mrtydi_fi.n} & \R{e1.rr.bm25.mrtydi_fi.full} & \R{e1.rr.bm25.mrtydi_fi.w200} & \R{e1.rr.bm25.mrtydi_fi.post} & \R{e1.rr.bm25.mrtydi_fi.zs} & \R{e1.rr.bm25.mrtydi_fi.d}~\R{e1.rr.bm25.mrtydi_fi.ci} & \R{e1.rr.bm25.mrtydi_fi.wtl} & \R{e1.rr.bm25.mrtydi_fi.p500} & \R{e1.rr.bm25.mrtydi_fi.p2000} & \R{e1.rr.bm25.mrtydi_fi.test} \\
    \cmidrule(lr){1-11}
    \textit{Dev BM25 sets (\R{e1.meta.nrr4}, Table~\ref{tab:v15abl})} & & \R{e1.rr4.full} & \R{e1.rr4.w200} & \R{e1.rr4.post} & \R{e1.rr4.zs} & \R{e1.rr4.d}~\R{e1.rr4.ci} & \R{e1.rr4.wtl} & \R{e1.rr4.p500} & \R{e1.rr4.p2000} & \R{e1.rr4.test} \\
    \textit{\R{e1.meta.nrr4new} additional BM25 sets} & & \R{e1.rr4new_bm25.full} & \R{e1.rr4new_bm25.w200} & \R{e1.rr4new_bm25.post} & \R{e1.rr4new_bm25.zs} & \R{e1.rr4new_bm25.d}~\R{e1.rr4new_bm25.ci} & \R{e1.rr4new_bm25.wtl} & \R{e1.rr4new_bm25.p500} & \R{e1.rr4new_bm25.p2000}$^{\ast}$ & \R{e1.rr4new_bm25.test} \\
    \textbf{Mean, all \R{e1.meta.nrr8} BM25 sets} & & \textbf{\R{e1.rr8.full}} & \R{e1.rr8.w200} & \textbf{\R{e1.rr8.post}} & \R{e1.rr8.zs} & \textbf{\R{e1.rr8.d}}~\R{e1.rr8.ci} & \textbf{\R{e1.rr8.wtl}} & \R{e1.rr8.p500} & \R{e1.rr8.p2000}$^{\ast}$ & \R{e1.rr8.test} \\
    \midrule
    \multicolumn{11}{@{}l}{\textbf{Panel C: Passage reranking, hybrid BM25 + dense (\numword{\R{e1.meta.nrr4new}} additional benchmarks, 4B teacher, nDCG@\dcRrMetricK{})}} \\
    FiQA & \R{e1.rr.rrf.fiqa.n} & \R{e1.rr.rrf.fiqa.full} & \R{e1.rr.rrf.fiqa.w200} & \R{e1.rr.rrf.fiqa.post} & \R{e1.rr.rrf.fiqa.zs} & \R{e1.rr.rrf.fiqa.d}~\R{e1.rr.rrf.fiqa.ci} & \R{e1.rr.rrf.fiqa.wtl} & \R{e1.rr.rrf.fiqa.p500} & \R{e1.rr.rrf.fiqa.p2000} & \R{e1.rr.rrf.fiqa.test} \\
    NFCorpus & \R{e1.rr.rrf.nfcorpus.n} & \R{e1.rr.rrf.nfcorpus.full} & \R{e1.rr.rrf.nfcorpus.w200} & \R{e1.rr.rrf.nfcorpus.post} & \R{e1.rr.rrf.nfcorpus.zs} & \R{e1.rr.rrf.nfcorpus.d}~\R{e1.rr.rrf.nfcorpus.ci} & \R{e1.rr.rrf.nfcorpus.wtl} & \R{e1.rr.rrf.nfcorpus.p500} & \R{e1.rr.rrf.nfcorpus.p2000} & \R{e1.rr.rrf.nfcorpus.test} \\
    SciFact$^{\ast}$ & \R{e1.rr.rrf.scifact.n} & \R{e1.rr.rrf.scifact.full} & \R{e1.rr.rrf.scifact.w200} & \R{e1.rr.rrf.scifact.post} & \R{e1.rr.rrf.scifact.zs} & \R{e1.rr.rrf.scifact.d}~\R{e1.rr.rrf.scifact.ci} & \R{e1.rr.rrf.scifact.wtl} & \R{e1.rr.rrf.scifact.p500} & \textit{n/a} & \R{e1.rr.rrf.scifact.test} \\
    Mr.\ TyDi-fi & \R{e1.rr.rrf.mrtydi_fi.n} & \R{e1.rr.rrf.mrtydi_fi.full} & \R{e1.rr.rrf.mrtydi_fi.w200} & \R{e1.rr.rrf.mrtydi_fi.post} & \R{e1.rr.rrf.mrtydi_fi.zs} & \R{e1.rr.rrf.mrtydi_fi.d}~\R{e1.rr.rrf.mrtydi_fi.ci} & \R{e1.rr.rrf.mrtydi_fi.wtl} & \R{e1.rr.rrf.mrtydi_fi.p500} & \R{e1.rr.rrf.mrtydi_fi.p2000} & \R{e1.rr.rrf.mrtydi_fi.test} \\
    \cmidrule(lr){1-11}
    \textbf{Mean, \R{e1.meta.nrr4new} hybrid sets} & & \textbf{\R{e1.rr4new_rrf.full}} & \R{e1.rr4new_rrf.w200} & \textbf{\R{e1.rr4new_rrf.post}} & \R{e1.rr4new_rrf.zs} & \textbf{\R{e1.rr4new_rrf.d}}~\R{e1.rr4new_rrf.ci} & \textbf{\R{e1.rr4new_rrf.wtl}} & \R{e1.rr4new_rrf.p500} & \R{e1.rr4new_rrf.p2000}$^{\ast}$ & \R{e1.rr4new_rrf.test} \\
    \bottomrule
  \end{tabular}
  \caption{\textbf{Prequential live-stream accuracy across document tagging and passage reranking} (three-seed means
  scored against training-split gold before any update on each block, higher is better). Columns report served stream
  length per seed, full-stream score (0 to end, shaded), warm-up score before the first retrain (0 to \dcWarm{}),
  post-warm-up score (\dcWarm{} to end, shaded) paired against zero-shot Qwen3.5-0.8B on the identical served inputs
  with seed-conditioned 95\% bootstrap intervals and per-set win/tie/loss outcomes (W/T/L), later-stream windows
  (\R{e1.win.p501} to end and \R{e1.win.p2001} to end), and the same deployed configuration's held-out test score (MS
  MARCO dev on MS MARCO) as an end-of-stream level reference. $^{\ast}$CodiEsp (\R{e1.tag.codiesp.n} docs) and SciFact
  (\R{e1.rr.bm25.scifact.n} queries) end before \dcCdLarge{} inputs, so \R{e1.win.p2001}-to-end group means average the
  remaining \R{e1.all19.p2000.n} tagging, \R{e1.rr8.p2000.n} BM25, and \R{e1.rr4new_rrf.p2000.n} hybrid sets.}
  \label{tab:livestream}
\end{table*}

\subsection{Shortlist Recall and Oracle Ceiling}
\label{app:lists}
\label{app:setmetrics}

Recall measures the fraction of gold tags in the slate. An oracle can reorder retrieved items but cannot recover missing ones. We also reverse the slate and vary the learned prior to probe order sensitivity and label frequency.
\begin{table}[t]
  \centering\scriptsize
  \setlength{\tabcolsep}{3.2pt}
  \begin{tabular}{@{}l c cc c@{}}
    \toprule
    & & \multicolumn{2}{c}{\sharedlist{}} & \ownlist{} \\
    \cmidrule(lr){3-4}\cmidrule(l){5-5}
    Set & tags & recall & best & recall \\
    \midrule
    \multicolumn{5}{@{}l}{\textit{$\le$\dcAllFit{} tags (all fit)}} \\
    Enron-Spam & \R{data.enron.tags} & \R{ktf.enron.r50.shared} & \R{rv.or.enron} & \R{lst.enron.r50.own} \\
    SMS Spam & \R{data.sms.tags} & \R{ktf.sms.r50.shared} & \R{rv.or.sms} & \R{lst.sms.r50.own} \\
    AG News & \R{data.agnews.tags} & \R{ktf.agnews.r50.shared} & \R{rv.or.agnews} & \R{lst.agnews.r50.own} \\
    20NG & \R{data.ng20.tags} & \R{ktf.ng20.r50.shared} & \R{rv.or.ng20} & \R{lst.ng20.r50.own} \\
    MultiEURLEX L1 & \R{data.mel1.tags} & \R{ktf.mel1.r50.shared} & \R{rv.or.mel1} & \R{lst.mel1.r50.own} \\
    \cmidrule(l{2pt}r{2pt}){1-5}
    \textit{mean, five sets} & & \R{ktf.rec50.fit5.shared} & \R{lst.fit5.best.shared} & \R{lst.fit5.r50.own} \\
    \midrule
    \multicolumn{5}{@{}l}{\textit{\dcMidMin{} to \dcMidMax{} tags}} \\
    AAPD & \R{data.aapd.tags} & \R{ktf.aapd.r50.shared} & \R{rv.or.aapd} & \R{lst.aapd.r50.own} \\
    MASSIVE en-US & \R{data.massive_en.tags} & \R{ktf.massive_en.r50.shared} & \R{rv.or.massive_en} & \R{lst.massive_en.r50.own} \\
    MPST & \R{data.mpst.tags} & \R{ktf.mpst.r50.shared} & \R{rv.or.mpst} & \R{lst.mpst.r50.own} \\
    BANKING77 & \R{data.banking77.tags} & \R{ktf.banking77.r50.shared} & \R{rv.or.banking77} & \R{lst.banking77.r50.own} \\
    EURLEX-100 & \R{data.eurlex100.tags} & \R{ktf.eurlex100.r50.shared} & \R{rv.or.eurlex100} & \R{lst.eurlex100.r50.own} \\
    Reuters-21578 & \R{data.reuters.tags} & \R{ktf.reuters.r50.shared} & \R{rv.or.reuters} & \R{lst.reuters.r50.own} \\
    BGC & \R{data.bgc.tags} & \R{ktf.bgc.r50.shared} & \R{rv.or.bgc} & \R{lst.bgc.r50.own} \\
    CLINC150 & \R{data.clinc150.tags} & \R{ktf.clinc150.r50.shared} & \R{rv.or.clinc150} & \R{lst.clinc150.r50.own} \\
    \cmidrule(l{2pt}r{2pt}){1-5}
    \textit{mean, eight sets} & & \R{ktf.rec50.mid8.shared} & \R{lst.mid8.best.shared} & \R{lst.mid8.r50.own} \\
    \midrule
    \multicolumn{5}{@{}l}{\textit{more than \dcMidMax{} tags}} \\
    MultiEURLEX L3 & \R{data.mel3.tags} & \R{ktf.mel3.r50.shared} & \R{rv.or.mel3} & \R{lst.mel3.r50.own} \\
    EURLex57K & \R{data.eurlex57k.tags} & \R{ktf.eurlex57k.r50.shared} & \R{rv.or.eurlex57k} & \R{lst.eurlex57k.r50.own} \\
    MAG-CS & \R{data.magcs.tags} & \R{ktf.magcs.r50.shared} & \R{rv.or.magcs} & \R{lst.magcs.r50.own} \\
    PubMed-MeSH & \R{data.mesh.tags} & \R{ktf.mesh.r50.shared} & \R{rv.or.mesh} & \R{lst.mesh.r50.own} \\
    BioDEX & \R{data.biodex.tags} & \R{ktf.biodex.r50.shared} & \R{rv.or.biodex} & \R{lst.biodex.r50.own} \\
    CodiEsp & \R{data.codiesp.tags} & \R{ktf.codiesp.r50.shared} & \R{rv.or.codiesp} & \R{lst.codiesp.r50.own} \\
    \cmidrule(l{2pt}r{2pt}){1-5}
    \textit{mean, six sets} & & \R{ktf.rec50.big6.shared} & \R{lst.big6.best.shared} & \R{lst.big6.r50.own} \\
    \bottomrule
  \end{tabular}
  \caption{\textbf{Shortlist recall@\dcK{} and oracle ceiling across all \R{kf.lang19.n} tagging test splits} (higher
  is better). Columns report tag vocabulary size, deterministic zero-shot \sharedlist{} recall@\dcK{}, oracle
  \emph{best} ceiling (single-label accuracy or multi-label nDCG@5 when all gold tags inside the \sharedlist{} are
  ranked first), and deployed \sysname{} \ownlist{} recall@\dcK{} at stream end (three-seed mean).}
  \label{tab:lists}
\end{table}

\paragraph{Retrieval and order.}\label{app:e7split}
\begin{table}[t]
  \centering\scriptsize
  \setlength{\tabcolsep}{2.2pt}
  \begin{tabular}{@{}l c cccc cc@{}}
    \toprule
    & & \multicolumn{4}{c}{\sysname{} $-$ 27B} & \multicolumn{2}{c}{Order} \\
    \cmidrule(lr){3-6}\cmidrule(l){7-8}
    Benchmark group & $n$ & Prior & Fetch & Scorer & Total & Shuf. & Rev. \\
    \midrule
    Small $|\mathcal{V}|$ & \R{e7.tele.smallv.n} & \R{e7.tele.smallv.prior} & \R{e7.tele.smallv.fetch} & \R{e7.tele.smallv.reader} & \R{e7.tele.smallv.total} & \R{e7.ord.smallv.own_shuf} & \R{e7.ord.smallv.own_rev} \\
    Medium $|\mathcal{V}|$ & \R{e7.tele.medv.n} & \R{e7.tele.medv.prior} & \R{e7.tele.medv.fetch} & \R{e7.tele.medv.reader} & \R{e7.tele.medv.total} & \R{e7.ord.medv.own_shuf} & \R{e7.ord.medv.own_rev} \\
    Extreme $|\mathcal{V}|$ & \R{e7.tele.extv.n} & \R{e7.tele.extv.prior} & \R{e7.tele.extv.fetch} & \R{e7.tele.extv.reader} & \R{e7.tele.extv.total} & \R{e7.ord.extv.own_shuf} & \R{e7.ord.extv.own_rev} \\
    Held-out (\R{e7.tele.held14.n}) & \R{e7.tele.held14.n} & \R{e7.tele.held14.prior} & \R{e7.tele.held14.fetch} & \R{e7.tele.held14.reader} & \R{e7.tele.held14.total} & \R{e7.ord.held14.own_shuf} & \R{e7.ord.held14.own_rev} \\
    Dev (\R{e7.tele.dev5.n}) & \R{e7.tele.dev5.n} & \R{e7.tele.dev5.prior} & \R{e7.tele.dev5.fetch} & \R{e7.tele.dev5.reader} & \R{e7.tele.dev5.total} & \R{e7.ord.dev5.own_shuf} & \R{e7.ord.dev5.own_rev} \\
    All (\R{e7.tele.all19.n}) & \R{e7.tele.all19.n} & \R{e7.tele.all19.prior} & \R{e7.tele.all19.fetch} & \R{e7.tele.all19.reader} & \R{e7.tele.all19.total} & \R{e7.ord.all19.own_shuf} & \R{e7.ord.all19.own_rev} \\
    \midrule
    \multicolumn{8}{@{}l}{\textit{Extreme sets ($|\mathcal{V}|$, right two cols.: 27B errors and \sysname{} fix rate)}} \\
    BioDEX & \R{e7.vocab.biodex} & \R{e7.tele.biodex.prior} & \R{e7.tele.biodex.fetch} & \R{e7.tele.biodex.reader} & \R{e7.tele.biodex.total} & \R{e7.denoise.biodex.n} & \R{e7.denoise.biodex.pct}\% \\
    EURLex57K & \R{e7.vocab.eurlex57k} & \R{e7.tele.eurlex57k.prior} & \R{e7.tele.eurlex57k.fetch} & \R{e7.tele.eurlex57k.reader} & \R{e7.tele.eurlex57k.total} & \R{e7.denoise.eurlex57k.n} & \R{e7.denoise.eurlex57k.pct}\% \\
    MAG-CS & \R{e7.vocab.magcs} & \R{e7.tele.magcs.prior} & \R{e7.tele.magcs.fetch} & \R{e7.tele.magcs.reader} & \R{e7.tele.magcs.total} & \R{e7.denoise.magcs.n} & \R{e7.denoise.magcs.pct}\% \\
    PubMed-MeSH & \R{e7.vocab.mesh} & \R{e7.tele.mesh.prior} & \R{e7.tele.mesh.fetch} & \R{e7.tele.mesh.reader} & \R{e7.tele.mesh.total} & \R{e7.denoise.mesh.n} & \R{e7.denoise.mesh.pct}\% \\
    CodiEsp & \R{e7.vocab.codiesp} & \R{e7.tele.codiesp.prior} & \R{e7.tele.codiesp.fetch} & \R{e7.tele.codiesp.reader} & \R{e7.tele.codiesp.total} & \R{e7.denoise.codiesp.n} & \R{e7.denoise.codiesp.pct}\% \\
    \bottomrule
  \end{tabular}
  \caption{\textbf{Additive decomposition of \sysname{} minus standalone 27B and order perturbations} (three-seed
  test means). Prior, Fetch, and Scorer telescope to Total (\sysname{} on \ownlist{} minus 27B on \sharedlist{}). Right
  columns report score deltas under shuffled or reversed \ownlist{} order on summary rows, and 27B top-1 error counts
  with \sysname{}'s recovery share on extreme vocabularies ($|\mathcal{V}|\ge\R{e7.vocab.eurlex57k}$, Medium:
  MultiEURLEX L3 at \R{e7.vocab.mel3}, Small: $\le$\R{e7.vocab.clinc150} tags).}
  \label{tab:e7split}
\end{table}

\paragraph{Prior and neighbor controls.}\label{app:e7ctrl}
Table~\ref{tab:e7ctrl} tests three alternatives on large vocabularies. We remove the prior throughout training, compare recovery from teacher mistakes with a nearest-neighbor vote, and add the learned prior to 27B.
\begin{table*}[t]
  \centering\scriptsize
  \setlength{\tabcolsep}{4.2pt}
  \begin{tabular}{@{}l r cc cc ccc@{}}
    \toprule
    & & \multicolumn{2}{c}{\textbf{Online $u_c=0$ retrain}} & \multicolumn{2}{c}{\textbf{Top-1 on 27B errors}} & \multicolumn{3}{c}{\textbf{27B on \sysname{}'s \ownlist{}}} \\
    \cmidrule(lr){3-4}\cmidrule(lr){5-6}\cmidrule(l){7-9}
    Benchmark & $|\mathcal{V}|$ & vs.\ \sysname{} & vs.\ 27B & \textbf{\sysname{}} & \R{e7.knn.k}-NN vote & Alone & + prior & \sysname{} $-$ (+ prior) \\
    \midrule
    MultiEURLEX L3 & \R{e7.vocab.mel3} & \R{e7.uc0on.mel3.d4} & \R{e7.uc0on.mel3.vt} & \textit{n/a} & \textit{n/a} & \R{e10.a.mel3.own27} & \R{e10.a.mel3.ownbhat} & \R{e10.a.mel3.kmb} \\
    EURLex57K & \R{e7.vocab.eurlex57k} & \R{e7.uc0on.eurlex57k.d4} & \R{e7.uc0on.eurlex57k.vt} & \R{e7.knn.eurlex57k.knack} & \R{e7.knn.eurlex57k.vote} & \R{e10.a.eurlex57k.own27} & \R{e10.a.eurlex57k.ownbhat} & \R{e10.a.eurlex57k.kmb} \\
    MAG-CS & \R{e7.vocab.magcs} & \R{e7.uc0on.magcs.d4} & \R{e7.uc0on.magcs.vt} & \R{e7.knn.magcs.knack} & \R{e7.knn.magcs.vote} & \R{e10.a.magcs.own27} & \R{e10.a.magcs.ownbhat} & \R{e10.a.magcs.kmb} \\
    PubMed-MeSH & \R{e7.vocab.mesh} & \R{e7.uc0on.mesh.d4} & \R{e7.uc0on.mesh.vt} & \R{e7.knn.mesh.knack} & \R{e7.knn.mesh.vote} & \R{e10.a.mesh.own27} & \R{e10.a.mesh.ownbhat} & \R{e10.a.mesh.kmb} \\
    BioDEX & \R{e7.vocab.biodex} & \R{e7.uc0on.biodex.d4} & \R{e7.uc0on.biodex.vt} & \R{e7.knn.biodex.knack} & \R{e7.knn.biodex.vote} & \R{e10.a.biodex.own27} & \R{e10.a.biodex.ownbhat} & \R{e10.a.biodex.kmb} \\
    CodiEsp & \R{e7.vocab.codiesp} & \R{e7.uc0on.codiesp.d4} & \R{e7.uc0on.codiesp.vt} & \R{e7.knn.codiesp.knack} & \R{e7.knn.codiesp.vote} & \R{e10.a.codiesp.own27} & \R{e10.a.codiesp.ownbhat} & \R{e10.a.codiesp.kmb} \\
    \midrule
    \textit{Pooled $\Delta$ or W/T/L} & & \R{e7.uc0on.pool.d4} & \textbf{\R{e7.uc0on.vt.w}/\R{e7.uc0on.vt.t}/\R{e7.uc0on.vt.l}} & \multicolumn{2}{c}{\textbf{\sysname{} wins \R{e7.knn.wins}/\R{e7.knn.nsets}}} & & & \textbf{\R{e10.a.big6.w}/\R{e10.a.big6.t}/\R{e10.a.big6.l}} \\
    \midrule
    \textit{All \R{kf.lang19.n} sets} (\sysname{} \R{e10.a.all19.knack4}) & & & & & & \R{e10.a.all19.own274} & \R{e10.a.all19.ownbhat4} & \R{e10.a.all19.vs.ownbhat.d4}~\R{e10.a.all19.vs.ownbhat.ci4} \\
    \textit{\quad 27B on \sharedlist{} instead} & & & & & & \R{e10.a.all19.sh274} & \R{e10.a.all19.shbhat4} & \textbf{\R{e10.a.all19.vs.shbhat.d4}~\R{e10.a.all19.vs.shbhat.ci4}} \\
    \bottomrule
  \end{tabular}
  \caption{\textbf{Controls for \sysname{}'s lead across the \numword{\R{e10.a.big6.n}} largest vocabularies}
  (three-seed test means, higher is better). \textit{Online $u_c=0$ retrain} runs the complete online loop with the
  marginal prior disabled from block zero and reports paired deltas against deployed \sysname{} (Table~\ref{tab:main1})
  and standalone 27B. \textit{Top-1 on 27B errors} compares \sysname{} against a \R{e7.knn.k}-nearest-neighbor vote over
  queried stream teacher labels on test documents where 27B's top prediction errs. \textit{27B on \sysname{}'s \ownlist{}}
  evaluates 27B alone and with \sysname{}'s learned label prior at holdout-selected strength (summary row reports pooled
  delta or per-benchmark paired bootstrap W/T/L). MultiEURLEX L3 (\R{e7.vocab.mel3} tags) is a medium vocabulary, outside
  the \numword{\R{e7.knn.nsets}} extreme sets of the error probe (\textit{n/a}). Bottom rows pool all \R{kf.lang19.n}
  sets (four decimals, 95\% interval), with 27B reading \sysname{}'s \ownlist{} or the \sharedlist{}.}
  \label{tab:e7ctrl}
\end{table*}

\section{Scaling Across Student Backbones}
\label{app:students}
\label{sec:students}
\label{app:fullftlr}
Expanding Section~\ref{sec:otherstudents}, this section evaluates \sysname{} across \R{st.nstudents} open student
backbones from \R{st.params.min} to \R{st.params.max} parameters on four document-tagging benchmarks (BANKING77, AG
News, AAPD, and EURLex57K). Supplement S8 and Figure~\ref{fig:size} separate backbone scoring capacity on
the fixed \sharedlist{} from the additional retrieval lift gained when each student serves its own \ownlist{}.
\begin{figure}[t]
  \centering
  \begin{tikzpicture}
  \begin{axis}[xmode=log, szone]
    \addlegendimage{szfroz}
    \addlegendentry{frozen}
    \addlegendimage{szsh}
    \addlegendentry{\sharedlist{}}
    \addlegendimage{szown}
    \addlegendentry{\ownlist{}}
    \fill[szband] ({axis cs:\Rx{sp.tip.lo.x},0} |- {rel axis cs:0,0}) rectangle ({axis cs:\Rx{sp.tip.hi.x},0} |- {rel axis cs:0,1});
    \draw[szline] ({rel axis cs:0,0} |- {axis cs:1,0}) -- ({rel axis cs:1,0} |- {axis cs:1,0});
    \szTeachLab{27B teacher}
    \addplot[szstem] coordinates {(\Rx{sp.s135.px.x},\Rx{sp.s135.lang.gapfr.x}) (\Rx{sp.s135.px.x},\Rx{st.s135.lang.gapown.x})};
    \addplot[szstem] coordinates {(\Rx{sp.g270.px.x},\Rx{sp.g270.lang.gapfr.x}) (\Rx{sp.g270.px.x},\Rx{st.g270.lang.gapown.x})};
    \addplot[szstem] coordinates {(\Rx{sp.s360.px.x},\Rx{sp.s360.lang.gapfr.x}) (\Rx{sp.s360.px.x},\Rx{st.s360.lang.gapown.x})};
    \addplot[szstem] coordinates {(\Rx{sp.q08.px.x},\Rx{sp.q08.lang.gapfr.x}) (\Rx{sp.q08.px.x},\Rx{st.q08.lang.gapown.x})};
    \addplot[szstem] coordinates {(\Rx{sp.llama1b.px.x},\Rx{sp.llama1b.lang.gapfr.x}) (\Rx{sp.llama1b.px.x},\Rx{st.llama1b.lang.gapown.x})};
    \addplot[szstem] coordinates {(\Rx{sp.gemma4.px.x},\Rx{sp.gemma4.lang.gapfr.x}) (\Rx{sp.gemma4.px.x},\Rx{st.gemma4.lang.gapown.x})};
    \addplot[szstem] coordinates {(\Rx{sp.q2.px.x},\Rx{sp.q2.lang.gapfr.x}) (\Rx{sp.q2.px.x},\Rx{st.q2.lang.gapown.x})};
    \addplot[szstem] coordinates {(\Rx{sp.l3.px.x},\Rx{sp.l3.lang.gapfr.x}) (\Rx{sp.l3.px.x},\Rx{st.l3.lang.gapown.x})};
    \addplot[szstem] coordinates {(\Rx{sp.q4.px.x},\Rx{sp.q4.lang.gapfr.x}) (\Rx{sp.q4.px.x},\Rx{st.q4.lang.gapown.x})};
    \addplot[szstem] coordinates {(\Rx{sp.q9.px.x},\Rx{sp.q9.lang.gapfr.x}) (\Rx{sp.q9.px.x},\Rx{st.q9.lang.gapown.x})};
    \addplot[szfroz] coordinates {(\Rx{sp.s135.px.x},\Rx{sp.s135.lang.gapfr.x}) (\Rx{sp.g270.px.x},\Rx{sp.g270.lang.gapfr.x})
      (\Rx{sp.s360.px.x},\Rx{sp.s360.lang.gapfr.x}) (\Rx{sp.q08.px.x},\Rx{sp.q08.lang.gapfr.x}) (\Rx{sp.llama1b.px.x},\Rx{sp.llama1b.lang.gapfr.x})
      (\Rx{sp.gemma4.px.x},\Rx{sp.gemma4.lang.gapfr.x}) (\Rx{sp.q2.px.x},\Rx{sp.q2.lang.gapfr.x}) (\Rx{sp.l3.px.x},\Rx{sp.l3.lang.gapfr.x})
      (\Rx{sp.q4.px.x},\Rx{sp.q4.lang.gapfr.x}) (\Rx{sp.q9.px.x},\Rx{sp.q9.lang.gapfr.x})};
    \addplot[szsh] coordinates {(\Rx{sp.s135.px.x},\Rx{st.s135.lang.gap.x}) (\Rx{sp.g270.px.x},\Rx{st.g270.lang.gap.x})
      (\Rx{sp.s360.px.x},\Rx{st.s360.lang.gap.x}) (\Rx{sp.q08.px.x},\Rx{st.q08.lang.gap.x}) (\Rx{sp.llama1b.px.x},\Rx{st.llama1b.lang.gap.x})
      (\Rx{sp.gemma4.px.x},\Rx{st.gemma4.lang.gap.x}) (\Rx{sp.q2.px.x},\Rx{st.q2.lang.gap.x}) (\Rx{sp.l3.px.x},\Rx{st.l3.lang.gap.x})
      (\Rx{sp.q4.px.x},\Rx{st.q4.lang.gap.x}) (\Rx{sp.q9.px.x},\Rx{st.q9.lang.gap.x})};
    \addplot[szown] coordinates {(\Rx{sp.s135.px.x},\Rx{st.s135.lang.gapown.x}) (\Rx{sp.g270.px.x},\Rx{st.g270.lang.gapown.x})
      (\Rx{sp.s360.px.x},\Rx{st.s360.lang.gapown.x}) (\Rx{sp.q08.px.x},\Rx{st.q08.lang.gapown.x}) (\Rx{sp.llama1b.px.x},\Rx{st.llama1b.lang.gapown.x})
      (\Rx{sp.gemma4.px.x},\Rx{st.gemma4.lang.gapown.x}) (\Rx{sp.q2.px.x},\Rx{st.q2.lang.gapown.x}) (\Rx{sp.l3.px.x},\Rx{st.l3.lang.gapown.x})
      (\Rx{sp.q4.px.x},\Rx{st.q4.lang.gapown.x}) (\Rx{sp.q9.px.x},\Rx{st.q9.lang.gapown.x})};
  \end{axis}
\end{tikzpicture}
  \caption{\textbf{Student scaling curve across \R{st.nstudents} backbones (\R{st.params.min} to \R{st.params.max}).}
  Vertical axis plots three-seed four-set mean test score (accuracy on BANKING77 and AG News, nDCG@5 on AAPD and
  EURLex57K, higher is better) minus the standalone \refmodel{} (\R{sp.teacher.lang} on the \sharedlist{}). Curves
  compare deployed \sysname{} (\ownlist{}), \sysname{} (\sharedlist{}), and frozen zero-shot students, with the grey band
  marking the \R{sp.tip.lo}B to \R{sp.tip.hi}B transition range (supplement S8).}
  \label{fig:size}
\end{figure}
Every student runs the single-pass loop of Section~\ref{sec:skills} with identical optimization hyperparameters,
attaching the \fetchhead{} at the full-attention decoder layer nearest \dcFetchLayer{} of Qwen3.5-0.8B's \dcLayers{}
layers (ties broken toward the lower layer, Figure~\ref{fig:size} and supplement S8). To evaluate every
trained row on the exact document population of the fixed frozen and teacher columns, streams cap unlabeled
arrivals at \dcSizeStream{} documents and test metrics score documents with at least one in-vocabulary gold tag.
Evaluated on Table~\ref{tab:main1}'s document population, Qwen3.5-0.8B's deployed scores here agree with
Table~\ref{tab:main1} within \R{st.q08.vs_ktf.maxabs} across all four sets.

Since pretraining corpora and model families vary, the curve describes the tested checkpoints and cannot identify a minimum parameter count. Supplement S8 gives scores by dataset and backbone.
\subsection{Cross-Family Student Generality Across Tagging and Reranking}
\label{app:gengrid}
Supplement S8 evaluates student scaling on four English tagging benchmarks. Table~\ref{tab:gengrid} extends
cross-family verification under Table~\ref{tab:v15abl}'s exact validation protocol (\dcDevDocs{}-input streams of
\dcWarm{} warm-up inputs plus ten blocks of \dcBlock{}, \R{gg.meta.ndraws} seeds across \R{gg.meta.nunits} runs) to both
tasks jointly: \R{gg.meta.ntagsets} tagging benchmarks spanning compact to extreme multi-label vocabularies (BANKING77,
CLINC150, EURLex57K, and BioDEX, \R{ds.val.tag.n} held-out validation documents each) taught by Qwen3.8-27B, and
\R{gg.meta.nrrsets} passage-reranking benchmarks (MS MARCO and multilingual Mr.TyDi-Arabic, \dcRrVal{} validation
queries each) taught by Qwen3-Reranker-4B. On reranking, passage and query truncations (\dcRrPassTok{} and
\dcRrQueryTok{} tokens) use each student's own tokenizer so the teacher scores the exact candidate text the student
reads. The default Qwen3.5-0.8B configurations match Table~\ref{tab:v15abl}'s control within \R{gg.meta.anc_maxabs}
across all \R{gg.meta.anc_n} benchmarks, and all \R{gg.meta.nunits} runs pass single-pass vs.\ full-context equivalence,
batched-vs.-single-item numerical match, and zero runtime or memory failures.

\begin{table*}[t]
  \centering\scriptsize
  \setlength{\tabcolsep}{4.0pt}
  \begin{tabular}{@{}l l c l c c c c c c c c@{}}
    \toprule
    & & Split & & Zero- & \multicolumn{2}{c}{\sysname{}} & \multicolumn{2}{c}{Gain vs.\ zero-shot} & & & Gap \\
    \cmidrule(lr){6-7}\cmidrule(lr){8-9}
    Task & Student backbone & $\ell / L$ & Teacher & shot & \dcDevCalls{} & End & $\Delta$ & 95\% interval & Teacher & R@\dcK{} & closed (\%) \\
    \midrule
    \multicolumn{12}{@{}l}{\textbf{Panel A: Document tagging} (\textit{BANKING77, CLINC150, EURLex57K, BioDEX, \R{ds.val.tag.n} validation documents each})} \\
    \rowcolor{OwnCell}\textbf{Tagging} & \textbf{Qwen3.5-0.8B} & \R{st.q08.layer}/\R{st.q08.nlayers} & Qwen3.8-27B & \R{gg.t1.zs} & \R{gg.t1.c1200} & \R{gg.t1.knack} & \R{gg.t1.gain} & \R{gg.t1.ci} & \R{gg.t1.teacher} & \R{gg.t1.r50} & \R{gg.t1.gap} \\
    Tagging & Qwen3.5-2B & \R{st.q2.layer}/\R{st.q2.nlayers} & Qwen3.8-27B & \R{gg.t2.zs} & \textbf{\R{gg.t2.c1200}} & \textbf{\R{gg.t2.knack}} & \R{gg.t2.gain} & \R{gg.t2.ci} & \R{gg.t2.teacher} & \textbf{\R{gg.t2.r50}} & \textbf{\R{gg.t2.gap}} \\
    Tagging & Llama-3.2-1B-Instruct & \R{st.llama1b.layer}/\R{st.llama1b.nlayers} & Qwen3.8-27B & \R{gg.t3.zs} & \R{gg.t3.c1200} & \R{gg.t3.knack} & \textbf{\R{gg.t3.gain}} & \R{gg.t3.ci} & \R{gg.t3.teacher} & \R{gg.t3.r50} & \R{gg.t3.gap} \\
    \midrule
    \multicolumn{12}{@{}l}{\textbf{Panel B: Passage reranking} (\textit{MS MARCO and Mr.TyDi-Arabic, \dcRrVal{} validation queries each, BM25 top-\dcRrNc{} pool})} \\
    \rowcolor{OwnCell}\textbf{Reranking} & \textbf{Qwen3.5-0.8B} & \R{st.q08.layer}/\R{st.q08.nlayers} & Qwen3-Reranker-4B & \R{gg.r1.zs} & \R{gg.r1.c1200} & \R{gg.r1.knack} & \R{gg.r1.gain} & \R{gg.r1.ci} & \R{gg.r1.teacher} & \R{gg.r1.r50} & \textbf{\R{gg.r1.gap}} \\
    Reranking & Qwen3.5-2B & \R{st.q2.layer}/\R{st.q2.nlayers} & Qwen3-Reranker-4B & \R{gg.r2.zs} & \textbf{\R{gg.r2.c1200}} & \textbf{\R{gg.r2.knack}} & \R{gg.r2.gain} & \R{gg.r2.ci} & \R{gg.r2.teacher} & \textbf{\R{gg.r2.r50}} & \R{gg.r2.gap} \\
    Reranking & Llama-3.2-1B-Instruct & \R{st.llama1b.layer}/\R{st.llama1b.nlayers} & Qwen3-Reranker-4B & \R{gg.r3.zs} & \R{gg.r3.c1200} & \R{gg.r3.knack} & \textbf{\R{gg.r3.gain}} & \R{gg.r3.ci} & \R{gg.r3.teacher} & \R{gg.r3.r50} & \R{gg.r3.gap} \\
    \bottomrule
  \end{tabular}
  \caption{\textbf{Cross-family student generality across tagging and passage reranking} (\R{gg.meta.ncells} task-student
  configurations, \R{gg.meta.nunits} streams across \R{gg.meta.ndraws} seeds on \dcDevDocs{}-input streams, higher is
  better). Panel~A reports four-benchmark mean validation score (accuracy on BANKING77 and CLINC150, nDCG@5 on EURLex57K
  and BioDEX) and Panel~B reports two-benchmark mean validation nDCG@\dcRrMetricK{} (MS MARCO and Mr.TyDi-Arabic).
  Columns report zero-shot student score on the external top-\dcK{} shortlist, single-pass \sysname{} on its \ownlist{}
  at input \dcDevCalls{} and stream end, paired end-of-stream gain over zero-shot with run-cluster 95\% bootstrap
  intervals, standalone teacher score on the student's final top-\dcK{} shortlist, final shortlist recall@\dcK{}, and
  percentage of the teacher-minus-zero-shot gap closed. Shaded rows mark the default 0.8B configurations and bold marks
  panel best among trained students.}
  \label{tab:gengrid}
\end{table*}

\section{Passage reranking controls}
\label{app:rerank}
\label{app:rerankdetail}
\paragraph{Five first-stage retrievers and 1-call vs.\ 9-call frontier LLMs.} Every pipeline is scored with
nDCG@\dcRrMetricK{} on the identical test queries and identical \dcRrPassTok{}-token passage strings as \sysname{} (the
scored half on half-split sets, with the \dcRrPassTok{}-token cut lowering absolute scores relative to longer native
cross-encoder contexts). Beyond the lexical BM25 and hybrid BM25 + dense ($k=60$, \citealp{cormack2009rrf}) baselines in
Table~\ref{tab:rrsota}, Table~\ref{tab:rrsota5fs} evaluates three external neural first stages: learned sparse SPLADE++
\citep{formal2022spladepp}, dense BGE (bge-base-en-v1.5, \citealp{xiao2023cpack}, and bge-m3, \citealp{chen2024bgem3}, on
the Arabic and Finnish Mr.\ TyDi splits), and Qwen3-Embedding-0.6B \citep{qwen3embedding2025}, comparing standalone rerankers with the student on identical queries. Supplementary tables S9 to S11 contain the additional first-stage matrices. We use native cross-encoder scoring, pointwise monoT5, sliding windows for RankZephyr and first-token logits for FIRST \citep{nogueira2020monot5,li2025prorank,pradeep2023rankzephyr,gangireddy2024first}. S14 reports the Contriever comparison \citep{izacard2022contriever}.
\begin{table*}[t]
  \centering\scriptsize
  \setlength{\tabcolsep}{2.4pt}
  \resizebox{\textwidth}{!}{\begin{tabular}{@{}l c c ccccc c c@{}}
    \toprule
    & & & \multicolumn{5}{c}{First-stage retriever (mean nDCG@\dcRrMetricK{} over \dcRrRows{} test sets)} & 5-retriever & BM25 q/s \\
    \cmidrule(lr){4-8}
    Reranker & Params & Training & BM25 & BM25 + dense & SPLADE++ & Dense & Qwen3-Emb-0.6B & mean & per GPU \\
    \midrule
    First stage only (no reranker) & \textit{n/a} & \textit{n/a} & \R{rrsota.bm25.none.mean} & \R{rrsota.rrf.none.mean} & \R{rrsota.splade.none.mean} & \R{rrsota.dense.none.mean} & \R{rrsota.qwen3emb06b.none.mean} & \R{rrsota.5fs.none.mean} & \textit{n/a} \\
    \midrule
    \multicolumn{10}{@{}l}{\textit{Zero-shot student \& offline-trained rerankers}} \\
    Zero-shot Qwen3.5-0.8B (1-call, top \dcK{}) & 0.8B & none & \R{rr1s.bm25.zs08b.mean} & \R{rr1s.rrf.zs08b.mean} & \R{rr1s.splade.zs08b.mean} & \R{rr1s.dense.zs08b.mean} & \R{rr1s.qwen3emb06b.zs08b.mean} & \R{rr1s.5fs.zs08b.mean} & \R{rr1s.bm25.zs08b.qps} \\
    Zero-shot Qwen3.5-0.8B (3-window, top \dcRrDepth{}) & 0.8B & none & \R{rrsota.bm25.zs08b.mean} & \R{rrsota.rrf.zs08b.mean} & \R{rrsota.splade.zs08b.mean} & \R{rrsota.dense.zs08b.mean} & \R{rrsota.qwen3emb06b.zs08b.mean} & \R{rrsota.5fs.zs08b.mean} & \textit{not timed} \\
    Qwen3-Reranker-0.6B & 0.6B & offline, labels & \R{rrsota.bm25.qwen3rr06b.mean} & \R{rrsota.rrf.qwen3rr06b.mean} & \R{rrsota.splade.qwen3rr06b.mean} & \R{rrsota.dense.qwen3rr06b.mean} & \R{rrsota.qwen3emb06b.qwen3rr06b.mean} & \R{rrsota.5fs.qwen3rr06b.mean} & \R{usb.rr.qwen3rr06b.qps} \\
    bge-reranker-v2-m3 & 0.6B & offline, labels & \R{rrsota.bm25.bgerr.mean} & \R{rrsota.rrf.bgerr.mean} & \R{rrsota.splade.bgerr.mean} & \R{rrsota.dense.bgerr.mean} & \R{rrsota.qwen3emb06b.bgerr.mean} & \R{rrsota.5fs.bgerr.mean} & \R{usb.rr.bgerr.qps} \\
    mxbai-rerank-large-v2 & 1.5B & offline, RL & \R{rrsota.bm25.mxbailv2.mean} & \R{rrsota.rrf.mxbailv2.mean} & \R{rrsota.splade.mxbailv2.mean} & \R{rrsota.dense.mxbailv2.mean} & \R{rrsota.qwen3emb06b.mxbailv2.mean} & \R{rrsota.5fs.mxbailv2.mean} & \R{usb.rr.mxbailv2.qps} \\
    monoT5-3B & 3B & offline, labels & \R{rrsota.bm25.monot5.mean} & \R{rrsota.rrf.monot5.mean} & \R{rrsota.splade.monot5.mean} & \R{rrsota.dense.monot5.mean} & \R{rrsota.qwen3emb06b.monot5.mean} & \R{rrsota.5fs.monot5.mean} & \R{usb.rr.monot5.qps} \\
    Qwen3-Reranker-4B & 4B & offline, labels & \R{rrsota.bm25.qwen3rr4b.mean} & \R{rrsota.rrf.qwen3rr4b.mean} & \R{rrsota.splade.qwen3rr4b.mean} & \R{rrsota.dense.qwen3rr4b.mean} & \R{rrsota.qwen3emb06b.qwen3rr4b.mean} & \R{rrsota.5fs.qwen3rr4b.mean} & \R{usb.rr.qwen3rr4b.qps} \\
    RankZephyr-7B & 7B & offline, LLM orders & \R{rrsota.bm25.rankzephyr.mean} & \R{rrsota.rrf.rankzephyr.mean} & \R{rrsota.splade.rankzephyr.mean} & \R{rrsota.dense.rankzephyr.mean} & \R{rrsota.qwen3emb06b.rankzephyr.mean} & \R{rrsota.5fs.rankzephyr.mean} & \R{usb.rr.rankzephyr.qps} \\
    FIRST-7B & 7B & offline, LLM orders & \R{rrsota.bm25.first.mean} & \R{rrsota.rrf.first.mean} & \R{rrsota.splade.first.mean} & \R{rrsota.dense.first.mean} & \R{rrsota.qwen3emb06b.first.mean} & \R{rrsota.5fs.first.mean} & \R{usb.rr.first.qps} \\
    Qwen3-Reranker-8B & 8B & offline, labels & \textbf{\R{rrsota.bm25.qwen3rr8b.mean}} & \textbf{\R{rrsota.rrf.qwen3rr8b.mean}} & \textbf{\R{rrsota.splade.qwen3rr8b.mean}} & \textbf{\R{rrsota.dense.qwen3rr8b.mean}} & \textbf{\R{rrsota.qwen3emb06b.qwen3rr8b.mean}} & \textbf{\R{rrsota.5fs.qwen3rr8b.mean}} & \R{usb.rr.qwen3rr8b.qps} \\
    \midrule
    \multicolumn{10}{@{}l}{\textit{Frontier LLMs, 1-call listwise over top \dcK{} (Table~\ref{tab:rrsota} protocol)}} \\
    GLM-5.3-Flash (1-call)$^*$ & \R{fp.glm.total}B/\R{fp.glm.active}B & none & \R{rr1s.bm25.glm.mean} & \R{rr1s.rrf.glm.mean} & \R{rr1s.splade.glm.mean} & \R{rr1s.dense.glm.mean} & \R{rr1s.qwen3emb06b.glm.mean} & \R{rr1s.5fs.glm.mean} & \R{rr1s.bm25.glm.qps} \\
    DeepSeek-V4.1-Flash (1-call)$^*$ & \R{fp.ds.total}B/\R{fp.ds.active} to \R{fp.ds.active.gen}B & none & \R{rr1s.bm25.ds.mean} & \R{rr1s.rrf.ds.mean} & \R{rr1s.splade.ds.mean} & \R{rr1s.dense.ds.mean} & \R{rr1s.qwen3emb06b.ds.mean} & \R{rr1s.5fs.ds.mean} & \R{rr1s.bm25.ds.qps} \\
    Qwen3.8-Flash-Next (1-call)$^*$ & \R{fp.fn.total}B/\R{fp.fn.active}B & none & \R{rr1s.bm25.fn.mean} & \R{rr1s.rrf.fn.mean} & \R{rr1s.splade.fn.mean} & \R{rr1s.dense.fn.mean} & \R{rr1s.qwen3emb06b.fn.mean} & \R{rr1s.5fs.fn.mean} & \R{rr1s.bm25.fn.qps} \\
    Qwen3.8-27B (1-call)$^*$ & \R{fp.t27.total}B & none & \R{rr1s.bm25.t27.mean} & \R{rr1s.rrf.t27.mean} & \R{rr1s.splade.t27.mean} & \R{rr1s.dense.t27.mean} & \R{rr1s.qwen3emb06b.t27.mean} & \R{rr1s.5fs.t27.mean} & \R{rr1s.bm25.t27.qps} \\
    \midrule
    \multicolumn{10}{@{}l}{\textit{Frontier LLMs, 9-call RankGPT sliding window (window \dcRrWin{}, step \dcRrStep{}) over top \dcRrDepth{}}} \\
    GLM-5.3-Flash (9-call)$^*$ & \R{fp.glm.total}B/\R{fp.glm.active}B & none & \R{rrsota.bm25.glm.mean} & \R{rrsota.rrf.glm.mean} & \R{rrsota.splade.glm.mean} & \R{rrsota.dense.glm.mean} & \R{rrsota.qwen3emb06b.glm.mean} & \R{rrsota.5fs.glm.mean} & \R{usb.rr.glm.qps} \\
    DeepSeek-V4.1-Flash (9-call)$^*$ & \R{fp.ds.total}B/\R{fp.ds.active} to \R{fp.ds.active.gen}B & none & \R{rrsota.bm25.ds.mean} & \R{rrsota.rrf.ds.mean} & \R{rrsota.splade.ds.mean} & \R{rrsota.dense.ds.mean} & \R{rrsota.qwen3emb06b.ds.mean} & \R{rrsota.5fs.ds.mean} & \R{usb.rr.ds.qps} \\
    Qwen3.8-Flash-Next (9-call)$^*$ & \R{fp.fn.total}B/\R{fp.fn.active}B & none & \R{rrsota.bm25.fn.mean} & \R{rrsota.rrf.fn.mean} & \R{rrsota.splade.fn.mean} & \R{rrsota.dense.fn.mean} & \R{rrsota.qwen3emb06b.fn.mean} & \R{rrsota.5fs.fn.mean} & \R{usb.rr.fn.qps} \\
    Qwen3.8-27B (9-call)$^*$ & \R{fp.t27.total}B & none & \R{rrsota.bm25.t27.mean} & \R{rrsota.rrf.t27.mean} & \R{rrsota.splade.t27.mean} & \R{rrsota.dense.t27.mean} & \R{rrsota.qwen3emb06b.t27.mean} & \R{rrsota.5fs.t27.mean} & \R{usb.rr.t27.qps} \\
    \midrule
    \multicolumn{10}{@{}l}{\textit{\sysname{} (Qwen3.5-0.8B, 1 pass), shortlisting \dcK{} from each first stage's top $N = \dcRrNc{}$}} \\
    \rowcolor{OwnCell}\ModelKey{SwatchKnack}\textbf{\sysname{} (online, Qwen3-Rr-4B)} & 0.8B & online, 4B & \R{rrq4b.bm25.knack.mean} & \R{rrq4b.rrf.knack.mean} & \R{rrq4b.splade.knack.mean} & \R{rrq4b.dense.knack.mean} & \R{rrq4b.qwen3emb06b.knack.mean} & \R{rrq4b.5fs.knack.mean} & \R{rrq4b.bm25.knack.qps} \\
      \ModelKey{SwatchKnack}\textbf{\sysname{} (online, Qwen3-Rr-8B)} & 0.8B & online, 8B & \R{rrt3.bm25.knack8t.all14} & \R{rrt3.rrf.knack8t.all14} & \multicolumn{3}{c}{\textit{two-retriever check (Tables~\ref{tab:rrsotabm25}, \ref{tab:rrsotarrf})}} & \textit{n/a} & \R{rrq4b.bm25.knack.qps} \\
    \bottomrule
  \end{tabular}}
  \caption{\textbf{Five-retriever passage-reranking summary and 1-call versus 9-call frontier LLM comparison} (mean
  nDCG@\dcRrMetricK{} across all \dcRrRows{} test splits and 5-retriever mean, higher is better, three-seed mean
  for \sysname{}, per-split matrices in Tables~\ref{tab:rrsotabm25} and~\ref{tab:rrsotarrf}, supplement S9 to S12). Offline rerankers score each
  first stage's top \dcRrDepth{}, 1-call frontier LLMs and single-pass zero-shot 0.8B read the top \dcK{}, 9-call RankGPT
  slides a \dcRrWin{}-passage window across top \dcRrDepth{}, and \sysname{} (Qwen3-Reranker-4B teacher, shaded, plus the
  two-retriever Qwen3-Reranker-8B check of Tables~\ref{tab:rrsotabm25} and~\ref{tab:rrsotarrf}) shortlists \dcK{} from top $N = \dcRrNc{}$ (direct
  top-\dcK{} averages \R{rrq4b.bm25.fstop50.mean} on BM25, \R{rrq4b.rrf.fstop50.mean} on hybrid,
  \R{rrq4b.splade.fstop50.mean} on SPLADE++, \R{rrq4b.dense.fstop50.mean} on Dense, and
  \R{rrq4b.qwen3emb06b.fstop50.mean} on Qwen3-Embedding-0.6B, 5-retriever mean \R{rrq4b.5fs.fstop50.mean}). The rightmost
  column reports end-to-end BM25 queries/s per H100 GPU (higher is better), and bold marks the highest score per
  retriever and 5-retriever mean column. $^*$Seeded sample of up to \R{rrsota.cap.maxq} test queries per split.}
  \label{tab:rrsota5fs}
\end{table*}
\begin{figure}[t]
  \centering
{\tiny
  \tikz[baseline=-0.5ex]\node[sharedstar, inner sep=0.85pt] {};\,\textbf{\sysname{} (Qwen3.5-0.8B)}\hspace{4.5pt}%
  \tikz[baseline=-0.5ex]\fill[SwatchBigDark] (-0.8mm,-0.8mm) rectangle (0.8mm,0.8mm);\,Frontier LLMs (1-call)\hspace{4.5pt}%
  \tikz[baseline=-0.5ex]\fill[SwatchQwen] (0,0) circle (0.8mm);\,Offline rerankers\\[1.5pt]
  \tikz[baseline=-0.5ex]\draw[SwatchQwen, fill=white, semithick] (0,0) circle (0.8mm);\,Zero-shot 0.8B\hspace{4.5pt}%
  \tikz[baseline=-0.5ex]\draw[SwatchQwen, fill=white, semithick] (-0.8mm,-0.65mm) -- (0.8mm,-0.65mm) -- (0,0.85mm) -- cycle;\,Distilled 0.6B\hspace{4.5pt}%
  \tikz[baseline=-0.5ex]\node[diamond, fill=SubtleInk, inner sep=0.8pt] {};\,4B teacher, 8B\hspace{4.5pt}%
  \tikz[baseline=-0.4ex]\draw[SwatchKnackDark, densely dashed, semithick] (0,0) -- (3.2mm,0);\,Pareto frontier\par
}\vspace{2pt}
\begin{tikzpicture}
  \begin{axis}[xmode=log, knackaxis, scale only axis, width=60mm, height=30mm,
      xmin=0.08, xmax=48, ymin=0.470, ymax=0.675,
      xtick={0.1,0.5,2,10,30}, xticklabels={0.1,0.5,2,10,30}, xminorticks=false,
      ytick={0.50,0.55,0.60,0.65}, yticklabels={.50,.55,.60,.65},
      axis lines*=left, axis line style={black!65, line width=0.5pt}, tick style={black!55, thin},
      ymajorgrids=true, xmajorgrids=false, grid style={black!10, thin},
      title style={font=\scriptsize, anchor=south west, at={(0,1.03)}, inner sep=0pt},
      xlabel style={yshift=1pt}, ylabel style={yshift=-2pt}, clip=false,
      xlabel={Model-only throughput (queries/s per GPU, log) $\rightarrow$},
      ylabel={Mean nDCG@\dcRrMetricK{} $\uparrow$},
      title={\textbf{Hybrid BM25 + dense} (RRF)}]
    \fill[black!4] (rel axis cs:0,0) rectangle (axis cs:\Rx{rrt3.spd.knack.mod_qps.x},\Rx{rrt3.rrf.knack.all14.x});
    \node[font=\tiny\itshape, text=RefLine, anchor=south west, inner sep=1pt, xshift=1.5mm, yshift=1.2mm]
      at (rel axis cs:0,0) {\R{rrt3.pareto.dom_n}/\R{rrt3.pareto.comp_n} rerankers dominated};
    \draw[RefLine, densely dashed, thin]
      ({rel axis cs:0,0}|-{axis cs:1,\Rx{rrt3.rrf.none.all14.x}}) --
      ({rel axis cs:1,0}|-{axis cs:1,\Rx{rrt3.rrf.none.all14.x}});
    \node[font=\tiny, text=RefLine, anchor=north west, inner sep=1pt, xshift=1.2mm, yshift=-0.4mm]
      at ({rel axis cs:0,0}|-{axis cs:1,\Rx{rrt3.rrf.none.all14.x}})
      {BM25 + dense only (\R{rrt3.rrf.none.all14})};
    \addplot[SwatchKnackDark, densely dashed, semithick] coordinates {
      (\Rx{rrt3.spd.qwen3rr8b.mod_qps.x},\Rx{rrt3.rrf.qwen3rr8b.all14.x})
      (\Rx{rrt3.spd.qwen3rr4b.mod_qps.x},\Rx{rrt3.rrf.qwen3rr4b.all14.x})
      (\Rx{rrt3.spd.knack.mod_qps.x},\Rx{rrt3.rrf.knack.all14.x})};
    \draw[-{Stealth[length=1.6mm,width=1.2mm]}, SwatchKnack, semithick, densely dotted, shorten >=3.0pt, shorten <=2.2pt]
      (axis cs:\Rx{rrt3.spd.zs08b.mod_qps.x},\Rx{rrt3.rrf.zs08b.all14.x}) --
      (axis cs:\Rx{rrt3.spd.knack.mod_qps.x},\Rx{rrt3.rrf.knack.all14.x});
    \node[font=\tiny, text=SwatchKnackDark, align=right, anchor=east, inner sep=1pt, xshift=-1.2mm, yshift=-10.30mm]
      at (axis cs:\Rx{rrt3.spd.knack.mod_qps.x},\Rx{rrt3.rrf.knack.all14.x})
      {\textbf{\R{rrq4b.rrf.d.zeroshot08b_1s}}\\[-1.5pt]vs.\ zero-shot};
    \addplot[only marks, mark=square*, mark size=1.6pt, color=SwatchBigDark] coordinates {
      (\Rx{rrt3.spd.t27_1s.mod_qps.x},\Rx{rrt3.rrf.t27_1s.all14.x})
      (\Rx{rrt3.spd.ds_1s.mod_qps.x},\Rx{rrt3.rrf.ds_1s.all14.x})
      (\Rx{rrt3.spd.glm_1s.mod_qps.x},\Rx{rrt3.rrf.glm_1s.all14.x})
      (\Rx{rrt3.spd.fn_1s.mod_qps.x},\Rx{rrt3.rrf.fn_1s.all14.x})};
    \addplot[only marks, mark=*, mark size=1.55pt, color=SwatchQwen] coordinates {
      (\Rx{rrt3.spd.rankzephyr.mod_qps.x},\Rx{rrt3.rrf.rankzephyr.all14.x})
      (\Rx{rrt3.spd.first.mod_qps.x},\Rx{rrt3.rrf.first.all14.x})
      (\Rx{rrt3.spd.monot5.mod_qps.x},\Rx{rrt3.rrf.monot5.all14.x})
      (\Rx{rrt3.spd.mxbailv2.mod_qps.x},\Rx{rrt3.rrf.mxbailv2.all14.x})
      (\Rx{rrt3.spd.qwen3rr06b.mod_qps.x},\Rx{rrt3.rrf.qwen3rr06b.all14.x})
      (\Rx{rrt3.spd.bgerr.mod_qps.x},\Rx{rrt3.rrf.bgerr.all14.x})};
    \addplot[only marks, mark=triangle*, mark size=1.9pt, draw=SwatchQwen, fill=white, line width=0.6pt] coordinates {
      (\Rx{rrt3.spd.bgerr_ft.mod_qps.x},\Rx{rrt3.rrf.bgerr_ft.all14.x})
      (\Rx{rrt3.spd.qwen3rr06b_ft.mod_qps.x},\Rx{rrt3.rrf.qwen3rr06b_ft.all14.x})};
    \addplot[only marks, mark=o, mark size=1.65pt, draw=SwatchQwen, fill=white, line width=0.6pt] coordinates {
      (\Rx{rrt3.spd.zs08b.mod_qps.x},\Rx{rrt3.rrf.zs08b.all14.x})};
    \addplot[only marks, mark=diamond*, mark size=1.9pt, color=SubtleInk] coordinates {
      (\Rx{rrt3.spd.qwen3rr8b.mod_qps.x},\Rx{rrt3.rrf.qwen3rr8b.all14.x})
      (\Rx{rrt3.spd.qwen3rr4b.mod_qps.x},\Rx{rrt3.rrf.qwen3rr4b.all14.x})};
    \node[circle, fill=OwnCell, minimum size=4.2mm, inner sep=0pt]
      at (axis cs:\Rx{rrt3.spd.knack.mod_qps.x},\Rx{rrt3.rrf.knack.all14.x}) {};
    \node[sharedstar, inner sep=1.4pt]
      at (axis cs:\Rx{rrt3.spd.knack.mod_qps.x},\Rx{rrt3.rrf.knack.all14.x}) {};
    \node[font=\scriptsize\bfseries, text=SwatchKnackDark, anchor=south, inner sep=1pt, xshift=0.00mm, yshift=2.45mm]
      at (axis cs:\Rx{rrt3.spd.knack.mod_qps.x},\Rx{rrt3.rrf.knack.all14.x}) {\sysname{}};
    \node[font=\tiny, text=SubtleInk, anchor=east, inner sep=1pt, xshift=-1.00mm, yshift=0.00mm]
      at (axis cs:\Rx{rrt3.spd.qwen3rr8b.mod_qps.x},\Rx{rrt3.rrf.qwen3rr8b.all14.x}) {Q3-Rr-8B};
    \node[font=\tiny, text=SubtleInk, anchor=south, inner sep=1pt, xshift=0.55mm, yshift=0.95mm]
      at (axis cs:\Rx{rrt3.spd.qwen3rr4b.mod_qps.x},\Rx{rrt3.rrf.qwen3rr4b.all14.x}) {4B teacher};
    \node[font=\tiny, text=SwatchBigDark, anchor=west, inner sep=1pt, xshift=1.00mm, yshift=0.00mm]
      at (axis cs:\Rx{rrt3.spd.t27_1s.mod_qps.x},\Rx{rrt3.rrf.t27_1s.all14.x}) {27B};
    \node[font=\tiny, text=SwatchBigDark, anchor=east, inner sep=1pt, xshift=-1.00mm, yshift=0.00mm]
      at (axis cs:\Rx{rrt3.spd.glm_1s.mod_qps.x},\Rx{rrt3.rrf.glm_1s.all14.x}) {GLM};
    \node[font=\tiny, text=SwatchBigDark, anchor=west, inner sep=1pt, xshift=1.00mm, yshift=0.00mm]
      at (axis cs:\Rx{rrt3.spd.fn_1s.mod_qps.x},\Rx{rrt3.rrf.fn_1s.all14.x}) {Flash-Next};
    \node[font=\tiny, text=SwatchBigDark, anchor=west, inner sep=1pt, xshift=1.00mm, yshift=0.00mm]
      at (axis cs:\Rx{rrt3.spd.ds_1s.mod_qps.x},\Rx{rrt3.rrf.ds_1s.all14.x}) {DeepSeek};
    \node[font=\tiny, text=SwatchQwen, align=left, anchor=north west, inner sep=0.8pt, xshift=-4.80mm, yshift=-1.00mm]
      at (axis cs:\Rx{rrt3.spd.rankzephyr.mod_qps.x},\Rx{rrt3.rrf.rankzephyr.all14.x}) {RankZephyr-\\[-1.6pt]7B};
    \node[font=\tiny, text=SwatchQwen, anchor=north, inner sep=1pt, xshift=0.00mm, yshift=-1.00mm]
      at (axis cs:\Rx{rrt3.spd.first.mod_qps.x},\Rx{rrt3.rrf.first.all14.x}) {FIRST-7B};
    \node[font=\tiny, text=SwatchQwen, anchor=east, inner sep=1pt, xshift=-1.00mm, yshift=0.00mm]
      at (axis cs:\Rx{rrt3.spd.monot5.mod_qps.x},\Rx{rrt3.rrf.monot5.all14.x}) {monoT5-3B};
    \node[font=\tiny, text=SwatchQwen, anchor=north east, inner sep=1pt, xshift=-0.50mm, yshift=-0.95mm]
      at (axis cs:\Rx{rrt3.spd.mxbailv2.mod_qps.x},\Rx{rrt3.rrf.mxbailv2.all14.x}) {mxbai-1.5B};
    \node[font=\tiny, text=SwatchQwen, anchor=north, inner sep=1pt, xshift=-0.40mm, yshift=-1.00mm]
      at (axis cs:\Rx{rrt3.spd.qwen3rr06b.mod_qps.x},\Rx{rrt3.rrf.qwen3rr06b.all14.x}) {Q3-0.6B};
    \node[font=\tiny, text=SwatchQwen, anchor=north, inner sep=1pt, xshift=0.30mm, yshift=-1.00mm]
      at (axis cs:\Rx{rrt3.spd.bgerr.mod_qps.x},\Rx{rrt3.rrf.bgerr.all14.x}) {BGE-0.6B};
    \draw[SwatchQwen, thin]
      ([yshift=0.85mm]axis cs:\Rx{rrt3.spd.qwen3rr06b_ft.mod_qps.x},\Rx{rrt3.rrf.qwen3rr06b_ft.all14.x}) --
      ([xshift=-0.20mm, yshift=2.85mm]axis cs:\Rx{rrt3.spd.qwen3rr06b_ft.mod_qps.x},\Rx{rrt3.rrf.qwen3rr06b_ft.all14.x});
    \node[font=\tiny, text=SwatchQwen, align=center, anchor=south, inner sep=0.8pt, xshift=-0.20mm, yshift=2.85mm]
      at (axis cs:\Rx{rrt3.spd.qwen3rr06b_ft.mod_qps.x},\Rx{rrt3.rrf.qwen3rr06b_ft.all14.x}) {Q3-0.6B\\[-1.6pt](dist.)};
    \draw[SwatchQwen, thin]
      ([yshift=0.85mm]axis cs:\Rx{rrt3.spd.bgerr_ft.mod_qps.x},\Rx{rrt3.rrf.bgerr_ft.all14.x}) --
      ([xshift=-0.65mm, yshift=2.85mm]axis cs:\Rx{rrt3.spd.bgerr_ft.mod_qps.x},\Rx{rrt3.rrf.bgerr_ft.all14.x});
    \node[font=\tiny, text=SwatchQwen, align=center, anchor=south, inner sep=0.8pt, xshift=-0.65mm, yshift=2.85mm]
      at (axis cs:\Rx{rrt3.spd.bgerr_ft.mod_qps.x},\Rx{rrt3.rrf.bgerr_ft.all14.x}) {BGE-0.6B\\[-1.6pt](dist.)};
    \node[font=\tiny, text=SwatchQwen, anchor=east, inner sep=1pt, xshift=-1.00mm, yshift=0.00mm]
      at (axis cs:\Rx{rrt3.spd.zs08b.mod_qps.x},\Rx{rrt3.rrf.zs08b.all14.x}) {Zero-shot 0.8B};
  \end{axis}
\end{tikzpicture}
  \caption{\textbf{Hybrid BM25 + dense (RRF) speed-accuracy frontier} across all \dcRrRows{} reranking splits in PyTorch (companion to lexical BM25 in Figure~\ref{fig:rrpareto}, Table~\ref{tab:rrsota}).
  At Table~\ref{tab:rrsota} depths, only \sysname{}, its 4B teacher, and Qwen3-Reranker-8B form the Pareto frontier, where \sysname{} matches or exceeds \R{rrt3.pareto.dom_n} of \R{rrt3.pareto.comp_n} competing rerankers (shaded) at higher throughput and lifts zero-shot 0.8B by \R{rrq4b.rrf.d.zeroshot08b_1s} at matched speed.}
  \label{fig:rrpareto_rrf}
\end{figure}
\begin{table*}[t]
  \centering\scriptsize
  \setlength{\tabcolsep}{2.2pt}
  \resizebox{\textwidth}{!}{\begin{tabular}{@{}l cccccccccccccccc@{}}
    \toprule
    Set & No reranker & ZS-0.8B & Q3-Rr-0.6B & bge-rr & mxbai-rr & monoT5-3B & Q3-Rr-4B & RankZephyr & FIRST & Q3-Rr-8B & GLM & DeepSeek & Flash-Next & 27B & \sysname{} (4B) & \sysname{} (8B) \\
    \midrule
    MS MARCO DL19$^\dagger$ & \R{rrsota.bm25.none.msmarco_dl19} & \R{rr1s.bm25.zs08b.msmarco_dl19} & \R{rrsota.bm25.qwen3rr06b.msmarco_dl19} & \R{rrsota.bm25.bgerr.msmarco_dl19} & \R{rrsota.bm25.mxbailv2.msmarco_dl19} & \R{rrsota.bm25.monot5.msmarco_dl19} & \R{rrsota.bm25.qwen3rr4b.msmarco_dl19} & \R{rrsota.bm25.rankzephyr.msmarco_dl19} & \R{rrsota.bm25.first.msmarco_dl19} & \R{rrsota.bm25.qwen3rr8b.msmarco_dl19} & \R{rr1s.bm25.glm.msmarco_dl19} & \R{rr1s.bm25.ds.msmarco_dl19} & \R{rr1s.bm25.fn.msmarco_dl19} & \R{rr1s.bm25.t27.msmarco_dl19} & \R{rrq4b.bm25.knack.msmarco_dl19} & \R{rrt3.bm25.knack8t.msmarco_dl19} \\
    MS MARCO DL20$^\dagger$ & \R{rrsota.bm25.none.msmarco_dl20} & \R{rr1s.bm25.zs08b.msmarco_dl20} & \R{rrsota.bm25.qwen3rr06b.msmarco_dl20} & \R{rrsota.bm25.bgerr.msmarco_dl20} & \R{rrsota.bm25.mxbailv2.msmarco_dl20} & \R{rrsota.bm25.monot5.msmarco_dl20} & \R{rrsota.bm25.qwen3rr4b.msmarco_dl20} & \R{rrsota.bm25.rankzephyr.msmarco_dl20} & \R{rrsota.bm25.first.msmarco_dl20} & \R{rrsota.bm25.qwen3rr8b.msmarco_dl20} & \R{rr1s.bm25.glm.msmarco_dl20} & \R{rr1s.bm25.ds.msmarco_dl20} & \R{rr1s.bm25.fn.msmarco_dl20} & \R{rr1s.bm25.t27.msmarco_dl20} & \R{rrq4b.bm25.knack.msmarco_dl20} & \R{rrt3.bm25.knack8t.msmarco_dl20} \\
    MS MARCO dev$^\dagger$ & \R{rrsota.bm25.none.msmarco_dev} & \R{rr1s.bm25.zs08b.msmarco_dev} & \R{rrsota.bm25.qwen3rr06b.msmarco_dev} & \R{rrsota.bm25.bgerr.msmarco_dev} & \R{rrsota.bm25.mxbailv2.msmarco_dev} & \R{rrsota.bm25.monot5.msmarco_dev} & \R{rrsota.bm25.qwen3rr4b.msmarco_dev} & \R{rrsota.bm25.rankzephyr.msmarco_dev} & \R{rrsota.bm25.first.msmarco_dev} & \R{rrsota.bm25.qwen3rr8b.msmarco_dev} & \R{rr1s.bm25.glm.msmarco_dev} & \R{rr1s.bm25.ds.msmarco_dev} & \R{rr1s.bm25.fn.msmarco_dev} & \R{rr1s.bm25.t27.msmarco_dev} & \R{rrq4b.bm25.knack.msmarco_dev} & \R{rrt3.bm25.knack8t.msmarco_dev} \\
    FiQA & \R{rrsota.bm25.none.fiqa} & \R{rr1s.bm25.zs08b.fiqa} & \R{rrsota.bm25.qwen3rr06b.fiqa} & \R{rrsota.bm25.bgerr.fiqa} & \R{rrsota.bm25.mxbailv2.fiqa} & \R{rrsota.bm25.monot5.fiqa} & \R{rrsota.bm25.qwen3rr4b.fiqa} & \R{rrsota.bm25.rankzephyr.fiqa} & \R{rrsota.bm25.first.fiqa} & \R{rrsota.bm25.qwen3rr8b.fiqa} & \R{rr1s.bm25.glm.fiqa} & \R{rr1s.bm25.ds.fiqa} & \R{rr1s.bm25.fn.fiqa} & \R{rr1s.bm25.t27.fiqa} & \R{rrq4b.bm25.knack.fiqa} & \R{rrt3.bm25.knack8t.fiqa} \\
    NFCorpus & \R{rrsota.bm25.none.nfcorpus} & \R{rr1s.bm25.zs08b.nfcorpus} & \R{rrsota.bm25.qwen3rr06b.nfcorpus} & \R{rrsota.bm25.bgerr.nfcorpus} & \R{rrsota.bm25.mxbailv2.nfcorpus} & \R{rrsota.bm25.monot5.nfcorpus} & \R{rrsota.bm25.qwen3rr4b.nfcorpus} & \R{rrsota.bm25.rankzephyr.nfcorpus} & \R{rrsota.bm25.first.nfcorpus} & \R{rrsota.bm25.qwen3rr8b.nfcorpus} & \R{rr1s.bm25.glm.nfcorpus} & \R{rr1s.bm25.ds.nfcorpus} & \R{rr1s.bm25.fn.nfcorpus} & \R{rr1s.bm25.t27.nfcorpus} & \R{rrq4b.bm25.knack.nfcorpus} & \R{rrt3.bm25.knack8t.nfcorpus} \\
    SciFact & \R{rrsota.bm25.none.scifact} & \R{rr1s.bm25.zs08b.scifact} & \R{rrsota.bm25.qwen3rr06b.scifact} & \R{rrsota.bm25.bgerr.scifact} & \R{rrsota.bm25.mxbailv2.scifact} & \R{rrsota.bm25.monot5.scifact} & \R{rrsota.bm25.qwen3rr4b.scifact} & \R{rrsota.bm25.rankzephyr.scifact} & \R{rrsota.bm25.first.scifact} & \R{rrsota.bm25.qwen3rr8b.scifact} & \R{rr1s.bm25.glm.scifact} & \R{rr1s.bm25.ds.scifact} & \R{rr1s.bm25.fn.scifact} & \R{rr1s.bm25.t27.scifact} & \R{rrq4b.bm25.knack.scifact} & \R{rrt3.bm25.knack8t.scifact} \\
    HotpotQA$^\dagger$ & \R{rrsota.bm25.none.hotpotqa} & \R{rr1s.bm25.zs08b.hotpotqa} & \R{rrsota.bm25.qwen3rr06b.hotpotqa} & \R{rrsota.bm25.bgerr.hotpotqa} & \R{rrsota.bm25.mxbailv2.hotpotqa} & \R{rrsota.bm25.monot5.hotpotqa} & \R{rrsota.bm25.qwen3rr4b.hotpotqa} & \R{rrsota.bm25.rankzephyr.hotpotqa} & \R{rrsota.bm25.first.hotpotqa} & \R{rrsota.bm25.qwen3rr8b.hotpotqa} & \R{rr1s.bm25.glm.hotpotqa} & \R{rr1s.bm25.ds.hotpotqa} & \R{rr1s.bm25.fn.hotpotqa} & \R{rr1s.bm25.t27.hotpotqa} & \R{rrq4b.bm25.knack.hotpotqa} & \R{rrt3.bm25.knack8t.hotpotqa} \\
    NQ$^\dagger$ & \R{rrsota.bm25.none.nq} & \R{rr1s.bm25.zs08b.nq} & \R{rrsota.bm25.qwen3rr06b.nq} & \R{rrsota.bm25.bgerr.nq} & \R{rrsota.bm25.mxbailv2.nq} & \R{rrsota.bm25.monot5.nq} & \R{rrsota.bm25.qwen3rr4b.nq} & \R{rrsota.bm25.rankzephyr.nq} & \R{rrsota.bm25.first.nq} & \R{rrsota.bm25.qwen3rr8b.nq} & \R{rr1s.bm25.glm.nq} & \R{rr1s.bm25.ds.nq} & \R{rr1s.bm25.fn.nq} & \R{rr1s.bm25.t27.nq} & \R{rrq4b.bm25.knack.nq} & \R{rrt3.bm25.knack8t.nq} \\
    SCIDOCS$^\S$ & \R{rrsota.bm25.none.scidocs} & \R{rr1s.bm25.zs08b.scidocs} & \R{rrsota.bm25.qwen3rr06b.scidocs} & \R{rrsota.bm25.bgerr.scidocs} & \R{rrsota.bm25.mxbailv2.scidocs} & \R{rrsota.bm25.monot5.scidocs} & \R{rrsota.bm25.qwen3rr4b.scidocs} & \R{rrsota.bm25.rankzephyr.scidocs} & \R{rrsota.bm25.first.scidocs} & \R{rrsota.bm25.qwen3rr8b.scidocs} & \R{rr1s.bm25.glm.scidocs} & \R{rr1s.bm25.ds.scidocs} & \R{rr1s.bm25.fn.scidocs} & \R{rr1s.bm25.t27.scidocs} & \R{rrq4b.bm25.knack.scidocs} & \R{rrt3.bm25.knack8t.scidocs} \\
    ArguAna$^\S$ & \R{rrsota.bm25.none.arguana} & \R{rr1s.bm25.zs08b.arguana} & \R{rrsota.bm25.qwen3rr06b.arguana} & \R{rrsota.bm25.bgerr.arguana} & \R{rrsota.bm25.mxbailv2.arguana} & \R{rrsota.bm25.monot5.arguana} & \R{rrsota.bm25.qwen3rr4b.arguana} & \R{rrsota.bm25.rankzephyr.arguana} & \R{rrsota.bm25.first.arguana} & \R{rrsota.bm25.qwen3rr8b.arguana} & \R{rr1s.bm25.glm.arguana} & \R{rr1s.bm25.ds.arguana} & \R{rr1s.bm25.fn.arguana} & \R{rr1s.bm25.t27.arguana} & \R{rrq4b.bm25.knack.arguana} & \R{rrt3.bm25.knack8t.arguana} \\
    FEVER & \R{rrsota.bm25.none.fever} & \R{rr1s.bm25.zs08b.fever} & \R{rrsota.bm25.qwen3rr06b.fever} & \R{rrsota.bm25.bgerr.fever} & \R{rrsota.bm25.mxbailv2.fever} & \R{rrsota.bm25.monot5.fever} & \R{rrsota.bm25.qwen3rr4b.fever} & \R{rrsota.bm25.rankzephyr.fever} & \R{rrsota.bm25.first.fever} & \R{rrsota.bm25.qwen3rr8b.fever} & \R{rr1s.bm25.glm.fever} & \R{rr1s.bm25.ds.fever} & \R{rr1s.bm25.fn.fever} & \R{rr1s.bm25.t27.fever} & \R{rrq4b.bm25.knack.fever} & \R{rrt3.bm25.knack8t.fever} \\
    Mr.TyDi-ar$^\dagger$ & \R{rrsota.bm25.none.mrtydi_ar} & \R{rr1s.bm25.zs08b.mrtydi_ar} & \R{rrsota.bm25.qwen3rr06b.mrtydi_ar} & \R{rrsota.bm25.bgerr.mrtydi_ar} & \R{rrsota.bm25.mxbailv2.mrtydi_ar} & \R{rrsota.bm25.monot5.mrtydi_ar} & \R{rrsota.bm25.qwen3rr4b.mrtydi_ar} & \R{rrsota.bm25.rankzephyr.mrtydi_ar} & \R{rrsota.bm25.first.mrtydi_ar} & \R{rrsota.bm25.qwen3rr8b.mrtydi_ar} & \R{rr1s.bm25.glm.mrtydi_ar} & \R{rr1s.bm25.ds.mrtydi_ar} & \R{rr1s.bm25.fn.mrtydi_ar} & \R{rr1s.bm25.t27.mrtydi_ar} & \R{rrq4b.bm25.knack.mrtydi_ar} & \R{rrt3.bm25.knack8t.mrtydi_ar} \\
    Mr.TyDi-fi$^\dagger$ & \R{rrsota.bm25.none.mrtydi_fi} & \R{rr1s.bm25.zs08b.mrtydi_fi} & \R{rrsota.bm25.qwen3rr06b.mrtydi_fi} & \R{rrsota.bm25.bgerr.mrtydi_fi} & \R{rrsota.bm25.mxbailv2.mrtydi_fi} & \R{rrsota.bm25.monot5.mrtydi_fi} & \R{rrsota.bm25.qwen3rr4b.mrtydi_fi} & \R{rrsota.bm25.rankzephyr.mrtydi_fi} & \R{rrsota.bm25.first.mrtydi_fi} & \R{rrsota.bm25.qwen3rr8b.mrtydi_fi} & \R{rr1s.bm25.glm.mrtydi_fi} & \R{rr1s.bm25.ds.mrtydi_fi} & \R{rr1s.bm25.fn.mrtydi_fi} & \R{rr1s.bm25.t27.mrtydi_fi} & \R{rrq4b.bm25.knack.mrtydi_fi} & \R{rrt3.bm25.knack8t.mrtydi_fi} \\
    LoTTE-science$^\S$ & \R{rrsota.bm25.none.lotte_science} & \R{rr1s.bm25.zs08b.lotte_science} & \R{rrsota.bm25.qwen3rr06b.lotte_science} & \R{rrsota.bm25.bgerr.lotte_science} & \R{rrsota.bm25.mxbailv2.lotte_science} & \R{rrsota.bm25.monot5.lotte_science} & \R{rrsota.bm25.qwen3rr4b.lotte_science} & \R{rrsota.bm25.rankzephyr.lotte_science} & \R{rrsota.bm25.first.lotte_science} & \R{rrsota.bm25.qwen3rr8b.lotte_science} & \R{rr1s.bm25.glm.lotte_science} & \R{rr1s.bm25.ds.lotte_science} & \R{rr1s.bm25.fn.lotte_science} & \R{rr1s.bm25.t27.lotte_science} & \R{rrq4b.bm25.knack.lotte_science} & \R{rrt3.bm25.knack8t.lotte_science} \\
    \midrule
    All \dcRrRows{} mean & \R{rrt3.bm25.none.all14} & \R{rrt3.bm25.zs08b.all14} & \R{rrt3.bm25.qwen3rr06b.all14} & \R{rrt3.bm25.bgerr.all14} & \R{rrt3.bm25.mxbailv2.all14} & \R{rrt3.bm25.monot5.all14} & \R{rrt3.bm25.qwen3rr4b.all14} & \R{rrt3.bm25.rankzephyr.all14} & \R{rrt3.bm25.first.all14} & \textbf{\R{rrt3.bm25.qwen3rr8b.all14}} & \R{rrt3.bm25.glm_1s.all14} & \R{rrt3.bm25.ds_1s.all14} & \R{rrt3.bm25.fn_1s.all14} & \R{rrt3.bm25.t27_1s.all14} & \R{rrt3.bm25.knack.all14} & \R{rrt3.bm25.knack8t.all14} \\
    \R{rrt3.n_ood} OOD mean & \R{rrt3.bm25.none.ood7} & \R{rrt3.bm25.zs08b.ood7} & \R{rrt3.bm25.qwen3rr06b.ood7} & \R{rrt3.bm25.bgerr.ood7} & \R{rrt3.bm25.mxbailv2.ood7} & \R{rrt3.bm25.monot5.ood7} & \R{rrt3.bm25.qwen3rr4b.ood7} & \R{rrt3.bm25.rankzephyr.ood7} & \R{rrt3.bm25.first.ood7} & \textbf{\R{rrt3.bm25.qwen3rr8b.ood7}} & \R{rrt3.bm25.glm_1s.ood7} & \R{rrt3.bm25.ds_1s.ood7} & \R{rrt3.bm25.fn_1s.ood7} & \R{rrt3.bm25.t27_1s.ood7} & \R{rrt3.bm25.knack.ood7} & \R{rrt3.bm25.knack8t.ood7} \\
    \R{rrt3.n_full} full mean & \R{rrt3.bm25.none.full11} & \R{rrt3.bm25.zs08b.full11} & \R{rrt3.bm25.qwen3rr06b.full11} & \R{rrt3.bm25.bgerr.full11} & \R{rrt3.bm25.mxbailv2.full11} & \R{rrt3.bm25.monot5.full11} & \R{rrt3.bm25.qwen3rr4b.full11} & \R{rrt3.bm25.rankzephyr.full11} & \R{rrt3.bm25.first.full11} & \textbf{\R{rrt3.bm25.qwen3rr8b.full11}} & \R{rrt3.bm25.glm_1s.full11} & \R{rrt3.bm25.ds_1s.full11} & \R{rrt3.bm25.fn_1s.full11} & \R{rrt3.bm25.t27_1s.full11} & \R{rrt3.bm25.knack.full11} & \R{rrt3.bm25.knack8t.full11} \\
    \bottomrule
  \end{tabular}}
  \caption{\textbf{Per-benchmark nDCG@\dcRrMetricK{} on the lexical BM25 first stage} across all \dcRrRows{} test splits (higher is better, expanding Table~\ref{tab:rrsota}). Offline rerankers score top \dcRrDepth{}, ZS-0.8B and frontier LLMs (seeded sample up to \R{rrsota.cap.maxq} queries/split) read top \dcK{} in one pass or call (9-call deltas in supplement S12), and \sysname{} (Qwen3-Reranker-4B or 8B teacher, three-seed mean) shortlists \dcK{} from top $N = \dcRrNc{}$ (\R{rrq4b.bm25.fstop50.mean} and \R{rrt3.bm25.knack8t.fstop50.all14} on direct top \dcK{}). Bold marks the highest mean in each summary row. $^\dagger$In Qwen3-Reranker offline training mix (excluded from \R{rrt3.n_ood} OOD). $^\S$Half-split test stream, scored on the disjoint half (excluded from \R{rrt3.n_full} full).}
  \label{tab:rrsotabm25}
\end{table*}
\begin{table*}[t]
  \centering\scriptsize
  \setlength{\tabcolsep}{2.2pt}
  \resizebox{\textwidth}{!}{\begin{tabular}{@{}l cccccccccccccccc@{}}
    \toprule
    Set & No reranker & ZS-0.8B & Q3-Rr-0.6B & bge-rr & mxbai-rr & monoT5-3B & Q3-Rr-4B & RankZephyr & FIRST & Q3-Rr-8B & GLM & DeepSeek & Flash-Next & 27B & \sysname{} (4B) & \sysname{} (8B) \\
    \midrule
    MS MARCO DL19$^\dagger$ & \R{rrsota.rrf.none.msmarco_dl19} & \R{rr1s.rrf.zs08b.msmarco_dl19} & \R{rrsota.rrf.qwen3rr06b.msmarco_dl19} & \R{rrsota.rrf.bgerr.msmarco_dl19} & \R{rrsota.rrf.mxbailv2.msmarco_dl19} & \R{rrsota.rrf.monot5.msmarco_dl19} & \R{rrsota.rrf.qwen3rr4b.msmarco_dl19} & \R{rrsota.rrf.rankzephyr.msmarco_dl19} & \R{rrsota.rrf.first.msmarco_dl19} & \R{rrsota.rrf.qwen3rr8b.msmarco_dl19} & \R{rr1s.rrf.glm.msmarco_dl19} & \R{rr1s.rrf.ds.msmarco_dl19} & \R{rr1s.rrf.fn.msmarco_dl19} & \R{rr1s.rrf.t27.msmarco_dl19} & \R{rrq4b.rrf.knack.msmarco_dl19} & \R{rrt3.rrf.knack8t.msmarco_dl19} \\
    MS MARCO DL20$^\dagger$ & \R{rrsota.rrf.none.msmarco_dl20} & \R{rr1s.rrf.zs08b.msmarco_dl20} & \R{rrsota.rrf.qwen3rr06b.msmarco_dl20} & \R{rrsota.rrf.bgerr.msmarco_dl20} & \R{rrsota.rrf.mxbailv2.msmarco_dl20} & \R{rrsota.rrf.monot5.msmarco_dl20} & \R{rrsota.rrf.qwen3rr4b.msmarco_dl20} & \R{rrsota.rrf.rankzephyr.msmarco_dl20} & \R{rrsota.rrf.first.msmarco_dl20} & \R{rrsota.rrf.qwen3rr8b.msmarco_dl20} & \R{rr1s.rrf.glm.msmarco_dl20} & \R{rr1s.rrf.ds.msmarco_dl20} & \R{rr1s.rrf.fn.msmarco_dl20} & \R{rr1s.rrf.t27.msmarco_dl20} & \R{rrq4b.rrf.knack.msmarco_dl20} & \R{rrt3.rrf.knack8t.msmarco_dl20} \\
    MS MARCO dev$^\dagger$ & \R{rrsota.rrf.none.msmarco_dev} & \R{rr1s.rrf.zs08b.msmarco_dev} & \R{rrsota.rrf.qwen3rr06b.msmarco_dev} & \R{rrsota.rrf.bgerr.msmarco_dev} & \R{rrsota.rrf.mxbailv2.msmarco_dev} & \R{rrsota.rrf.monot5.msmarco_dev} & \R{rrsota.rrf.qwen3rr4b.msmarco_dev} & \R{rrsota.rrf.rankzephyr.msmarco_dev} & \R{rrsota.rrf.first.msmarco_dev} & \R{rrsota.rrf.qwen3rr8b.msmarco_dev} & \R{rr1s.rrf.glm.msmarco_dev} & \R{rr1s.rrf.ds.msmarco_dev} & \R{rr1s.rrf.fn.msmarco_dev} & \R{rr1s.rrf.t27.msmarco_dev} & \R{rrq4b.rrf.knack.msmarco_dev} & \R{rrt3.rrf.knack8t.msmarco_dev} \\
    FiQA & \R{rrsota.rrf.none.fiqa} & \R{rr1s.rrf.zs08b.fiqa} & \R{rrsota.rrf.qwen3rr06b.fiqa} & \R{rrsota.rrf.bgerr.fiqa} & \R{rrsota.rrf.mxbailv2.fiqa} & \R{rrsota.rrf.monot5.fiqa} & \R{rrsota.rrf.qwen3rr4b.fiqa} & \R{rrsota.rrf.rankzephyr.fiqa} & \R{rrsota.rrf.first.fiqa} & \R{rrsota.rrf.qwen3rr8b.fiqa} & \R{rr1s.rrf.glm.fiqa} & \R{rr1s.rrf.ds.fiqa} & \R{rr1s.rrf.fn.fiqa} & \R{rr1s.rrf.t27.fiqa} & \R{rrq4b.rrf.knack.fiqa} & \R{rrt3.rrf.knack8t.fiqa} \\
    NFCorpus & \R{rrsota.rrf.none.nfcorpus} & \R{rr1s.rrf.zs08b.nfcorpus} & \R{rrsota.rrf.qwen3rr06b.nfcorpus} & \R{rrsota.rrf.bgerr.nfcorpus} & \R{rrsota.rrf.mxbailv2.nfcorpus} & \R{rrsota.rrf.monot5.nfcorpus} & \R{rrsota.rrf.qwen3rr4b.nfcorpus} & \R{rrsota.rrf.rankzephyr.nfcorpus} & \R{rrsota.rrf.first.nfcorpus} & \R{rrsota.rrf.qwen3rr8b.nfcorpus} & \R{rr1s.rrf.glm.nfcorpus} & \R{rr1s.rrf.ds.nfcorpus} & \R{rr1s.rrf.fn.nfcorpus} & \R{rr1s.rrf.t27.nfcorpus} & \R{rrq4b.rrf.knack.nfcorpus} & \R{rrt3.rrf.knack8t.nfcorpus} \\
    SciFact & \R{rrsota.rrf.none.scifact} & \R{rr1s.rrf.zs08b.scifact} & \R{rrsota.rrf.qwen3rr06b.scifact} & \R{rrsota.rrf.bgerr.scifact} & \R{rrsota.rrf.mxbailv2.scifact} & \R{rrsota.rrf.monot5.scifact} & \R{rrsota.rrf.qwen3rr4b.scifact} & \R{rrsota.rrf.rankzephyr.scifact} & \R{rrsota.rrf.first.scifact} & \R{rrsota.rrf.qwen3rr8b.scifact} & \R{rr1s.rrf.glm.scifact} & \R{rr1s.rrf.ds.scifact} & \R{rr1s.rrf.fn.scifact} & \R{rr1s.rrf.t27.scifact} & \R{rrq4b.rrf.knack.scifact} & \R{rrt3.rrf.knack8t.scifact} \\
    HotpotQA$^\dagger$ & \R{rrsota.rrf.none.hotpotqa} & \R{rr1s.rrf.zs08b.hotpotqa} & \R{rrsota.rrf.qwen3rr06b.hotpotqa} & \R{rrsota.rrf.bgerr.hotpotqa} & \R{rrsota.rrf.mxbailv2.hotpotqa} & \R{rrsota.rrf.monot5.hotpotqa} & \R{rrsota.rrf.qwen3rr4b.hotpotqa} & \R{rrsota.rrf.rankzephyr.hotpotqa} & \R{rrsota.rrf.first.hotpotqa} & \R{rrsota.rrf.qwen3rr8b.hotpotqa} & \R{rr1s.rrf.glm.hotpotqa} & \R{rr1s.rrf.ds.hotpotqa} & \R{rr1s.rrf.fn.hotpotqa} & \R{rr1s.rrf.t27.hotpotqa} & \R{rrq4b.rrf.knack.hotpotqa} & \R{rrt3.rrf.knack8t.hotpotqa} \\
    NQ$^\dagger$ & \R{rrsota.rrf.none.nq} & \R{rr1s.rrf.zs08b.nq} & \R{rrsota.rrf.qwen3rr06b.nq} & \R{rrsota.rrf.bgerr.nq} & \R{rrsota.rrf.mxbailv2.nq} & \R{rrsota.rrf.monot5.nq} & \R{rrsota.rrf.qwen3rr4b.nq} & \R{rrsota.rrf.rankzephyr.nq} & \R{rrsota.rrf.first.nq} & \R{rrsota.rrf.qwen3rr8b.nq} & \R{rr1s.rrf.glm.nq} & \R{rr1s.rrf.ds.nq} & \R{rr1s.rrf.fn.nq} & \R{rr1s.rrf.t27.nq} & \R{rrq4b.rrf.knack.nq} & \R{rrt3.rrf.knack8t.nq} \\
    SCIDOCS$^\S$ & \R{rrsota.rrf.none.scidocs} & \R{rr1s.rrf.zs08b.scidocs} & \R{rrsota.rrf.qwen3rr06b.scidocs} & \R{rrsota.rrf.bgerr.scidocs} & \R{rrsota.rrf.mxbailv2.scidocs} & \R{rrsota.rrf.monot5.scidocs} & \R{rrsota.rrf.qwen3rr4b.scidocs} & \R{rrsota.rrf.rankzephyr.scidocs} & \R{rrsota.rrf.first.scidocs} & \R{rrsota.rrf.qwen3rr8b.scidocs} & \R{rr1s.rrf.glm.scidocs} & \R{rr1s.rrf.ds.scidocs} & \R{rr1s.rrf.fn.scidocs} & \R{rr1s.rrf.t27.scidocs} & \R{rrq4b.rrf.knack.scidocs} & \R{rrt3.rrf.knack8t.scidocs} \\
    ArguAna$^\S$ & \R{rrsota.rrf.none.arguana} & \R{rr1s.rrf.zs08b.arguana} & \R{rrsota.rrf.qwen3rr06b.arguana} & \R{rrsota.rrf.bgerr.arguana} & \R{rrsota.rrf.mxbailv2.arguana} & \R{rrsota.rrf.monot5.arguana} & \R{rrsota.rrf.qwen3rr4b.arguana} & \R{rrsota.rrf.rankzephyr.arguana} & \R{rrsota.rrf.first.arguana} & \R{rrsota.rrf.qwen3rr8b.arguana} & \R{rr1s.rrf.glm.arguana} & \R{rr1s.rrf.ds.arguana} & \R{rr1s.rrf.fn.arguana} & \R{rr1s.rrf.t27.arguana} & \R{rrq4b.rrf.knack.arguana} & \R{rrt3.rrf.knack8t.arguana} \\
    FEVER & \R{rrsota.rrf.none.fever} & \R{rr1s.rrf.zs08b.fever} & \R{rrsota.rrf.qwen3rr06b.fever} & \R{rrsota.rrf.bgerr.fever} & \R{rrsota.rrf.mxbailv2.fever} & \R{rrsota.rrf.monot5.fever} & \R{rrsota.rrf.qwen3rr4b.fever} & \R{rrsota.rrf.rankzephyr.fever} & \R{rrsota.rrf.first.fever} & \R{rrsota.rrf.qwen3rr8b.fever} & \R{rr1s.rrf.glm.fever} & \R{rr1s.rrf.ds.fever} & \R{rr1s.rrf.fn.fever} & \R{rr1s.rrf.t27.fever} & \R{rrq4b.rrf.knack.fever} & \R{rrt3.rrf.knack8t.fever} \\
    Mr.TyDi-ar$^\dagger$ & \R{rrsota.rrf.none.mrtydi_ar} & \R{rr1s.rrf.zs08b.mrtydi_ar} & \R{rrsota.rrf.qwen3rr06b.mrtydi_ar} & \R{rrsota.rrf.bgerr.mrtydi_ar} & \R{rrsota.rrf.mxbailv2.mrtydi_ar} & \R{rrsota.rrf.monot5.mrtydi_ar} & \R{rrsota.rrf.qwen3rr4b.mrtydi_ar} & \R{rrsota.rrf.rankzephyr.mrtydi_ar} & \R{rrsota.rrf.first.mrtydi_ar} & \R{rrsota.rrf.qwen3rr8b.mrtydi_ar} & \R{rr1s.rrf.glm.mrtydi_ar} & \R{rr1s.rrf.ds.mrtydi_ar} & \R{rr1s.rrf.fn.mrtydi_ar} & \R{rr1s.rrf.t27.mrtydi_ar} & \R{rrq4b.rrf.knack.mrtydi_ar} & \R{rrt3.rrf.knack8t.mrtydi_ar} \\
    Mr.TyDi-fi$^\dagger$ & \R{rrsota.rrf.none.mrtydi_fi} & \R{rr1s.rrf.zs08b.mrtydi_fi} & \R{rrsota.rrf.qwen3rr06b.mrtydi_fi} & \R{rrsota.rrf.bgerr.mrtydi_fi} & \R{rrsota.rrf.mxbailv2.mrtydi_fi} & \R{rrsota.rrf.monot5.mrtydi_fi} & \R{rrsota.rrf.qwen3rr4b.mrtydi_fi} & \R{rrsota.rrf.rankzephyr.mrtydi_fi} & \R{rrsota.rrf.first.mrtydi_fi} & \R{rrsota.rrf.qwen3rr8b.mrtydi_fi} & \R{rr1s.rrf.glm.mrtydi_fi} & \R{rr1s.rrf.ds.mrtydi_fi} & \R{rr1s.rrf.fn.mrtydi_fi} & \R{rr1s.rrf.t27.mrtydi_fi} & \R{rrq4b.rrf.knack.mrtydi_fi} & \R{rrt3.rrf.knack8t.mrtydi_fi} \\
    LoTTE-science$^\S$ & \R{rrsota.rrf.none.lotte_science} & \R{rr1s.rrf.zs08b.lotte_science} & \R{rrsota.rrf.qwen3rr06b.lotte_science} & \R{rrsota.rrf.bgerr.lotte_science} & \R{rrsota.rrf.mxbailv2.lotte_science} & \R{rrsota.rrf.monot5.lotte_science} & \R{rrsota.rrf.qwen3rr4b.lotte_science} & \R{rrsota.rrf.rankzephyr.lotte_science} & \R{rrsota.rrf.first.lotte_science} & \R{rrsota.rrf.qwen3rr8b.lotte_science} & \R{rr1s.rrf.glm.lotte_science} & \R{rr1s.rrf.ds.lotte_science} & \R{rr1s.rrf.fn.lotte_science} & \R{rr1s.rrf.t27.lotte_science} & \R{rrq4b.rrf.knack.lotte_science} & \R{rrt3.rrf.knack8t.lotte_science} \\
    \midrule
    All \dcRrRows{} mean & \R{rrt3.rrf.none.all14} & \R{rrt3.rrf.zs08b.all14} & \R{rrt3.rrf.qwen3rr06b.all14} & \R{rrt3.rrf.bgerr.all14} & \R{rrt3.rrf.mxbailv2.all14} & \R{rrt3.rrf.monot5.all14} & \R{rrt3.rrf.qwen3rr4b.all14} & \R{rrt3.rrf.rankzephyr.all14} & \R{rrt3.rrf.first.all14} & \textbf{\R{rrt3.rrf.qwen3rr8b.all14}} & \R{rrt3.rrf.glm_1s.all14} & \R{rrt3.rrf.ds_1s.all14} & \R{rrt3.rrf.fn_1s.all14} & \R{rrt3.rrf.t27_1s.all14} & \R{rrt3.rrf.knack.all14} & \R{rrt3.rrf.knack8t.all14} \\
    \R{rrt3.n_ood} OOD mean & \R{rrt3.rrf.none.ood7} & \R{rrt3.rrf.zs08b.ood7} & \R{rrt3.rrf.qwen3rr06b.ood7} & \R{rrt3.rrf.bgerr.ood7} & \R{rrt3.rrf.mxbailv2.ood7} & \R{rrt3.rrf.monot5.ood7} & \R{rrt3.rrf.qwen3rr4b.ood7} & \R{rrt3.rrf.rankzephyr.ood7} & \R{rrt3.rrf.first.ood7} & \textbf{\R{rrt3.rrf.qwen3rr8b.ood7}} & \R{rrt3.rrf.glm_1s.ood7} & \R{rrt3.rrf.ds_1s.ood7} & \R{rrt3.rrf.fn_1s.ood7} & \R{rrt3.rrf.t27_1s.ood7} & \R{rrt3.rrf.knack.ood7} & \R{rrt3.rrf.knack8t.ood7} \\
    \R{rrt3.n_full} full mean & \R{rrt3.rrf.none.full11} & \R{rrt3.rrf.zs08b.full11} & \R{rrt3.rrf.qwen3rr06b.full11} & \R{rrt3.rrf.bgerr.full11} & \R{rrt3.rrf.mxbailv2.full11} & \R{rrt3.rrf.monot5.full11} & \R{rrt3.rrf.qwen3rr4b.full11} & \R{rrt3.rrf.rankzephyr.full11} & \R{rrt3.rrf.first.full11} & \textbf{\R{rrt3.rrf.qwen3rr8b.full11}} & \R{rrt3.rrf.glm_1s.full11} & \R{rrt3.rrf.ds_1s.full11} & \R{rrt3.rrf.fn_1s.full11} & \R{rrt3.rrf.t27_1s.full11} & \R{rrt3.rrf.knack.full11} & \R{rrt3.rrf.knack8t.full11} \\
    \bottomrule
  \end{tabular}}
  \caption{\textbf{Per-benchmark nDCG@\dcRrMetricK{} on the hybrid BM25 + dense first stage} (reciprocal-rank fusion, $k=60$, \citealp{cormack2009rrf}) across all \dcRrRows{} test splits (higher is better, expanding Table~\ref{tab:rrsota}). Offline rerankers score top \dcRrDepth{}, ZS-0.8B and frontier LLMs (seeded sample up to \R{rrsota.cap.maxq} queries/split) read top \dcK{} in one pass or call (9-call deltas in supplement S12), and \sysname{} (Qwen3-Reranker-4B or 8B teacher, three-seed mean) shortlists \dcK{} from top $N = \dcRrNc{}$ (\R{rrq4b.rrf.fstop50.mean} and \R{rrt3.rrf.knack8t.fstop50.all14} on direct top \dcK{}). Bold marks the highest mean in each summary row. $^\dagger$In Qwen3-Reranker offline training mix (excluded from \R{rrt3.n_ood} OOD). $^\S$Half-split test stream, scored on the disjoint half (excluded from \R{rrt3.n_full} full).}
  \label{tab:rrsotarrf}
\end{table*}

\paragraph{Windows and parsing.}
Using one call on the first \dcK{} BM25 passages in place of nine overlapping windows on \dcRrDepth{} reduces mean nDCG@\dcRrMetricK{} by \R{rr1s.bm25.llm_d9.min} to \R{rr1s.bm25.llm_d9.max}. DeepSeek returns unusable permutations on \R{rr1s.parse.ds.empty_pct}\% of calls. We retain the original order on failures and append missing identifiers in first-stage order for partial replies (supplement S12 to S13).
\begin{table*}[t]
  \centering\scriptsize
  \setlength{\tabcolsep}{3pt}
  \begin{tabular}{@{}p{0.27\textwidth} p{0.36\textwidth} p{0.31\textwidth}@{}}
    \toprule
    In tagging & Why it differs & Rule for passages \\
    \midrule
    every step scores the global tag vocabulary & candidate passages vary per query across million-passage corpora & the candidate set is the query's first-stage top $N$, with outsiders masked to $-\infty$ \\
    fetch score $Z(d,c)$ (Eq.~\ref{eq:fetch}) and initial scales & tagging has no external first stage and passages rarely recur across queries & adds $+ w\,z_d(c)$ on the per-query $z$-scored first-stage score, starting at $\tau = \beta = \gamma = u_c = 0$ and $w = 1$ (exact first-stage order) with a straight-through zero floor ($\ge 0$) on $\tau, \beta, \gamma$ \\
    offline bank caches each tag name ($\le \dcKeyTok{}$ tokens) & candidates are multi-sentence passages & offline bank caches frozen base-model key $k_c$ (first \dcRrKeyTok{} tokens) and layer-\dcFetchLayer{} option states (first \dcRrPassTok{} tokens) \\
    projection $W_{P0}$ and mean $\mu$ fit over all tag keys & no small closed vocabulary & fitted once offline on a seeded sample of \dcRrSample{} corpus passages and kept fixed \\
    seen prior $u_c$ and unseen boost in the fourth candidate view & individual passages rarely repeat across queries & $u_c$ indexed by global passage ID, and the fourth candidate view uses the first stage's top \dcK{} \\
    $M_0$ with IDF over tag-name words & per-query IDF is noisy on $N$ passages & IDF statistics estimated once on the \dcRrSample{}-passage offline sample \\
    offline warm start from synthetic views of tag names & first-stage retrieval already ranks candidates before any teacher query & skips synthetic warm-starting and initializes $\tau = \beta = \gamma = u_c = 0$ with $w = 1$ so initial serving preserves first-stage order until labeled queries arrive \\
    stream blocks of $B = \dcBlock{}$ inputs with \dcTbRatePct{} query-credit refill & five benchmarks have smaller query pools & stream length is the smaller of the query pool and the cap, under the same query-credit rate limiter \\
    27B LLM teacher reads $U_i$ in one or two listwise passes & multi-passage LLM prompts incur long contexts and position bias on \dcCand{} passages & Qwen3-Reranker-4B cross-encoder scores every passage of $U_i$ pointwise as $s_c = \log P(\text{yes}) - \log P(\text{no})$, sets $G_i$ to the \dcPicks{} highest, and forms calibrated target $T(s) = \tfrac{1}{2}\operatorname{softmax}(s/\sigma) + \tfrac{1}{2}\pi_{\text{rank}}$ over both $U_i$ and the served \dcK{} slate (Appendix~\ref{app:knackdetail}) \\
    agreement $q_t$ is binary nDCG@5 against teacher picks & cross-encoder teacher supplies continuous calibrated gains over all of $U_i$ & nDCG@\dcRrMetricK{} of the served top \dcRrMetricK{} under the gains $T(s)$ across every scored passage in $U_i$ \\
    student prompt header ``Candidate tags'' & domain wording & ``Candidate passages'' with query repetition chosen on validation \\
    validation after each development retrain & held-out queries replace held-out documents & \dcRrVal{} held-out training queries evaluated at the \dcDevCalls{}-call development checkpoint \\
    accuracy or nDCG@5 & standard retrieval metric & nDCG@\dcRrMetricK{} over the student's ranking of its \dcK{} options followed by \fetchhead{} order \\
    \bottomrule
  \end{tabular}
  \caption{\textbf{Minimal rule adaptations from document tagging to passage reranking} when candidates come from a
  first-stage passage retriever rather than a fixed tag vocabulary (all unlisted loop components run unchanged,
  descriptive specification with no performance metric).}
  \label{tab:rrdiff}
\end{table*}

\paragraph{Depth and overlap.} The 4B teacher's training mix includes the \R{rrt3.n_mix} marked splits. We report the other \R{rrt3.n_ood} separately. The depth control reloads all \R{rrn100.meta.units} final checkpoints and changes only the pool at inference. Reloaded $N=\dcRrNc{}$ scores agree with the original means within \R{rrn100.nf.max_sci}.
\begin{table*}[t]
  \centering\scriptsize
  \setlength{\tabcolsep}{2.6pt}
  \resizebox{\textwidth}{!}{\begin{tabular}{@{}l r @{\hspace{4pt}}!{\color{black!45}\vrule width 0.5pt}@{\hspace{4pt}} ccccc @{\hspace{4pt}}!{\color{black!45}\vrule width 0.5pt}@{\hspace{4pt}} ccccc@{}}
    \toprule
    & & \multicolumn{5}{c}{\textbf{Lexical BM25} (zero dense retriever)} & \multicolumn{5}{c}{\textbf{Hybrid BM25 + dense} (RRF, $k=60$)} \\
    \cmidrule(lr){3-7}\cmidrule(l){8-12}
    Split / comparison & Queries & $N=\dcRrNc{}$ & $N=\dcRrDepth{}$ & $\Delta$ [CI] & vs.\ 4B & vs.\ 8B & $N=\dcRrNc{}$ & $N=\dcRrDepth{}$ & $\Delta$ [CI] & vs.\ 4B & vs.\ 8B \\
    \midrule
    MS MARCO DL19$^\dagger$ & \R{rrn100.bm25.row.msmarco_dl19.nq} & \R{rrn100.bm25.row.msmarco_dl19.own500} & \R{rrn100.bm25.row.msmarco_dl19.own100} & \R{rrn100.bm25.row.msmarco_dl19.d100_500}~\R{rrn100.bm25.row.msmarco_dl19.d100_500.ci} & \R{rrn100.bm25.row.msmarco_dl19.d_q4b} & \R{rrn100.bm25.row.msmarco_dl19.d_q8b} & \R{rrn100.rrf.row.msmarco_dl19.own500} & \R{rrn100.rrf.row.msmarco_dl19.own100} & \R{rrn100.rrf.row.msmarco_dl19.d100_500}~\R{rrn100.rrf.row.msmarco_dl19.d100_500.ci} & \R{rrn100.rrf.row.msmarco_dl19.d_q4b} & \R{rrn100.rrf.row.msmarco_dl19.d_q8b} \\
    MS MARCO DL20$^\dagger$ & \R{rrn100.bm25.row.msmarco_dl20.nq} & \R{rrn100.bm25.row.msmarco_dl20.own500} & \R{rrn100.bm25.row.msmarco_dl20.own100} & \R{rrn100.bm25.row.msmarco_dl20.d100_500}~\R{rrn100.bm25.row.msmarco_dl20.d100_500.ci} & \R{rrn100.bm25.row.msmarco_dl20.d_q4b} & \R{rrn100.bm25.row.msmarco_dl20.d_q8b} & \R{rrn100.rrf.row.msmarco_dl20.own500} & \R{rrn100.rrf.row.msmarco_dl20.own100} & \R{rrn100.rrf.row.msmarco_dl20.d100_500}~\R{rrn100.rrf.row.msmarco_dl20.d100_500.ci} & \R{rrn100.rrf.row.msmarco_dl20.d_q4b} & \R{rrn100.rrf.row.msmarco_dl20.d_q8b} \\
    MS MARCO dev$^\dagger$ & \R{rrn100.bm25.row.msmarco_dev.nq} & \R{rrn100.bm25.row.msmarco_dev.own500} & \R{rrn100.bm25.row.msmarco_dev.own100} & \R{rrn100.bm25.row.msmarco_dev.d100_500}~\R{rrn100.bm25.row.msmarco_dev.d100_500.ci} & \R{rrn100.bm25.row.msmarco_dev.d_q4b} & \R{rrn100.bm25.row.msmarco_dev.d_q8b} & \R{rrn100.rrf.row.msmarco_dev.own500} & \R{rrn100.rrf.row.msmarco_dev.own100} & \R{rrn100.rrf.row.msmarco_dev.d100_500}~\R{rrn100.rrf.row.msmarco_dev.d100_500.ci} & \R{rrn100.rrf.row.msmarco_dev.d_q4b} & \R{rrn100.rrf.row.msmarco_dev.d_q8b} \\
    FiQA & \R{rrn100.bm25.row.fiqa.nq} & \R{rrn100.bm25.row.fiqa.own500} & \R{rrn100.bm25.row.fiqa.own100} & \R{rrn100.bm25.row.fiqa.d100_500}~\R{rrn100.bm25.row.fiqa.d100_500.ci} & \R{rrn100.bm25.row.fiqa.d_q4b} & \R{rrn100.bm25.row.fiqa.d_q8b} & \R{rrn100.rrf.row.fiqa.own500} & \R{rrn100.rrf.row.fiqa.own100} & \R{rrn100.rrf.row.fiqa.d100_500}~\R{rrn100.rrf.row.fiqa.d100_500.ci} & \R{rrn100.rrf.row.fiqa.d_q4b} & \R{rrn100.rrf.row.fiqa.d_q8b} \\
    NFCorpus & \R{rrn100.bm25.row.nfcorpus.nq} & \R{rrn100.bm25.row.nfcorpus.own500} & \R{rrn100.bm25.row.nfcorpus.own100} & \R{rrn100.bm25.row.nfcorpus.d100_500}~\R{rrn100.bm25.row.nfcorpus.d100_500.ci} & \R{rrn100.bm25.row.nfcorpus.d_q4b} & \R{rrn100.bm25.row.nfcorpus.d_q8b} & \R{rrn100.rrf.row.nfcorpus.own500} & \R{rrn100.rrf.row.nfcorpus.own100} & \R{rrn100.rrf.row.nfcorpus.d100_500}~\R{rrn100.rrf.row.nfcorpus.d100_500.ci} & \R{rrn100.rrf.row.nfcorpus.d_q4b} & \R{rrn100.rrf.row.nfcorpus.d_q8b} \\
    SciFact & \R{rrn100.bm25.row.scifact.nq} & \R{rrn100.bm25.row.scifact.own500} & \R{rrn100.bm25.row.scifact.own100} & \R{rrn100.bm25.row.scifact.d100_500}~\R{rrn100.bm25.row.scifact.d100_500.ci} & \R{rrn100.bm25.row.scifact.d_q4b} & \R{rrn100.bm25.row.scifact.d_q8b} & \R{rrn100.rrf.row.scifact.own500} & \R{rrn100.rrf.row.scifact.own100} & \R{rrn100.rrf.row.scifact.d100_500}~\R{rrn100.rrf.row.scifact.d100_500.ci} & \R{rrn100.rrf.row.scifact.d_q4b} & \R{rrn100.rrf.row.scifact.d_q8b} \\
    HotpotQA$^\dagger$ & \R{rrn100.bm25.row.hotpotqa.nq} & \R{rrn100.bm25.row.hotpotqa.own500} & \R{rrn100.bm25.row.hotpotqa.own100} & \R{rrn100.bm25.row.hotpotqa.d100_500}~\R{rrn100.bm25.row.hotpotqa.d100_500.ci} & \R{rrn100.bm25.row.hotpotqa.d_q4b} & \R{rrn100.bm25.row.hotpotqa.d_q8b} & \R{rrn100.rrf.row.hotpotqa.own500} & \R{rrn100.rrf.row.hotpotqa.own100} & \R{rrn100.rrf.row.hotpotqa.d100_500}~\R{rrn100.rrf.row.hotpotqa.d100_500.ci} & \R{rrn100.rrf.row.hotpotqa.d_q4b} & \R{rrn100.rrf.row.hotpotqa.d_q8b} \\
    NQ$^\dagger$ & \R{rrn100.bm25.row.nq.nq} & \R{rrn100.bm25.row.nq.own500} & \R{rrn100.bm25.row.nq.own100} & \R{rrn100.bm25.row.nq.d100_500}~\R{rrn100.bm25.row.nq.d100_500.ci} & \R{rrn100.bm25.row.nq.d_q4b} & \R{rrn100.bm25.row.nq.d_q8b} & \R{rrn100.rrf.row.nq.own500} & \R{rrn100.rrf.row.nq.own100} & \R{rrn100.rrf.row.nq.d100_500}~\R{rrn100.rrf.row.nq.d100_500.ci} & \R{rrn100.rrf.row.nq.d_q4b} & \R{rrn100.rrf.row.nq.d_q8b} \\
    SCIDOCS$^\S$ & \R{rrn100.bm25.row.scidocs.nq} & \R{rrn100.bm25.row.scidocs.own500} & \R{rrn100.bm25.row.scidocs.own100} & \R{rrn100.bm25.row.scidocs.d100_500}~\R{rrn100.bm25.row.scidocs.d100_500.ci} & \R{rrn100.bm25.row.scidocs.d_q4b} & \R{rrn100.bm25.row.scidocs.d_q8b} & \R{rrn100.rrf.row.scidocs.own500} & \R{rrn100.rrf.row.scidocs.own100} & \R{rrn100.rrf.row.scidocs.d100_500}~\R{rrn100.rrf.row.scidocs.d100_500.ci} & \R{rrn100.rrf.row.scidocs.d_q4b} & \R{rrn100.rrf.row.scidocs.d_q8b} \\
    ArguAna$^\S$ & \R{rrn100.bm25.row.arguana.nq} & \R{rrn100.bm25.row.arguana.own500} & \R{rrn100.bm25.row.arguana.own100} & \R{rrn100.bm25.row.arguana.d100_500}~\R{rrn100.bm25.row.arguana.d100_500.ci} & \R{rrn100.bm25.row.arguana.d_q4b} & \R{rrn100.bm25.row.arguana.d_q8b} & \R{rrn100.rrf.row.arguana.own500} & \R{rrn100.rrf.row.arguana.own100} & \R{rrn100.rrf.row.arguana.d100_500}~\R{rrn100.rrf.row.arguana.d100_500.ci} & \R{rrn100.rrf.row.arguana.d_q4b} & \R{rrn100.rrf.row.arguana.d_q8b} \\
    FEVER & \R{rrn100.bm25.row.fever.nq} & \R{rrn100.bm25.row.fever.own500} & \R{rrn100.bm25.row.fever.own100} & \R{rrn100.bm25.row.fever.d100_500}~\R{rrn100.bm25.row.fever.d100_500.ci} & \R{rrn100.bm25.row.fever.d_q4b} & \R{rrn100.bm25.row.fever.d_q8b} & \R{rrn100.rrf.row.fever.own500} & \R{rrn100.rrf.row.fever.own100} & \R{rrn100.rrf.row.fever.d100_500}~\R{rrn100.rrf.row.fever.d100_500.ci} & \R{rrn100.rrf.row.fever.d_q4b} & \R{rrn100.rrf.row.fever.d_q8b} \\
    Mr.TyDi-ar$^\dagger$ & \R{rrn100.bm25.row.mrtydi_ar.nq} & \R{rrn100.bm25.row.mrtydi_ar.own500} & \R{rrn100.bm25.row.mrtydi_ar.own100} & \R{rrn100.bm25.row.mrtydi_ar.d100_500}~\R{rrn100.bm25.row.mrtydi_ar.d100_500.ci} & \R{rrn100.bm25.row.mrtydi_ar.d_q4b} & \R{rrn100.bm25.row.mrtydi_ar.d_q8b} & \R{rrn100.rrf.row.mrtydi_ar.own500} & \R{rrn100.rrf.row.mrtydi_ar.own100} & \R{rrn100.rrf.row.mrtydi_ar.d100_500}~\R{rrn100.rrf.row.mrtydi_ar.d100_500.ci} & \R{rrn100.rrf.row.mrtydi_ar.d_q4b} & \R{rrn100.rrf.row.mrtydi_ar.d_q8b} \\
    Mr.TyDi-fi$^\dagger$ & \R{rrn100.bm25.row.mrtydi_fi.nq} & \R{rrn100.bm25.row.mrtydi_fi.own500} & \R{rrn100.bm25.row.mrtydi_fi.own100} & \R{rrn100.bm25.row.mrtydi_fi.d100_500}~\R{rrn100.bm25.row.mrtydi_fi.d100_500.ci} & \R{rrn100.bm25.row.mrtydi_fi.d_q4b} & \R{rrn100.bm25.row.mrtydi_fi.d_q8b} & \R{rrn100.rrf.row.mrtydi_fi.own500} & \R{rrn100.rrf.row.mrtydi_fi.own100} & \R{rrn100.rrf.row.mrtydi_fi.d100_500}~\R{rrn100.rrf.row.mrtydi_fi.d100_500.ci} & \R{rrn100.rrf.row.mrtydi_fi.d_q4b} & \R{rrn100.rrf.row.mrtydi_fi.d_q8b} \\
    LoTTE-science$^\S$ & \R{rrn100.bm25.row.lotte_science.nq} & \R{rrn100.bm25.row.lotte_science.own500} & \R{rrn100.bm25.row.lotte_science.own100} & \R{rrn100.bm25.row.lotte_science.d100_500}~\R{rrn100.bm25.row.lotte_science.d100_500.ci} & \R{rrn100.bm25.row.lotte_science.d_q4b} & \R{rrn100.bm25.row.lotte_science.d_q8b} & \R{rrn100.rrf.row.lotte_science.own500} & \R{rrn100.rrf.row.lotte_science.own100} & \R{rrn100.rrf.row.lotte_science.d100_500}~\R{rrn100.rrf.row.lotte_science.d100_500.ci} & \R{rrn100.rrf.row.lotte_science.d_q4b} & \R{rrn100.rrf.row.lotte_science.d_q8b} \\
    \midrule
    All \dcRrRows{} mean (W/T/L: \R{rrn100.bm25.d100_500.wtl}, \R{rrn100.rrf.d100_500.wtl}) & \R{rrn100.nq.all14} & \R{rrn100.bm25.own500.all14} & \R{rrn100.bm25.own100.all14} & \R{rrn100.bm25.d100_500}~\R{rrn100.bm25.d100_500.ci} & \R{rrn100.bm25.vs.qwen3rr4b.d} & \R{rrn100.bm25.vs.qwen3rr8b.d} & \R{rrn100.rrf.own500.all14} & \R{rrn100.rrf.own100.all14} & \R{rrn100.rrf.d100_500.d4}~\R{rrn100.rrf.d100_500.ci} & \R{rrn100.rrf.vs.qwen3rr4b.d} & \R{rrn100.rrf.vs.qwen3rr8b.d} \\
    \R{rrt3.n_ood} OOD mean & \R{rrn100.nq.ood7} & \R{rrn100.bm25.own500.ood7} & \R{rrn100.bm25.own100.ood7} & \R{rrn100.bm25.d100_500.ood7} & \R{rrn100.bm25.vs_q4b.ood7} & \R{rrn100.bm25.vs_q8b.ood7} & \R{rrn100.rrf.own500.ood7} & \R{rrn100.rrf.own100.ood7} & \R{rrn100.rrf.d100_500.ood7.d4} & \R{rrn100.rrf.vs_q4b.ood7} & \R{rrn100.rrf.vs_q8b.ood7} \\
    \R{rrt3.n_full} full mean & \R{rrn100.nq.full11} & \R{rrn100.bm25.own500.full11} & \R{rrn100.bm25.own100.full11} & \R{rrn100.bm25.d100_500.full11} & \R{rrn100.bm25.vs_q4b.full11} & \R{rrn100.bm25.vs_q8b.full11} & \R{rrn100.rrf.own500.full11} & \R{rrn100.rrf.own100.full11} & \R{rrn100.rrf.d100_500.full11.d4} & \R{rrn100.rrf.vs_q4b.full11} & \R{rrn100.rrf.vs_q8b.full11} \\
    Checkpoint reload check ($N=\dcRrNc{}$ minus Table~\ref{tab:rrsota}) & \R{rrn100.nq.all14} & \R{rrn100.bm25.own500.all14} & \R{rrt3.bm25.knack.all14} & \R{rrn100.bm25.nf.sci} (\R{rrn100.bm25.nf.wtl}) & \textit{n/a} & \textit{n/a} & \R{rrn100.rrf.own500.all14} & \R{rrt3.rrf.knack.all14} & \R{rrn100.rrf.nf.sci} (\R{rrn100.rrf.nf.wtl}) & \textit{n/a} & \textit{n/a} \\
    \midrule
    \multicolumn{12}{@{}l}{\textit{Paired comparison of \sysname{} ($N=\dcRrDepth{}$) minus Table~\ref{tab:rrsota} baselines (columns: Baseline, \sysname{} $N=\dcRrDepth{}$, $\Delta$ [CI], and split W/T/L)}} \\
    First stage only (no reranker) & \R{rrn100.bm25.vs.none.nq} & \R{rrn100.bm25.vs.none.b} & \R{rrn100.bm25.vs.none.a} & \multicolumn{2}{c}{\R{rrn100.bm25.vs.none.d}~\R{rrn100.bm25.vs.none.ci}} & \R{rrn100.bm25.vs.none.wtl} & \R{rrn100.rrf.vs.none.b} & \R{rrn100.rrf.vs.none.a} & \multicolumn{2}{c}{\R{rrn100.rrf.vs.none.d}~\R{rrn100.rrf.vs.none.ci}} & \R{rrn100.rrf.vs.none.wtl} \\
    Zero-shot Qwen3.5-0.8B (1-call) & \R{rrn100.bm25.vs.zs08b.nq} & \R{rrn100.bm25.vs.zs08b.b} & \R{rrn100.bm25.vs.zs08b.a} & \multicolumn{2}{c}{\R{rrn100.bm25.vs.zs08b.d}~\R{rrn100.bm25.vs.zs08b.ci}} & \R{rrn100.bm25.vs.zs08b.wtl} & \R{rrn100.rrf.vs.zs08b.b} & \R{rrn100.rrf.vs.zs08b.a} & \multicolumn{2}{c}{\R{rrn100.rrf.vs.zs08b.d}~\R{rrn100.rrf.vs.zs08b.ci}} & \R{rrn100.rrf.vs.zs08b.wtl} \\
    DeepSeek-V4.1-Flash (1-call)$^*$ & \R{rrn100.bm25.vs.ds_1s.nq} & \R{rrn100.bm25.vs.ds_1s.b} & \R{rrn100.bm25.vs.ds_1s.a} & \multicolumn{2}{c}{\R{rrn100.bm25.vs.ds_1s.d}~\R{rrn100.bm25.vs.ds_1s.ci}} & \R{rrn100.bm25.vs.ds_1s.wtl} & \R{rrn100.rrf.vs.ds_1s.b} & \R{rrn100.rrf.vs.ds_1s.a} & \multicolumn{2}{c}{\R{rrn100.rrf.vs.ds_1s.d}~\R{rrn100.rrf.vs.ds_1s.ci}} & \R{rrn100.rrf.vs.ds_1s.wtl} \\
    Qwen3.8-27B (1-call)$^*$ & \R{rrn100.bm25.vs.t27_1s.nq} & \R{rrn100.bm25.vs.t27_1s.b} & \R{rrn100.bm25.vs.t27_1s.a} & \multicolumn{2}{c}{\R{rrn100.bm25.vs.t27_1s.d}~\R{rrn100.bm25.vs.t27_1s.ci}} & \R{rrn100.bm25.vs.t27_1s.wtl} & \R{rrn100.rrf.vs.t27_1s.b} & \R{rrn100.rrf.vs.t27_1s.a} & \multicolumn{2}{c}{\R{rrn100.rrf.vs.t27_1s.d}~\R{rrn100.rrf.vs.t27_1s.ci}} & \R{rrn100.rrf.vs.t27_1s.wtl} \\
    Qwen3.8-Flash-Next (1-call)$^*$ & \R{rrn100.bm25.vs.fn_1s.nq} & \R{rrn100.bm25.vs.fn_1s.b} & \R{rrn100.bm25.vs.fn_1s.a} & \multicolumn{2}{c}{\R{rrn100.bm25.vs.fn_1s.d}~\R{rrn100.bm25.vs.fn_1s.ci}} & \R{rrn100.bm25.vs.fn_1s.wtl} & \R{rrn100.rrf.vs.fn_1s.b} & \R{rrn100.rrf.vs.fn_1s.a} & \multicolumn{2}{c}{\R{rrn100.rrf.vs.fn_1s.d}~\R{rrn100.rrf.vs.fn_1s.ci}} & \R{rrn100.rrf.vs.fn_1s.wtl} \\
    GLM-5.3-Flash (1-call)$^*$ & \R{rrn100.bm25.vs.glm_1s.nq} & \R{rrn100.bm25.vs.glm_1s.b} & \R{rrn100.bm25.vs.glm_1s.a} & \multicolumn{2}{c}{\R{rrn100.bm25.vs.glm_1s.d}~\R{rrn100.bm25.vs.glm_1s.ci}} & \R{rrn100.bm25.vs.glm_1s.wtl} & \R{rrn100.rrf.vs.glm_1s.b} & \R{rrn100.rrf.vs.glm_1s.a} & \multicolumn{2}{c}{\R{rrn100.rrf.vs.glm_1s.d}~\R{rrn100.rrf.vs.glm_1s.ci}} & \R{rrn100.rrf.vs.glm_1s.wtl} \\
    Qwen3-Reranker-4B (top \dcRrDepth{}) & \R{rrn100.bm25.vs.qwen3rr4b.nq} & \R{rrn100.bm25.vs.qwen3rr4b.b} & \R{rrn100.bm25.vs.qwen3rr4b.a} & \multicolumn{2}{c}{\R{rrn100.bm25.vs.qwen3rr4b.d}~\R{rrn100.bm25.vs.qwen3rr4b.ci}} & \R{rrn100.bm25.vs.qwen3rr4b.wtl} & \R{rrn100.rrf.vs.qwen3rr4b.b} & \R{rrn100.rrf.vs.qwen3rr4b.a} & \multicolumn{2}{c}{\R{rrn100.rrf.vs.qwen3rr4b.d}~\R{rrn100.rrf.vs.qwen3rr4b.ci}} & \R{rrn100.rrf.vs.qwen3rr4b.wtl} \\
    Qwen3-Reranker-8B (top \dcRrDepth{}) & \R{rrn100.bm25.vs.qwen3rr8b.nq} & \R{rrn100.bm25.vs.qwen3rr8b.b} & \R{rrn100.bm25.vs.qwen3rr8b.a} & \multicolumn{2}{c}{\R{rrn100.bm25.vs.qwen3rr8b.d}~\R{rrn100.bm25.vs.qwen3rr8b.ci}} & \R{rrn100.bm25.vs.qwen3rr8b.wtl} & \R{rrn100.rrf.vs.qwen3rr8b.b} & \R{rrn100.rrf.vs.qwen3rr8b.a} & \multicolumn{2}{c}{\R{rrn100.rrf.vs.qwen3rr8b.d}~\R{rrn100.rrf.vs.qwen3rr8b.ci}} & \R{rrn100.rrf.vs.qwen3rr8b.wtl} \\
    \bottomrule
  \end{tabular}}
  \caption{\textbf{Matched top-\dcRrDepth{} versus top-\dcRrNc{} candidate-pool control} across all \dcRrRows{} test splits
  (nDCG@\dcRrMetricK{}, three-seed mean per query, archived Table~\ref{tab:rrsota} checkpoints evaluated without
  retraining). Top rows report per-split scores at $N=\dcRrNc{}$ and $N=\dcRrDepth{}$, paired difference $N=\dcRrDepth{}$
  minus $N=\dcRrNc{}$ with 95\% bootstrap intervals ($\Delta$ [CI]), and $N=\dcRrDepth{}$ minus Qwen3-Reranker-4B/8B.
  Summary rows verify that reloaded $N=\dcRrNc{}$ matches Table~\ref{tab:rrsota} within \R{rrn100.nf.max_sci}, and bottom
  rows compare \sysname{} ($N=\dcRrDepth{}$) against baselines on identical queries ($^*$seeded sample up to
  \R{rrsota.cap.maxq} queries/split). $^\dagger$In Qwen3-Reranker training mix. $^\S$Half-split test stream.}
  \label{tab:rrn100}
\end{table*}
\subsection{Offline fine-tuning on the same teacher labels}
\label{app:e6}

Qwen3-Reranker-0.6B and bge-reranker-v2-m3 use the same labeled queries as \sysname{} (median \R{e6.meta.labels.median} per split). The student in Table~\ref{tab:e6ft} retrieves from \dcRrNc{} candidates. Use Table~\ref{tab:rrn100} for its matched-depth scores.
Offline students train for
\dcFtEpochs{} epochs under listwise KL over \dcFtGroup{}-passage groups sampled from each query's \dcFtPool{}
teacher-scored candidates using AdamW (weight decay \dcFtWd{}, \dcFtWarm{} linear warm-up, cosine decay, \dcFtQpb{}
queries per step), with validation-locked recipes of rank-\dcFtLoraR{} LoRA at \dcFtLrQ{} for Qwen3-Reranker-0.6B and

full fine-tuning at \dcFtLrB{} for bge-reranker-v2-m3.
\subsection{Candidate order invariance}
Shuffling the \dcK{} passages \sysname{} serves shifts nDCG@\dcRrMetricK{} by
\R{e7.ord.rr.bm25.shuf} \R{e7.ord.rr.bm25.shuf.ci} on BM25 and \R{e7.ord.rr.rrf.shuf} \R{e7.ord.rr.rrf.shuf.ci} on hybrid
(split W/T/L \R{e7.ord.rr.bm25.shuf.wtl} and \R{e7.ord.rr.rrf.shuf.wtl}), and reversing the shortlist shifts it by
\R{e7.ord.rr.bm25.rev} and \R{e7.ord.rr.rrf.rev}. After shuffling, the student scorer preserves its top passage on
\R{e7.ord.rr.bm25.top1} (BM25) and \R{e7.ord.rr.rrf.top1} (hybrid) of queries while drawing from slots one to five
\R{e7.ord.rr.bm25.s15} and \R{e7.ord.rr.rrf.s15} of the time versus \R{e7.ord.rr.bm25.u15} uniform chance, and on
reversed shortlists its top pick follows the original top five candidates into slots \dcRevStart{} to \dcK{} on
\R{e7.rev.rr.bm25} of BM25 and \R{e7.rev.rr.rrf} of hybrid queries versus \R{e7.rev.chance} chance
(Table~\ref{tab:e7split}).

\begin{table*}[t]
  \centering\scriptsize
  \setlength{\tabcolsep}{3.0pt}
  \resizebox{\textwidth}{!}{\begin{tabular}{@{}l cccccc @{\hspace{4pt}}!{\color{black!45}\vrule width 0.5pt}@{\hspace{4pt}} cccccc@{}}
    \toprule
    & \multicolumn{6}{c}{\textbf{Lexical BM25}} & \multicolumn{6}{c}{\textbf{Hybrid BM25 + dense} (RRF)} \\
    \cmidrule(lr){2-7}\cmidrule(l){8-13}
    Split & Q3-0.6B & Q3-0.6B (dist.) & BGE-0.6B & BGE-0.6B (dist.) & \sysname{} & Q3-4B & Q3-0.6B & Q3-0.6B (dist.) & BGE-0.6B & BGE-0.6B (dist.) & \sysname{} & Q3-4B \\
    \midrule
    MS MARCO DL19$^\dagger$ & \R{e6.row.bm25.q06zs.msmarco_dl19} & \R{e6.row.bm25.q06ft.msmarco_dl19} & \R{e6.row.bm25.bgezs.msmarco_dl19} & \R{e6.row.bm25.bgeft.msmarco_dl19} & \R{e6.row.bm25.knack.msmarco_dl19} & \R{e6.row.bm25.q4b.msmarco_dl19} & \R{e6.row.rrf.q06zs.msmarco_dl19} & \R{e6.row.rrf.q06ft.msmarco_dl19} & \R{e6.row.rrf.bgezs.msmarco_dl19} & \R{e6.row.rrf.bgeft.msmarco_dl19} & \R{e6.row.rrf.knack.msmarco_dl19} & \R{e6.row.rrf.q4b.msmarco_dl19} \\
    MS MARCO DL20$^\dagger$ & \R{e6.row.bm25.q06zs.msmarco_dl20} & \R{e6.row.bm25.q06ft.msmarco_dl20} & \R{e6.row.bm25.bgezs.msmarco_dl20} & \R{e6.row.bm25.bgeft.msmarco_dl20} & \R{e6.row.bm25.knack.msmarco_dl20} & \R{e6.row.bm25.q4b.msmarco_dl20} & \R{e6.row.rrf.q06zs.msmarco_dl20} & \R{e6.row.rrf.q06ft.msmarco_dl20} & \R{e6.row.rrf.bgezs.msmarco_dl20} & \R{e6.row.rrf.bgeft.msmarco_dl20} & \R{e6.row.rrf.knack.msmarco_dl20} & \R{e6.row.rrf.q4b.msmarco_dl20} \\
    MS MARCO dev$^\dagger$ & \R{e6.row.bm25.q06zs.msmarco_dev} & \R{e6.row.bm25.q06ft.msmarco_dev} & \R{e6.row.bm25.bgezs.msmarco_dev} & \R{e6.row.bm25.bgeft.msmarco_dev} & \R{e6.row.bm25.knack.msmarco_dev} & \R{e6.row.bm25.q4b.msmarco_dev} & \R{e6.row.rrf.q06zs.msmarco_dev} & \R{e6.row.rrf.q06ft.msmarco_dev} & \R{e6.row.rrf.bgezs.msmarco_dev} & \R{e6.row.rrf.bgeft.msmarco_dev} & \R{e6.row.rrf.knack.msmarco_dev} & \R{e6.row.rrf.q4b.msmarco_dev} \\
    FiQA & \R{e6.row.bm25.q06zs.fiqa} & \R{e6.row.bm25.q06ft.fiqa} & \R{e6.row.bm25.bgezs.fiqa} & \R{e6.row.bm25.bgeft.fiqa} & \R{e6.row.bm25.knack.fiqa} & \R{e6.row.bm25.q4b.fiqa} & \R{e6.row.rrf.q06zs.fiqa} & \R{e6.row.rrf.q06ft.fiqa} & \R{e6.row.rrf.bgezs.fiqa} & \R{e6.row.rrf.bgeft.fiqa} & \R{e6.row.rrf.knack.fiqa} & \R{e6.row.rrf.q4b.fiqa} \\
    NFCorpus & \R{e6.row.bm25.q06zs.nfcorpus} & \R{e6.row.bm25.q06ft.nfcorpus} & \R{e6.row.bm25.bgezs.nfcorpus} & \R{e6.row.bm25.bgeft.nfcorpus} & \R{e6.row.bm25.knack.nfcorpus} & \R{e6.row.bm25.q4b.nfcorpus} & \R{e6.row.rrf.q06zs.nfcorpus} & \R{e6.row.rrf.q06ft.nfcorpus} & \R{e6.row.rrf.bgezs.nfcorpus} & \R{e6.row.rrf.bgeft.nfcorpus} & \R{e6.row.rrf.knack.nfcorpus} & \R{e6.row.rrf.q4b.nfcorpus} \\
    SciFact & \R{e6.row.bm25.q06zs.scifact} & \R{e6.row.bm25.q06ft.scifact} & \R{e6.row.bm25.bgezs.scifact} & \R{e6.row.bm25.bgeft.scifact} & \R{e6.row.bm25.knack.scifact} & \R{e6.row.bm25.q4b.scifact} & \R{e6.row.rrf.q06zs.scifact} & \R{e6.row.rrf.q06ft.scifact} & \R{e6.row.rrf.bgezs.scifact} & \R{e6.row.rrf.bgeft.scifact} & \R{e6.row.rrf.knack.scifact} & \R{e6.row.rrf.q4b.scifact} \\
    HotpotQA$^\dagger$ & \R{e6.row.bm25.q06zs.hotpotqa} & \R{e6.row.bm25.q06ft.hotpotqa} & \R{e6.row.bm25.bgezs.hotpotqa} & \R{e6.row.bm25.bgeft.hotpotqa} & \R{e6.row.bm25.knack.hotpotqa} & \R{e6.row.bm25.q4b.hotpotqa} & \R{e6.row.rrf.q06zs.hotpotqa} & \R{e6.row.rrf.q06ft.hotpotqa} & \R{e6.row.rrf.bgezs.hotpotqa} & \R{e6.row.rrf.bgeft.hotpotqa} & \R{e6.row.rrf.knack.hotpotqa} & \R{e6.row.rrf.q4b.hotpotqa} \\
    NQ$^\dagger$ & \R{e6.row.bm25.q06zs.nq} & \R{e6.row.bm25.q06ft.nq} & \R{e6.row.bm25.bgezs.nq} & \R{e6.row.bm25.bgeft.nq} & \R{e6.row.bm25.knack.nq} & \R{e6.row.bm25.q4b.nq} & \R{e6.row.rrf.q06zs.nq} & \R{e6.row.rrf.q06ft.nq} & \R{e6.row.rrf.bgezs.nq} & \R{e6.row.rrf.bgeft.nq} & \R{e6.row.rrf.knack.nq} & \R{e6.row.rrf.q4b.nq} \\
    SCIDOCS$^\S$ & \R{e6.row.bm25.q06zs.scidocs} & \R{e6.row.bm25.q06ft.scidocs} & \R{e6.row.bm25.bgezs.scidocs} & \R{e6.row.bm25.bgeft.scidocs} & \R{e6.row.bm25.knack.scidocs} & \R{e6.row.bm25.q4b.scidocs} & \R{e6.row.rrf.q06zs.scidocs} & \R{e6.row.rrf.q06ft.scidocs} & \R{e6.row.rrf.bgezs.scidocs} & \R{e6.row.rrf.bgeft.scidocs} & \R{e6.row.rrf.knack.scidocs} & \R{e6.row.rrf.q4b.scidocs} \\
    ArguAna$^\S$ & \R{e6.row.bm25.q06zs.arguana} & \R{e6.row.bm25.q06ft.arguana} & \R{e6.row.bm25.bgezs.arguana} & \R{e6.row.bm25.bgeft.arguana} & \R{e6.row.bm25.knack.arguana} & \R{e6.row.bm25.q4b.arguana} & \R{e6.row.rrf.q06zs.arguana} & \R{e6.row.rrf.q06ft.arguana} & \R{e6.row.rrf.bgezs.arguana} & \R{e6.row.rrf.bgeft.arguana} & \R{e6.row.rrf.knack.arguana} & \R{e6.row.rrf.q4b.arguana} \\
    FEVER & \R{e6.row.bm25.q06zs.fever} & \R{e6.row.bm25.q06ft.fever} & \R{e6.row.bm25.bgezs.fever} & \R{e6.row.bm25.bgeft.fever} & \R{e6.row.bm25.knack.fever} & \R{e6.row.bm25.q4b.fever} & \R{e6.row.rrf.q06zs.fever} & \R{e6.row.rrf.q06ft.fever} & \R{e6.row.rrf.bgezs.fever} & \R{e6.row.rrf.bgeft.fever} & \R{e6.row.rrf.knack.fever} & \R{e6.row.rrf.q4b.fever} \\
    Mr.TyDi-ar$^\dagger$ & \R{e6.row.bm25.q06zs.mrtydi_ar} & \R{e6.row.bm25.q06ft.mrtydi_ar} & \R{e6.row.bm25.bgezs.mrtydi_ar} & \R{e6.row.bm25.bgeft.mrtydi_ar} & \R{e6.row.bm25.knack.mrtydi_ar} & \R{e6.row.bm25.q4b.mrtydi_ar} & \R{e6.row.rrf.q06zs.mrtydi_ar} & \R{e6.row.rrf.q06ft.mrtydi_ar} & \R{e6.row.rrf.bgezs.mrtydi_ar} & \R{e6.row.rrf.bgeft.mrtydi_ar} & \R{e6.row.rrf.knack.mrtydi_ar} & \R{e6.row.rrf.q4b.mrtydi_ar} \\
    Mr.TyDi-fi$^\dagger$ & \R{e6.row.bm25.q06zs.mrtydi_fi} & \R{e6.row.bm25.q06ft.mrtydi_fi} & \R{e6.row.bm25.bgezs.mrtydi_fi} & \R{e6.row.bm25.bgeft.mrtydi_fi} & \R{e6.row.bm25.knack.mrtydi_fi} & \R{e6.row.bm25.q4b.mrtydi_fi} & \R{e6.row.rrf.q06zs.mrtydi_fi} & \R{e6.row.rrf.q06ft.mrtydi_fi} & \R{e6.row.rrf.bgezs.mrtydi_fi} & \R{e6.row.rrf.bgeft.mrtydi_fi} & \R{e6.row.rrf.knack.mrtydi_fi} & \R{e6.row.rrf.q4b.mrtydi_fi} \\
    LoTTE-science$^\S$ & \R{e6.row.bm25.q06zs.lotte_science} & \R{e6.row.bm25.q06ft.lotte_science} & \R{e6.row.bm25.bgezs.lotte_science} & \R{e6.row.bm25.bgeft.lotte_science} & \R{e6.row.bm25.knack.lotte_science} & \R{e6.row.bm25.q4b.lotte_science} & \R{e6.row.rrf.q06zs.lotte_science} & \R{e6.row.rrf.q06ft.lotte_science} & \R{e6.row.rrf.bgezs.lotte_science} & \R{e6.row.rrf.bgeft.lotte_science} & \R{e6.row.rrf.knack.lotte_science} & \R{e6.row.rrf.q4b.lotte_science} \\
    \midrule
    \multicolumn{13}{@{}l}{\textit{Means, every reranker on the first-stage top \dcRrDepth{} (\sysname{} on its own \dcRrNc{}-pool shortlist)}} \\
    All \dcRrRows{} & \R{e6.bm25.k100.all14.q06zs} & \R{e6.bm25.k100.all14.q06ft} & \R{e6.bm25.k100.all14.bgezs} & \R{e6.bm25.k100.all14.bgeft} & \R{e6.bm25.k100.all14.knack} & \R{e6.bm25.k100.all14.q4b} & \R{e6.rrf.k100.all14.q06zs} & \R{e6.rrf.k100.all14.q06ft} & \R{e6.rrf.k100.all14.bgezs} & \R{e6.rrf.k100.all14.bgeft} & \R{e6.rrf.k100.all14.knack} & \R{e6.rrf.k100.all14.q4b} \\
    \R{e6.meta.nseen} seen$^\dagger$ & \R{e6.bm25.k100.seen7.q06zs} & \R{e6.bm25.k100.seen7.q06ft} & \R{e6.bm25.k100.seen7.bgezs} & \R{e6.bm25.k100.seen7.bgeft} & \R{e6.bm25.k100.seen7.knack} & \R{e6.bm25.k100.seen7.q4b} & \R{e6.rrf.k100.seen7.q06zs} & \R{e6.rrf.k100.seen7.q06ft} & \R{e6.rrf.k100.seen7.bgezs} & \R{e6.rrf.k100.seen7.bgeft} & \R{e6.rrf.k100.seen7.knack} & \R{e6.rrf.k100.seen7.q4b} \\
    \R{e6.meta.nood} OOD & \R{e6.bm25.k100.ood7.q06zs} & \R{e6.bm25.k100.ood7.q06ft} & \R{e6.bm25.k100.ood7.bgezs} & \R{e6.bm25.k100.ood7.bgeft} & \R{e6.bm25.k100.ood7.knack} & \R{e6.bm25.k100.ood7.q4b} & \R{e6.rrf.k100.ood7.q06zs} & \R{e6.rrf.k100.ood7.q06ft} & \R{e6.rrf.k100.ood7.bgezs} & \R{e6.rrf.k100.ood7.bgeft} & \R{e6.rrf.k100.ood7.knack} & \R{e6.rrf.k100.ood7.q4b} \\
    \multicolumn{13}{@{}l}{\textit{Means, every reranker on the first-stage top \dcK{} (\sysname{} reads the same top \dcK{})}} \\
    All \dcRrRows{} & \R{e6.bm25.k50.all14.q06zs} & \R{e6.bm25.k50.all14.q06ft} & \R{e6.bm25.k50.all14.bgezs} & \R{e6.bm25.k50.all14.bgeft} & \R{e6.bm25.k50.all14.knack50} & \R{e6.bm25.k50.all14.q4b} & \R{e6.rrf.k50.all14.q06zs} & \R{e6.rrf.k50.all14.q06ft} & \R{e6.rrf.k50.all14.bgezs} & \R{e6.rrf.k50.all14.bgeft} & \R{e6.rrf.k50.all14.knack50} & \R{e6.rrf.k50.all14.q4b} \\
    \R{e6.meta.nseen} seen$^\dagger$ & \R{e6.bm25.k50.seen7.q06zs} & \R{e6.bm25.k50.seen7.q06ft} & \R{e6.bm25.k50.seen7.bgezs} & \R{e6.bm25.k50.seen7.bgeft} & \R{e6.bm25.k50.seen7.knack50} & \R{e6.bm25.k50.seen7.q4b} & \R{e6.rrf.k50.seen7.q06zs} & \R{e6.rrf.k50.seen7.q06ft} & \R{e6.rrf.k50.seen7.bgezs} & \R{e6.rrf.k50.seen7.bgeft} & \R{e6.rrf.k50.seen7.knack50} & \R{e6.rrf.k50.seen7.q4b} \\
    \R{e6.meta.nood} OOD & \R{e6.bm25.k50.ood7.q06zs} & \R{e6.bm25.k50.ood7.q06ft} & \R{e6.bm25.k50.ood7.bgezs} & \R{e6.bm25.k50.ood7.bgeft} & \R{e6.bm25.k50.ood7.knack50} & \R{e6.bm25.k50.ood7.q4b} & \R{e6.rrf.k50.ood7.q06zs} & \R{e6.rrf.k50.ood7.q06ft} & \R{e6.rrf.k50.ood7.bgezs} & \R{e6.rrf.k50.ood7.bgeft} & \R{e6.rrf.k50.ood7.knack50} & \R{e6.rrf.k50.ood7.q4b} \\
    \bottomrule
  \end{tabular}}
  \caption{\textbf{Offline cross-encoder fine-tuning on \sysname{}'s online teacher labels} (nDCG@\dcRrMetricK{},
  three-seed means). Q3-0.6B and BGE-0.6B denote zero-shot Qwen3-Reranker-0.6B and bge-reranker-v2-m3, and \textit{(dist.)} columns distill
  them offline on the \R{e6.meta.labels.min} to \R{e6.meta.labels.max} queries per split scored online by \sysname{}'s
  Qwen3-Reranker-4B teacher. Per-split rows evaluate top \dcRrDepth{}. $^\dagger$In the Qwen3-Reranker offline training
  mix (seen). $^\S$Half-split test stream.}
  \label{tab:e6ft}
\end{table*}

\section{Component and hyperparameter ablations}
\label{app:loo}
\label{app:loopsens}
Table~\ref{tab:v15ablfull} expands Section~\ref{sec:mechabl} (Table~\ref{tab:v15abl}) across all seven trained ablation variants and
the zero-shot 0.8B baseline on the identical single-pass online loop (\R{tcalls.nstreams} streams per variant over
\R{tcalls.ndocs}-input streams, \R{tcalls.ndraws} seeds per benchmark across the \R{abl.tag.nsets} $>$\dcAllFit{}-tag dev/val
tagging benchmarks with the 27B teacher and \R{abl.rr.nsets} development passage-reranking benchmarks with the 4B
cross-encoder teacher). Every variant is paired per benchmark, seed and held-out validation input against full
\sysname{} in the same evaluation run, and all architectural decisions were locked on validation splits before any test
evaluation (Appendix~\ref{app:protocol}).
For the call-matched uniform variant, post-warm-up inputs are sampled uniformly using \sysname{}'s realized per-benchmark call count.
This matches total calls closely: \R{ablu.unif.tag.calls} vs.\ \R{ablu.ctrl.tag.calls} mean calls on tagging (\R{ablu.unif.tag.callgap}\% mean difference) and \R{ablu.unif.rr.calls} vs.\ \R{ablu.ctrl.rr.calls} on reranking (\R{ablu.unif.rr.callgap}\% mean difference).
Both tie on end-of-stream validation (\R{ablu.unif.tag.d} \R{ablu.unif.tag.ci} tagging, \R{ablu.unif.rr.d} \R{ablu.unif.rr.ci} reranking), while Eq.~\ref{eq:send} lifts live accuracy (\R{ablu.unif.tag.live.d} tagging, \R{ablu.unif.rr.live.d} reranking) without knowing stream length.
\begin{table*}[t]
  \centering\scriptsize
  \newcommand{\ablna}{\textemdash}
  \setlength{\tabcolsep}{4.8pt}
  \begin{tabular}{@{}l ccccccc@{}}
    \toprule
    Method / ablation & Val.\ $\Delta$ & 95\% interval & Harder-\R{abl.taghr.nsets} $\Delta$ & W / T / L & R@\dcK{} $\Delta$ & Live $\Delta$ & Early $\Delta$ \\
    \midrule
    \multicolumn{8}{@{}l}{\textbf{Panel A: \R{abl.tag.nsets} $>$\dcAllFit{}-tag dev/val tagging benchmarks} (\textit{plus \R{abl.taghr.nsets} harder tagging sets})} \\
    Zero-shot student & \R{ablu.zs.tag.d} & \R{ablu.zs.tag.ci} & \R{ablu.zs.taghr.d} & \R{ablu.zs.tag.wtl} & \R{ablu.zs.tag.r50.d} & \R{ablu.zs.tag.live.d} & \ablna{} \\
    Initial untrained state & \R{ablu.day0.tag.d} & \R{ablu.day0.tag.ci} & \R{ablu.day0.taghr.d} & \R{ablu.day0.tag.wtl} & \R{ablu.day0.tag.r50.d} & \ablna{} & \ablna{} \\
    \cmidrule(lr){1-8}
    \multicolumn{8}{@{}l}{\textit{Shared-backbone fetch (Section~\ref{sec:readout}, Eq.~\ref{eq:fetch})}} \\
    w/o \fetchhead{} (\sharedlist{}) & \R{ablu.nfh.tag.d} & \R{ablu.nfh.tag.ci} & \R{ablu.nfh.taghr.d} & \R{ablu.nfh.tag.wtl} & \R{ablu.nfh.tag.r50.d} & \R{ablu.nfh.tag.live.d} & \R{ablu.nfh.tag.c1200.d} \\
    \multicolumn{8}{@{}l}{\textit{Soft listwise distillation and multi-view \dcCand{}-way teacher pool (Sections~\ref{sec:loop} and~\ref{sec:loss})}} \\
    Hard-winner SFT (no soft KL) & \R{ablu.hard.tag.d} & \R{ablu.hard.tag.ci} & \R{ablu.hard.taghr.d} & \R{ablu.hard.tag.wtl} & \R{ablu.hard.tag.r50.d} & \R{ablu.hard.tag.live.d} & \R{ablu.hard.tag.c1200.d} \\
    Served-\dcK{} teacher pool ($|U_i|=\dcK{}$) & \R{ablu.s50.tag.d} & \R{ablu.s50.tag.ci} & \R{ablu.s50.taghr.d} & \R{ablu.s50.tag.wtl} & \R{ablu.s50.tag.r50.d} & \R{ablu.s50.tag.live.d} & \R{ablu.s50.tag.c1200.d} \\
    \multicolumn{8}{@{}l}{\textit{Single-pass linear-cost serving (Sections~\ref{sec:readout} and~\ref{sec:headloss})}} \\
    Exact full re-encoding & \R{ablu.exact2p.tag.d} & \R{ablu.exact2p.tag.ci} & \R{ablu.exact2p.taghr.d} & \R{ablu.exact2p.tag.wtl} & \R{ablu.exact2p.tag.r50.d} & \R{ablu.exact2p.tag.live.d} & \R{ablu.exact2p.tag.c1200.d} \\
    Single-pass w/o contextualizer \& $\delta$ & \R{ablu.noctx.tag.d} & \R{ablu.noctx.tag.ci} & \R{ablu.noctx.taghr.d} & \R{ablu.noctx.tag.wtl} & \R{ablu.noctx.tag.r50.d} & \R{ablu.noctx.tag.live.d} & \R{ablu.noctx.tag.c1200.d} \\
    \multicolumn{8}{@{}l}{\textit{Adaptive online teacher querying (Section~\ref{sec:loop}, Eq.~\ref{eq:send})}} \\
    Uniform random querying (call-matched) & \R{ablu.unif.tag.d} & \R{ablu.unif.tag.ci} & \R{ablu.unif.taghr.d} & \R{ablu.unif.tag.wtl} & \R{ablu.unif.tag.r50.d} & \R{ablu.unif.tag.live.d} & \R{ablu.unif.tag.c1200.d} \\
    \midrule
    \multicolumn{8}{@{}l}{\textbf{Panel B: \R{abl.rr.nsets} development passage-reranking benchmarks}} \\
    Zero-shot student & \R{ablu.zs.rr.d} & \R{ablu.zs.rr.ci} & \ablna{} & \R{ablu.zs.rr.wtl} & \R{ablu.zs.rr.r50.d} & \R{ablu.zs.rr.live.d} & \ablna{} \\
    Initial untrained state & \R{ablu.day0.rr.d} & \R{ablu.day0.rr.ci} & \ablna{} & \R{ablu.day0.rr.wtl} & \R{ablu.day0.rr.r50.d} & \ablna{} & \ablna{} \\
    \cmidrule(lr){1-8}
    \multicolumn{8}{@{}l}{\textit{Shared-backbone fetch (Section~\ref{sec:readout}, Eq.~\ref{eq:fetch})}} \\
    w/o \fetchhead{} (\sharedlist{}) & \R{ablu.nfh.rr.d} & \R{ablu.nfh.rr.ci} & \ablna{} & \R{ablu.nfh.rr.wtl} & \R{ablu.nfh.rr.r50.d} & \R{ablu.nfh.rr.live.d} & \R{ablu.nfh.rr.c1200.d} \\
    \multicolumn{8}{@{}l}{\textit{Soft listwise distillation and multi-view \dcCand{}-way teacher pool (Sections~\ref{sec:loop} and~\ref{sec:loss})}} \\
    Hard-winner SFT (no soft KL) & \R{ablu.hard.rr.d} & \R{ablu.hard.rr.ci} & \ablna{} & \R{ablu.hard.rr.wtl} & \R{ablu.hard.rr.r50.d} & \R{ablu.hard.rr.live.d} & \R{ablu.hard.rr.c1200.d} \\
    Served-\dcK{} teacher pool ($|U_i|=\dcK{}$) & \R{ablu.s50.rr.d} & \R{ablu.s50.rr.ci} & \ablna{} & \R{ablu.s50.rr.wtl} & \R{ablu.s50.rr.r50.d} & \R{ablu.s50.rr.live.d} & \R{ablu.s50.rr.c1200.d} \\
    \multicolumn{8}{@{}l}{\textit{Single-pass linear-cost serving (Sections~\ref{sec:readout} and~\ref{sec:headloss})}} \\
    Exact full re-encoding & \R{ablu.exact2p.rr.d} & \R{ablu.exact2p.rr.ci} & \ablna{} & \R{ablu.exact2p.rr.wtl} & \R{ablu.exact2p.rr.r50.d} & \R{ablu.exact2p.rr.live.d} & \R{ablu.exact2p.rr.c1200.d} \\
    Single-pass w/o contextualizer \& $\delta$ & \R{ablu.noctx.rr.d} & \R{ablu.noctx.rr.ci} & \ablna{} & \R{ablu.noctx.rr.wtl} & \R{ablu.noctx.rr.r50.d} & \R{ablu.noctx.rr.live.d} & \R{ablu.noctx.rr.c1200.d} \\
    \multicolumn{8}{@{}l}{\textit{Adaptive online teacher querying (Section~\ref{sec:loop}, Eq.~\ref{eq:send})}} \\
    Uniform random querying (call-matched) & \R{ablu.unif.rr.d} & \R{ablu.unif.rr.ci} & \ablna{} & \R{ablu.unif.rr.wtl} & \R{ablu.unif.rr.r50.d} & \R{ablu.unif.rr.live.d} & \R{ablu.unif.rr.c1200.d} \\
    \bottomrule
  \end{tabular}
  \caption{\textbf{Paired validation differences for Table~\ref{tab:v15abl}} across \R{abl.tag.nsets}
  $>$\dcAllFit{}-tag dev/val tagging benchmarks (Panel~A, accuracy or nDCG@5) and \R{abl.rr.nsets} development
  passage-reranking benchmarks (Panel~B, nDCG@\dcRrMetricK{}, higher is better, \R{tcalls.nstreams} streams per variant,
  \R{tcalls.ndraws} seeds, \R{tcalls.ndocs} inputs). Differences subtract each variant from full \sysname{} (levels in Table~\ref{tab:v15abl}). \textit{Harder-\R{abl.taghr.nsets}} covers the \R{abl.taghr.nsets} non-saturated tagging sets (BioDEX, MPST, MultiEURLEX L3, PubMed-MeSH, EURLEX-100, EURLex57K, and MAG-CS). We report run-cluster 95\% bootstrap intervals and benchmark wins, ties and losses. Early scores use \dcDevCalls{} inputs.}
  \label{tab:v15ablfull}
\end{table*}

Breaking the \R{abl.tag.nsets} $>$\dcAllFit{}-tag dev/val tagging benchmarks into the five development sets and eight validation sets shows similar trends across groups. In particular, retaining the \fetchhead{} adds \R{ablu.nfh.tagdev.d} on
development and \R{ablu.nfh.tagheld.d} on validation benchmarks, soft listwise KL adds \R{ablu.hard.tagdev.d} and
\R{ablu.hard.tagheld.d}, the contextualizer and upper-layer residual $\delta$ prevent collapse on both groups
(\R{ablu.noctx.tagdev.d} and \R{ablu.noctx.tagheld.d}), and adaptive teacher querying leads Uniform random querying on
live streams across both groups (\R{ablu.unif.tagdev.live.d} and \R{ablu.unif.tagheld.live.d}). The \dcCand{}-way teacher
pool concentrates its held-out validation gain on development benchmarks (\R{ablu.s50.tagdev.d} versus
\R{ablu.s50.tagheld.d}) while lifting final shortlist recall@\dcK{} on validation benchmarks by
\R{ablu.s50.tagheld.r50.d} (\R{ablu.s50.tagheld.r50.ci}). On live streams, single-pass \sysname{} trails exact
full re-encoding mainly on the six high-baseline-recall sets (\R{ablu.exact2p.tagceil.live.d}) and eight validation sets
(\R{ablu.exact2p.tagheld.live.d}), while full \sysname{} leads or ties on held-out validation across every subgroup
(\R{ablu.exact2p.tagdev.d} development, \R{ablu.exact2p.tagheld.d} validation, \R{ablu.exact2p.tagceil.d} high-baseline-recall).

Figure~\ref{fig:tcalls} plots the per-block and cumulative teacher queries spent by Eq.~\ref{eq:send} across all
\R{tcalls.nstreams} validation control streams. Front-loading queries during initial adaptation and tapering once
student-teacher agreement stabilizes brings cumulative spend to \R{tcalls.single.total.mean} (single-label) and
\R{tcalls.multi.total.mean} (multi-label) calls per stream, well below the \R{tcalls.ceil.total}-call rate-limiter
ceiling without requiring a known horizon.

\subsection{Serving throughput, folded weights and sub-component diagnostics}
\label{app:subcomp}
\KnackRepairTable

\paragraph{Must cache alignment track the student?}
We fork each run after 200 inputs. One branch freezes the contextualizer and $\delta$, while the other refits both. Both continue updating LoRA and the retrieval head. The same query policy can select different inputs, so Table~\ref{tab:knack-rone} measures the overall effect. Refitting improves mean validation scores on all 17 datasets. Recall@50 changes by only $+0.0005$ for tagging and $+0.0003$ for reranking, with both intervals spanning zero.

\paragraph{Separating retrieval from alignment.}
Table~\ref{tab:bankcheck} changes one component at a time. With the final student and fixed bank, replacing warm-up input and key projections with their final values raises recall. Holding the ordered warm-up shortlist fixed instead, replacing warm-up alignment with final alignment improves task scores. To control for training data, we also fit separate alignments to the warm-up and final students on the same 2,000 unqueried inputs collected after warm-up. Each student has lower divergence with its own alignment on all four datasets.

\paragraph{Frozen option reuse versus full option-bank refresh.}
Table~\ref{tab:e1bank} tests whether re-encoding both option keys $k_c$ and layer-\dcFetchLayer{} option states $H_c$ after every accepted student update improves quality over keeping the Day-0 bank frozen across EURLex57K, PubMed-MeSH, HotpotQA, and MS MARCO (\R{e13.e1.n_main_units} main runs across \dcSeedCount{} seeds and four variants, forked from the shared \dcWarm{}-input warm-up checkpoint over inputs \dcWarm{} to \dcDevDocs{}, plus \R{e13.e1.n_ctrl_units} continuous-run controls).
Full refresh with refitted alignment matches frozen reuse on every pooled and per-dataset validation metric (\R{e13.e1.all4.full_rep.val_d} across all four sets, doc CI \R{e13.e1.all4.full_rep.val_dci}, run-cluster CI \R{e13.e1.all4.full_rep.val_rci}).
However, it raises steady-state reranking update latency by \R{e13.e1.rr.upd_pct_min}\% to \R{e13.e1.rr.upd_pct_max}\% and stream GPU-hours by \R{e13.e1.rr.gpuh_pct_min}\% to \R{e13.e1.rr.gpuh_pct_max}\% (\R{e13.e1.msmarco.full_rep.corpus_s}~s, or \R{e13.e1.msmarco.corpus_h}~h per update analytically across MS MARCO's 8.84M passages).
Conversely, refreshing $k_c$ and $H_c$ without cache alignment collapses all four datasets (\R{e13.e1.all4.full_norep.val_d} pooled).
Readout KL vs.\ exact re-encoding jumps \R{e13.e1.kl.jump_min}$\times$ to \R{e13.e1.kl.jump_max}$\times$ (to \R{e13.e1.kl.norep_min}--\R{e13.e1.kl.norep_max}), confirming that cache alignment fixes missing cross-attention rather than LoRA staleness alone.
A paired seed-0 continuous-run control with a frozen bank on EURLex57K and MS MARCO shifts two-set validation by \R{e13.e1.all4.redo.val_d} \R{e13.e1.all4.redo.val_dci} (\R{e13.e1.all4.redo.c1200_d} at \dcDevCalls{} inputs, \R{e13.e1.all4.redo.live_d} live), confirming zero checkpoint-resume bias.

\begin{table*}[t]
  \centering\scriptsize
  \newcommand{\eonebar}{\textemdash}
  \setlength{\tabcolsep}{2.4pt}
  \resizebox{\textwidth}{!}{\begin{tabular}{@{}l l c c c c c c c c c c@{}}
    \toprule
    Scope & Bank \& alignment variant & Val.\ end & $\Delta$ Val.\ (doc / run 95\% CI) & Val.\ 1.2k & Live & KL (mean / end) & Bank (s/upd.: meas.\ / eager$^*$ / 8.84M$^*$) & Align.\ (s/upd.) & Update (s/upd.) & GPU-h & GPU / Host GiB \\
    \midrule
    \multicolumn{12}{@{}l}{\textbf{Panel A: Pooled three-seed summaries} (\textit{Tag-2: EURLex57K + PubMed-MeSH, RR-2: HotpotQA + MS MARCO, All-4: equal dataset weight})} \\
    Tag-2 & (1) Frozen + alignment (\sysname{}) & \R{e13.e1.tag2.froz.val} & \textit{ref} & \R{e13.e1.tag2.froz.c1200} & \R{e13.e1.tag2.froz.live} & \R{e13.e1.tag2.froz.kl_mean} / \R{e13.e1.tag2.froz.kl_end} & 0.00 / \eonebar{} / \eonebar{} & \R{e13.e1.tag2.froz.rep_s} & \R{e13.e1.tag2.froz.upd_s} & \R{e13.e1.tag2.froz.gpuh} & \R{e13.e1.tag2.froz.peak_gpu} / \R{e13.e1.tag2.froz.peak_host} \\
     & (2) Full refresh + alignment & \R{e13.e1.tag2.full_rep.val} & \R{e13.e1.tag2.full_rep.val_d} (\R{e13.e1.tag2.full_rep.val_dci} / \R{e13.e1.tag2.full_rep.val_rci}) & \R{e13.e1.tag2.full_rep.c1200} & \R{e13.e1.tag2.full_rep.live} & \R{e13.e1.tag2.full_rep.kl_mean} / \R{e13.e1.tag2.full_rep.kl_end} & \R{e13.e1.tag2.full_rep.bank_s} / \eonebar{} / \eonebar{} & \R{e13.e1.tag2.full_rep.rep_s} & \R{e13.e1.tag2.full_rep.upd_s} & \R{e13.e1.tag2.full_rep.gpuh} & \R{e13.e1.tag2.full_rep.peak_gpu} / \R{e13.e1.tag2.full_rep.peak_host} \\
     & (3) Full refresh, no alignment & \R{e13.e1.tag2.full_norep.val} & \R{e13.e1.tag2.full_norep.val_d} (\R{e13.e1.tag2.full_norep.val_dci} / \R{e13.e1.tag2.full_norep.val_rci}) & \R{e13.e1.tag2.full_norep.c1200} & \R{e13.e1.tag2.full_norep.live} & \R{e13.e1.tag2.full_norep.kl_mean} / \R{e13.e1.tag2.full_norep.kl_end} & \R{e13.e1.tag2.full_norep.bank_s} / \eonebar{} / \eonebar{} & \R{e13.e1.tag2.full_norep.rep_s} & \R{e13.e1.tag2.full_norep.upd_s} & \R{e13.e1.tag2.full_norep.gpuh} & \R{e13.e1.tag2.full_norep.peak_gpu} / \R{e13.e1.tag2.full_norep.peak_host} \\
     & (4) Keys refresh + alignment & \R{e13.e1.tag2.keys_rep.val} & \R{e13.e1.tag2.keys_rep.val_d} (\R{e13.e1.tag2.keys_rep.val_dci} / \R{e13.e1.tag2.keys_rep.val_rci}) & \R{e13.e1.tag2.keys_rep.c1200} & \R{e13.e1.tag2.keys_rep.live} & \R{e13.e1.tag2.keys_rep.kl_mean} / \R{e13.e1.tag2.keys_rep.kl_end} & \R{e13.e1.tag2.keys_rep.bank_s} / \eonebar{} / \eonebar{} & \R{e13.e1.tag2.keys_rep.rep_s} & \R{e13.e1.tag2.keys_rep.upd_s} & \R{e13.e1.tag2.keys_rep.gpuh} & \R{e13.e1.tag2.keys_rep.peak_gpu} / \R{e13.e1.tag2.keys_rep.peak_host} \\
    \cmidrule(lr){1-12}
    RR-2 & (1) Frozen + alignment (\sysname{}) & \R{e13.e1.rr2.froz.val} & \textit{ref} & \R{e13.e1.rr2.froz.c1200} & \R{e13.e1.rr2.froz.live} & \R{e13.e1.rr2.froz.kl_mean} / \R{e13.e1.rr2.froz.kl_end} & 0.00 / \eonebar{} / \eonebar{} & \R{e13.e1.rr2.froz.rep_s} & \R{e13.e1.rr2.froz.upd_s} & \R{e13.e1.rr2.froz.gpuh} & \R{e13.e1.rr2.froz.peak_gpu} / \R{e13.e1.rr2.froz.peak_host} \\
     & (2) Full refresh + alignment & \R{e13.e1.rr2.full_rep.val} & \R{e13.e1.rr2.full_rep.val_d} (\R{e13.e1.rr2.full_rep.val_dci} / \R{e13.e1.rr2.full_rep.val_rci}) & \R{e13.e1.rr2.full_rep.c1200} & \R{e13.e1.rr2.full_rep.live} & \R{e13.e1.rr2.full_rep.kl_mean} / \R{e13.e1.rr2.full_rep.kl_end} & \R{e13.e1.rr2.full_rep.bank_s} / \R{e13.e1.rr2.full_rep.eager_s} / \eonebar{} & \R{e13.e1.rr2.full_rep.rep_s} & \R{e13.e1.rr2.full_rep.upd_s} & \R{e13.e1.rr2.full_rep.gpuh} & \R{e13.e1.rr2.full_rep.peak_gpu} / \R{e13.e1.rr2.full_rep.peak_host} \\
     & (3) Full refresh, no alignment & \R{e13.e1.rr2.full_norep.val} & \R{e13.e1.rr2.full_norep.val_d} (\R{e13.e1.rr2.full_norep.val_dci} / \R{e13.e1.rr2.full_norep.val_rci}) & \R{e13.e1.rr2.full_norep.c1200} & \R{e13.e1.rr2.full_norep.live} & \R{e13.e1.rr2.full_norep.kl_mean} / \R{e13.e1.rr2.full_norep.kl_end} & \R{e13.e1.rr2.full_norep.bank_s} / \R{e13.e1.rr2.full_norep.eager_s} / \eonebar{} & \R{e13.e1.rr2.full_norep.rep_s} & \R{e13.e1.rr2.full_norep.upd_s} & \R{e13.e1.rr2.full_norep.gpuh} & \R{e13.e1.rr2.full_norep.peak_gpu} / \R{e13.e1.rr2.full_norep.peak_host} \\
     & (4) Keys refresh + alignment & \R{e13.e1.rr2.keys_rep.val} & \R{e13.e1.rr2.keys_rep.val_d} (\R{e13.e1.rr2.keys_rep.val_dci} / \R{e13.e1.rr2.keys_rep.val_rci}) & \R{e13.e1.rr2.keys_rep.c1200} & \R{e13.e1.rr2.keys_rep.live} & \R{e13.e1.rr2.keys_rep.kl_mean} / \R{e13.e1.rr2.keys_rep.kl_end} & \R{e13.e1.rr2.keys_rep.bank_s} / \R{e13.e1.rr2.keys_rep.eager_s} / \eonebar{} & \R{e13.e1.rr2.keys_rep.rep_s} & \R{e13.e1.rr2.keys_rep.upd_s} & \R{e13.e1.rr2.keys_rep.gpuh} & \R{e13.e1.rr2.keys_rep.peak_gpu} / \R{e13.e1.rr2.keys_rep.peak_host} \\
    \cmidrule(lr){1-12}
    \rowcolor{OwnCell}\textbf{All-4} & \textbf{(1) Frozen + alignment (\sysname{})} & \textbf{\R{e13.e1.all4.froz.val}} & \textit{ref} & \R{e13.e1.all4.froz.c1200} & \R{e13.e1.all4.froz.live} & \R{e13.e1.all4.froz.kl_mean} / \R{e13.e1.all4.froz.kl_end} & 0.00 / \eonebar{} / \eonebar{} & \R{e13.e1.all4.froz.rep_s} & \R{e13.e1.all4.froz.upd_s} & \textbf{\R{e13.e1.all4.froz.gpuh}} & \R{e13.e1.all4.froz.peak_gpu} / \R{e13.e1.all4.froz.peak_host} \\
     & (2) Full refresh + alignment & \R{e13.e1.all4.full_rep.val} & \R{e13.e1.all4.full_rep.val_d} (\R{e13.e1.all4.full_rep.val_dci} / \R{e13.e1.all4.full_rep.val_rci}) & \R{e13.e1.all4.full_rep.c1200} & \R{e13.e1.all4.full_rep.live} & \R{e13.e1.all4.full_rep.kl_mean} / \R{e13.e1.all4.full_rep.kl_end} & \R{e13.e1.all4.full_rep.bank_s} / \R{e13.e1.all4.full_rep.eager_s} / \eonebar{} & \R{e13.e1.all4.full_rep.rep_s} & \R{e13.e1.all4.full_rep.upd_s} & \R{e13.e1.all4.full_rep.gpuh} & \R{e13.e1.all4.full_rep.peak_gpu} / \R{e13.e1.all4.full_rep.peak_host} \\
     & (3) Full refresh, no alignment & \R{e13.e1.all4.full_norep.val} & \R{e13.e1.all4.full_norep.val_d} (\R{e13.e1.all4.full_norep.val_dci} / \R{e13.e1.all4.full_norep.val_rci}) & \R{e13.e1.all4.full_norep.c1200} & \R{e13.e1.all4.full_norep.live} & \R{e13.e1.all4.full_norep.kl_mean} / \R{e13.e1.all4.full_norep.kl_end} & \R{e13.e1.all4.full_norep.bank_s} / \R{e13.e1.all4.full_norep.eager_s} / \eonebar{} & \R{e13.e1.all4.full_norep.rep_s} & \R{e13.e1.all4.full_norep.upd_s} & \R{e13.e1.all4.full_norep.gpuh} & \R{e13.e1.all4.full_norep.peak_gpu} / \R{e13.e1.all4.full_norep.peak_host} \\
     & (4) Keys refresh + alignment & \R{e13.e1.all4.keys_rep.val} & \R{e13.e1.all4.keys_rep.val_d} (\R{e13.e1.all4.keys_rep.val_dci} / \R{e13.e1.all4.keys_rep.val_rci}) & \R{e13.e1.all4.keys_rep.c1200} & \R{e13.e1.all4.keys_rep.live} & \R{e13.e1.all4.keys_rep.kl_mean} / \R{e13.e1.all4.keys_rep.kl_end} & \R{e13.e1.all4.keys_rep.bank_s} / \R{e13.e1.all4.keys_rep.eager_s} / \eonebar{} & \R{e13.e1.all4.keys_rep.rep_s} & \R{e13.e1.all4.keys_rep.upd_s} & \R{e13.e1.all4.keys_rep.gpuh} & \R{e13.e1.all4.keys_rep.peak_gpu} / \R{e13.e1.all4.keys_rep.peak_host} \\
    \cmidrule(lr){1-12}
    2-set$^\dagger$ & \textit{Cont.\ ctrl.\ (frozen, seed 0)} & \R{e13.e1.all4.redo.val} & \R{e13.e1.all4.redo.val_d} (\R{e13.e1.all4.redo.val_dci} / \R{e13.e1.all4.redo.val_rci}) & \R{e13.e1.all4.redo.c1200} & \R{e13.e1.all4.redo.live} & \eonebar{} & 0.00 / \eonebar{} / \eonebar{} & \eonebar{} & \eonebar{} & \eonebar{} & \eonebar{} \\
    \midrule
    \multicolumn{12}{@{}l}{\textbf{Panel B: Per-benchmark three-seed breakdown} (\textit{steady-state alignment and update times over blocks 2 to 10 exclude first-call Triton compilation on block 1})} \\
    EURLex57K & (1) Frozen + alignment & \R{e13.e1.eurlex.froz.val} & \textit{ref} & \R{e13.e1.eurlex.froz.c1200} & \R{e13.e1.eurlex.froz.live} & \R{e13.e1.eurlex.froz.kl_mean} / \R{e13.e1.eurlex.froz.kl_end} & 0.00 / \eonebar{} / \eonebar{} & \R{e13.e1.eurlex.froz.rep_s} & \R{e13.e1.eurlex.froz.upd_s} & \R{e13.e1.eurlex.froz.gpuh} & \R{e13.e1.eurlex.froz.peak_gpu} / \R{e13.e1.eurlex.froz.peak_host} \\
     & (2) Full refresh + alignment & \R{e13.e1.eurlex.full_rep.val} & \R{e13.e1.eurlex.full_rep.val_d} (\R{e13.e1.eurlex.full_rep.val_dci} / \R{e13.e1.eurlex.full_rep.val_rci}) & \R{e13.e1.eurlex.full_rep.c1200} & \R{e13.e1.eurlex.full_rep.live} & \R{e13.e1.eurlex.full_rep.kl_mean} / \R{e13.e1.eurlex.full_rep.kl_end} & \R{e13.e1.eurlex.full_rep.bank_s} / \eonebar{} / \eonebar{} & \R{e13.e1.eurlex.full_rep.rep_s} & \R{e13.e1.eurlex.full_rep.upd_s} & \R{e13.e1.eurlex.full_rep.gpuh} & \R{e13.e1.eurlex.full_rep.peak_gpu} / \R{e13.e1.eurlex.full_rep.peak_host} \\
     & (3) Full refresh, no alignment & \R{e13.e1.eurlex.full_norep.val} & \R{e13.e1.eurlex.full_norep.val_d} (\R{e13.e1.eurlex.full_norep.val_dci} / \R{e13.e1.eurlex.full_norep.val_rci}) & \R{e13.e1.eurlex.full_norep.c1200} & \R{e13.e1.eurlex.full_norep.live} & \R{e13.e1.eurlex.full_norep.kl_mean} / \R{e13.e1.eurlex.full_norep.kl_end} & \R{e13.e1.eurlex.full_norep.bank_s} / \eonebar{} / \eonebar{} & \R{e13.e1.eurlex.full_norep.rep_s} & \R{e13.e1.eurlex.full_norep.upd_s} & \R{e13.e1.eurlex.full_norep.gpuh} & \R{e13.e1.eurlex.full_norep.peak_gpu} / \R{e13.e1.eurlex.full_norep.peak_host} \\
     & (4) Keys refresh + alignment & \R{e13.e1.eurlex.keys_rep.val} & \R{e13.e1.eurlex.keys_rep.val_d} (\R{e13.e1.eurlex.keys_rep.val_dci} / \R{e13.e1.eurlex.keys_rep.val_rci}) & \R{e13.e1.eurlex.keys_rep.c1200} & \R{e13.e1.eurlex.keys_rep.live} & \R{e13.e1.eurlex.keys_rep.kl_mean} / \R{e13.e1.eurlex.keys_rep.kl_end} & \R{e13.e1.eurlex.keys_rep.bank_s} / \eonebar{} / \eonebar{} & \R{e13.e1.eurlex.keys_rep.rep_s} & \R{e13.e1.eurlex.keys_rep.upd_s} & \R{e13.e1.eurlex.keys_rep.gpuh} & \R{e13.e1.eurlex.keys_rep.peak_gpu} / \R{e13.e1.eurlex.keys_rep.peak_host} \\
    \cmidrule(lr){1-12}
    PubMed-MeSH & (1) Frozen + alignment & \R{e13.e1.mesh.froz.val} & \textit{ref} & \R{e13.e1.mesh.froz.c1200} & \R{e13.e1.mesh.froz.live} & \R{e13.e1.mesh.froz.kl_mean} / \R{e13.e1.mesh.froz.kl_end} & 0.00 / \eonebar{} / \eonebar{} & \R{e13.e1.mesh.froz.rep_s} & \R{e13.e1.mesh.froz.upd_s} & \R{e13.e1.mesh.froz.gpuh} & \R{e13.e1.mesh.froz.peak_gpu} / \R{e13.e1.mesh.froz.peak_host} \\
     & (2) Full refresh + alignment & \R{e13.e1.mesh.full_rep.val} & \R{e13.e1.mesh.full_rep.val_d} (\R{e13.e1.mesh.full_rep.val_dci} / \R{e13.e1.mesh.full_rep.val_rci}) & \R{e13.e1.mesh.full_rep.c1200} & \R{e13.e1.mesh.full_rep.live} & \R{e13.e1.mesh.full_rep.kl_mean} / \R{e13.e1.mesh.full_rep.kl_end} & \R{e13.e1.mesh.full_rep.bank_s} / \eonebar{} / \eonebar{} & \R{e13.e1.mesh.full_rep.rep_s} & \R{e13.e1.mesh.full_rep.upd_s} & \R{e13.e1.mesh.full_rep.gpuh} & \R{e13.e1.mesh.full_rep.peak_gpu} / \R{e13.e1.mesh.full_rep.peak_host} \\
     & (3) Full refresh, no alignment & \R{e13.e1.mesh.full_norep.val} & \R{e13.e1.mesh.full_norep.val_d} (\R{e13.e1.mesh.full_norep.val_dci} / \R{e13.e1.mesh.full_norep.val_rci}) & \R{e13.e1.mesh.full_norep.c1200} & \R{e13.e1.mesh.full_norep.live} & \R{e13.e1.mesh.full_norep.kl_mean} / \R{e13.e1.mesh.full_norep.kl_end} & \R{e13.e1.mesh.full_norep.bank_s} / \eonebar{} / \eonebar{} & \R{e13.e1.mesh.full_norep.rep_s} & \R{e13.e1.mesh.full_norep.upd_s} & \R{e13.e1.mesh.full_norep.gpuh} & \R{e13.e1.mesh.full_norep.peak_gpu} / \R{e13.e1.mesh.full_norep.peak_host} \\
     & (4) Keys refresh + alignment & \R{e13.e1.mesh.keys_rep.val} & \R{e13.e1.mesh.keys_rep.val_d} (\R{e13.e1.mesh.keys_rep.val_dci} / \R{e13.e1.mesh.keys_rep.val_rci}) & \R{e13.e1.mesh.keys_rep.c1200} & \R{e13.e1.mesh.keys_rep.live} & \R{e13.e1.mesh.keys_rep.kl_mean} / \R{e13.e1.mesh.keys_rep.kl_end} & \R{e13.e1.mesh.keys_rep.bank_s} / \eonebar{} / \eonebar{} & \R{e13.e1.mesh.keys_rep.rep_s} & \R{e13.e1.mesh.keys_rep.upd_s} & \R{e13.e1.mesh.keys_rep.gpuh} & \R{e13.e1.mesh.keys_rep.peak_gpu} / \R{e13.e1.mesh.keys_rep.peak_host} \\
    \cmidrule(lr){1-12}
    HotpotQA & (1) Frozen + alignment & \R{e13.e1.hotpot.froz.val} & \textit{ref} & \R{e13.e1.hotpot.froz.c1200} & \R{e13.e1.hotpot.froz.live} & \R{e13.e1.hotpot.froz.kl_mean} / \R{e13.e1.hotpot.froz.kl_end} & 0.00 / \eonebar{} / \eonebar{} & \R{e13.e1.hotpot.froz.rep_s} & \R{e13.e1.hotpot.froz.upd_s} & \R{e13.e1.hotpot.froz.gpuh} & \R{e13.e1.hotpot.froz.peak_gpu} / \R{e13.e1.hotpot.froz.peak_host} \\
     & (2) Full refresh + alignment & \R{e13.e1.hotpot.full_rep.val} & \R{e13.e1.hotpot.full_rep.val_d} (\R{e13.e1.hotpot.full_rep.val_dci} / \R{e13.e1.hotpot.full_rep.val_rci}) & \R{e13.e1.hotpot.full_rep.c1200} & \R{e13.e1.hotpot.full_rep.live} & \R{e13.e1.hotpot.full_rep.kl_mean} / \R{e13.e1.hotpot.full_rep.kl_end} & \R{e13.e1.hotpot.full_rep.bank_s} / \R{e13.e1.hotpot.full_rep.eager_s} / \eonebar{} & \R{e13.e1.hotpot.full_rep.rep_s} & \R{e13.e1.hotpot.full_rep.upd_s} & \R{e13.e1.hotpot.full_rep.gpuh} & \R{e13.e1.hotpot.full_rep.peak_gpu} / \R{e13.e1.hotpot.full_rep.peak_host} \\
     & (3) Full refresh, no alignment & \R{e13.e1.hotpot.full_norep.val} & \R{e13.e1.hotpot.full_norep.val_d} (\R{e13.e1.hotpot.full_norep.val_dci} / \R{e13.e1.hotpot.full_norep.val_rci}) & \R{e13.e1.hotpot.full_norep.c1200} & \R{e13.e1.hotpot.full_norep.live} & \R{e13.e1.hotpot.full_norep.kl_mean} / \R{e13.e1.hotpot.full_norep.kl_end} & \R{e13.e1.hotpot.full_norep.bank_s} / \R{e13.e1.hotpot.full_norep.eager_s} / \eonebar{} & \R{e13.e1.hotpot.full_norep.rep_s} & \R{e13.e1.hotpot.full_norep.upd_s} & \R{e13.e1.hotpot.full_norep.gpuh} & \R{e13.e1.hotpot.full_norep.peak_gpu} / \R{e13.e1.hotpot.full_norep.peak_host} \\
     & (4) Keys refresh + alignment & \R{e13.e1.hotpot.keys_rep.val} & \R{e13.e1.hotpot.keys_rep.val_d} (\R{e13.e1.hotpot.keys_rep.val_dci} / \R{e13.e1.hotpot.keys_rep.val_rci}) & \R{e13.e1.hotpot.keys_rep.c1200} & \R{e13.e1.hotpot.keys_rep.live} & \R{e13.e1.hotpot.keys_rep.kl_mean} / \R{e13.e1.hotpot.keys_rep.kl_end} & \R{e13.e1.hotpot.keys_rep.bank_s} / \R{e13.e1.hotpot.keys_rep.eager_s} / \eonebar{} & \R{e13.e1.hotpot.keys_rep.rep_s} & \R{e13.e1.hotpot.keys_rep.upd_s} & \R{e13.e1.hotpot.keys_rep.gpuh} & \R{e13.e1.hotpot.keys_rep.peak_gpu} / \R{e13.e1.hotpot.keys_rep.peak_host} \\
    \cmidrule(lr){1-12}
    MS MARCO & (1) Frozen + alignment & \R{e13.e1.msmarco.froz.val} & \textit{ref} & \R{e13.e1.msmarco.froz.c1200} & \R{e13.e1.msmarco.froz.live} & \R{e13.e1.msmarco.froz.kl_mean} / \R{e13.e1.msmarco.froz.kl_end} & 0.00 / \eonebar{} / \eonebar{} & \R{e13.e1.msmarco.froz.rep_s} & \R{e13.e1.msmarco.froz.upd_s} & \R{e13.e1.msmarco.froz.gpuh} & \R{e13.e1.msmarco.froz.peak_gpu} / \R{e13.e1.msmarco.froz.peak_host} \\
     & (2) Full refresh + alignment & \R{e13.e1.msmarco.full_rep.val} & \R{e13.e1.msmarco.full_rep.val_d} (\R{e13.e1.msmarco.full_rep.val_dci} / \R{e13.e1.msmarco.full_rep.val_rci}) & \R{e13.e1.msmarco.full_rep.c1200} & \R{e13.e1.msmarco.full_rep.live} & \R{e13.e1.msmarco.full_rep.kl_mean} / \R{e13.e1.msmarco.full_rep.kl_end} & \R{e13.e1.msmarco.full_rep.bank_s} / \R{e13.e1.msmarco.full_rep.eager_s} / \R{e13.e1.msmarco.full_rep.corpus_s} & \R{e13.e1.msmarco.full_rep.rep_s} & \R{e13.e1.msmarco.full_rep.upd_s} & \R{e13.e1.msmarco.full_rep.gpuh} & \R{e13.e1.msmarco.full_rep.peak_gpu} / \R{e13.e1.msmarco.full_rep.peak_host} \\
     & (3) Full refresh, no alignment & \R{e13.e1.msmarco.full_norep.val} & \R{e13.e1.msmarco.full_norep.val_d} (\R{e13.e1.msmarco.full_norep.val_dci} / \R{e13.e1.msmarco.full_norep.val_rci}) & \R{e13.e1.msmarco.full_norep.c1200} & \R{e13.e1.msmarco.full_norep.live} & \R{e13.e1.msmarco.full_norep.kl_mean} / \R{e13.e1.msmarco.full_norep.kl_end} & \R{e13.e1.msmarco.full_norep.bank_s} / \R{e13.e1.msmarco.full_norep.eager_s} / \R{e13.e1.msmarco.full_norep.corpus_s} & \R{e13.e1.msmarco.full_norep.rep_s} & \R{e13.e1.msmarco.full_norep.upd_s} & \R{e13.e1.msmarco.full_norep.gpuh} & \R{e13.e1.msmarco.full_norep.peak_gpu} / \R{e13.e1.msmarco.full_norep.peak_host} \\
     & (4) Keys refresh + alignment & \R{e13.e1.msmarco.keys_rep.val} & \R{e13.e1.msmarco.keys_rep.val_d} (\R{e13.e1.msmarco.keys_rep.val_dci} / \R{e13.e1.msmarco.keys_rep.val_rci}) & \R{e13.e1.msmarco.keys_rep.c1200} & \R{e13.e1.msmarco.keys_rep.live} & \R{e13.e1.msmarco.keys_rep.kl_mean} / \R{e13.e1.msmarco.keys_rep.kl_end} & \R{e13.e1.msmarco.keys_rep.bank_s} / \R{e13.e1.msmarco.keys_rep.eager_s} / \R{e13.e1.msmarco.keys_rep.corpus_s} & \R{e13.e1.msmarco.keys_rep.rep_s} & \R{e13.e1.msmarco.keys_rep.upd_s} & \R{e13.e1.msmarco.keys_rep.gpuh} & \R{e13.e1.msmarco.keys_rep.peak_gpu} / \R{e13.e1.msmarco.keys_rep.peak_host} \\
    \bottomrule
  \end{tabular}}
  \caption{\textbf{Frozen Day-0 option bank versus full option-bank refresh} across EURLex57K, PubMed-MeSH, HotpotQA, and MS MARCO (\dcSeedCount{} seeds per variant, \R{e13.e1.n_main_units} main runs forked at input \dcWarm{} over \dcDevDocs{}-input streams, \R{e13.e1.boot} paired bootstrap replicates).
  $\Delta$ Val.\ subtracts Variant~(1) from each variant, reporting both item-level (doc) and run-cluster (run) 95\% intervals.
  \textit{KL} reports mean and final divergence vs.\ exact re-encoding (lower is better).
  \textit{s/upd.} denotes seconds per update; \textit{Align.} and \textit{Update (s/upd.)} average post-compile blocks 2 to 10.
  On reranking, passage refresh is lazy, so measured refresh time (\textit{meas.}) is already embedded inside \textit{Align.} and \textit{Update (s/upd.)} rather than additive.
  $^*$Analytical model estimates from measured per-passage encode rates (MS MARCO Variant~2: \R{e13.e1.rate.msm.key_us}~$\mu$s key and \R{e13.e1.rate.msm.state_us}~$\mu$s state, HotpotQA Variant~2: \R{e13.e1.rate.hp.key_us}~$\mu$s and \R{e13.e1.rate.hp.state_us}~$\mu$s) for an eager active-pool sweep (\textit{eager}) and MS MARCO's 8.84M-passage corpus (\textit{8.84M}, \R{e13.e1.msmarco.corpus_h}~h/update on Variant~2).
  $^\dagger$Equal-weight two-set continuous-run control (seed 0) on EURLex57K (\R{e13.e1.eurlex.redo.val_d}) and MS MARCO (\R{e13.e1.msmarco.redo.val_d}).}
  \label{tab:e1bank}
\end{table*}

\paragraph{Throughput.}
Full-validation serving throughput for each architecture in Table~\ref{tab:v15abl} (prewarmed option keys and lexical
tables, one untimed warm-up chunk, CUDA-synchronized passes and folded student LoRA plus upper-layer residual $\delta$)
shows that single-pass \sysname{} runs \R{ablu.lin.tag.speedup} times faster than exact full re-encoding on tagging and
\R{ablu.lin.rr.speedup} times faster on reranking. Merging the full-re-encoding
student LoRA into base weights matches unmerged LoRA hooks within numerical noise (\R{abl.exact2p.merge.tag.d}
\R{abl.exact2p.merge.tag.ci} on tagging and \R{abl.exact2p.merge.rr.d} \R{abl.exact2p.merge.rr.ci} on reranking, with
\R{abl.lin.tag.merge_eq}\% and \R{abl.lin.rr.merge_eq}\% identical top-one predictions), and pass-one retrieval agrees
with the single-pass shortlist on \R{abl.lin.tag.slate_set}\% and \R{abl.lin.rr.slate_set}\% of unordered option sets (Jaccard
\R{abl.lin.tag.slate_jac} and \R{abl.lin.rr.slate_jac}, with ordered differences restricted to near-tied bfloat16 fetch
scores on thousand-label vocabularies). Evaluated on identical final shortlists, single-pass serving matches folded
exact full re-encoding within \R{abl.exact2p.sameslates.tag.d} \R{abl.exact2p.sameslates.tag.ci} on tagging and
\R{abl.exact2p.sameslates.rr.d} \R{abl.exact2p.sameslates.rr.ci} on reranking. Even when shortlists are pre-computed
without timing pass-one retrieval, single-pass \sysname{} (\R{ablu.ctrl.tag.dps} docs/s and \R{ablu.ctrl.rr.dps} q/s)
remains faster than the standalone full-depth student (\R{ablu.exact2p.tag.reader_dps} docs/s and
\R{ablu.exact2p.rr.reader_dps} q/s) because option tokens traverse only upper decoder layers above layer \dcFetchLayer{}.

Supplementary sub-component ablations on the same \R{abl.tag.nsets} tagging and \R{abl.rr.nsets} reranking validation benchmarks isolate six internal design choices (\R{tcalls.ndocs}-input streams, \R{tcalls.ndraws} seeds).
Each variant is paired on the deployed codebase against a single-pass control matching Table~\ref{tab:v15abl}'s reference within \R{subablu.ctrld999t4.tag.d} \R{subablu.ctrld999t4.tag.ci} on tagging and \R{subablu.ctrld999t4.rr.d} \R{subablu.ctrld999t4.rr.ci} on reranking.

\paragraph{1. Contextualizer vs.\ residual $\delta$.}
Both parts of cache alignment contribute: full \sysname{} improves live-stream scores over a $\delta$-only variant by \R{subablu.deltaonly.tag.live.d} on tagging and \R{subablu.deltaonly.rr.live.d} on reranking while tying held-out validation (\R{subablu.deltaonly.tag.d} \R{subablu.deltaonly.tag.ci}, \R{subablu.deltaonly.rr.d} \R{subablu.deltaonly.rr.ci}).
It also beats a contextualizer-only variant (no $\delta$) on reranking validation (\R{subablu.ctxonly.rr.d} \R{subablu.ctxonly.rr.ci}), harder-\R{abl.taghr.nsets} tagging (\R{subablu.ctxonly.taghr.d} \R{subablu.ctxonly.taghr.ci}), and live streams (\R{subablu.ctxonly.tag.live.d} tagging, \R{subablu.ctxonly.rr.live.d} reranking; all-set tagging validation \R{subablu.ctxonly.tag.d} \R{subablu.ctxonly.tag.ci}).

\paragraph{2. Split layer (\dcFetchLayer{} vs.\ layer 3).}
Splitting at layer \dcFetchLayer{} outperforms an earlier split at layer 3 in recall, speed, and full-stream quality.
Layer \dcFetchLayer{} raises shortlist recall@\dcK{} by \R{subablu.splitl3.tag.r50.d} on tagging and \R{subablu.splitl3.rr.r50.d} on reranking, and serves faster (\R{subablu.ctrl.tag.dps} vs.\ \R{subablu.splitl3.tag.dps} docs/s; \R{subablu.ctrl.rr.dps} vs.\ \R{subablu.splitl3.rr.dps} q/s) because option tokens traverse four fewer upper layers.
On short streams it matches layer 3 on validation (\R{subablu.splitl3.tag.d} \R{subablu.splitl3.tag.ci} tagging, \R{subablu.splitl3.rr.d} \R{subablu.splitl3.rr.ci} reranking; reranking calls \R{subablu.splitl3.rr.calls} vs.\ \R{subablu.ctrl.rr.calls}; live deltas \R{subablu.splitl3.tag.live.d}, \R{subablu.splitl3.rr.live.d}), while on full-stream sweeps layer \dcFetchLayer{} leads by \R{abl.lsweep30.tag.d} on tagging and \R{abl.lsweep30.rr.d} on reranking.

\paragraph{3. Token-level late interaction ($M_7$).}
Keeping $M_7$ in Eq.~\ref{eq:fetch} helps tagging without hurting reranking.
It lifts tagging recall@\dcK{} by \R{subablu.nom7.tag.r50.d} and held-out score by \R{subablu.nom7.tag.d} \R{subablu.nom7.tag.ci} (\R{subablu.nom7.taghr.d} harder-\R{abl.taghr.nsets}, \R{subablu.nom7.tag.live.d} live), while leaving reranking validation nearly flat (\R{subablu.nom7.rr.d} \R{subablu.nom7.rr.ci}).

\paragraph{4. Online key re-encoding.}
Frozen initial keys suffice: re-encoding option keys after every update leaves validation unchanged (\R{subablu.reenc.tag.d} \R{subablu.reenc.tag.ci} tagging, \R{subablu.reenc.rr.d} \R{subablu.reenc.rr.ci} reranking).
Doing so adds \R{subablu.reenc.rr.refresh_s}~s per update on reranking (\R{subablu.reenc.rr.refresh_total_s}~s over \R{subablu.reenc.n_rekeys} updates) and \R{subablu.reenc.tag.refresh_s}~s per update on tagging, vs.\ zero online re-encoding in \sysname{}.

\paragraph{5. Shared-backbone \fetchhead{} vs.\ two backbones.}
In an earlier two-backbone diagnostic motivating Table~\ref{tab:v15ablfull}'s \sharedlist{} variant, sharing one backbone beats a separate retrieval-plus-scoring pair by \R{abl.twobk.tag.d} \R{abl.twobk.tag.ci} on tagging and \R{abl.twobk.rr.d} \R{abl.twobk.rr.ci} on reranking (recall@\dcK{} gains of \R{abl.twobk.tag.r50.d} and \R{abl.twobk.rr.r50.d}).

\paragraph{6. Multi-label pick weights ($q_j$).}
Rank-based weights are a viable fallback when teacher token probabilities are unavailable.
Across the \R{subablu.meta.ntagm10} multi-label tagging sets (single-label uses direct letter readout and reranking uses pointwise cross-encoder probabilities), rank weights tie all-set validation (\R{subablu.rankw.tagm10.d} \R{subablu.rankw.tagm10.ci}), whereas token-probability weights add \R{subablu.rankw.taghr.d} on harder-\R{abl.taghr.nsets} validation and \R{subablu.rankw.tagm10.live.d} live.

\paragraph{Reinforcement learning.}
A policy gradient on the two-pass retrieval head changes recall by \R{lad.norl.r50.d} without a clear validation improvement (\R{lad.norl.d} \R{lad.norl.ci}).
Adding a listwise policy gradient to LoRA yields no clear tagging gain, and supervised training alone leads on reranking by \R{ablu.ctrlr.rr.d} \R{ablu.ctrlr.rr.ci}.
\subsection{Sub-component ablations on uncached scoring and prior internal scorers}
\label{app:priorart}
\label{app:koablate}
For design choices carried over unchanged from the two-pass variant and not re-ablated in Table~\ref{tab:v15ablfull},
Table~\ref{tab:priorart} records paired validation evidence at \dcDevCalls{} teacher labels without single-pass
contextualizer self-distillation. We omit two-pass rows already covered by Table~\ref{tab:v15ablfull} and the
sub-component diagnostics above (two-backbone pipeline, $M_7$ late interaction and pick weighting).

On the \R{lad.nsets} $>$\dcAllFit{}-tag dev/val sets, placing out-of-shortlist teacher picks into a random non-pick slot adds
\R{lad.notail.d} (run-cluster interval \R{lad.notail.ci}, shortlist recall shift \R{lad.notail.r50.d}). Replacing plain
forward KL with a supervised runner-up loss that ranks every teacher pick against the remaining options in sequence
\citep{xia2008listmle,bassam2025pld} ties plain KL (\R{lad.ko.d}, run-cluster interval \R{lad.ko.ci}, \R{lad.ko.wtl.w} wins,
\R{lad.ko.wtl.t} ties and \R{lad.ko.wtl.l} losses for plain KL), so we keep plain forward KL in Eq.~\ref{eq:kl}. Adding a
learned tag-name BM25 term to Eq.~\ref{eq:fetch} shifts tagging validation accuracy by \R{lad.bm25t.d} \R{lad.bm25t.ci}
across the \R{lad.nsets} sets and is omitted on tagging.

Replacing the semantic bilinear term of Eq.~\ref{eq:fetch} with prior in-model scorers confirms our four-signal head: an
\emph{ImpRAG-style scorer} \citep{zhang2025impragtitle} (layer-\dcFetchLayer{} dot product between the input's
final-token attention query and each candidate name's final-token key, trained on frozen lower-layer inputs so serving
stays single-pass) trails by \R{pa.imp.d}, and \emph{ReAtt's average-maximum attention scorer} \citep{jiang2022reatt}
trails by \R{pa.reatt.d}. On the five development sets, varying shortlist size $K$ around \dcK{} (evaluated under the
tied runner-up loss) shows that halving $K$ drops score by \R{lad.dev5.k25.d}, while raising $K$ to one and a half times
or twice \dcK{} or learning a dynamic per-input cutoff moves score by \R{lad.dev5.k75.d} to \R{lad.dev5.kdyn.d}. Finally,
asking the 27B teacher before serving to write offline tag synonyms shifts validation score by \R{sheet.eqbudget.d}
\R{sheet.eqbudget.ci} across the \R{sheet.eqbudget.nsets} sets where offline synonym calls fit inside a matched teacher
budget (one call per \R{sheet.tags.percall} tags), so \sysname{} initializes from raw candidate names alone.

\begin{table}[t]
  \centering\scriptsize
  \setlength{\tabcolsep}{2.2pt}
  \resizebox{\columnwidth}{!}{\begin{tabular}{@{}l p{0.31\columnwidth} c c c@{}}
    \toprule
    Modified choice & Alternative tested & $\Delta$ score & $\Delta$ recall & W / T / L \\
    \midrule
    \multicolumn{5}{@{}l}{\textit{Two-pass leave-one-out choices (\R{lad.nsets} validation sets, \dcDevCalls{} labels, ref.\ \R{lad.full.score}, recall \R{lad.full.r50})}} \\
    Without random replacement slot & out-of-shortlist picks in final slot & \R{lad.notail.d} & \R{lad.notail.r50.d} & \R{lad.notail.wtl.w}/\R{lad.notail.wtl.t}/\R{lad.notail.wtl.l} \\
    Without \fetchhead{} RL & supervised Eq.~\ref{eq:headloss} only on \fetchhead{} & \R{lad.norl.d} & \R{lad.norl.r50.d} & \R{lad.norl.wtl.w}/\R{lad.norl.wtl.t}/\R{lad.norl.wtl.l} \\
    Supervised runner-up KL & listwise loss also ordering runners-up & \R{lad.ko.d} & \R{lad.ko.r50.d} & \R{lad.ko.wtl.w}/\R{lad.ko.wtl.t}/\R{lad.ko.wtl.l} \\
    Sampled teacher pool & Plackett-Luce draws vs.\ deterministic 4-view pool & \R{lad.l13pl.d} & \R{lad.l13pl.r50.d} & \R{lad.l13pl.wtl.w}/\R{lad.l13pl.wtl.t}/\R{lad.l13pl.wtl.l} \\
    \midrule
    \multicolumn{5}{@{}l}{\textit{Controlled prior-art scorer swaps (\R{pa.nsets} validation sets, \dcDevCalls{} labels)}} \\
    ImpRAG-style scorer & layer-\dcFetchLayer{} final-token dot product & \R{pa.imp.d} & \R{pa.imp.r50.d} & \R{pa.imp.wtl.w}/\R{pa.imp.wtl.t}/\R{pa.imp.wtl.l} \\
    ReAtt avg-max scorer & ReAtt attention score on semantic term & \R{pa.reatt.d} & \R{pa.reatt.r50.d} & \R{pa.reatt.wtl.w}/\R{pa.reatt.wtl.t}/\R{pa.reatt.wtl.l} \\
    \midrule
    \multicolumn{5}{@{}l}{\textit{Shortlist capacity $K$ around \dcK{} (five development sets, tried minus \dcK{}, runner-up loss)}} \\
    Half as many & \dcK{} options halved & \R{lad.dev5.k25.d} & \textemdash{} & \textemdash{} \\
    One and a half times & \dcK{} increased by half & \R{lad.dev5.k75.d} & \textemdash{} & \textemdash{} \\
    Twice as many & \dcK{} doubled & \R{lad.dev5.k100.d} & \textemdash{} & \textemdash{} \\
    Dynamic $K$ per input & learned per-input cutoff & \R{lad.dev5.kdyn.d} & \textemdash{} & \textemdash{} \\
    \bottomrule
  \end{tabular}}
  \caption{\textbf{Validation ablations on the two-pass variant and prior in-model scorers} across multi-option tagging
  validation splits (accuracy or nDCG@5 and shortlist recall@\dcK{}, higher is better, three-seed mean at \dcDevCalls{}
  teacher labels without contextualizer self-distillation). Top two blocks report paired full two-pass variant minus
  modified arm (positive values favor the full variant) with per-set win/tie/loss counts (W/T/L). Bottom block reports
  tried shortlist size $K$ minus $K = \dcK{}$ across five development sets (dashes mark not applicable, no bold
  highlights).}
  \label{tab:priorart}
\end{table}

The adaptive online query schedule (\dcWarm{} warm-up inputs followed by blocks of \dcBlock{} inputs governed by
Eq.~\ref{eq:send} within the $\dcTbWallet{}B + \dcTbRate{}N$ post-warm-up call bound) and all student LoRA, \fetchhead{}
and contextualizer optimization hyperparameters (Appendix~\ref{app:loraloss}) are fixed across every benchmark without
per-task tuning. For example, on a \R{tcalls.ndocs}-input stream, the \R{tcalls.warm} warm-up calls, \R{tcalls.wallet}-call
starting wallet and nine refills of \R{tcalls.refill} cap the teacher at \R{tcalls.ceil.total} calls.

\section{Task differences at a fixed label budget}
\label{app:boundary}\label{app:knowledge}
For each offline probe we fit Qwen3.5-0.8B LoRA on fixed slates using direct 27B labels, a thinking teacher (generation for multi-label tasks), or gold labels. Training uses \R{k2.lim.nmin} to \R{k2.lim.nmax} examples with \numword{\R{k2.lim.seeds}} seeds. Table~\ref{tab:capbound} reports test means at the largest budget. Supplement S15 and Fig.~S2 give the dataset scores and curves.
\begin{table}[!t]
  \centering\scriptsize
  \setlength{\tabcolsep}{2.6pt}
  \begin{tabular}{@{}l c c c c@{}}
    \toprule
    Family (sets) & Frozen & 27B labels & Gold & 27B \\
    \midrule
    Language (\R{lim.kind.language.n}) & \R{lim.kind.language.frozen} & \R{lim.kind.language.P} & \textbf{\R{lim.kind.language.G}} & \R{lim.kind.language.teacher_P} \\
    Knowledge (\R{lim.kind.knowledge.n}) & \R{lim.kind.knowledge.frozen} & \R{lim.kind.knowledge.P} & \R{lim.kind.knowledge.G} & \textbf{\R{lim.kind.knowledge.teacher_P}} \\
    Logic CoT (\R{lim.kind.logic.n})\smash{$^{*}$} & \R{lim.kind.logic.frozen} & \R{lim.kind.logic.T} & \R{lim.kind.logic.G} & \textbf{\R{lim.kind.logic.teacher_T}} \\
    CLUTRR, weak teacher (\R{lim.kind.logic_bad_teacher.n}) & \R{lim.kind.logic_bad_teacher.frozen} & \R{lim.kind.logic_bad_teacher.P} & \textbf{\R{lim.kind.logic_bad_teacher.G}} & \R{lim.kind.logic_bad_teacher.teacher_P} \\
    \bottomrule
  \end{tabular}
  \caption{Offline test means on fixed options. Columns distinguish the frozen student, two student fits and the teacher. $^*$Thinking teacher.}
\label{tab:capbound}
\end{table}
\paragraph{Failure cases.}
On the knowledge exams \citep{wang2024mmlupro,pal2022medmcqa,clark2018arc,welbl2017sciq,mihaylov2018obqa}, even the gold-trained student trails 27B. On StepGame and ProofWriter \citep{shi2022stepgame,tafjord2021proofwriter}, the gap depends on whether the teacher can reason over multiple steps. CLUTRR \citep{sinha2019clutrr} illustrates a different problem. Gold labels help where the teacher itself is weak. These contrasts leave the roles of model size, training budget and decoding depth unresolved.

\subsection{Online checks and exploratory gates}\label{app:earlygate}
We count a configuration as successful when the teacher exceeds the initial student by at least \R{e2.thr.viable} and the student closes at least \R{e2.thr.closed_pct}\% of that gap.
This criterion holds for \R{e2.fam.know.npos} of \R{e2.fam.know.n} knowledge configurations, \R{e2.fam.logi_dir.npos} of \R{e2.fam.logi_dir.n} direct logic configurations and \R{e2.fam.logi_thk.npos} of \R{e2.fam.logi_thk.n} thinking logic configurations.
A small initial gap can also preclude success by definition.

The first gate checks whether the teacher improves on the initial student by at least \R{e2.thr.s1}. A gold-label check after \dcWarm{} queries yields leave-one-dataset-out accuracy \R{e2.rule.s1_g200.acc} \R{e2.rule.s1_g200.ci} against an always-distill baseline of \R{e2.rule.s1_g200.base}. Tagging summary rows use full-test gate proxies in place of a small labeled gate; replacing three proxies with disjoint \dcGoldGateMax{}-doc validation gates raises accuracy to \R{e2.sens.ctrl_rep.s1_g200.acc}. The thresholds in supplement S16 are exploratory.
\begin{table*}[t]
  \centering
  \fontsize{6.6}{7.6}\selectfont
  \setlength{\tabcolsep}{1.8pt}
  \begin{tabular}{@{}l l r c c >{\columncolor{OwnCell}}c c c c c c c c@{}}
    \toprule
    \multicolumn{13}{@{}l}{\textbf{Online results by teacher mode (\R{e2.meta.nnew_runs} new \sysname{} runs + Tagging (\R{e2.fam.tag.n}) and Reranking (\R{e2.fam.rr.n}) summaries)}} \\
    Stream (set : 27B mode) & Family & Calls & Day-0 & Teacher & \multicolumn{1}{c}{\cellcolor{OwnCell}Final} & Closed & Worth & Init.\ gap $g_1$ & Val.@\dcWarm{} & Val.@\dcCdStepA{} & Agree.\ $q_t$ & Asymp.\ $\hat{c}$ \\
    \midrule
    ARC : direct & knowledge & \R{e2.row.arc.direct.calls} & \R{e2.row.arc.direct.stu0} & \R{e2.row.arc.direct.teacher} & \R{e2.row.arc.direct.fin} & \R{e2.row.arc.direct.closed} & \R{e2.row.arc.direct.y} & \R{e2.row.arc.direct.g1} & \R{e2.row.arc.direct.g200} & \R{e2.row.arc.direct.g700} & \R{e2.row.arc.direct.qv1} & \R{e2.row.arc.direct.c500} \\
    ARC : thinking & knowledge & \R{e2.row.arc.thinking.calls} & \R{e2.row.arc.thinking.stu0} & \R{e2.row.arc.thinking.teacher} & \R{e2.row.arc.thinking.fin} & \R{e2.row.arc.thinking.closed} & \R{e2.row.arc.thinking.y} & \R{e2.row.arc.thinking.g1} & \R{e2.row.arc.thinking.g200} & \R{e2.row.arc.thinking.g700} & \R{e2.row.arc.thinking.qv1} & \R{e2.row.arc.thinking.c500} \\
    SciQ : direct & knowledge & \R{e2.row.sciq.direct.calls} & \R{e2.row.sciq.direct.stu0} & \R{e2.row.sciq.direct.teacher} & \R{e2.row.sciq.direct.fin} & \R{e2.row.sciq.direct.closed} & \R{e2.row.sciq.direct.y} & \R{e2.row.sciq.direct.g1} & \R{e2.row.sciq.direct.g200} & \R{e2.row.sciq.direct.g700} & \R{e2.row.sciq.direct.qv1} & \R{e2.row.sciq.direct.c500} \\
    SciQ : thinking & knowledge & \R{e2.row.sciq.thinking.calls} & \R{e2.row.sciq.thinking.stu0} & \R{e2.row.sciq.thinking.teacher} & \R{e2.row.sciq.thinking.fin} & \R{e2.row.sciq.thinking.closed} & \R{e2.row.sciq.thinking.y} & \R{e2.row.sciq.thinking.g1} & \R{e2.row.sciq.thinking.g200} & \R{e2.row.sciq.thinking.g700} & \R{e2.row.sciq.thinking.qv1} & \R{e2.row.sciq.thinking.c500} \\
    MMLU-Pro : direct & knowledge & \R{e2.row.mmlupro.direct.calls} & \R{e2.row.mmlupro.direct.stu0} & \R{e2.row.mmlupro.direct.teacher} & \R{e2.row.mmlupro.direct.fin} & \R{e2.row.mmlupro.direct.closed} & \R{e2.row.mmlupro.direct.y} & \R{e2.row.mmlupro.direct.g1} & \R{e2.row.mmlupro.direct.g200} & \R{e2.row.mmlupro.direct.g700} & \R{e2.row.mmlupro.direct.qv1} & \R{e2.row.mmlupro.direct.c500} \\
    MMLU-Pro : thinking & knowledge & \R{e2.row.mmlupro.thinking.calls} & \R{e2.row.mmlupro.thinking.stu0} & \R{e2.row.mmlupro.thinking.teacher} & \R{e2.row.mmlupro.thinking.fin} & \R{e2.row.mmlupro.thinking.closed} & \R{e2.row.mmlupro.thinking.y} & \R{e2.row.mmlupro.thinking.g1} & \R{e2.row.mmlupro.thinking.g200} & \R{e2.row.mmlupro.thinking.g700} & \R{e2.row.mmlupro.thinking.qv1} & \R{e2.row.mmlupro.thinking.c500} \\
    MedMCQA : direct & knowledge & \R{e2.row.medmcqa.direct.calls} & \R{e2.row.medmcqa.direct.stu0} & \R{e2.row.medmcqa.direct.teacher} & \R{e2.row.medmcqa.direct.fin} & \R{e2.row.medmcqa.direct.closed} & \R{e2.row.medmcqa.direct.y} & \R{e2.row.medmcqa.direct.g1} & \R{e2.row.medmcqa.direct.g200} & \R{e2.row.medmcqa.direct.g700} & \R{e2.row.medmcqa.direct.qv1} & \R{e2.row.medmcqa.direct.c500} \\
    MedMCQA : thinking & knowledge & \R{e2.row.medmcqa.thinking.calls} & \R{e2.row.medmcqa.thinking.stu0} & \R{e2.row.medmcqa.thinking.teacher} & \R{e2.row.medmcqa.thinking.fin} & \R{e2.row.medmcqa.thinking.closed} & \R{e2.row.medmcqa.thinking.y} & \R{e2.row.medmcqa.thinking.g1} & \R{e2.row.medmcqa.thinking.g200} & \R{e2.row.medmcqa.thinking.g700} & \R{e2.row.medmcqa.thinking.qv1} & \R{e2.row.medmcqa.thinking.c500} \\
    \cmidrule(lr){1-13}
    ProofWriter : direct & logic & \R{e2.row.proofwriter.direct.calls} & \R{e2.row.proofwriter.direct.stu0} & \R{e2.row.proofwriter.direct.teacher} & \R{e2.row.proofwriter.direct.fin} & \R{e2.row.proofwriter.direct.closed} & \textbf{\R{e2.row.proofwriter.direct.y}} & \R{e2.row.proofwriter.direct.g1} & \R{e2.row.proofwriter.direct.g200} & \R{e2.row.proofwriter.direct.g700} & \R{e2.row.proofwriter.direct.qv1} & \R{e2.row.proofwriter.direct.c500} \\
    StepGame : direct & logic & \R{e2.row.stepgame.direct.calls} & \R{e2.row.stepgame.direct.stu0} & \R{e2.row.stepgame.direct.teacher} & \R{e2.row.stepgame.direct.fin} & \R{e2.row.stepgame.direct.closed} & \textbf{\R{e2.row.stepgame.direct.y}} & \R{e2.row.stepgame.direct.g1} & \R{e2.row.stepgame.direct.g200} & \R{e2.row.stepgame.direct.g700} & \R{e2.row.stepgame.direct.qv1} & \R{e2.row.stepgame.direct.c500} \\
    CLUTRR : direct$^{\ast}$ & logic & \R{e2.row.clutrr.direct.calls} & \R{e2.row.clutrr.direct.stu0} & \R{e2.row.clutrr.direct.teacher} & \R{e2.row.clutrr.direct.fin} & \R{e2.row.clutrr.direct.closed} & \textbf{\R{e2.row.clutrr.direct.y}} & \R{e2.row.clutrr.direct.g1} & \R{e2.row.clutrr.direct.g200} & \R{e2.row.clutrr.direct.g700} & \R{e2.row.clutrr.direct.qv1} & \R{e2.row.clutrr.direct.c500} \\
    ProofWriter : thinking & logic & \R{e2.row.proofwriter.thinking.calls} & \R{e2.row.proofwriter.thinking.stu0} & \R{e2.row.proofwriter.thinking.teacher} & \R{e2.row.proofwriter.thinking.fin} & \R{e2.row.proofwriter.thinking.closed} & \R{e2.row.proofwriter.thinking.y} & \R{e2.row.proofwriter.thinking.g1} & \R{e2.row.proofwriter.thinking.g200} & \R{e2.row.proofwriter.thinking.g700} & \R{e2.row.proofwriter.thinking.qv1} & \R{e2.row.proofwriter.thinking.c500} \\
    StepGame : thinking & logic & \R{e2.row.stepgame.thinking.calls} & \R{e2.row.stepgame.thinking.stu0} & \R{e2.row.stepgame.thinking.teacher} & \R{e2.row.stepgame.thinking.fin} & \R{e2.row.stepgame.thinking.closed} & \R{e2.row.stepgame.thinking.y} & \R{e2.row.stepgame.thinking.g1} & \R{e2.row.stepgame.thinking.g200} & \R{e2.row.stepgame.thinking.g700} & \R{e2.row.stepgame.thinking.qv1} & \R{e2.row.stepgame.thinking.c500} \\
    CLUTRR : thinking$^{\ast}$ & logic & \R{e2.row.clutrr.thinking.calls} & \R{e2.row.clutrr.thinking.stu0} & \R{e2.row.clutrr.thinking.teacher} & \R{e2.row.clutrr.thinking.fin} & \R{e2.row.clutrr.thinking.closed} & \R{e2.row.clutrr.thinking.y} & \R{e2.row.clutrr.thinking.g1} & \R{e2.row.clutrr.thinking.g200} & \R{e2.row.clutrr.thinking.g700} & \R{e2.row.clutrr.thinking.qv1} & \R{e2.row.clutrr.thinking.c500} \\
    \cmidrule(lr){1-13}
    BANKING77 : direct (ctrl.)$^{\dagger}$ & language & \R{e2.ctrl.banking77.calls} & \R{e2.ctrl.banking77.stu0} & \R{e2.ctrl.banking77.teacher} & \R{e2.ctrl.banking77.fin} & \R{e2.ctrl.banking77.closed} & \textbf{\R{e2.ctrl.banking77.y}} & \R{e2.ctrl.banking77.g1} & \R{e2.ctrl.banking77.g200} & \R{e2.ctrl.banking77.g700} & \R{e2.ctrl.banking77.qv1} & \R{e2.ctrl.banking77.c500} \\
    CLINC150 : direct (ctrl.)$^{\dagger}$ & language & \R{e2.ctrl.clinc150.calls} & \R{e2.ctrl.clinc150.stu0} & \R{e2.ctrl.clinc150.teacher} & \R{e2.ctrl.clinc150.fin} & \R{e2.ctrl.clinc150.closed} & \textbf{\R{e2.ctrl.clinc150.y}} & \R{e2.ctrl.clinc150.g1} & \R{e2.ctrl.clinc150.g200} & \R{e2.ctrl.clinc150.g700} & \R{e2.ctrl.clinc150.qv1} & \R{e2.ctrl.clinc150.c500} \\
    EURLEX-100 : direct (ctrl.)$^{\dagger}$ & language & \R{e2.ctrl.eurlex100.calls} & \R{e2.ctrl.eurlex100.stu0} & \R{e2.ctrl.eurlex100.teacher} & \R{e2.ctrl.eurlex100.fin} & \R{e2.ctrl.eurlex100.closed} & \textbf{\R{e2.ctrl.eurlex100.y}} & \R{e2.ctrl.eurlex100.g1} & \R{e2.ctrl.eurlex100.g200} & \R{e2.ctrl.eurlex100.g700} & \R{e2.ctrl.eurlex100.qv1} & \R{e2.ctrl.eurlex100.c500} \\
    \midrule
    \textit{Tagging summary (\R{e2.fam.tag.n} sets)} & tagging & \R{ktf.grp.all19.labels} & \R{e2.fam.tag.stu0} & \R{e2.fam.tag.teacher} & \R{e2.fam.tag.fin} & \R{e2.fam.tag.closed_min}..\R{e2.fam.tag.closed_max} & \textbf{\R{e2.fam.tag.npos}/\R{e2.fam.tag.n}} & \R{e2.fam.tag.g1} & \textit{full test} & \textit{n/a} & \R{e2.fam.tag.qv1} & \textit{n/a} \\
    \textit{BM25 reranking summary (\R{e2.fam.rr.n} splits)} & rerank & \textit{stream} & \R{e2.fam.rr.stu0} & \R{e2.fam.rr.teacher} & \R{e2.fam.rr.fin} & \R{e2.fam.rr.closed_min}..\R{e2.fam.rr.closed_max} & \textbf{\R{e2.fam.rr.npos}/\R{e2.fam.rr.n}} & \R{e2.fam.rr.g1} & \textit{n/a} & \textit{n/a} & \R{e2.fam.rr.qv1} & \textit{n/a} \\
    \bottomrule
  \end{tabular}

\caption{Three-seed online means across task families. \textit{Closed}: fraction of the initial teacher-minus-Day-0 gap recovered; \textit{Worth}: meets the distillation criterion. \textit{Init.\ gap $g_1$}: initial \dcGoldGateMax{}-item teacher minus Day-0 score; \textit{Val.@\dcWarm{}}, \textit{Val.@\dcCdStepA{}}: \dcGoldGateMax{}-item labeled validation gate gap closure after \dcWarm{} and \dcCdStepA{} queries (\textit{full test}: full-test proxy on tagging summary); \textit{Agree.\ $q_t$}: label-free student-teacher agreement on the post-warm-up checkpoint ($\sim$\dcCdStepA{} inputs); \textit{Asymp.\ $\hat{c}$}: power-law agreement asymptote fitted at \dcBlock{} queries. $^{\ast}$Fails Stage~1 ($g_1 < \R{e2.thr.s1}$). $^{\dagger}$Disjoint \dcGoldGateMax{}-doc validation gates. Supplement S16 gives LODO decision rules and dataset-cluster bootstrap intervals.}
\label{tab:earlygate}
\end{table*}

\section{Serving costs and update delays}
\label{app:deploy}
\label{sec:deployshort}
\label{sec:deploy}
\label{sec:deployres}

\paragraph{Who serves during learning?}
The student serves from the first request in our evaluation. Operators may instead keep an incumbent in service while the student runs in shadow mode until it meets a quality threshold. They can also vary block size and update frequency or schedule promotion during low traffic. These choices change the cost and timing of adaptation. We do not evaluate these policies.

\paragraph{Option-bank reuse and multi-tenant serving.}
Successive student checkpoints share a single immutable option bank, letting operators promote or roll back checkpoints without rebuilding the bank or duplicating large option caches during rolling updates.
The same property lets $M \in \{1, 2, 4, 8\}$ independently adapted students sharing one frozen Qwen3.5-0.8B base model and inventory reuse a single read-only bank in GPU and host memory (Table~\ref{tab:e2multitenant}).
To isolate bank sharing from single-tenant weight folding, every tenant runs unmerged LoRA forward hooks on the shared base model in isolated subprocesses per workload and mode.
Across all \R{e13.e2.n_checks} paired tenant-query checks on EURLex57K ($|\mathcal{V}|=\R{data.eurlex57k.tags}$), CodiEsp ($|\mathcal{V}|=\R{data.codiesp.tags}$), and FiQA (\dcRrSample{} pre-indexed passages), shared-bank serving produces bitwise-exact probabilities ($\max|\Delta p|=\R{e13.e2.max_dp}$) while preserving saturated throughput (\R{e13.e2.m8.qps_min}$\times$ to \R{e13.e2.m8.qps_max}$\times$ at $M=8$).
At $M=8$, it cuts GPU allocation by \R{e13.e2.codiesp.m8.gpu_red}\% on CodiEsp (\R{e13.e2.codiesp.m8.gpu_saved_gib}~GiB saved) and \R{e13.e2.fiqa.m8.gpu_red}\% on FiQA (\R{e13.e2.fiqa.m8.gpu_saved_gib}~GiB GPU and \R{e13.e2.fiqa.m8.rss_saved_gib}~GiB host RSS saved).
Measured initialization speedups at $M=8$ (\R{e13.e2.eurlex.m8.init_x}$\times$, \R{e13.e2.codiesp.m8.init_x}$\times$, and \R{e13.e2.fiqa.m8.init_x}$\times$) are conservative lower bounds because shared mode ran first and absorbed Triton compilation (\R{e13.e2.eurlex.m8.warm_init_x}$\times$, \R{e13.e2.codiesp.m8.warm_init_x}$\times$, and \R{e13.e2.fiqa.m8.warm_init_x}$\times$ under warm caches).
Zero-copy bank views also preserve exact parity across historical checkpoints with distinct initial PCA or IDF tables.

\begin{table*}[t]
  \centering\scriptsize
  \setlength{\tabcolsep}{2.8pt}
  \resizebox{\textwidth}{!}{\begin{tabular}{@{}l c r r r r r r r c c c@{}}
    \toprule
    & & \multicolumn{2}{c}{Bank GPU (MiB)} & \multicolumn{2}{c}{Total GPU alloc.\ (GiB)} & \multicolumn{2}{c}{Host RSS (GiB)} & \multicolumn{2}{c}{Total init (s)} & \multicolumn{2}{c}{Saturated q/s (batch-1 p95 ms)} \\
    \cmidrule(lr){3-4}\cmidrule(lr){5-6}\cmidrule(lr){7-8}\cmidrule(lr){9-10}\cmidrule(l){11-12}
    Workload (per-tenant GPU) & $M$ & Shared & Replic.\ & Shared & Replic.\ & Shared & Replic.\ & Shared & Replic.\ & Shared & Replicated \\
    \midrule
    \multicolumn{12}{@{}l}{\textbf{Panel A: Measured single-H100 multi-tenant serving} (\textit{unmerged LoRA hooks, bitwise parity $\max|\Delta p| = \R{e13.e2.max_dp}$ across all \R{e13.e2.n_checks} checks})} \\
    EURLex57K ($|\mathcal{V}|=\R{data.eurlex57k.tags}$, \R{e13.e2.eurlex.tenant_mib}~MiB) & 1 & \R{e13.e2.eurlex.m1.sh.bank_mib} & \R{e13.e2.eurlex.m1.rp.bank_mib} & \R{e13.e2.eurlex.m1.sh.gpu_gib} & \R{e13.e2.eurlex.m1.rp.gpu_gib} & \R{e13.e2.eurlex.m1.sh.rss_gib} & \R{e13.e2.eurlex.m1.rp.rss_gib} & \R{e13.e2.eurlex.m1.sh.init_s} & \R{e13.e2.eurlex.m1.rp.init_s} & \R{e13.e2.eurlex.m1.sh.qps} (\R{e13.e2.eurlex.m1.sh.p95}) & \R{e13.e2.eurlex.m1.rp.qps} (\R{e13.e2.eurlex.m1.rp.p95}) \\
     & 2 & \R{e13.e2.eurlex.m2.sh.bank_mib} & \R{e13.e2.eurlex.m2.rp.bank_mib} & \R{e13.e2.eurlex.m2.sh.gpu_gib} & \R{e13.e2.eurlex.m2.rp.gpu_gib} & \R{e13.e2.eurlex.m2.sh.rss_gib} & \R{e13.e2.eurlex.m2.rp.rss_gib} & \R{e13.e2.eurlex.m2.sh.init_s} & \R{e13.e2.eurlex.m2.rp.init_s} & \R{e13.e2.eurlex.m2.sh.qps} (\R{e13.e2.eurlex.m2.sh.p95}) & \R{e13.e2.eurlex.m2.rp.qps} (\R{e13.e2.eurlex.m2.rp.p95}) \\
     & 4 & \R{e13.e2.eurlex.m4.sh.bank_mib} & \R{e13.e2.eurlex.m4.rp.bank_mib} & \R{e13.e2.eurlex.m4.sh.gpu_gib} & \R{e13.e2.eurlex.m4.rp.gpu_gib} & \R{e13.e2.eurlex.m4.sh.rss_gib} & \R{e13.e2.eurlex.m4.rp.rss_gib} & \R{e13.e2.eurlex.m4.sh.init_s} & \R{e13.e2.eurlex.m4.rp.init_s} & \R{e13.e2.eurlex.m4.sh.qps} (\R{e13.e2.eurlex.m4.sh.p95}) & \R{e13.e2.eurlex.m4.rp.qps} (\R{e13.e2.eurlex.m4.rp.p95}) \\
     & 8 & \textbf{\R{e13.e2.eurlex.m8.sh.bank_mib}} & \R{e13.e2.eurlex.m8.rp.bank_mib} & \textbf{\R{e13.e2.eurlex.m8.sh.gpu_gib}} & \R{e13.e2.eurlex.m8.rp.gpu_gib} & \textbf{\R{e13.e2.eurlex.m8.sh.rss_gib}} & \R{e13.e2.eurlex.m8.rp.rss_gib} & \textbf{\R{e13.e2.eurlex.m8.sh.init_s}} & \R{e13.e2.eurlex.m8.rp.init_s} & \R{e13.e2.eurlex.m8.sh.qps} (\R{e13.e2.eurlex.m8.sh.p95}) & \R{e13.e2.eurlex.m8.rp.qps} (\R{e13.e2.eurlex.m8.rp.p95}) \\
    \cmidrule(lr){1-12}
    CodiEsp ($|\mathcal{V}|=\R{data.codiesp.tags}$, \R{e13.e2.codiesp.tenant_mib}~MiB) & 1 & \R{e13.e2.codiesp.m1.sh.bank_mib} & \R{e13.e2.codiesp.m1.rp.bank_mib} & \R{e13.e2.codiesp.m1.sh.gpu_gib} & \R{e13.e2.codiesp.m1.rp.gpu_gib} & \R{e13.e2.codiesp.m1.sh.rss_gib} & \R{e13.e2.codiesp.m1.rp.rss_gib} & \R{e13.e2.codiesp.m1.sh.init_s} & \R{e13.e2.codiesp.m1.rp.init_s} & \R{e13.e2.codiesp.m1.sh.qps} (\R{e13.e2.codiesp.m1.sh.p95}) & \R{e13.e2.codiesp.m1.rp.qps} (\R{e13.e2.codiesp.m1.rp.p95}) \\
     & 2 & \R{e13.e2.codiesp.m2.sh.bank_mib} & \R{e13.e2.codiesp.m2.rp.bank_mib} & \R{e13.e2.codiesp.m2.sh.gpu_gib} & \R{e13.e2.codiesp.m2.rp.gpu_gib} & \R{e13.e2.codiesp.m2.sh.rss_gib} & \R{e13.e2.codiesp.m2.rp.rss_gib} & \R{e13.e2.codiesp.m2.sh.init_s} & \R{e13.e2.codiesp.m2.rp.init_s} & \R{e13.e2.codiesp.m2.sh.qps} (\R{e13.e2.codiesp.m2.sh.p95}) & \R{e13.e2.codiesp.m2.rp.qps} (\R{e13.e2.codiesp.m2.rp.p95}) \\
     & 4 & \R{e13.e2.codiesp.m4.sh.bank_mib} & \R{e13.e2.codiesp.m4.rp.bank_mib} & \R{e13.e2.codiesp.m4.sh.gpu_gib} & \R{e13.e2.codiesp.m4.rp.gpu_gib} & \R{e13.e2.codiesp.m4.sh.rss_gib} & \R{e13.e2.codiesp.m4.rp.rss_gib} & \R{e13.e2.codiesp.m4.sh.init_s} & \R{e13.e2.codiesp.m4.rp.init_s} & \R{e13.e2.codiesp.m4.sh.qps} (\R{e13.e2.codiesp.m4.sh.p95}) & \R{e13.e2.codiesp.m4.rp.qps} (\R{e13.e2.codiesp.m4.rp.p95}) \\
     & 8 & \textbf{\R{e13.e2.codiesp.m8.sh.bank_mib}} & \R{e13.e2.codiesp.m8.rp.bank_mib} & \textbf{\R{e13.e2.codiesp.m8.sh.gpu_gib}} & \R{e13.e2.codiesp.m8.rp.gpu_gib} & \textbf{\R{e13.e2.codiesp.m8.sh.rss_gib}} & \R{e13.e2.codiesp.m8.rp.rss_gib} & \textbf{\R{e13.e2.codiesp.m8.sh.init_s}} & \R{e13.e2.codiesp.m8.rp.init_s} & \R{e13.e2.codiesp.m8.sh.qps} (\R{e13.e2.codiesp.m8.sh.p95}) & \R{e13.e2.codiesp.m8.rp.qps} (\R{e13.e2.codiesp.m8.rp.p95}) \\
    \cmidrule(lr){1-12}
    FiQA rerank (\dcRrSample{} passages, \R{e13.e2.fiqa.tenant_mib}~MiB) & 1 & \R{e13.e2.fiqa.m1.sh.bank_mib} & \R{e13.e2.fiqa.m1.rp.bank_mib} & \R{e13.e2.fiqa.m1.sh.gpu_gib} & \R{e13.e2.fiqa.m1.rp.gpu_gib} & \R{e13.e2.fiqa.m1.sh.rss_gib} & \R{e13.e2.fiqa.m1.rp.rss_gib} & \R{e13.e2.fiqa.m1.sh.init_s} & \R{e13.e2.fiqa.m1.rp.init_s} & \R{e13.e2.fiqa.m1.sh.qps} (\R{e13.e2.fiqa.m1.sh.p95}) & \R{e13.e2.fiqa.m1.rp.qps} (\R{e13.e2.fiqa.m1.rp.p95}) \\
     & 2 & \R{e13.e2.fiqa.m2.sh.bank_mib} & \R{e13.e2.fiqa.m2.rp.bank_mib} & \R{e13.e2.fiqa.m2.sh.gpu_gib} & \R{e13.e2.fiqa.m2.rp.gpu_gib} & \R{e13.e2.fiqa.m2.sh.rss_gib} & \R{e13.e2.fiqa.m2.rp.rss_gib} & \R{e13.e2.fiqa.m2.sh.init_s} & \R{e13.e2.fiqa.m2.rp.init_s} & \R{e13.e2.fiqa.m2.sh.qps} (\R{e13.e2.fiqa.m2.sh.p95}) & \R{e13.e2.fiqa.m2.rp.qps} (\R{e13.e2.fiqa.m2.rp.p95}) \\
     & 4 & \R{e13.e2.fiqa.m4.sh.bank_mib} & \R{e13.e2.fiqa.m4.rp.bank_mib} & \R{e13.e2.fiqa.m4.sh.gpu_gib} & \R{e13.e2.fiqa.m4.rp.gpu_gib} & \R{e13.e2.fiqa.m4.sh.rss_gib} & \R{e13.e2.fiqa.m4.rp.rss_gib} & \R{e13.e2.fiqa.m4.sh.init_s} & \R{e13.e2.fiqa.m4.rp.init_s} & \R{e13.e2.fiqa.m4.sh.qps} (\R{e13.e2.fiqa.m4.sh.p95}) & \R{e13.e2.fiqa.m4.rp.qps} (\R{e13.e2.fiqa.m4.rp.p95}) \\
     & 8 & \textbf{\R{e13.e2.fiqa.m8.sh.bank_mib}} & \R{e13.e2.fiqa.m8.rp.bank_mib} & \textbf{\R{e13.e2.fiqa.m8.sh.gpu_gib}} & \R{e13.e2.fiqa.m8.rp.gpu_gib} & \textbf{\R{e13.e2.fiqa.m8.sh.rss_gib}} & \R{e13.e2.fiqa.m8.rp.rss_gib} & \textbf{\R{e13.e2.fiqa.m8.sh.init_s}} & \R{e13.e2.fiqa.m8.rp.init_s} & \R{e13.e2.fiqa.m8.sh.qps} (\R{e13.e2.fiqa.m8.sh.p95}) & \R{e13.e2.fiqa.m8.rp.qps} (\R{e13.e2.fiqa.m8.rp.p95}) \\
    \midrule
    \multicolumn{12}{@{}l}{\textbf{Panel B: Analytical H100-80GB tenant capacity$^*$} (\textit{extrapolated from measured footprints with 2.0~GiB allocator margin and peak activation headroom, not directly run above $M=8$})} \\
    \multicolumn{2}{@{}l}{\textit{EURLex57K ($|\mathcal{V}|=\R{data.eurlex57k.tags}$, meas.)}} & \multicolumn{6}{l}{Max tenants $M_{\max}$: \textbf{\R{e13.e2.cap.eurlex.sh}} shared vs.\ \R{e13.e2.cap.eurlex.rp} replicated (\textbf{\R{e13.e2.cap.eurlex.x}$\times$} density)} & \multicolumn{4}{l}{Small bank (\R{e13.e2.eurlex.m1.sh.bank_mib}~MiB), tenant weights dominate} \\
    \multicolumn{2}{@{}l}{\textit{CodiEsp ($|\mathcal{V}|=\R{data.codiesp.tags}$, meas.)}} & \multicolumn{6}{l}{Max tenants $M_{\max}$: \textbf{\R{e13.e2.cap.codiesp.sh}} shared vs.\ \R{e13.e2.cap.codiesp.rp} replicated (\textbf{\R{e13.e2.cap.codiesp.x2}$\times$} density)} & \multicolumn{4}{l}{\R{e13.e2.codiesp.m8.gpu_red}\% GPU saved at $M=8$ (\R{e13.e2.codiesp.m8.gpu_saved_gib}~GiB)} \\
    \multicolumn{2}{@{}l}{\textit{FiQA \dcRrSample{} (\R{e13.e2.cap.fiqa20k.bank_gib}~GiB bank, meas.)}} & \multicolumn{6}{l}{Max tenants $M_{\max}$: \textbf{\R{e13.e2.cap.fiqa.sh}} shared vs.\ \R{e13.e2.cap.fiqa.rp} replicated (\textbf{\R{e13.e2.cap.fiqa20k.x2}$\times$} density)} & \multicolumn{4}{l}{\R{e13.e2.fiqa.m8.gpu_red}\% GPU saved at $M=8$ (\R{e13.e2.fiqa.m8.gpu_saved_gib}~GiB)} \\
    \multicolumn{2}{@{}l}{\textit{FiQA \dcBankMax{}, uncapped GPU$^*$ (\R{e13.e2.cap.fiqa100k.bank_gib}~GiB)}} & \multicolumn{6}{l}{Max tenants $M_{\max}$: \textbf{\R{e13.e2.cap.fiqa100k.sh}} shared vs.\ \R{e13.e2.cap.fiqa100k.rp} replicated (\textbf{\R{e13.e2.cap.fiqa100k.x}$\times$} density)} & \multicolumn{4}{l}{Replicated exceeds 80~GB at $M=4$} \\
    \multicolumn{2}{@{}l}{\textit{FiQA \dcBankMax{} / 1M, 8~GiB GPU LRU$^*$}} & \multicolumn{6}{l}{Max tenants $M_{\max}$: \textbf{\R{e13.e2.cap.fiqa100k_lru.sh}} shared vs.\ \R{e13.e2.cap.fiqa100k_lru.rp} replicated (\textbf{\R{e13.e2.cap.fiqa100k_lru.x}$\times$} density)} & \multicolumn{4}{l}{Saves \R{e13.e2.cap.fiqa100k_lru.host_saved_gib}~GiB (\dcBankMax{}) and \R{e13.e2.cap.fiqa1m_lru.host_saved_gib}~GiB (1M) host RAM at $M=8$} \\
    \bottomrule
  \end{tabular}}
  \caption{\textbf{Multi-tenant serving with a shared immutable Day-0 option bank versus per-tenant replicated banks} on one NVIDIA H100 80GB GPU across $M \in \{1, 2, 4, 8\}$ distinct trained student checkpoints (eight distinct trained checkpoints per workload, unmerged LoRA forward hooks on one frozen Qwen3.5-0.8B base).
  Panel~A reports directly measured GPU bank memory, total steady-state GPU allocation, host RSS, initialization time (shared ran first per workload and absorbed residual Triton compilation, understating warm-cache init speedups of \R{e13.e2.eurlex.m8.warm_init_x}$\times$, \R{e13.e2.codiesp.m8.warm_init_x}$\times$, and \R{e13.e2.fiqa.m8.warm_init_x}$\times$ at $M=8$), saturated throughput with batch-1 p95 latency, and exact bitwise parity ($\max|\Delta p|=\R{e13.e2.max_dp}$).
  $^*$Panel~B extrapolates single-GPU tenant capacity analytically from Panel~A's measured base, bank, activation, and per-tenant footprints.}
  \label{tab:e2multitenant}
\end{table*}

\paragraph{Concurrent serving and fitting.}
In the delayed replay (Supplement, Table~S19), each request uses the most recently promoted checkpoint while labeling and fitting proceed in parallel with serving. A later promotion cannot improve predictions already served. At 10 inputs/s, only 500 seconds remain after warm-up in our fixed stream. This horizon limits how many requests can benefit from training.

\subsection{Speed, latency and cost}\label{app:speed}
\paragraph{How we measure speed.}
Throughput follows the offline scenario of MLPerf Inference \citep{reddi2020mlperf}: up to \dcUsbQ{} sampled test
documents (or reranking queries) per benchmark are dispatched in \dcUsbChunk{}-item chunks after one untimed
\dcUsbChunk{}-item warm-up chunk, packing length-sorted micro-batches up to \dcUsbTok{} tokens. Elapsed wall time runs
end to end from request dispatch to final ranking, including stage-one candidate retrieval (building the \sharedlist{}
or running the first-stage passage retriever for standalone baselines, and running the layer-\dcFetchLayer{}
\fetchhead{} plus contextualizer inside deployed \sysname{}). PyTorch serving setups time live stage-one retrieval and model
inference per chunk, whereas vLLM serving setups time model inference on pre-computed shortlists and add the benchmark's
PyTorch-measured stage-one time per item (verified within \R{e11.live.maxerr}\% of live-coupled vLLM serving on one GPU
in Appendix~\ref{app:fastdense}).

We time single requests after \dcUsbBOneWarm{} warm-ups and normalize multi-GPU node throughput by GPU count. Table~\ref{tab:arrival} varies request arrivals for a fixed serving model. It does not measure delays in training.
\paragraph{Latency under load.}\label{app:arrival} Offline speed queues every document at once, and one-at-a-time
latency has no queue at all. In between, we sent \R{btm.arr.n} test documents per set with random (Poisson) arrival
times at \R{btm.arr.f25}\% and \R{btm.arr.f50}\% of each system's own saturated rate, \sysname{} on one GPU
(\R{sys.arr.nsets} representative sets in the standalone \sysname{} server, or \R{btm.arr.knack.f25.p50}~ms median at \R{btm.arr.f25}\%
load on the \R{btm.nsets}-set MoE comparison suite) and each large model on one \R{mdl.glm.gpus}-GPU node across \R{btm.nsets} sets
(Table~\ref{tab:arrival}).
\begin{table}[t]
  \centering\scriptsize
  \setlength{\tabcolsep}{3.5pt}
  \begin{tabular}{@{}l c cc cc@{}}
    \toprule
    & one at & \multicolumn{2}{c}{\R{btm.arr.f25}\% load} & \multicolumn{2}{c}{\R{btm.arr.f50}\% load} \\
    \cmidrule(lr){3-4}\cmidrule(l){5-6}
    System & a time & median & p95 & median & p95 \\
    \midrule
    \sysname{}, deployed (one GPU) & \R{sys.arr.knack.one} & \R{sys.arr.knack.f25.p50} & \R{sys.arr.knack.f25.p95} & \R{sys.arr.knack.f50.p50} & \R{sys.arr.knack.f50.p95} \\
    GLM-5.3-Flash & \R{btm.arr.glm.one} & \R{btm.arr.glm.f25.p50} & \R{btm.arr.glm.f25.p95} & \R{btm.arr.glm.f50.p50} & \R{btm.arr.glm.f50.p95} \\
    Qwen3.8-Flash-Next & \R{btm.arr.fn.one} & \R{btm.arr.fn.f25.p50} & \R{btm.arr.fn.f25.p95} & \R{btm.arr.fn.f50.p50} & \R{btm.arr.fn.f50.p95} \\
    DeepSeek-V4.1-Flash & \R{btm.arr.ds.one} & \R{btm.arr.ds.f25.p50} & \R{btm.arr.ds.f25.p95} & \R{btm.arr.ds.f50.p50} & \R{btm.arr.ds.f50.p95} \\
    \bottomrule
  \end{tabular}
  \caption{\textbf{End-to-end latency (ms, lower is better) under Poisson arrivals} at \R{btm.arr.f25}\% and
    \R{btm.arr.f50}\% of each system's saturated rate (\R{btm.arr.n} docs/set, single timed run per set after warm-up).
    Values are cross-set medians of per-set median and p95 latency (\sysname{} on one H100 across \R{sys.arr.nsets}
    sets in the standalone \sysname{} server, frontier MoE models on one \R{mdl.glm.gpus}-GPU H100 node across
    \R{btm.nsets} sets).}
  \label{tab:arrival}
\end{table}

\paragraph{Projected cost.}\label{app:cost}
We sum GPU seconds for serving, teacher labels, LoRA updates, retrieval refits and alignment over the measured run. We charge only student inference for subsequent documents. Continued learning, teacher-first service or drift would change the projection.
\begin{table}[t]
  \centering\scriptsize
  \begin{tabular}{@{}lccc@{}}
    \toprule
    documents & GLM & DeepSeek & Flash-Next \\
    \midrule
    \R{rv.cost.n.10k} & \R{cost.glm.10k} & \R{cost.ds.10k} & \R{cost.fn.10k} \\
    \R{rv.cost.n.100k} & \R{cost.glm.100k} & \R{cost.ds.100k} & \R{cost.fn.100k} \\
    \R{rv.cost.n.1m} & \R{cost.glm.1m} & \R{cost.ds.1m} & \R{cost.fn.1m} \\
    \bottomrule
  \end{tabular}
  \caption{\textbf{Total GPU-time ratio (frontier inference over \sysname{} including online learning, higher favors
    \sysname{}).} Cross-set median across Table~\ref{tab:main1}'s \R{kf.lang19.n} benchmarks by stream length
    (three-seed \sysname{} training cost on one H100 plus 27B teacher labeling versus frontier single-pass inference
    on \R{mdl.glm.gpus} H100 GPUs). Values above one indicate that \sysname{} consumes less total GPU time per
    decision.}
  \label{tab:cost}
\end{table}

\paragraph{Serving as LoRA or merged.}\label{app:loraserve} A trained student can serve either with dynamic LoRA hooks
or with the student LoRA and upper-layer residual adapter merged directly into the base weights, which is the deployed
serving configuration. Re-evaluated with merged weights, predictions remain within the repeated-evaluation spread on
\R{sys.lt.c1.pass} of \R{sys.lt.nsets} sets (and within \R{sys.lt.eurlex57k.absd} nDCG@5 on the third).

\paragraph{Throughput and latency across benchmark subsets.} Reported \sysname{} serving throughputs reflect the
benchmark subset, document lengths, and label-pool sizes of each table's evaluation suite on the identical single-H100
PyTorch bf16 stack (Appendix~\ref{app:speed}). Table~\ref{tab:main1} averages \R{sf.knack.dps} docs/s across all
\R{kf.lang19.n} tagging benchmarks (including long-document biomedical and legal collections up to BioDEX and
MultiEURLEX L3, with batch-1 median latency \R{usb.t1.knack.p50.min} to \R{usb.t1.knack.p50.max}~ms).
Table~\ref{tab:frontier} averages \R{sf.knack.dps.s1} docs/s across its \numword{\R{usb.t2.nsets}}-benchmark prior-art
speed suite (where documents are shorter on average), Table~\ref{tab:v15abl} averages \R{ablu.ctrl.tag.dps} docs/s
across the \R{abl.tag.nsets} multi-option validation splits with prewarmed banks, and the \R{sys.arr.nsets}-set
framework arrival suite of Table~\ref{tab:arrival} spans \R{sys.lat.knack.min} to \R{sys.lat.knack.max}~ms in
one-at-a-time median latency (\R{sys.arr.knack.one}~ms cross-set median). Every speedup ratio in the main text is
based on its own benchmark subset.

\begin{table}[t]
  \centering\scriptsize
  \setlength{\tabcolsep}{2.4pt}
  \resizebox{\columnwidth}{!}{\begin{tabular}{@{}l l c c c c@{}}
    \toprule
    & Stage (one H100, bf16) & docs/s & batch-1 ms & Step & vLLM step \\
    \midrule
    S0 & 27B generation, \dcTestTok{} tokens & \R{e9.ladder.R0.dps} & \R{e9.ladder.R0.b1ms} & & \\
    S1 & 27B generation, \dcDocTok{} tokens & \R{e9.ladder.R1.dps} & \R{e9.ladder.R1.b1ms} & \R{e9.f_length}$\times$ & \R{e9.vgen.f_length}$\times$ \\
    S2 & 0.8B Distilled SFT, generation & \R{e9.ladder.R2.dps} & \R{e9.ladder.R2.b1ms} & \R{e9.f_modelsize}$\times$ & \R{e9.vgen.f_modelsize}$\times$ \\
    S2b & 0.8B zero-shot, letter readout & \R{e9.split.s2b.dps} & \R{e9.split.s2b.b1ms} & \R{e9.split.f_letter}$\times$ & \R{e9.split.vgen.f_letter}$\times$ \\
    S3 & 0.8B exact full re-encoding & \R{e9.ladder.R3.dps} & \R{e9.ladder.R3.b1ms} & \R{e9.split.f_inmodel}$\times$ & \R{e9.split.vgen.f_inmodel}$\times$ \\
    S4 & \sysname{}, one spliced pass & \R{e9.ladder.R4.dps} & \R{e9.ladder.R4.b1ms} & \R{e9.f_splicing}$\times$ & \R{e9.vgen.f_splicing}$\times$ \\
    \midrule
    & S4 over S0 (queued / batch-1) & & & \R{e9.total}$\times$ / \R{e9.total.b1}$\times$ & \R{e9.vgen.total}$\times$ / \R{e9.vgen.total.b1}$\times$ \\
    \bottomrule
  \end{tabular}}
  \caption{\textbf{Factorized single-GPU speedup ladder from generative 27B to single-pass \sysname{}} (end-to-end queued docs/s and batch-1 latency, geometric mean across four benchmarks in PyTorch bf16). Stages S0 to S2b include external \sharedlist{} stage-one time, whereas S3 and S4 replace it with the in-model \fetchhead{} (combined S2 to S3: \R{e9.f_letter_vs_gen}$\times$ PyTorch, \R{e9.vgen.f_letter_vs_gen}$\times$ vLLM). Model-only letter-versus-generation (S2 to S2b) is \R{e9.split.f_letter_mod}$\times$ in PyTorch and \R{e9.split.vgen.f_letter_mod}$\times$ in vLLM (\R{e9.split.vgen.s2.mod} to \R{e9.split.vgen.s2b.mod} docs/s, \R{e9.split.vgen.s2.e2e} to \R{e9.split.vgen.s2b.e2e} E2E). The vLLM column serves S0 to S2b on vLLM and S3 to S4 in PyTorch.}
  \label{tab:speedladder}
\end{table}
\begin{table}[t]
  \centering\scriptsize
  \setlength{\tabcolsep}{2.4pt}
  \resizebox{\columnwidth}{!}{\begin{tabular}{@{}l l c c c@{}}
    \toprule
    Model (one H100, bf16) & Engine & Model-only & End-to-end & \sysname{} speedup \\
    \midrule
    \multicolumn{5}{@{}l}{\textit{Tagging, docs/s, geometric mean over \numword{\R{e10.b.tag.nsets}} benchmarks}} \\
    \ModelKey{SwatchKnack}\textbf{\sysname{}}, one spliced pass & PyTorch & \R{e10.b.tag.knack.mod} & \textbf{\R{e10.b.tag.knack.e2e}} & \\
    Zero-shot 0.8B, letter readout & vLLM & \textbf{\R{e10.b.tag.zs.mod}} & \R{e10.b.tag.zs.e2e} & \R{e10.b.tag.zs.xmod}$\times$ / \R{e10.b.tag.zs.xe2e}$\times$ \\
    0.8B Distilled SFT, generation & vLLM & \R{e10.b.tag.seqkd.mod} & \R{e10.b.tag.seqkd.e2e} & \R{e10.b.tag.seqkd.xmod}$\times$ / \R{e10.b.tag.seqkd.xe2e}$\times$ \\
    Exact full re-encoding (0.8B) & PyTorch & \R{e10.b.tag.exact.mod} & \R{e10.b.tag.exact.e2e} & \R{e10.b.tag.exact.xmod}$\times$ / \R{e10.b.tag.exact.xe2e}$\times$ \\
    Qwen3.5-9B, letter readout & vLLM & \R{e10.b.tag.q9b.mod} & \R{e10.b.tag.q9b.e2e} & \R{e10.b.tag.q9b.xmod}$\times$ / \R{e10.b.tag.q9b.xe2e}$\times$ \\
    27B, letter readout & vLLM & \R{e10.b.tag.q27b.mod} & \R{e10.b.tag.q27b.e2e} & \R{e10.b.tag.q27b.xmod}$\times$ / \R{e10.b.tag.q27b.xe2e}$\times$ \\
    27B, generation & vLLM & \R{e10.b.tag.gen27.mod} & \R{e10.b.tag.gen27.e2e} & \R{e10.b.tag.gen27.xmod}$\times$ / \R{e10.b.tag.gen27.xe2e}$\times$ \\
    Qwen3-Reranker-4B, pointwise over \dcK{} & vLLM & \R{e10.b.tag.qrr4.mod} & \R{e10.b.tag.qrr4.e2e} & \R{e10.b.tag.qrr4.xmod}$\times$ / \R{e10.b.tag.qrr4.xe2e}$\times$ \\
    \midrule
    \multicolumn{5}{@{}l}{\textit{Reranking top \dcK{}, queries/s, geometric mean over MS MARCO, HotpotQA, SciFact}} \\
    bge-reranker-v2-m3$^{a}$ & PyTorch & \R{e10.b.rr.bgerr.mod} & \textbf{\R{e10.b.rr.bgerr.e2e}} & \R{e10.b.rr.bgerr.xmod}$\times$ / \R{e10.b.rr.bgerr.xe2e}$\times$ \\
    Zero-shot 0.8B, letter readout & vLLM & \textbf{\R{e10.b.rr.zs.mod}} & \R{e10.b.rr.zs.e2e} & \R{e10.b.rr.zs.xmod}$\times$ / \R{e10.b.rr.zs.xe2e}$\times$ \\
    \ModelKey{SwatchKnack}\textbf{\sysname{}}, one spliced pass & PyTorch & \R{e10.b.rr.knack.mod} & \R{e10.b.rr.knack.e2e} & \\
    Qwen3-Reranker-0.6B & vLLM & \R{e10.b.rr.qrr06.mod} & \R{e10.b.rr.qrr06.e2e} & \R{e10.b.rr.qrr06.xmod}$\times$ / \R{e10.b.rr.qrr06.xe2e}$\times$ \\
    Exact full re-encoding (0.8B) & PyTorch & \R{e10.b.rr.exact.mod} & \R{e10.b.rr.exact.e2e} & \R{e10.b.rr.exact.xmod}$\times$ / \R{e10.b.rr.exact.xe2e}$\times$ \\
    mxbai-rerank-large-v2 & vLLM & \R{e10.b.rr.mxbai.mod} & \R{e10.b.rr.mxbai.e2e} & \R{e10.b.rr.mxbai.xmod}$\times$ / \R{e10.b.rr.mxbai.xe2e}$\times$ \\
    Qwen3-Reranker-4B & vLLM & \R{e10.b.rr.qrr4.mod} & \R{e10.b.rr.qrr4.e2e} & \R{e10.b.rr.qrr4.xmod}$\times$ / \R{e10.b.rr.qrr4.xe2e}$\times$ \\
    Qwen3-Reranker-8B & vLLM & \R{e10.b.rr.qrr8.mod} & \R{e10.b.rr.qrr8.e2e} & \R{e10.b.rr.qrr8.xmod}$\times$ / \R{e10.b.rr.qrr8.xe2e}$\times$ \\
    FIRST-7B, listwise & vLLM & \R{e10.b.rr.first.mod} & \R{e10.b.rr.first.e2e} & \R{e10.b.rr.first.xmod}$\times$ / \R{e10.b.rr.first.xe2e}$\times$ \\
    RankZephyr-7B, listwise & vLLM & \R{e10.b.rr.rankzephyr.mod} & \R{e10.b.rr.rankzephyr.e2e} & \R{e10.b.rr.rankzephyr.xmod}$\times$ / \R{e10.b.rr.rankzephyr.xe2e}$\times$ \\
    \midrule
    \multicolumn{5}{@{}l}{\textit{Reranking top \dcRrDepth{} (Table~\ref{tab:rrsota} baseline depth), queries/s, same three sets}} \\
    \ModelKey{SwatchKnack}\textbf{\sysname{} ($N=\dcRrDepth{}$)}, saved student checkpoint$^{b}$ & PyTorch & \textbf{\R{e13.e3.c128.k100.mod1}} & \textbf{\R{e13.e3.c128.k100.e2e1}} & \R{e13.e3.c128.k100_vs_k500.mod_x}$\times$ / \R{e13.e3.c128.k100_vs_k500.e2e_x}$\times$ vs.\ $N=\dcRrNc{}$ \\
    bge-reranker-v2-m3 & vLLM & \R{e10.b.rr100.bgerr.mod} & \R{e10.b.rr100.bgerr.e2e} & \R{e10.b.rr100.bgerr.xmod}$\times$ / \R{e10.b.rr100.bgerr.xe2e}$\times$ \\
    Qwen3-Reranker-0.6B & vLLM & \R{e10.b.rr100.qrr06.mod} & \R{e10.b.rr100.qrr06.e2e} & \R{e10.b.rr100.qrr06.xmod}$\times$ / \R{e10.b.rr100.qrr06.xe2e}$\times$ \\
    mxbai-rerank-large-v2 & vLLM & \R{e10.b.rr100.mxbai.mod} & \R{e10.b.rr100.mxbai.e2e} & \R{e10.b.rr100.mxbai.xmod}$\times$ / \R{e10.b.rr100.mxbai.xe2e}$\times$ \\
    Qwen3-Reranker-4B & vLLM & \R{e10.b.rr100.qrr4.mod} & \R{e10.b.rr100.qrr4.e2e} & \R{e10.b.rr100.qrr4.xmod}$\times$ / \R{e10.b.rr100.qrr4.xe2e}$\times$ \\
    Qwen3-Reranker-8B & vLLM & \R{e10.b.rr100.qrr8.mod} & \R{e10.b.rr100.qrr8.e2e} & \R{e10.b.rr100.qrr8.xmod}$\times$ / \R{e10.b.rr100.qrr8.xe2e}$\times$ \\
    FIRST-7B, listwise & vLLM & \R{e10.b.rr100.first.mod} & \R{e10.b.rr100.first.e2e} & \R{e10.b.rr100.first.xmod}$\times$ / \R{e10.b.rr100.first.xe2e}$\times$ \\
    RankZephyr-7B, listwise & vLLM & \R{e10.b.rr100.rankzephyr.mod} & \R{e10.b.rr100.rankzephyr.e2e} & \R{e10.b.rr100.rankzephyr.xmod}$\times$ / \R{e10.b.rr100.rankzephyr.xe2e}$\times$ \\
    \bottomrule
  \end{tabular}}
  \caption{\textbf{Like-for-like single-H100 serving throughput} (queued, bf16, model-only and end-to-end, speedup as
  \sysname{} over each row, model-only / end-to-end, bold marks the fastest row in each panel). End-to-end includes
  the external \sharedlist{} for standalone tagging baselines (\sysname{} and exact full re-encoding 0.8B run the in-model
  \fetchhead{}) and BM25 retrieval for every reranker, timed live in PyTorch and added via
  $1/(1/\text{model}+t_{\text{s1}})$ on vLLM (verified within \R{e11.live.maxerr}\% of live-coupled serving and paired
  with fast dense shortlists in Section~\ref{app:fastdense}). In the bottom panel (Table~\ref{tab:rrsota}'s
  top-\dcRrDepth{} baseline depth), vLLM rows report speedups against top-\dcK{} \sysname{}
  (\R{e10.b.rr.knack.mod} / \R{e10.b.rr.knack.e2e} q/s). Both 27B rows read at most \dcDocTok{} tokens. $^{a}$PyTorch is
  its faster engine end to end at top \dcK{} (vLLM: \R{e10.b.rr.bgev.mod} / \R{e10.b.rr.bgev.e2e}). $^{b}$Paired
  1-GPU matched-depth timing with saved Table~\ref{tab:rrsota} student checkpoints (\R{e13.e3.c128.k500.mod1} /
  \R{e13.e3.c128.k500.e2e1} at $N=\dcRrNc{}$, Table~\ref{tab:e3depth}).}
  \label{tab:likeforlike_speed}
\end{table}

\paragraph{Matched-depth reranking throughput ($N=\dcRrDepth{}$).}
Table~\ref{tab:e3depth} benchmarks trained Table~\ref{tab:rrsota} \sysname{} checkpoints at $N=\dcRrDepth{}$ and $N=\dcRrNc{}$ head to head against distilled Qwen3-Reranker-0.6B at $N=\dcRrDepth{}$ in both PyTorch bf16 and vLLM on the same isolated H100 GPU.
In Section~\ref{app:e6}, distilled 0.6B merges its LoRA weights directly into the bf16 base linear layers prior to serving, so timing the pinned base 0.6B architecture gives identical tensor shapes, FLOPs, latency, and GPU memory while offline CPU evaluation on the exact timed queries verifies unchanged nDCG@\dcRrMetricK{}.
To compare $N=\dcRrDepth{}$ and $N=\dcRrNc{}$ without confounds, Panels~A and~B pre-index the same top-\dcRrNc{} passage bank for both \sysname{} variants.
On Table~\ref{tab:rrsota}'s 6-split protocol, $N=\dcRrDepth{}$ runs \R{e13.e3.t4.k100_vs_q06.mod_x}$\times$ faster model-only (\R{e13.e3.t4.k100_vs_q06.e2e_x}$\times$ E2E) than PyTorch 0.6B and \R{e13.e3.t4.k100_vs_vq06.mod_x}$\times$ (\R{e13.e3.t4.k100_vs_vq06.e2e_x}$\times$ E2E) faster than vLLM 0.6B (\R{e13.e3.c128.k100_vs_vq06.mod_x}$\times$ model and \R{e13.e3.c128.k100_vs_vq06.e2e_x}$\times$ E2E under Panel~B's \dcRrPassTok{}-token cap).
Pre-indexing only top-\dcRrDepth{} candidates in Panel~C leaves nDCG@\dcRrMetricK{} identical (\R{e13.e3.b100.fiqa.ndcg} on FiQA and \R{e13.e3.b100.msm.ndcg} on MS MARCO dev) while raising MS MARCO dev model throughput by \R{e13.e3.b100.msm.mod_pct}\% (\R{e13.e3.b100.msm.p500.mod2} to \R{e13.e3.b100.msm.p100.mod2} q/s) due to higher GPU LRU state-cache locality.

\begin{table}[t]
  \centering\scriptsize
  \setlength{\tabcolsep}{2.0pt}
  \resizebox{\columnwidth}{!}{\begin{tabular}{@{}l l r r c r c@{}}
    \toprule
    System (1 H100) & Engine & Mod.\ & E2E & batch-1 p50/p95 & Peak GB & \sysname{} ($N=\dcRrDepth{}$) $\times$ \\
    \midrule
    \multicolumn{7}{@{}l}{\textit{Panel A: Table~\ref{tab:rrsota} 6-split arithmetic mean (live BM25, shared top-\dcRrNc{} bank)}} \\
    \rowcolor{OwnCell}\ModelKey{SwatchKnack}\textbf{\sysname{} ($N=\dcRrDepth{}$)} (\R{e13.e3.ndcg.k100}) & PyTorch & \textbf{\R{e13.e3.t4.k100.mod2}} & \textbf{\R{e13.e3.t4.k100.e2e2}} & \R{e13.e3.t4.k100.p50}/\R{e13.e3.t4.k100.p95} & \R{e13.e3.t4.k100.alloc_gb} & \textit{ref} \\
    \ModelKey{SwatchKnack}\sysname{} ($N=\dcRrNc{}$) (\R{e13.e3.ndcg.k500}) & PyTorch & \R{e13.e3.t4.k500.mod2} & \R{e13.e3.t4.k500.e2e2} & \R{e13.e3.t4.k500.p50}/\R{e13.e3.t4.k500.p95} & \R{e13.e3.t4.k500.alloc_gb} & \R{e13.e3.t4.k100_vs_k500.mod_x}$\times$/\R{e13.e3.t4.k100_vs_k500.e2e_x}$\times$ \\
    Distil.\ 0.6B ($N=\dcRrDepth{}$)$^{a}$ (\R{e13.e3.ndcg.q06ft}) & PyTorch & \R{e13.e3.t4.q06.mod2} & \R{e13.e3.t4.q06.e2e2} & \R{e13.e3.t4.q06.p50}/\R{e13.e3.t4.q06.p95} & \R{e13.e3.t4.q06.alloc_gb} & \R{e13.e3.t4.k100_vs_q06.mod_x}$\times$/\R{e13.e3.t4.k100_vs_q06.e2e_x}$\times$ \\
    Distil.\ 0.6B ($N=\dcRrDepth{}$)$^{a}$ (\R{e13.e3.ndcg.q06ft}) & vLLM & \R{e13.e3.t4.vq06.mod2} & \R{e13.e3.t4.vq06.e2e2} & \R{e13.e3.t4.vq06.p50}/\R{e13.e3.t4.vq06.p95} & \R{e13.e3.t4.vq06.smi_gb}$^{b}$ & \R{e13.e3.t4.k100_vs_vq06.mod_x}$\times$/\R{e13.e3.t4.k100_vs_vq06.e2e_x}$\times$ \\
    \midrule
    \multicolumn{7}{@{}l}{\textit{Panel B: 3-split \dcRrPassTok{}-token-cap geometric mean (MS MARCO dev, HotpotQA, SciFact)}} \\
    \rowcolor{OwnCell}\ModelKey{SwatchKnack}\textbf{\sysname{} ($N=\dcRrDepth{}$)} & PyTorch & \textbf{\R{e13.e3.c128.k100.mod2}} & \textbf{\R{e13.e3.c128.k100.e2e2}} & \R{e13.e3.c128.k100.p50}/\R{e13.e3.c128.k100.p95} & \R{e13.e3.t4.k100.alloc_gb} & \textit{ref} \\
    \ModelKey{SwatchKnack}\sysname{} ($N=\dcRrNc{}$) & PyTorch & \R{e13.e3.c128.k500.mod2} & \R{e13.e3.c128.k500.e2e2} & \R{e13.e3.c128.k500.p50}/\R{e13.e3.c128.k500.p95} & \R{e13.e3.t4.k500.alloc_gb} & \R{e13.e3.c128.k100_vs_k500.mod_x}$\times$/\R{e13.e3.c128.k100_vs_k500.e2e_x}$\times$ \\
    Distil.\ 0.6B ($N=\dcRrDepth{}$, cap \dcRrPassTok{}) & PyTorch & \R{e13.e3.c128.q06.mod2} & \R{e13.e3.c128.q06.e2e2} & \R{e13.e3.c128.q06.p50}/\R{e13.e3.c128.q06.p95} & \R{e13.e3.t4.q06.alloc_gb} & \R{e13.e3.c128.k100_vs_q06.mod_x}$\times$/\R{e13.e3.c128.k100_vs_q06.e2e_x}$\times$ \\
    Distil.\ 0.6B ($N=\dcRrDepth{}$, cap \dcRrPassTok{}) & vLLM & \R{e13.e3.c128.vq06.mod2} & \R{e13.e3.c128.vq06.e2e2} & \R{e13.e3.c128.vq06.p50}/\R{e13.e3.c128.vq06.p95} & \R{e13.e3.t4.vq06.smi_gb}$^{b}$ & \R{e13.e3.c128.k100_vs_vq06.mod_x}$\times$/\R{e13.e3.c128.k100_vs_vq06.e2e_x}$\times$ \\
    \midrule
    \multicolumn{7}{@{}l}{\textit{Panel C: \sysname{} ($N=\dcRrDepth{}$) bank-size control (top-\dcRrDepth{} bank vs.\ shared top-\dcRrNc{} bank)}} \\
    FiQA (top-\dcRrDepth{} vs.\ top-\dcRrNc{}) & PyTorch & \R{e13.e3.b100.fiqa.p100.mod2} & \R{e13.e3.b100.fiqa.p100.e2e2} & \R{e13.e3.b100.fiqa.p100.mod_p50}/\R{e13.e3.b100.fiqa.p500.mod_p50}$^{c}$ & \R{e13.e3.b100.fiqa.p100.alloc_gb} & \R{e13.e3.b100.fiqa.mod_x}$\times$ mod.\ \\
    MS MARCO dev (top-\dcRrDepth{} vs.\ \dcRrNc{}) & PyTorch & \R{e13.e3.b100.msm.p100.mod2} & \R{e13.e3.b100.msm.p100.e2e2} & \R{e13.e3.b100.msm.p100.mod_p50}/\R{e13.e3.b100.msm.p500.mod_p50}$^{c}$ & \R{e13.e3.b100.msm.p100.alloc_gb} & \R{e13.e3.b100.msm.mod_x}$\times$ (\R{e13.e3.b100.msm.mod_pct}\%) \\
    \bottomrule
  \end{tabular}}
  \caption{\textbf{Matched-depth passage-reranking throughput and latency at $N=\dcRrDepth{}$} (queries/s and batch-1 E2E p50/p95~ms on one isolated H100, parenthesized Panel~A scores show All-\dcRrRows{} BM25 nDCG@\dcRrMetricK{}).
  $^{a}$Pinned Qwen3-Reranker-0.6B bf16 architecture (identical shapes, FLOPs, and memory to merged LoRA).
  $^{b}$vLLM KV-cache pre-allocation at 0.90 utilization (\R{e13.e3.t4.q06.min_alloc_gb}~GiB active model and activations in PyTorch, vs.\ \R{e13.e3.t4.k100.res_gb}~GB PyTorch reserved for \sysname{} ($N=\dcRrDepth{}$)).
  $^{c}$Model-only batch-1 p50~ms (top-\dcRrDepth{} bank / shared top-\dcRrNc{} bank, vs.\ \R{e13.e3.b100.fiqa.p500.mod2} and \R{e13.e3.b100.msm.p500.mod2} model q/s on the shared bank).}
  \label{tab:e3depth}
\end{table}

\subsection{Shortlist Cost Breakdown and Fast Dense Replacement}
\label{app:fastdense}

Table~\ref{tab:r28cost} gives queued latencies for each first stage. We estimate combined throughput by adding retrieval time to reciprocal model throughput. In two live checks, Qwen3-Embedding and vLLM SFT share an H100. Predictions differ from measurements by at most \R{e11.live.maxerr}\% (Table~\ref{tab:fastdense_e2e}).
\begin{table}[t]
\centering\scriptsize
\begin{tabular}{@{}lrrr@{}}
\toprule
Dataset & Shared & Qwen3 GPU & bge GPU\\
\midrule
BANKING77 & \R{e11.s1.banking77.r28} & \R{e11.s1.banking77.q3gpu} & \R{e11.s1.banking77.bgegpu}\\
CLINC150 & \R{e11.s1.clinc150.r28} & \R{e11.s1.clinc150.q3gpu} & \R{e11.s1.clinc150.bgegpu}\\
BGC & \R{e11.s1.bgc.r28} & \R{e11.s1.bgc.q3gpu} & \R{e11.s1.bgc.bgegpu}\\
EURLex57K & \R{e11.s1.eurlex57k.r28} & \R{e11.s1.eurlex57k.q3gpu} & \R{e11.s1.eurlex57k.bgegpu}\\
MAG-CS & \R{e11.s1.magcs.r28} & \R{e11.s1.magcs.q3gpu} & \R{e11.s1.magcs.bgegpu}\\
BioDEX & \R{e11.s1.biodex.r28} & \R{e11.s1.biodex.q3gpu} & \R{e11.s1.biodex.bgegpu}\\
\bottomrule
\end{tabular}
\caption{Queued first-stage time on one H100 in ms per document including tokenization. Dense retrieval uses exact GPU top-\dcK{} search.}
\label{tab:r28cost}
\end{table}
\begin{table*}[p]
  \centering\scriptsize
  \setlength{\tabcolsep}{2.2pt}
  \resizebox{0.78\textwidth}{!}{\begin{tabular}{@{}l c c c c c@{}}
    \toprule
    Model (one H100, bf16) & Model-only & + Shared & + Qwen3 & + bge & \sysname{} $\times$ (Sh / Q3 / bge) \\
    \midrule
    \multicolumn{6}{@{}l}{\textit{Analytical end-to-end docs/s, geometric mean over \numword{\R{e11.tag6.n}} benchmarks}} \\
    \ModelKey{SwatchKnack}\textbf{\sysname{}}, one pass (PyTorch) & \R{e10.b.tag.knack.mod} & \multicolumn{3}{c}{\textbf{\R{e11.ana.knack}} (\fetchhead{} in-model)} & \\
    Zero-shot 0.8B, letter (vLLM) & \textbf{\R{e11.ana.zs08.mod}} & \R{e11.ana.zs08.r28} & \R{e11.ana.zs08.q3} & \R{e11.ana.zs08.bge} & \R{e11.ana.zs08.x.r28}$\times$ / \R{e11.ana.zs08.x.q3}$\times$ / \R{e11.ana.zs08.x.bge}$\times$ \\
    0.8B Distilled SFT, gen.\ (vLLM) & \R{e11.ana.sft08.mod} & \R{e11.ana.sft08.r28} & \R{e11.ana.sft08.q3} & \R{e11.ana.sft08.bge} & \R{e11.ana.sft08.x.r28}$\times$ / \R{e11.ana.sft08.x.q3}$\times$ / \R{e11.ana.sft08.x.bge}$\times$ \\
    27B, letter readout (vLLM) & \R{e11.ana.q27let.mod} & \R{e11.ana.q27let.r28} & \R{e11.ana.q27let.q3} & \R{e11.ana.q27let.bge} & \R{e11.ana.q27let.x.r28}$\times$ / \R{e11.ana.q27let.x.q3}$\times$ / \R{e11.ana.q27let.x.bge}$\times$ \\
    27B, generation (vLLM) & \R{e11.ana.q27gen.mod} & \R{e11.ana.q27gen.r28} & \R{e11.ana.q27gen.q3} & \R{e11.ana.q27gen.bge} & \R{e11.ana.q27gen.x.r28}$\times$ / \R{e11.ana.q27gen.x.q3}$\times$ / \R{e11.ana.q27gen.x.bge}$\times$ \\
    \midrule
    \multicolumn{6}{@{}l}{\textit{Live-coupled single-GPU check: vLLM 0.8B Distilled SFT + Qwen3-Embedding-0.6B}} \\
    Benchmark & Model-only & Stage-1 ms & Predicted & Measured & Measured / predicted \\
    \cmidrule(lr){1-6}
    BGC & \R{e11.live.bgc.mod} & \R{e11.live.bgc.s1ms} & \R{e11.live.bgc.pred} & \R{e11.live.bgc.meas} & \R{e11.live.bgc.ratio} \\
    BioDEX & \R{e11.live.biodex.mod} & \R{e11.live.biodex.s1ms} & \R{e11.live.biodex.pred} & \R{e11.live.biodex.meas} & \R{e11.live.biodex.ratio} \\
    \bottomrule
  \end{tabular}}
  \caption{\textbf{Single-H100 end-to-end tagging throughput on fast GPU dense shortlists} (docs/s, higher is faster). Top: Table~\ref{tab:likeforlike_speed}'s vLLM model-only rows combined per benchmark via $1/(1/\text{model}+t_{\text{s1}})$ with Table~\ref{tab:r28cost}'s queued stage-1 latencies (exact GPU top-\dcK{} for Qwen3-Embedding-0.6B and bge-small, and same-node \sharedlist{} timing, vs.\ \R{e11.ana.sft08.r28x10} docs/s and \R{e11.ana.sft08.x.r28x10}$\times$ on Table~\ref{tab:likeforlike_speed}'s \sharedlist{} run for 0.8B SFT). Bottom: live-coupled verification running stage-1 retrieval and vLLM 0.8B SFT sequentially per chunk on the same H100.}
  \label{tab:fastdense_e2e}
\end{table*}
\paragraph{Accuracy and recall on fast dense shortlists.}
Speeding up external retrieval by pooling each document into one vector loses multi-label and large-vocabulary coverage
even when the student is retrained end to end on the fast shortlist (Table~\ref{tab:fastdense_acc}). To make each
dense-shortlist baseline completely independent of the \sharedlist{}, we relabeled \R{e11.b0.ndocs} stream documents
across the \R{e11.grp.b0_9.n} shortlist-restricted benchmarks (\R{e11.b0.ntables} shortlist-specific 27B label sets, one per
embedder and benchmark, while reusing the unrestricted all-tag 27B label sets on the other \R{e11.grp.cached10.n}
sets) and trained 0.8B Distilled SFT (\dcCdLarge{} teacher labels, three random seeds, matching Section~\ref{app:samebb})
directly on each embedder's stream top-\dcK{} before evaluating on its test top-\dcK{}. Across all \R{e11.nsets} benchmarks, the largest losses in recall occur above \dcMidMax{} tags (Table~\ref{tab:fastdense_acc}).
\begin{table*}[p]
  \centering\scriptsize
  \setlength{\tabcolsep}{2.6pt}
  \resizebox{\textwidth}{!}{\begin{tabular}{@{}l r @{\hspace{3pt}} >{\columncolor{OwnCell}}c c c c c @{\hspace{3pt}}!{\color{black!45}\vrule width 0.5pt}@{\hspace{3pt}} c c @{\hspace{3pt}}!{\color{black!45}\vrule width 0.5pt}@{\hspace{3pt}} c c c c@{}}
    \toprule
    & & \multicolumn{5}{c}{\textbf{Test score at $\le$\dcCdLarge{} teacher calls}} & \multicolumn{2}{c}{\textbf{\sysname{} $\Delta$}} & \multicolumn{4}{c}{\textbf{Gold shortlist recall@\dcK{}}} \\
    \cmidrule(lr){3-7}\cmidrule(lr){8-9}\cmidrule(l){10-13}
    Benchmark & $|\mathcal{V}|$ & \ModelKey{SwatchKnack}\textbf{\sysname{}} & SFT+Q3 & SFT+bge & SFT+Shared & SFT+Learned & vs.\ Q3 & vs.\ bge & Learned & Shared & Q3 & bge \\
    \midrule
    \multicolumn{13}{@{}l}{\textit{$\le$\dcAllFit{} tags (all fit in \dcK{})}} \\
    Enron-Spam & \R{data.enron.tags} & \R{e11.acc.enron.knack} & \R{e11.acc.enron.q3} & \R{e11.acc.enron.bge} & \R{e11.acc.enron.r28} & \R{e11.acc.enron.ownlist} & \R{e11.acc.enron.knack_vs_q3.d} & \R{e11.acc.enron.knack_vs_bge.d} & \R{e11.rec50.enron.own} & \R{e11.rec50.enron.r28} & \R{e11.rec50.enron.q3} & \R{e11.rec50.enron.bge} \\
    SMS Spam & \R{data.sms.tags} & \R{e11.acc.sms.knack} & \R{e11.acc.sms.q3} & \R{e11.acc.sms.bge} & \R{e11.acc.sms.r28} & \R{e11.acc.sms.ownlist} & \R{e11.acc.sms.knack_vs_q3.d} & \R{e11.acc.sms.knack_vs_bge.d} & \R{e11.rec50.sms.own} & \R{e11.rec50.sms.r28} & \R{e11.rec50.sms.q3} & \R{e11.rec50.sms.bge} \\
    AG News & \R{data.agnews.tags} & \R{e11.acc.agnews.knack} & \R{e11.acc.agnews.q3} & \R{e11.acc.agnews.bge} & \R{e11.acc.agnews.r28} & \R{e11.acc.agnews.ownlist} & \R{e11.acc.agnews.knack_vs_q3.d} & \R{e11.acc.agnews.knack_vs_bge.d} & \R{e11.rec50.agnews.own} & \R{e11.rec50.agnews.r28} & \R{e11.rec50.agnews.q3} & \R{e11.rec50.agnews.bge} \\
    20NG & \R{data.ng20.tags} & \R{e11.acc.ng20.knack} & \R{e11.acc.ng20.q3} & \R{e11.acc.ng20.bge} & \R{e11.acc.ng20.r28} & \R{e11.acc.ng20.ownlist} & \R{e11.acc.ng20.knack_vs_q3.d} & \R{e11.acc.ng20.knack_vs_bge.d} & \R{e11.rec50.ng20.own} & \R{e11.rec50.ng20.r28} & \R{e11.rec50.ng20.q3} & \R{e11.rec50.ng20.bge} \\
    MultiEURLEX L1 & \R{data.mel1.tags} & \R{e11.acc.mel1.knack} & \R{e11.acc.mel1.q3} & \R{e11.acc.mel1.bge} & \R{e11.acc.mel1.r28} & \R{e11.acc.mel1.ownlist} & \R{e11.acc.mel1.knack_vs_q3.d} & \R{e11.acc.mel1.knack_vs_bge.d} & \R{e11.rec50.mel1.own} & \R{e11.rec50.mel1.r28} & \R{e11.rec50.mel1.q3} & \R{e11.rec50.mel1.bge} \\
    \cmidrule(lr){1-13}
    \multicolumn{2}{@{}l}{\textit{mean, \numword{\R{e11.grp.vle50.n}} sets}} & \R{e11.acc.vle50.knack} & \R{e11.acc.vle50.q3} & \R{e11.acc.vle50.bge} & \R{e11.acc.vle50.r28} & \textbf{\R{e11.acc.vle50.ownlist}} & \R{e11.acc.vle50.knack_vs_q3.d} & \R{e11.acc.vle50.knack_vs_bge.d} & \textbf{\R{e11.rec50.vle50.own}} & \textbf{\R{e11.rec50.vle50.r28}} & \textbf{\R{e11.rec50.vle50.q3}} & \textbf{\R{e11.rec50.vle50.bge}} \\
    \midrule
    \multicolumn{13}{@{}l}{\textit{\dcMidMin{} to \dcMidMax{} tags}} \\
    AAPD & \R{data.aapd.tags} & \R{e11.acc.aapd.knack} & \R{e11.acc.aapd.q3} & \R{e11.acc.aapd.bge} & \R{e11.acc.aapd.r28} & \R{e11.acc.aapd.ownlist} & \R{e11.acc.aapd.knack_vs_q3.d} & \R{e11.acc.aapd.knack_vs_bge.d} & \R{e11.rec50.aapd.own} & \R{e11.rec50.aapd.r28} & \R{e11.rec50.aapd.q3} & \R{e11.rec50.aapd.bge} \\
    MASSIVE en-US$^{b}$ & \R{data.massive_en.tags} & \R{e11.acc.massive_en.knack} & \R{e11.acc.massive_en.q3} & \R{e11.acc.massive_en.bge} & \R{e11.acc.massive_en.r28} & \R{e11.acc.massive_en.ownlist} & \R{e11.acc.massive_en.knack_vs_q3.d} & \R{e11.acc.massive_en.knack_vs_bge.d} & \R{e11.rec50.massive_en.own} & \R{e11.rec50.massive_en.r28} & \R{e11.rec50.massive_en.q3} & \R{e11.rec50.massive_en.bge} \\
    MPST & \R{data.mpst.tags} & \R{e11.acc.mpst.knack} & \R{e11.acc.mpst.q3} & \R{e11.acc.mpst.bge} & \R{e11.acc.mpst.r28} & \R{e11.acc.mpst.ownlist} & \R{e11.acc.mpst.knack_vs_q3.d} & \R{e11.acc.mpst.knack_vs_bge.d} & \R{e11.rec50.mpst.own} & \R{e11.rec50.mpst.r28} & \R{e11.rec50.mpst.q3} & \R{e11.rec50.mpst.bge} \\
    BANKING77$^{b}$ & \R{data.banking77.tags} & \R{e11.acc.banking77.knack} & \R{e11.acc.banking77.q3} & \R{e11.acc.banking77.bge} & \R{e11.acc.banking77.r28} & \R{e11.acc.banking77.ownlist} & \R{e11.acc.banking77.knack_vs_q3.d} & \R{e11.acc.banking77.knack_vs_bge.d} & \R{e11.rec50.banking77.own} & \R{e11.rec50.banking77.r28} & \R{e11.rec50.banking77.q3} & \R{e11.rec50.banking77.bge} \\
    EURLEX-100 & \R{data.eurlex100.tags} & \R{e11.acc.eurlex100.knack} & \R{e11.acc.eurlex100.q3} & \R{e11.acc.eurlex100.bge} & \R{e11.acc.eurlex100.r28} & \R{e11.acc.eurlex100.ownlist} & \R{e11.acc.eurlex100.knack_vs_q3.d} & \R{e11.acc.eurlex100.knack_vs_bge.d} & \R{e11.rec50.eurlex100.own} & \R{e11.rec50.eurlex100.r28} & \R{e11.rec50.eurlex100.q3} & \R{e11.rec50.eurlex100.bge} \\
    Reuters-21578 & \R{data.reuters.tags} & \R{e11.acc.reuters.knack} & \R{e11.acc.reuters.q3} & \R{e11.acc.reuters.bge} & \R{e11.acc.reuters.r28} & \R{e11.acc.reuters.ownlist} & \R{e11.acc.reuters.knack_vs_q3.d} & \R{e11.acc.reuters.knack_vs_bge.d} & \R{e11.rec50.reuters.own} & \R{e11.rec50.reuters.r28} & \R{e11.rec50.reuters.q3} & \R{e11.rec50.reuters.bge} \\
    BGC & \R{data.bgc.tags} & \R{e11.acc.bgc.knack} & \R{e11.acc.bgc.q3} & \R{e11.acc.bgc.bge} & \R{e11.acc.bgc.r28} & \R{e11.acc.bgc.ownlist} & \R{e11.acc.bgc.knack_vs_q3.d} & \R{e11.acc.bgc.knack_vs_bge.d} & \R{e11.rec50.bgc.own} & \R{e11.rec50.bgc.r28} & \R{e11.rec50.bgc.q3} & \R{e11.rec50.bgc.bge} \\
    CLINC150$^{b}$ & \R{data.clinc150.tags} & \R{e11.acc.clinc150.knack} & \R{e11.acc.clinc150.q3} & \R{e11.acc.clinc150.bge} & \R{e11.acc.clinc150.r28} & \R{e11.acc.clinc150.ownlist} & \R{e11.acc.clinc150.knack_vs_q3.d} & \R{e11.acc.clinc150.knack_vs_bge.d} & \R{e11.rec50.clinc150.own} & \R{e11.rec50.clinc150.r28} & \R{e11.rec50.clinc150.q3} & \R{e11.rec50.clinc150.bge} \\
    \cmidrule(lr){1-13}
    \multicolumn{2}{@{}l}{\textit{mean, \numword{\R{e11.grp.v51_150.n}} sets}} & \textbf{\R{e11.acc.v51_150.knack}} & \R{e11.acc.v51_150.q3} & \R{e11.acc.v51_150.bge} & \R{e11.acc.v51_150.r28} & \R{e11.acc.v51_150.ownlist} & \R{e11.acc.v51_150.knack_vs_q3.d} & \R{e11.acc.v51_150.knack_vs_bge.d} & \textbf{\R{e11.rec50.v51_150.own}} & \R{e11.rec50.v51_150.r28} & \R{e11.rec50.v51_150.q3} & \R{e11.rec50.v51_150.bge} \\
    \midrule
    \multicolumn{13}{@{}l}{\textit{more than \dcMidMax{} tags}} \\
    MultiEURLEX L3$^{b}$ & \R{data.mel3.tags} & \R{e11.acc.mel3.knack} & \R{e11.acc.mel3.q3} & \R{e11.acc.mel3.bge} & \R{e11.acc.mel3.r28} & \R{e11.acc.mel3.ownlist} & \R{e11.acc.mel3.knack_vs_q3.d} & \R{e11.acc.mel3.knack_vs_bge.d} & \R{e11.rec50.mel3.own} & \R{e11.rec50.mel3.r28} & \R{e11.rec50.mel3.q3} & \R{e11.rec50.mel3.bge} \\
    EURLex57K$^{b}$ & \R{data.eurlex57k.tags} & \R{e11.acc.eurlex57k.knack} & \R{e11.acc.eurlex57k.q3} & \R{e11.acc.eurlex57k.bge} & \R{e11.acc.eurlex57k.r28} & \R{e11.acc.eurlex57k.ownlist} & \R{e11.acc.eurlex57k.knack_vs_q3.d} & \R{e11.acc.eurlex57k.knack_vs_bge.d} & \R{e11.rec50.eurlex57k.own} & \R{e11.rec50.eurlex57k.r28} & \R{e11.rec50.eurlex57k.q3} & \R{e11.rec50.eurlex57k.bge} \\
    MAG-CS$^{b}$ & \R{data.magcs.tags} & \R{e11.acc.magcs.knack} & \R{e11.acc.magcs.q3} & \R{e11.acc.magcs.bge} & \R{e11.acc.magcs.r28} & \R{e11.acc.magcs.ownlist} & \R{e11.acc.magcs.knack_vs_q3.d} & \R{e11.acc.magcs.knack_vs_bge.d} & \R{e11.rec50.magcs.own} & \R{e11.rec50.magcs.r28} & \R{e11.rec50.magcs.q3} & \R{e11.rec50.magcs.bge} \\
    PubMed-MeSH$^{b}$ & \R{data.mesh.tags} & \R{e11.acc.mesh.knack} & \R{e11.acc.mesh.q3} & \R{e11.acc.mesh.bge} & \R{e11.acc.mesh.r28} & \R{e11.acc.mesh.ownlist} & \R{e11.acc.mesh.knack_vs_q3.d} & \R{e11.acc.mesh.knack_vs_bge.d} & \R{e11.rec50.mesh.own} & \R{e11.rec50.mesh.r28} & \R{e11.rec50.mesh.q3} & \R{e11.rec50.mesh.bge} \\
    BioDEX$^{b}$ & \R{data.biodex.tags} & \R{e11.acc.biodex.knack} & \R{e11.acc.biodex.q3} & \R{e11.acc.biodex.bge} & \R{e11.acc.biodex.r28} & \R{e11.acc.biodex.ownlist} & \R{e11.acc.biodex.knack_vs_q3.d} & \R{e11.acc.biodex.knack_vs_bge.d} & \R{e11.rec50.biodex.own} & \R{e11.rec50.biodex.r28} & \R{e11.rec50.biodex.q3} & \R{e11.rec50.biodex.bge} \\
    CodiEsp$^{b,\dagger}$ & \R{data.codiesp.tags} & \R{e11.acc.codiesp.knack} & \R{e11.acc.codiesp.q3} & \R{e11.acc.codiesp.bge} & \R{e11.acc.codiesp.r28} & \R{e11.acc.codiesp.ownlist} & \R{e11.acc.codiesp.knack_vs_q3.d} & \R{e11.acc.codiesp.knack_vs_bge.d} & \R{e11.rec50.codiesp.own} & \R{e11.rec50.codiesp.r28} & \R{e11.rec50.codiesp.q3} & \R{e11.rec50.codiesp.bge} \\
    \cmidrule(lr){1-13}
    \multicolumn{2}{@{}l}{\textit{mean, \numword{\R{e11.grp.vgt150.n}} sets}} & \textbf{\R{e11.acc.vgt150.knack}} & \R{e11.acc.vgt150.q3} & \R{e11.acc.vgt150.bge} & \R{e11.acc.vgt150.r28} & \R{e11.acc.vgt150.ownlist} & \R{e11.acc.vgt150.knack_vs_q3.d} & \R{e11.acc.vgt150.knack_vs_bge.d} & \textbf{\R{e11.rec50.vgt150.own}} & \R{e11.rec50.vgt150.r28} & \R{e11.rec50.vgt150.q3} & \R{e11.rec50.vgt150.bge} \\
    \midrule
    \multicolumn{2}{@{}l}{Single-label (\R{e11.grp.single7.n})} & \textbf{\R{e11.acc.single7.knack}} & \R{e11.acc.single7.q3} & \R{e11.acc.single7.bge} & \R{e11.acc.single7.r28} & \R{e11.acc.single7.ownlist} & \R{e11.acc.single7.knack_vs_q3.d} & \R{e11.acc.single7.knack_vs_bge.d} & \textbf{\R{e11.rec50.single7.own}} & \R{e11.rec50.single7.r28} & \R{e11.rec50.single7.q3} & \R{e11.rec50.single7.bge} \\
    \multicolumn{2}{@{}l}{Multi-label (\R{e11.grp.multi12.n})} & \textbf{\R{e11.acc.multi12.knack}} & \R{e11.acc.multi12.q3} & \R{e11.acc.multi12.bge} & \R{e11.acc.multi12.r28} & \R{e11.acc.multi12.ownlist} & \R{e11.acc.multi12.knack_vs_q3.d} & \R{e11.acc.multi12.knack_vs_bge.d} & \textbf{\R{e11.rec50.multi12.own}} & \R{e11.rec50.multi12.r28} & \R{e11.rec50.multi12.q3} & \R{e11.rec50.multi12.bge} \\
    \multicolumn{2}{@{}l}{Development (\R{e11.grp.dev5.n})} & \textbf{\R{e11.acc.dev5.knack}} & \R{e11.acc.dev5.q3} & \R{e11.acc.dev5.bge} & \R{e11.acc.dev5.r28} & \R{e11.acc.dev5.ownlist} & \R{e11.acc.dev5.knack_vs_q3.d} & \R{e11.acc.dev5.knack_vs_bge.d} & \textbf{\R{e11.rec50.dev5.own}} & \R{e11.rec50.dev5.r28} & \R{e11.rec50.dev5.q3} & \R{e11.rec50.dev5.bge} \\
    \multicolumn{2}{@{}l}{Held-out (\R{e11.grp.held14.n})} & \textbf{\R{e11.acc.held14.knack}} & \R{e11.acc.held14.q3} & \R{e11.acc.held14.bge} & \R{e11.acc.held14.r28} & \R{e11.acc.held14.ownlist} & \R{e11.acc.held14.knack_vs_q3.d} & \R{e11.acc.held14.knack_vs_bge.d} & \textbf{\R{e11.rec50.held14.own}} & \R{e11.rec50.held14.r28} & \R{e11.rec50.held14.q3} & \R{e11.rec50.held14.bge} \\
    \multicolumn{2}{@{}l}{Shortlist-specific 27B labels (\R{e11.grp.b0_9.n})$^{b}$} & \textbf{\R{e11.acc.b0_9.knack}} & \R{e11.acc.b0_9.q3} & \R{e11.acc.b0_9.bge} & \R{e11.acc.b0_9.r28} & \R{e11.acc.b0_9.ownlist} & \R{e11.acc.b0_9.knack_vs_q3.d} & \R{e11.acc.b0_9.knack_vs_bge.d} & \textbf{\R{e11.rec50.b0_9.own}} & \R{e11.rec50.b0_9.r28} & \R{e11.rec50.b0_9.q3} & \R{e11.rec50.b0_9.bge} \\
    \multicolumn{2}{@{}l}{Reused all-tag 27B labels (\R{e11.grp.cached10.n})} & \textbf{\R{e11.acc.cached10.knack}} & \R{e11.acc.cached10.q3} & \R{e11.acc.cached10.bge} & \R{e11.acc.cached10.r28} & \R{e11.acc.cached10.ownlist} & \R{e11.acc.cached10.knack_vs_q3.d} & \R{e11.acc.cached10.knack_vs_bge.d} & \textbf{\R{e11.rec50.cached10.own}} & \R{e11.rec50.cached10.r28} & \R{e11.rec50.cached10.q3} & \R{e11.rec50.cached10.bge} \\
    \multicolumn{2}{@{}l}{Speed subset (\R{e11.tag6.n})} & \textbf{\R{e11.acc.tag6.knack}} & \R{e11.acc.tag6.q3} & \R{e11.acc.tag6.bge} & \R{e11.acc.tag6.r28} & \R{e11.acc.tag6.ownlist} & \R{e11.acc.tag6.knack_vs_q3.d} & \R{e11.acc.tag6.knack_vs_bge.d} & \textbf{\R{e11.rec50.tag6.own}} & \R{e11.rec50.tag6.r28} & \R{e11.rec50.tag6.q3} & \R{e11.rec50.tag6.bge} \\
    \midrule
    \multicolumn{2}{@{}l}{\textbf{Mean, all \R{e11.nsets} sets}$^{\ast}$} & \textbf{\R{e11.acc.all19.knack}} & \R{e11.acc.all19.q3} & \R{e11.acc.all19.bge} & \R{e11.acc.all19.r28} & \R{e11.acc.all19.ownlist} & \R{e11.acc.all19.knack_vs_q3.d} & \R{e11.acc.all19.knack_vs_bge.d} & \textbf{\R{e11.rec50.all19.own}} & \R{e11.rec50.all19.r28} & \R{e11.rec50.all19.q3} & \R{e11.rec50.all19.bge} \\
    \multicolumn{3}{@{}l}{\sysname{} minus column (95\% CI, W/T/L)} & \dci{\R{e11.acc.all19.knack_vs_q3.d}}{\R{e11.acc.all19.knack_vs_q3.ci}} & \dci{\R{e11.acc.all19.knack_vs_bge.d}}{\R{e11.acc.all19.knack_vs_bge.ci}} & \dci{\R{samebb.b2000.vs_seqkd_sh}}{\R{samebb.b2000.vs_seqkd_sh.ci}} & \dci{\R{samebb.b2000.vs_seqkd_own}}{\R{samebb.b2000.vs_seqkd_own.ci}} & \R{e11.acc.all19.knack_vs_q3.wtl} & \R{e11.acc.all19.knack_vs_bge.wtl} & & \dci{\R{e11.rec50.all19.own_vs_r28.d}}{\R{e11.rec50.all19.own_vs_r28.ci}} & & \\
    \addlinespace[1.5pt]
    \multicolumn{3}{@{}l}{Dense minus Shared (95\% CI, W/T/L)} & \dci{\R{e11.acc.all19.q3_vs_r28.d}}{\R{e11.acc.all19.q3_vs_r28.ci}} & \dci{\R{e11.acc.all19.bge_vs_r28.d}}{\R{e11.acc.all19.bge_vs_r28.ci}} & & & \R{e11.acc.all19.q3_vs_r28.wtl} & \R{e11.acc.all19.bge_vs_r28.wtl} & & & \dci{\R{e11.rec50.all19.q3_vs_r28.d}}{\R{e11.rec50.all19.q3_vs_r28.ci}} & \dci{\R{e11.rec50.all19.bge_vs_r28.d}}{\R{e11.rec50.all19.bge_vs_r28.ci}} \\
    \bottomrule
  \end{tabular}}
  \caption{\textbf{End-to-end test accuracy and gold shortlist recall@\dcK{} on fast single-vector dense shortlists across all \R{e11.nsets} benchmarks} (single-label accuracy or multi-label nDCG@5, three-seed mean at the \dcCdLarge{}-label cap, higher is better, bold marks best group mean). \textit{SFT+Q3} and \textit{SFT+bge} train and evaluate Qwen3.5-0.8B LoRA Distilled SFT (Section~\ref{app:samebb}) on Qwen3-Embedding-0.6B and bge-small-en-v1.5 exact top-\dcK{} shortlists, compared against deployed \sysname{} (Table~\ref{tab:frontier}'s $\le$\dcCdLarge{}-call row) and Table~\ref{tab:samebb19}'s Distilled SFT rows on the \sharedlist{} (\textit{SFT+Shared}) and \sysname{}'s \ownlist{} (\textit{SFT+Learned}). $^{b}$Shortlist-specific 27B label sets built on each embedder's own shortlist (\R{e11.b0.ntables} label sets, \R{e11.b0.ndocs} relabeled stream documents), whereas the other \R{e11.grp.cached10.n} sets reuse unrestricted all-tag 27B label sets. $^{\ast}$\sysname{} averages \R{t2pa.cd.c2000.mean} calls. $^{\dagger}$\R{kt.codiesp.nstream}-document stream.}
  \label{tab:fastdense_acc}
\end{table*}

\paragraph{Runtime verification.}\label{app:framework}\label{sec:fwdetail}\label{sec:framework}
We checked the standalone package on BANKING77, AAPD and FiQA. Using the default config, score differences from the reported benchmark runs are \R{fe.new.p1.db}, \R{fe.new.p2.db} and \R{fe.new.p3.db}. Supplementary tables S17 to S18 give the configuration and paired checks.

\end{document}